%% file: main.tex
\pdfoutput=1
\documentclass[10pt]{wlscirep}
\usepackage[utf8]{inputenc}
\usepackage[T1]{fontenc}
\usepackage{colortbl}
\usepackage{bm}
\usepackage{marvosym}
\usepackage{booktabs}
\usepackage{multirow}
\usepackage{makecell}
\usepackage{longtable}
\usepackage{tabularx}
\usepackage{graphicx}
\usepackage{caption}
\usepackage{lineno}
\usepackage[most]{tcolorbox}
\usepackage{fvextra}
\usepackage{xspace}
\usepackage{placeins}

\newsavebox{\SmartXTableBox}
\newcommand{\SmartXFitTable}[2]{%
  \sbox{\SmartXTableBox}{#2}%
  \ifdim\wd\SmartXTableBox>#1\relax
    \resizebox{#1}{!}{\usebox{\SmartXTableBox}}%
  \else
    \usebox{\SmartXTableBox}%
  \fi
}

\newsavebox{\SmartXImageBox}
\newsavebox{\SmartXCaptionBox}
\newcommand{\SmartXFigure}[3]{%
  \sbox{\SmartXImageBox}{\includegraphics[width=\textwidth,height=0.95\textheight,keepaspectratio]{#1}}%
  \setbox\SmartXCaptionBox=\vbox{\hsize=\textwidth
    \captionsetup{font=small,hypcap=false}%
    \captionof{figure}{#2}\label{#3}}%
  \ifdim\dimexpr\ht\SmartXImageBox+\dp\SmartXImageBox+\ht\SmartXCaptionBox+\dp\SmartXCaptionBox\relax<\textheight
    \begin{figure}[!tp]\centering
      \usebox{\SmartXImageBox}\par\nointerlineskip\usebox{\SmartXCaptionBox}
    \end{figure}%
  \else
    \begin{figure}[p]\centering\usebox{\SmartXImageBox}\end{figure}%
    \begin{figure}[!t]\usebox{\SmartXCaptionBox}\end{figure}%
  \fi
}

\usepackage[ruled,vlined]{algorithm2e}
\usepackage{amsmath, amssymb}
\SetKwInput{KwInput}{Input}
\SetKwInput{KwOutput}{Output}

\definecolor{graycolor}{gray}{.95}
\newcommand{\grayrow}{\rowcolor[gray]{.95}}

\title{SmartX: an open vision--language foundation model for real-world multi-anatomy X-ray interpretation}

\author[1,*]{Zhixuan Chen}
\author[2,*]{Weihong Huang}
\author[1,*]{Moo Hyun Son}
\author[1]{Sunan He}
\author[1]{Yequan Bie}
\author[1]{Haibo Jin}
\author[1]{Junlin Hou}
\author[1]{Linshan Wu}
\author[1]{Yihui Wang}
\author[1]{Yuxiang Nie}
\author[1]{Shu Yang}
\author[1]{Zelin Qiu}
\author[3]{Bin Li}
\author[3]{Linglong Chen}
\author[2]{Qiang Ye}
\author[2]{Rui Zhang}
\author[3]{Xiao Liang}
\author[3]{Yanyan Zhu}
\author[3]{Zheng Bi}
\author[2]{Zhiruo Zhang}
\author[4]{Haimei Chen}
\author[5]{Kanrong Yang}
\author[6]{Nianlan Cheng}
\author[7]{Wenjian Tang}
\author[7]{Yixiu Pei}
\author[8]{Chenlei Zhang}
\author[9]{Chun Lei}
\author[10]{Fang Yu}
\author[11]{Feifei Zhou}
\author[12]{Huafang Guan}
\author[13]{Jianlong Ouyang}
\author[14]{Jie Xu}
\author[15]{Ting He}
\author[16]{Yinsheng Wu}
\author[17]{Keith Wan-Hang Chiu}
\author[18]{Neeraj Ramesh Mahboobani}
\author[19]{Varut Vardhanabhuti}
\author[3,\Letter]{Lin Wu}
\author[2,\Letter]{Yinghua Zhao}
\author[1,20,21,22,23,24,\Letter]{Hao Chen}

\affil[1]{Department of Computer Science and Engineering, The Hong Kong University of Science and Technology, Hong Kong, China}
\affil[2]{Department of Radiology, The Third Affiliated Hospital, Southern Medical University, Guangzhou, China}
\affil[3]{Department of Radiology, The First Affiliated Hospital, Jiangxi Medical College, Nanchang University, Nanchang, China}
\affil[4]{Department of Radiology, The Third Affiliated Hospital, Sun Yat-Sen University, Guangzhou, China}
\affil[5]{Department of Radiology, The Second People's Hospital of Foshan, Affiliated Foshan Hospital of Guangdong Pharmaceutical University, Foshan, China}
\affil[6]{Department of Radiology, Affiliated Hospital of Zunyi Medical University, Zunyi, China}
\affil[7]{Medical Imaging Center, Ganzhou People's Hospital, Ganzhou Hospital-Nanfang Hospital, Southern Medical University, Ganzhou, China}
\affil[8]{Department of Radiology, Gaoxin Hospital, The First Affiliated Hospital of Nanchang University, Nanchang, China}
\affil[9]{Department of Radiology, Gao'an People's Hospital, Yichun, China}
\affil[10]{Department of Radiology, Poyang County People's Hospital, Shangrao, China}
\affil[11]{Department of Radiology, Shangrao People's Hospital, Shangrao, China}
\affil[12]{Department of Radiology, Affiliated Hospital, Jiangxi University of Traditional Chinese Medicine, Nanchang, China}
\affil[13]{Department of Radiology, Affiliated Hospital of Jiujiang University, Jiujiang, China}
\affil[14]{Department of Radiology, Affiliated Rehabilitation Hospital of Nanchang University, Nanchang, China}
\affil[15]{Department of Radiology, Pingxiang People's Hospital, Pingxiang, China}
\affil[16]{Department of Radiology, Gongqingcheng People's Hospital, Jiujiang, China}
\affil[17]{Department of Diagnostic and Interventional Radiology, Queen Elizabeth Hospital, Hong Kong, China}
\affil[18]{Department of Imaging and Interventional Radiology, Faculty of Medicine, The Chinese University of Hong Kong, Hong Kong, China}
\affil[19]{Department of Diagnostic Radiology, The University of Hong Kong, Hong Kong, China}
\affil[20]{Department of Chemical and Biological Engineering, The Hong Kong University of Science and Technology, Hong Kong, China}
\affil[21]{Division of Life Science, The Hong Kong University of Science and Technology, Hong Kong, China}
\affil[22]{HKUST Shenzhen-Hong Kong Collaborative Innovation Research Institute, Futian, Shenzhen, China}
\affil[23]{State Key Laboratory of Nervous System Disorders, The Hong Kong University of Science and Technology, Hong Kong, China}
\affil[24]{SIAT-HKUST Joint Laboratory for Brain Science, The Hong Kong University of Science and Technology, Hong Kong, China}

\affil[*]{These authors contributed equally to this work.}
\affil[\Letter]{Corresponding Authors}
\affil[ ]{Lead Contact: Hao Chen (jhc@ust.hk)}
\newcommand{\ours}{SmartX\xspace}
\begin{abstract}
Routine radiographic interpretation spans diverse anatomical regions, yet existing foundation models have largely focused on chest imaging, with limited evidence of clinical utility elsewhere. Here we present \ours{}, an open vision--language foundation model pretrained on the largest anatomically diverse X-ray--report corpus among its peers, comprising 2.7~million radiographs spanning 10 anatomical regions. Across 78 tasks covering classification, detection, report generation and image--text retrieval, \ours{} outperformed comparators in each task category. In internal clinical validation, \ours{} achieved the highest AUROCs of 85.0--94.7\% for abnormality classification in all 10 regions, while identifying coexisting abnormalities more completely with fewer false-positive predictions. Strong generalization was observed across 14 external centers, with a substantial mean AUROC gain of 8.72 percentage points (95\% CI, 7.49--9.84) over the strongest comparator. In a prospective study of 7,557 examinations, \ours{} sustained robust AUROC gains: 6.16 percentage points (95\% CI, 4.49--7.83) at 1 internal center and a mean of 8.45 percentage points (95\% CI, 6.73--9.92) across 4 external centers. \ours{} also showed potential for disease-specific clinical triage, identifying 27.3--56.1\% of examinations for rule-out (negative predictive values, 98.5--100\%) and prioritizing rule-in groups for review (positive predictive values, 80.6--100\%) in external prospective cohorts. In a randomized crossover reader study involving 10 radiologists and 6,400 individual readings of radiographs from multiple anatomical regions, \ours{} assistance increased macro balanced accuracy by 7.0 percentage points while reducing reading time by 8.4\% versus unaided reading. \ours{} also significantly improved inter-reader agreement (Fleiss' $\kappa$, 0.537 to 0.687) and narrowed the balanced accuracy gap between junior and senior radiologists from 5.4 to 2.6 percentage points. These findings support \ours{} as a generalizable foundation model for more accurate, efficient and consistent radiographic interpretation across diverse anatomical regions.
\end{abstract}


\begin{document}

\maketitle

\input{sections/introduction}
\input{sections/results}

\input{sections/discussions}
\FloatBarrier
\input{sections/methods}

\section*{Ethics Approval}
This study was reviewed and approved by the relevant institutional ethics committees, including the Human and Artefacts Research Ethics Committee of The Hong Kong University of Science and Technology, the ethics committee of the Third Affiliated Hospital of Southern Medical University, and the ethics committee of the First Affiliated Hospital of Nanchang University. The multicenter prospective study was approved by the Clinical Research Ethics Committee of the coordinating center, the Third Affiliated Hospital of Southern Medical University. The requirement for informed consent for the use of patient clinical data was waived by the relevant ethics committees. The reader study was registered with ClinicalTrials.gov and the Chinese Clinical Trial Registry.

\section*{Data Availability}
The publicly available datasets used to construct the pretraining corpus and evaluation benchmark are summarized in Supplementary Tables~\ref{tab:pretraining-datasets} and \ref{tab:public-downstream-datasets}.
Private clinical cohorts are summarized in Supplementary Table~\ref{tab:private-downstream-cohorts}. The private radiographs and associated reports used in this study are not publicly available owing to patient privacy and institutional restrictions.
Interested researchers may request access from the corresponding authors, subject to approval by the relevant institution, ethics approval and a data-use agreement.

\section*{Code Availability}
The source code, model configuration and pretrained \ours{} weights will be publicly released upon publication.

\section*{Author Contributions}
Z.C., M.H.S. and Hao Chen conceived the study. Z.C. coordinated the overall project, curated and preprocessed the private validation data, and contributed to the reader study. Z.C. and M.H.S. designed the methodology, model framework and experimental strategy. S.H., Y.B. and Y.N. advised on the pretraining strategy, and Y.B. and Y.W. advised on study design. W.H. contributed to the collection of the private pretraining data; H.J. assisted with pretraining-data collection and processing; and Z.C. and M.H.S. curated and preprocessed the data and performed model pretraining. C.Z., C.L., F.Y., F.Z., Haimei Chen, H.G., J.O., J.X., K.Y., N.C., T.H., W.T., Yinsheng Wu and Y.P. contributed to clinical validation data collection at their respective centers. For downstream evaluation, S.Y. and J.H. advised on task design, and Z.C. and M.H.S. performed the evaluation. For the reader study, S.H. developed the system platform; Yinghua Zhao and Lin Wu organized institutional data collection and coordinated the participating radiologists; Z.C., W.H. and Lin Wu organized and evaluated the study; and W.H., Lin Wu, L.C., B.L., Q.Y., R.Z., Z.B., X.L., Z.Z. and Yanyan Zhu performed the clinical readings. Z.Q. advised on result visualization and statistical testing. Z.C. and M.H.S. analyzed the results, prepared the figures and wrote the original draft; J.H. and Linshan Wu critically reviewed and revised the manuscript, and K.W.H.C., N.R.M. and V.V. contributed to manuscript review. Hao Chen supervised the study. All authors reviewed and approved the manuscript.

\section*{Funding}
This work was supported by the Hong Kong Innovation and Technology Commission (Project Nos. GHP/006/22GD and ITC-SKLNSD26SC01), the Pneumoconiosis Compensation Fund Board, HKSAR (Project No. PCFB22EG01), the Research Grants Council of the Hong Kong Special Administrative Region, China (Project Nos. T45-401/22-N and JLFS/M-604/24), and the Health and Medical Research Fund (Ref: 20211021) of the Health Bureau, Government of the Hong Kong Special Administrative Region.

\section*{Competing Interests}
The authors declare no competing interests.

\bibliography{sample.bib}
\newpage
\input{sections/appendix}

\end{document}

%% file: sections/introduction.tex
\section{Introduction}\label{sec:intro}

Radiography is widely used across emergency, primary and specialist care~\cite{Hardy2013ImmediateReporting,Mettler2020PatientExposure}, with an estimated 2.6~billion examinations performed annually worldwide~\cite{Frija2021,UNSCEAR2022MedicalExposure}. It supports the assessment of abnormalities across the chest, abdomen, spine and extremities~\cite{Mettler2020PatientExposure}. Interpreting these examinations requires radiologists to assess diverse anatomical structures, integrate complementary views and recognize coexisting abnormalities. High workloads and unequal access to specialist expertise may contribute to missed findings and variation in interpretation among radiologists~\cite{Poyiadji2023EDImaging,Waite2017,Reiner2009} (Fig.~\ref{fig:framing}a). These challenges highlight the need for diagnostic assistance that supports accurate, efficient and consistent interpretation across the anatomical breadth of routine radiography.

Radiographic foundation models offer a promising basis for diagnostic assistance by learning generalizable representations that support multiple image interpretation tasks. Previous studies have explored image-only self-supervised learning~\cite{rad_dino,chess,XR0}, vision--language learning from paired radiographs and reports~\cite{ConVIRT,GLoRIA,CheXzero,maco,BioViL,BioViLT}, and supervised pretraining using expert annotations~\cite{ark_plus} to develop foundation models. However, much of the development and evaluation of these models has focused on chest radiographs, supported by the availability of public chest radiograph datasets~\cite{MIMIC_CXR,CheXpert,PadChest}. Radiographs of the abdomen, pelvis, spine and extremities remain less extensively studied despite their importance in clinical practice~\cite{Mettler2020PatientExposure,Yaseen2025RejectAnalysis,Mizrahi2018SkeletalRadiography}. Moreover, evidence for the clinical utility of these models across anatomical regions remains limited, particularly regarding generalization across institutions and the impact of model assistance on radiologists’ interpretation.

The clinical utility of diagnostic assistance depends on reliable performance across anatomical regions and institutions, as well as over time. Validation should therefore extend beyond the setting in which a model was developed to establish how well it generalizes to other hospitals and maintains performance in prospective cohorts. Clinical application also involves distinct priorities: rule-out assessment aims to identify examinations without a given disease while minimizing missed positive cases; rule-in assessment focuses on detecting disease-positive examinations for prioritized review while limiting false alerts to reduce unnecessary review burden. To translate model performance into clinical value, radiographic foundation models should be validated through demonstrated improvements in diagnostic reliability, gains in radiologists’ interpretive efficiency and greater consistency in interpretation (Fig.~\ref{fig:framing}a).

Here we present \ours{}, an open vision--language foundation model for radiographic interpretation across multiple anatomical regions (Fig.~\ref{fig:framing}a). Pretrained on 2.7~million radiographs with associated reports spanning 10 anatomical regions (Fig.~\ref{fig:framing}d), \ours{} learns transferable representations that support diverse tasks, including classification (linear-probe, zero-shot and multi-region examination-level), detection, report generation and image--text retrieval (Fig.~\ref{fig:framing}a,e). Further clinical evaluation in retrospective cohorts (1 internal and 14 external centers) and prospective cohorts (1 internal and 4 external centers) demonstrated consistent diagnostic advantages over comparator models. Disease-specific operating-point analyses highlighted potential clinical uses in identifying examinations unlikely to show a given disease and prioritizing likely positive examinations for review. In a randomized crossover study involving 10 radiologists, \ours{} assistance enabled more accurate and consistent diagnostic judgments while reducing interpretation time. Together, these findings demonstrate the broad applicability of \ours{} across anatomical regions and its robustness in external and prospective cohorts, supporting its potential to enhance radiologists’ interpretation in clinical practice (Fig.~\ref{fig:framing}b).

%% file: sections/results.tex
\section{Results}\label{sec:results}

To develop and evaluate a foundation model for radiographic interpretation across multiple anatomical regions, we assembled a study corpus of 3.4~million radiographs from public datasets and clinical centers (Fig.~\ref{fig:framing}c). \ours{} was pretrained on the 2.7~million radiographs in this corpus with paired reports, spanning 10 anatomical regions (Fig.~\ref{fig:framing}d).

We evaluated \ours{} across 78 tasks spanning 6 task categories to assess its capabilities across anatomical regions and its clinical utility (Fig.~\ref{fig:framing}b). The initial evaluation examined the transferability of \ours{} representations across anatomical regions through diverse tasks encompassing linear-probe classification, detection, zero-shot classification, report generation and image--text retrieval. Clinical evaluation then assessed abnormality recognition at the examination level using 46,874 examinations covering multiple anatomical regions from 15 centers, including external and prospective validation of cross-center generalization and temporal stability. To examine how these predictions could inform clinical decisions, disease-specific operating-point analyses explored their potential for rule-out assessment and prioritized review. Finally, a randomized crossover reader study assessed the effects of \ours{} assistance on diagnostic performance, interpretation time and inter-reader agreement.

\SmartXFigure{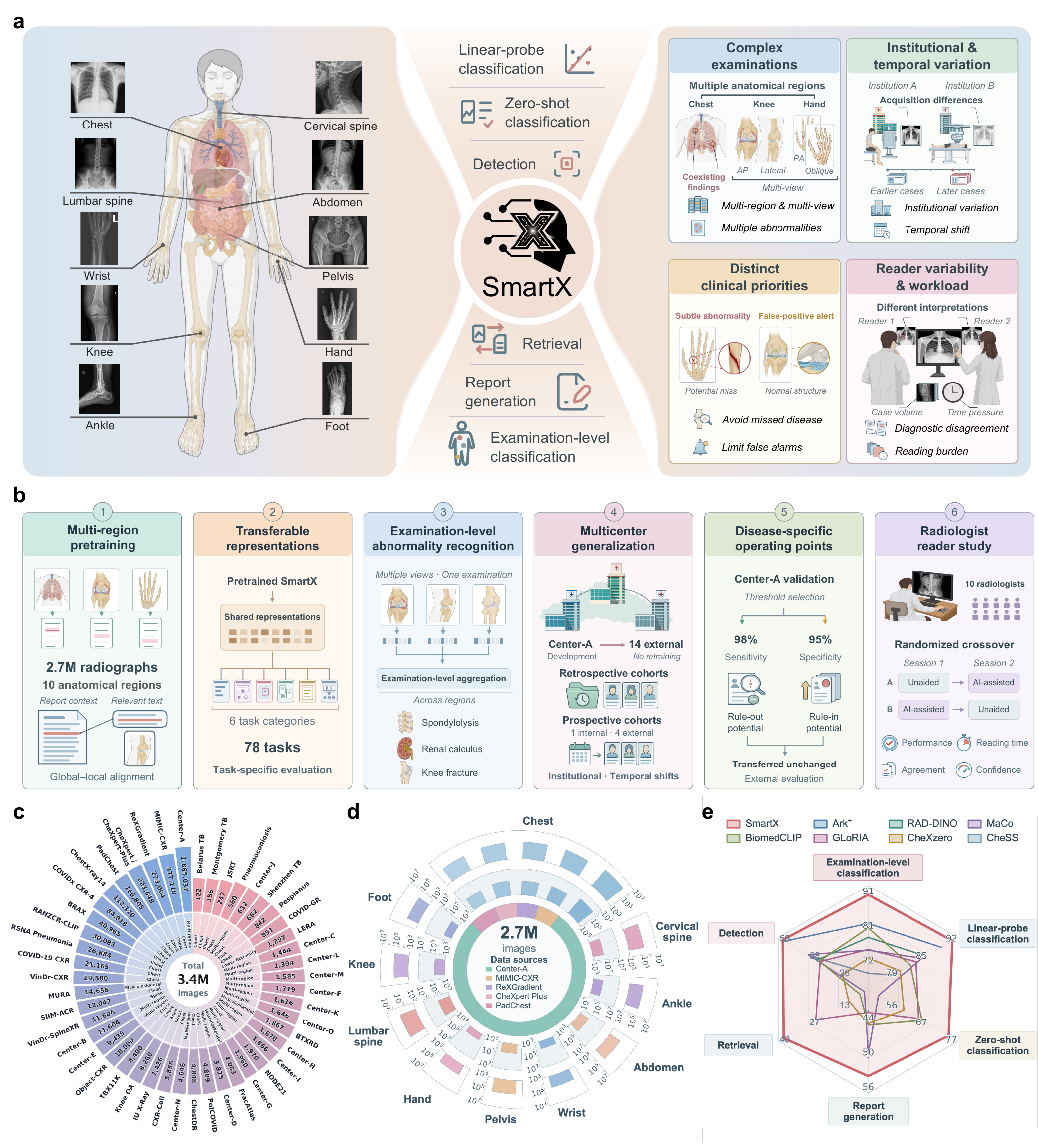}{%
\textbf{Overview of the SmartX study.}
\textbf{a,} Anatomical coverage, evaluation tasks and clinical challenges: complex examinations, institutional and temporal variation, distinct clinical priorities, and reader variability and workload.
\textbf{b,} Study framework connecting multi-region pretraining with evaluation across 78 tasks in 6 categories, examination-level abnormality recognition, multicenter retrospective and prospective validation, disease-specific operating points and a randomized crossover reader study.
\textbf{c,} Composition of the 3.4-million-radiograph study corpus from 31 public dataset sources and 15 clinical centers.
\textbf{d,} Pretraining data comprising 2.7 million radiographs across 10 anatomical regions from 4 public datasets and 1 clinical center. Inner rings identify data sources; middle and outer bars show examination and radiograph counts, respectively, on logarithmic scales.
\textbf{e,} Model performance across 6 task categories. Scores are unweighted dataset means of AUROC for linear-probe and zero-shot classification, AP$_{50}$ for detection, CheXbert micro-F1 for report generation, and bidirectional Recall@1 and Recall@10 for retrieval. Examination-level classification scores are unweighted means of regional AUROCs across 10 anatomical regions. Axes use metric-specific ranges; open traces indicate unavailable results.
}{fig:framing}

\subsection{\ours{} supports diverse radiographic tasks across anatomical regions}\label{sec:results-discriminative}

In this evaluation, we assessed \ours{}'s ability to recognize and localize abnormalities from visual features, as well as its cross-modal capabilities through vision--language tasks (Figs.~\ref{fig:benchmark}a,b and \ref{fig:retrieval}a--c).

\SmartXFigure{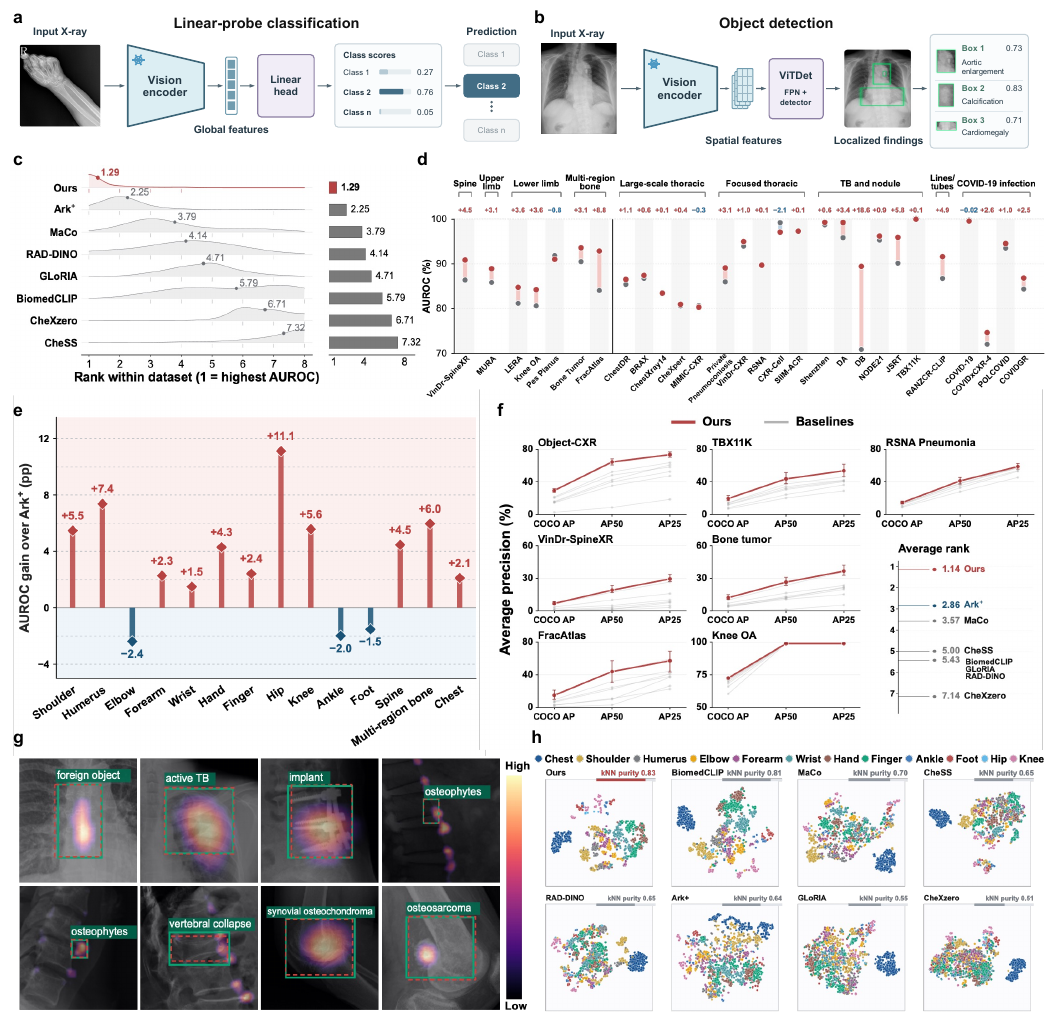}{%
\textbf{Recognition and localization across anatomical regions.}
\textbf{a,b,} Linear-probe classification (\textbf{a}) and object-detection (\textbf{b}) workflows using frozen visual encoders.
\textbf{c,} Linear-probe ranking distributions and average ranks across 28 datasets, based on macro AUROC; lower ranks indicate better performance.
\textbf{d,} Dataset-level AUROC comparison with Ark$^{+}$, the next-best model by average rank. Labels show gains in percentage points (pp).
\textbf{e,} Linear-probe AUROC gains over Ark$^{+}$, with evaluation datasets grouped by anatomical region.
\textbf{f,} COCO AP, AP$_{50}$ and AP$_{25}$ across 7 detection datasets, with average ranks based on AP$_{50}$. COCO AP is average precision averaged over intersection-over-union (IoU) thresholds from 0.50 to 0.95 in increments of 0.05; AP$_{50}$ and AP$_{25}$ use IoU thresholds of 0.50 and 0.25, respectively. Error bars indicate 95\% confidence intervals for \ours{}.
\textbf{g,} Representative activation maps and predicted (green) and reference (red) bounding boxes.
\textbf{h,} t-SNE~\cite{vandermaaten2008tsne} visualization of image features, colored by anatomical region. Labels report k-nearest-neighbor region purity, defined as the proportion of neighboring samples from the same anatomical region.
Model-comparison statistics are provided in Supplementary Tables~\ref{tab:friedman_results} and \ref{tab:wilcoxon_results}.
}{fig:benchmark}

We first evaluated classification performance using linear probing with frozen visual encoders. Across 28 benchmarks, \ours{} achieved the highest mean macro AUROC (90.7\% versus 88.2\% for Ark$^{+}$), with the best average rank of 1.29 (Fig.~\ref{fig:benchmark}c,d). AUROC gains over Ark$^{+}$ were observed across multiple anatomical regions, including the chest, spine and extremities, with particularly large improvements in the hip (11.1~pp) and humerus (7.4~pp; Fig.~\ref{fig:benchmark}e). At the dataset level, \ours{} substantially outperformed Ark$^{+}$ on non-chest benchmarks, with macro AUROC gains of 3.1~pp on MURA, 3.6~pp on LERA, 4.5~pp on VinDr-SpineXR and 8.8~pp on FracAtlas (Supplementary Tables~\ref{tab:lp_mura}, \ref{tab:lp_lera}, \ref{tab:lp_vindr_spinexr} and \ref{tab:lp_fracatlas}). These gains together with competitive performance on chest benchmarks demonstrate strong recognition performance across diverse anatomical regions.

\ours{} also demonstrated strong abnormality localization performance, achieving the best average rank of 1.14 across 7 detection benchmarks (Fig.~\ref{fig:benchmark}f). \ours{} achieved AP$_{50}$ scores of 64.49\% on Object-CXR and 26.50\% on BTXRD (bone tumor), exceeding the strongest baseline Ark$^{+}$ by 1.15 and 2.80~pp, respectively (Supplementary Tables~\ref{tab:detection_object_cxr} and \ref{tab:detection_bone_tumor}). Representative activation maps and predicted bounding boxes illustrated the correspondence between localized findings and reference annotations (Fig.~\ref{fig:benchmark}g). Consistent with its recognition and localization performance, \ours{} showed more distinct separation among anatomical regions in the visual embedding space than the comparator models, further indicating that its visual representations captured more discriminative anatomical information (Fig.~\ref{fig:benchmark}h).

We next assessed \ours{}'s cross-modal capabilities, beginning with zero-shot recognition using textual descriptions to identify abnormalities without training a task-specific classifier (Fig.~\ref{fig:retrieval}a). Across 28 benchmarks, \ours{} achieved the best average rank (1.46) with a mean macro AUROC of 73.8\%, compared with 64.6\% for the second-ranked model BiomedCLIP (Fig.~\ref{fig:retrieval}d). Performance advantages over BiomedCLIP extended across multiple anatomical regions (Fig.~\ref{fig:retrieval}e). These gains highlight the anatomical breadth of \ours{}'s zero-shot recognition capabilities, with AUROC improvements of 9.4~pp for the chest, 17.0~pp for the humerus and 3.7~pp for the spine (Fig.~\ref{fig:retrieval}e; Supplementary Tables~\ref{tab:zs_mura}--\ref{tab:zs_db}).

\SmartXFigure{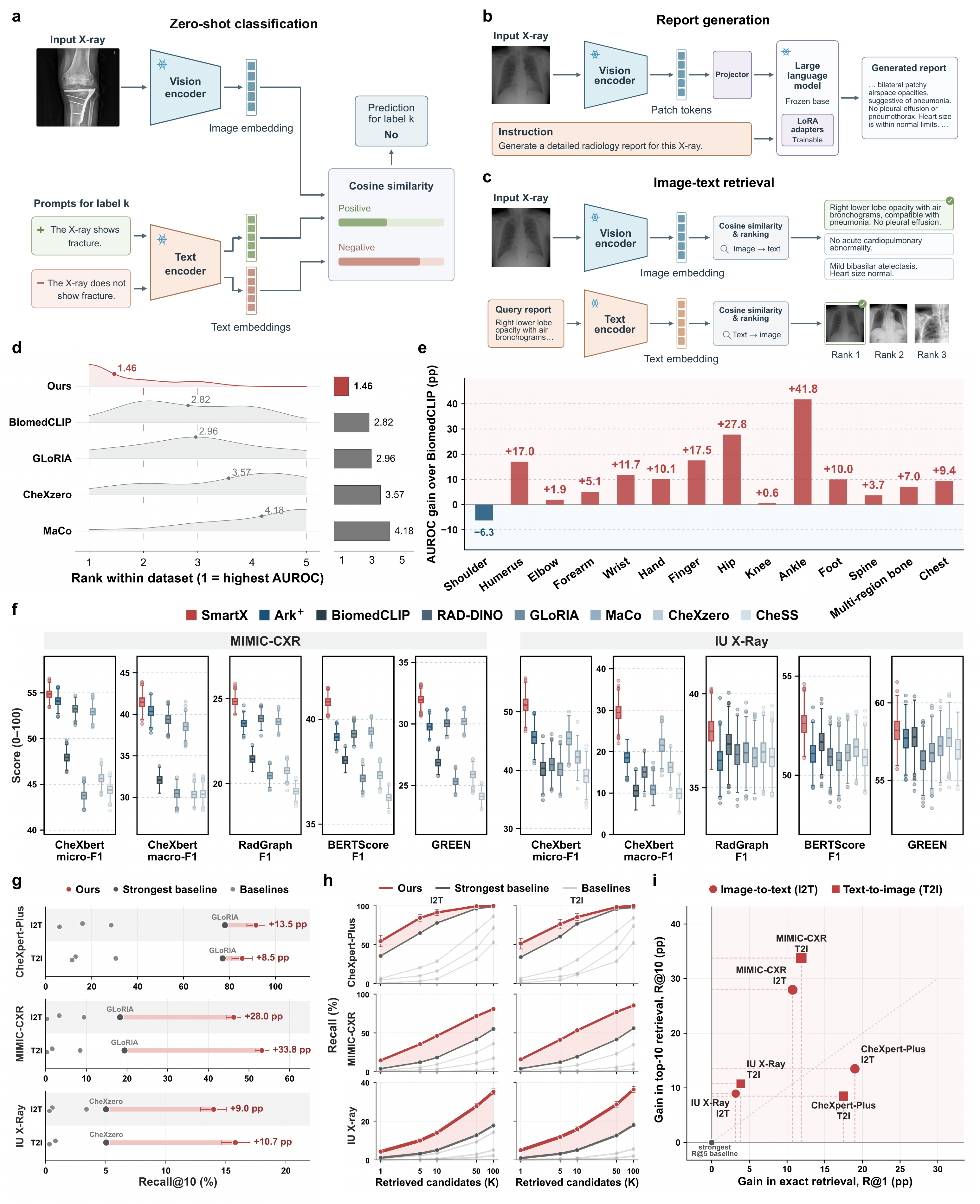}{%
\textbf{Cross-modal capabilities of SmartX across vision--language tasks.}
\textbf{a--c,} Workflows for zero-shot classification (\textbf{a}), report generation (\textbf{b}) and bidirectional image--text retrieval (\textbf{c}).
\textbf{d,} Zero-shot ranking distributions and average ranks across 28 datasets, based on macro AUROC; lower ranks indicate better performance.
\textbf{e,} Zero-shot AUROC gains over BiomedCLIP, with public evaluation datasets grouped by anatomical region.
\textbf{f,} Report-generation performance on MIMIC-CXR and IU X-Ray, measured by RadGraph F1, CheXbert micro-F1 and macro-F1, BERTScore F1 and GREEN. Boxplots summarize metric distributions from 1,000 bootstrap resamples. Center lines indicate medians, boxes span the interquartile range, and whiskers extend to the most extreme observations within 1.5 interquartile ranges of the box edges. Outliers are shown individually.
\textbf{g,} Recall@10 comparison across 3 datasets in image-to-text (I2T) and text-to-image (T2I) retrieval. Red annotations show gains over the strongest Recall@10 baseline.
\textbf{h,} Recall@\(K\) curves. The comparator is selected by Recall@10 for each dataset and retrieval direction; shading highlights the gap between \ours{} and this comparator.
\textbf{i,} Gains in Recall@1 and Recall@10 relative to the strongest Recall@5 baseline. Circles denote I2T and squares T2I retrieval. Larger markers indicate greater Recall@5 gains; the diagonal denotes equal gains in Recall@1 and Recall@10.
Error bars in \textbf{g} and \textbf{h} indicate 95\% confidence intervals for \ours{}.
Gains are expressed in percentage points. Detailed results and statistical comparisons are provided in Supplementary Tables~\ref{tab:report_generation_mimic}, \ref{tab:report_generation_openi} and \ref{tab:ret_chexpert}--\ref{tab:ret_openi}.
}{fig:retrieval}

Report generation further evaluated \ours{}'s cross-modal ability to translate radiographic findings into textual descriptions (Fig.~\ref{fig:retrieval}b). Using the same language-model backbone and training protocol for all visual encoders, \ours{} achieved the highest scores on both MIMIC-CXR and IU X-Ray across all 5 evaluation metrics shown in Fig.~\ref{fig:retrieval}f. For agreement on clinical findings, \ours{} achieved CheXbert micro-F1 and macro-F1 scores of 54.9\% and 41.4\% on MIMIC-CXR, exceeding the strongest baselines by 0.7 and 1.0~pp, respectively. The corresponding gains on IU X-Ray were 5.7 and 8.0~pp. Higher RadGraph F1, BERTScore F1 and GREEN scores on both datasets further supported the clinical and semantic consistency of generated reports with reference reports (Supplementary Tables~\ref{tab:report_generation_mimic} and \ref{tab:report_generation_openi}).

Bidirectional image--text retrieval assessed \ours{}'s vision--language alignment ability to match radiographs with their corresponding reports in the shared embedding space (Fig.~\ref{fig:retrieval}c). \ours{} achieved the highest Recall@10 in both retrieval directions on CheXpert-Plus, MIMIC-CXR and IU X-Ray (Fig.~\ref{fig:retrieval}g). On MIMIC-CXR, \ours{} achieved Recall@10 scores of 46.3\% for image-to-text retrieval and 53.2\% for text-to-image retrieval, exceeding the strongest baseline GLoRIA by 28.0 and 33.8~pp, respectively (Fig.~\ref{fig:retrieval}g; Supplementary Tables~\ref{tab:ret_chexpert}--\ref{tab:ret_openi}). The Recall@\(K\) curves showed sustained retrieval advantages as the number of retrieved candidates increased in both directions across datasets (Fig.~\ref{fig:retrieval}h). Improvements at both Recall@1 and Recall@10 further demonstrated substantial gains in top-ranked matching as well as retrieval within a broader candidate set (Fig.~\ref{fig:retrieval}i).

Together, these results demonstrate that \ours{} extracts transferable representations that support diverse downstream tasks, spanning abnormality recognition and localization across anatomical regions as well as cross-modal tasks linking radiographs with language.

\subsection{\ours{} improves examination-level multi-abnormality recognition across anatomical regions}\label{sec:results-multiregion-classification}

Clinical interpretation requires integrating information from multiple radiographic views to identify abnormalities that may coexist within an examination. To support examination-level abnormality recognition, we aggregated features from all available views using region-specific CLAM-style multiple-instance learning (MIL) heads~\cite{lu2021clam}, with the head architecture and training protocol held constant across models (Fig.~\ref{fig:mil}a). We first evaluated performance in the internal retrospective cohort from Center-A, which covered 10 anatomical regions.

\SmartXFigure{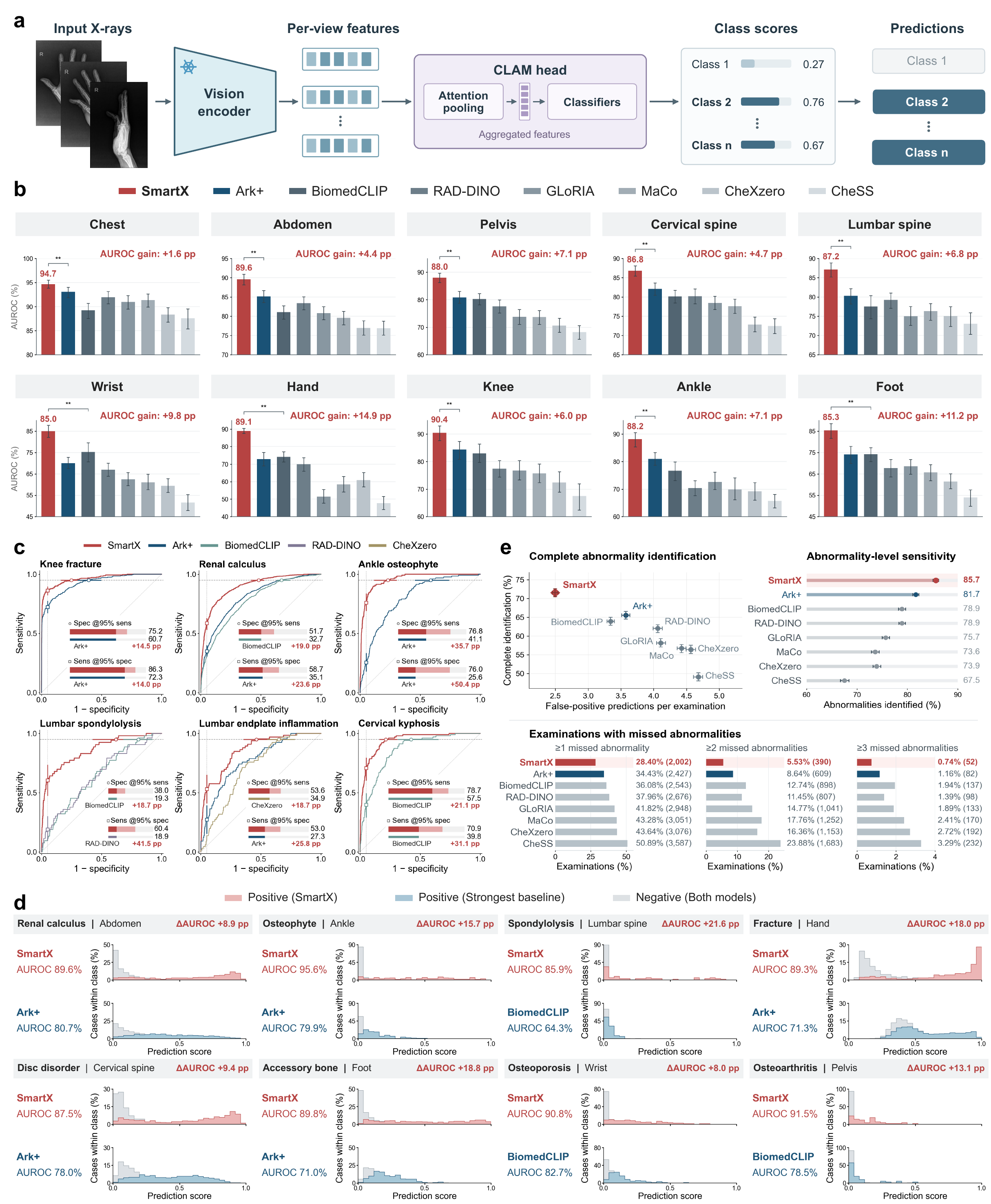}{%
\textbf{Examination-level recognition across anatomical regions and coexisting abnormalities.}
\textbf{a,} Prediction workflow combining frozen visual features from multiple radiographic views with a region-specific CLAM head~\cite{lu2021clam}.
\textbf{b,} Regional macro AUROC, calculated by averaging abnormality-specific AUROCs within each of the 10 anatomical regions. Annotations show gains over the strongest baseline in each region.
\textbf{c,} ROC curves for representative findings. Circles mark specificity at 95\% sensitivity and squares sensitivity at 95\% specificity. Baselines for ROC comparisons were selected by AUROC, whereas those for operating-point comparisons were selected by the corresponding sensitivity or specificity. Operating points were interpolated from evaluation ROC curves.
\textbf{d,} Prediction-score distributions for \ours{} and the strongest AUROC baseline for each finding. Red and blue denote positive cases for \ours{} and the comparator, respectively; gray denotes negative cases. Percentages are normalized separately within the positive and negative classes.
\textbf{e,} Recognition of coexisting abnormalities in 7,049 examinations with at least 2 reference-standard abnormalities. Panels show complete identification of annotated abnormalities versus false-positive predictions per examination (upper left), abnormality-level sensitivity (upper right), and examinations with at least 1, 2 or 3 missed abnormalities (lower). Abnormality-level sensitivity is the proportion of all annotated abnormalities correctly identified across examinations.
Panels \textbf{b--e} use the Center-A retrospective cohort. Error bars indicate 95\% bootstrap confidence intervals. Gains are in percentage points. Brackets in \textbf{b} compare \ours{} with the strongest baseline within each anatomical region using Wilcoxon signed-rank tests with Benjamini--Hochberg adjustment: *\(P<0.05\), **\(P<0.01\). AUROC axis ranges vary across regions.
}{fig:mil}

\ours{} outperformed the strongest baseline in each of the 10 anatomical regions, achieving regional macro AUROCs of 85.0--94.7\%, with a mean of 88.4\%. Performance gains ranged from 1.6 to 14.9 percentage points and averaged 7.4 percentage points across regions (Fig.~\ref{fig:mil}b).

These advantages were also evident across distinct types of abnormalities in different anatomical regions. For example, \ours{} achieved AUROCs of 89.6\% for renal calculus, 95.6\% for ankle osteophyte and 85.9\% for lumbar spondylolysis, exceeding the respective strongest baselines by 8.9, 15.7 and 21.6 percentage points (Fig.~\ref{fig:mil}d). Across representative abnormalities, the corresponding prediction-score distributions further illustrated clearer separation between positive and negative examinations for \ours{} than for the strongest baselines (Fig.~\ref{fig:mil}d).

We further evaluated whether these discrimination advantages translated into fewer false-positive or false-negative predictions at matched sensitivity or specificity (Fig.~\ref{fig:mil}c). At 95\% sensitivity, \ours{} achieved a specificity of 78.7\% for cervical kyphosis, compared with 57.5\% for the strongest baseline, reducing false-positive predictions while maintaining the same sensitivity. When specificity was fixed at 95\%, \ours{} achieved higher sensitivity for knee fracture than the strongest baseline (86.3\% versus 72.3\%), indicating fewer false-negative predictions (Fig.~\ref{fig:mil}c).

Beyond recognizing individual abnormalities, we assessed whether \ours{} could more completely identify coexisting abnormalities within an examination. Among 7,049 internal examinations with at least two reference-standard abnormalities, \ours{} identified all annotated abnormalities in 71.6\% of examinations, compared with 65.6\% for Ark$^{+}$, while producing fewer false-positive predictions per examination (2.50 versus 3.57; Fig.~\ref{fig:mil}e). \ours{} also achieved higher abnormality-level sensitivity than Ark$^{+}$ (85.7\% versus 81.7\%).

These results demonstrate \ours{}'s advantages in examination-level abnormality recognition across anatomical regions, including more complete identification of coexisting abnormalities with fewer false-positive predictions per examination.

\subsection{Diagnostic advantages generalize across external centers and persist in prospective validation}\label{sec:results-clinical-generalization}

We next assessed whether the diagnostic advantages observed in the internal retrospective cohort generalized to external centers and persisted in prospective cohorts. Models trained at Center-A were evaluated in retrospective cohorts (Center-A and 14 external centers) and prospective cohorts (Center-A and 4 external centers).

\ours{} achieved higher center-level AUROC than the strongest baseline at all 14 retrospective and 4 prospective external centers, with mean gains across centers of 8.72 and 8.45 percentage points, respectively (Fig.~\ref{fig:clinical-generalization}a). These performance gains extended across all 10 anatomical regions in both periods, with \ours{} consistently outperforming the strongest baseline in each region (Fig.~\ref{fig:clinical-generalization}b). Beyond the gains in AUROC, improvements in balanced accuracy, F1 and Matthews correlation coefficient further demonstrated \ours{}'s advantages in threshold-based classification performance (Fig.~\ref{fig:clinical-generalization}c).

\SmartXFigure{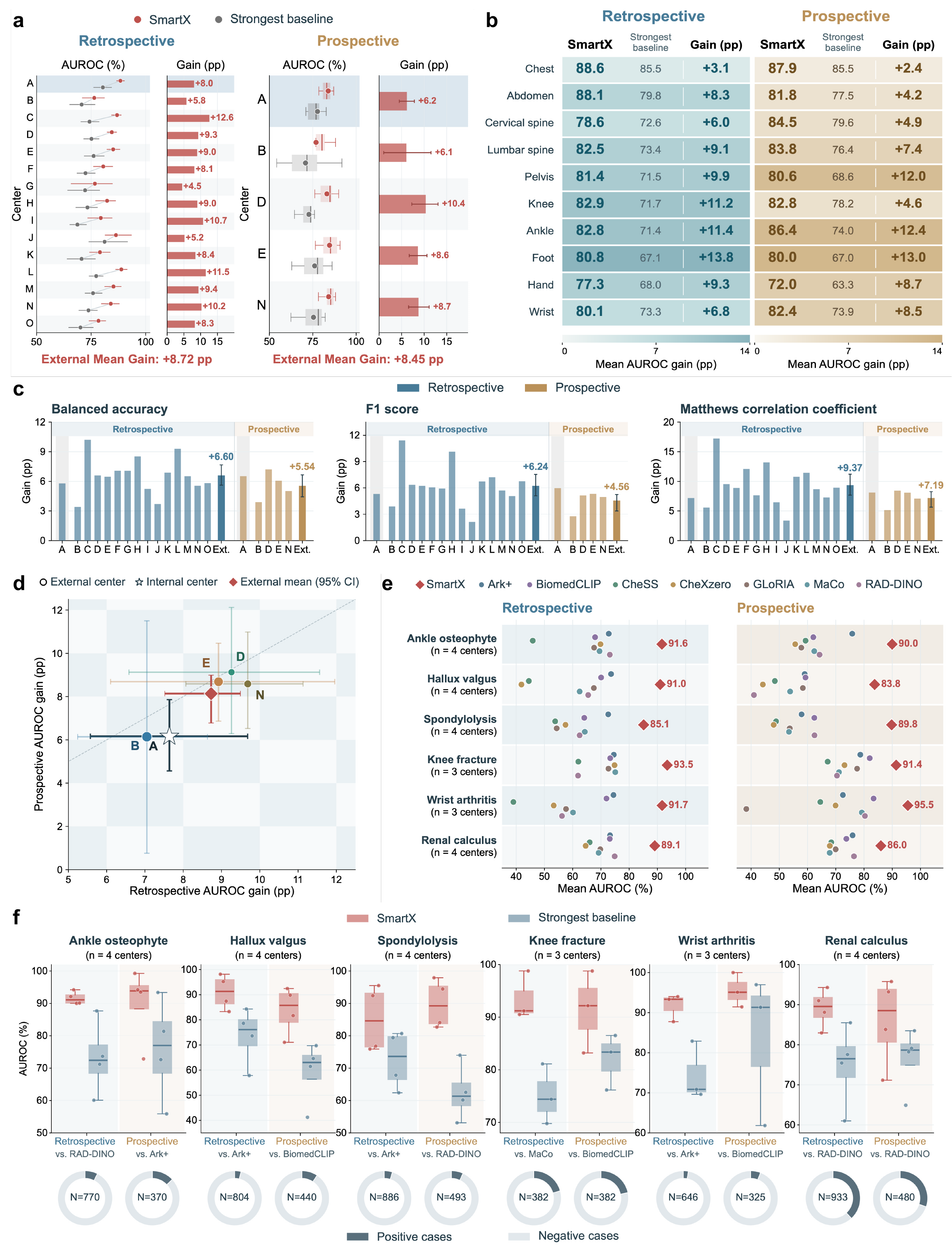}{%
\textbf{Generalization across centers in retrospective and prospective cohorts.}
Center-A is internal; Centers-B--O are external. Prospective cohorts comprise Centers-A, B, D, E and N. Gains are expressed in percentage points relative to the strongest baseline for each metric and evaluation setting.
\textbf{a,} Center-level AUROC and gains, averaged equally across anatomical regions. Retrospective AUROC intervals and prospective gain error bars show 95\% bootstrap confidence intervals obtained by resampling anatomical regions. Prospective AUROC boxes show medians and interquartile ranges across anatomical regions, with whiskers extending to observations within 1.5 interquartile ranges; circles show means.
\textbf{b,} Regional AUROC averaged equally across evaluable external centers, with gains over the strongest baseline.
\textbf{c,} Center-level gains in balanced accuracy, F1 and Matthews correlation coefficient. Light gray shading marks Center-A. Bars labeled ``Ext.'' average external centers equally; error bars show 95\% bootstrap confidence intervals obtained by resampling external centers.
\textbf{d,} Retrospective and prospective AUROC gains for diagnostic tasks evaluable in both periods within each center. Circles denote external centers, the star Center-A and the diamond the external mean with 95\% bootstrap confidence intervals obtained by resampling external centers. Center-specific error bars show 95\% bootstrap confidence intervals obtained by jointly resampling anatomical regions across periods. Marker sizes reflect total retrospective and prospective examination counts within each center. The diagonal indicates equal gains.
\textbf{e,} Disease-specific mean AUROC across the same external centers in both periods, with each center weighted equally. For each disease, n denotes the number of external centers evaluable in both periods.
\textbf{f,} Corresponding center-level AUROC distributions. Each point denotes a center; boxes show medians and interquartile ranges, with whiskers extending to observations within 1.5 interquartile ranges. The strongest baseline is selected by mean AUROC for each disease and period and held fixed across centers. Donut charts show pooled counts of positive and negative examinations for each disease and period. AUROC ranges vary by disease.
}{fig:clinical-generalization}

To assess the temporal stability of these performance gains, we restricted the comparison to diagnostic tasks evaluable in both periods within each center, thereby ensuring consistent task composition across periods (Fig.~\ref{fig:clinical-generalization}d). Across these shared tasks, \ours{} retained positive AUROC gains at all 4 external centers in both periods, with equally weighted mean gains across centers of 8.73 percentage points (95\% CI, 7.52--9.50) in the retrospective period and 8.14 percentage points (95\% CI, 6.78--8.99) in the prospective period. The similar mean gains across periods support the persistence of the diagnostic advantage in prospective evaluation.

We further examined whether these advantages were consistently observed for individual abnormalities across external centers. When evaluated at the same external centers across periods for each abnormality, \ours{} achieved the highest mean AUROC among all eight models for all representative abnormalities in both retrospective and prospective cohorts (Fig.~\ref{fig:clinical-generalization}e). For example, \ours{} achieved a mean AUROC of 91.6\% for ankle osteophyte in retrospective cohorts and maintained high performance in prospective cohorts (90.0\%), with similar results for lumbar spondylolysis (85.1\% and 89.8\%, respectively). The distributions of center-specific AUROCs further showed that \ours{} outperformed the corresponding strongest baseline in most evaluable centers for each representative abnormality in both periods (Fig.~\ref{fig:clinical-generalization}f). These findings show that \ours{}'s diagnostic advantages generalized across external centers and were maintained in prospective evaluation.

\subsection{Disease-specific predictions support rule-out assessment and prioritized review}\label{sec:results-operating-points}

We next evaluated whether \ours{}'s disease-specific predictions could support rule-out assessment by identifying examinations unlikely to show the target disease and prioritize likely positive examinations for review. Disease-specific thresholds targeting 98\% sensitivity for rule-out and 95\% specificity for rule-in were selected using Center-A validation data and applied unchanged to test cohorts (Fig.~\ref{fig:operating-points}a).

\SmartXFigure{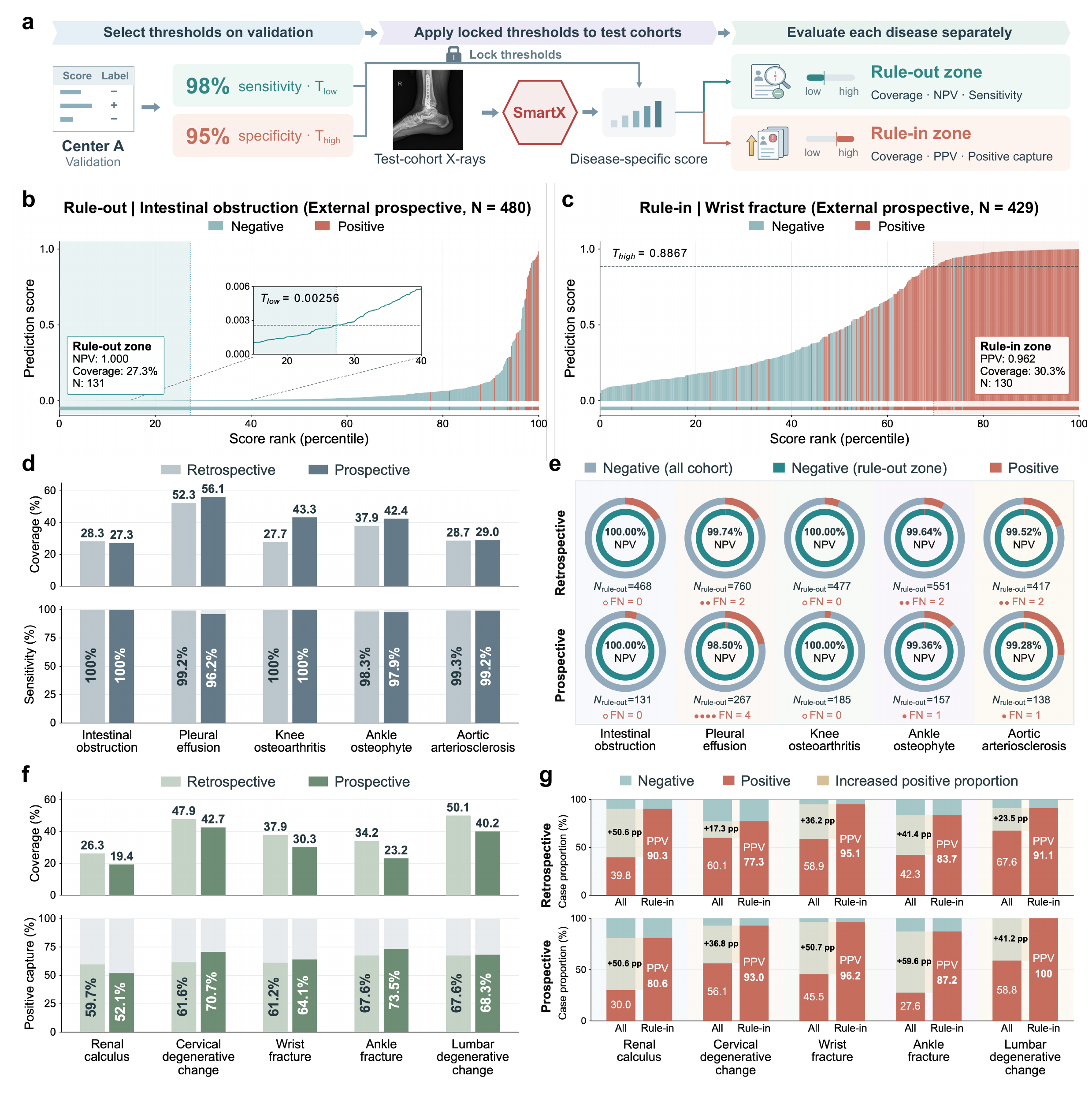}{%
\textbf{Rule-out and rule-in potential at disease-specific operating points.}
\textbf{a,} Thresholds targeting 98\% sensitivity for rule-out and 95\% specificity for rule-in were selected on Center-A validation data and applied unchanged to test cohorts.
\textbf{b,c,} Ranked prediction scores for intestinal obstruction (\textbf{b}) and wrist fracture (\textbf{c}) in external prospective cohorts. Each point represents an examination, ordered by predicted score; the horizontal axis indicates score percentile rank. Colors indicate reference labels; shaded regions identify the rule-out and rule-in subsets.
\textbf{d,} Rule-out coverage (upper) and retained sensitivity (lower).
\textbf{e,} Positive and negative proportions in the full cohort (outer rings) and rule-out subset (inner rings). Values at the centers of the donut charts indicate negative predictive value (NPV); labels report subset sizes and false negatives (FN). Filled dots each denote one FN; hollow circles denote zero FN.
\textbf{f,} Rule-in coverage (upper) and positive capture (lower).
\textbf{g,} Positive and negative proportions in the full cohort and rule-in subset. Shading shows the increase in positive predictive value (PPV) over cohort prevalence, in percentage points.
Coverage is the proportion of all examinations in the selected disease-specific subset. Retained sensitivity is the proportion of all reference-positive examinations outside the rule-out subset. Positive capture is the proportion of all reference-positive examinations within the rule-in subset. Panels \textbf{b--g} use external centers, pooled separately by period in \textbf{d--g}. Percentages are point estimates; counts and confidence intervals are provided in Supplementary Table~\ref{tab:clinical-operating-points}.
}{fig:operating-points}

Ranked prediction scores for intestinal obstruction and wrist fracture illustrated how these thresholds identified low-scoring examinations for disease-specific rule-out assessment and high-scoring examinations for prioritized review (Fig.~\ref{fig:operating-points}b,c). For intestinal obstruction in external prospective cohorts, \ours{} selected 27.3\% of examinations for rule-out assessment, with a negative predictive value (NPV) of 100\% (95\% Wilson CI, 97.2--100\%; Fig.~\ref{fig:operating-points}b). For wrist fracture, the rule-in threshold identified 30.3\% of examinations in external prospective cohorts for prioritized review. The selected group had a positive predictive value (PPV) of 96.2\% (95\% Wilson CI, 91.3--98.3\%) and captured 64.1\% of all positive cases (Fig.~\ref{fig:operating-points}c).

Across five representative diseases in external retrospective and prospective cohorts, the rule-out subsets comprised 27.3--56.1\% of examinations, with retained sensitivities of 96.2--100\% (Fig.~\ref{fig:operating-points}d). Negative predictive values of 98.5--100\% indicated that almost all examinations within the rule-out subsets were negative for the corresponding disease (Fig.~\ref{fig:operating-points}e).

In the rule-in assessment, the selected subsets comprised 19.4--50.1\% of examinations while capturing 52.1--73.5\% of all positive cases across five representative diseases in external retrospective and prospective cohorts (Fig.~\ref{fig:operating-points}f). PPVs within the rule-in subsets ranged from 77.3\% to 100\%, exceeding the corresponding cohort prevalence by 17.3--59.6 percentage points (Fig.~\ref{fig:operating-points}g). These operating-point analyses highlight \ours{}'s potential to help allocate diagnostic attention according to disease likelihood.

\subsection{\ours{} assistance improves diagnostic accuracy and efficiency while strengthening inter-reader agreement}\label{sec:results-reader-study}

We next assessed whether \ours{} assistance improved radiologists' interpretation of radiographs from multiple anatomical regions. In a randomized crossover study, 10 radiologists interpreted radiographs with and without \ours{} assistance across 4 diagnostic tasks involving pneumothorax, intestinal obstruction, renal calculus and lumbar spondylolysis (Fig.~\ref{fig:reader}a). With \ours{} assistance, radiologists' macro balanced accuracy increased from 79.3\% to 86.4\%, a gain of 7.0 percentage points (95\% CI, 4.1--9.9; Fig.~\ref{fig:reader}b; Supplementary Table~\ref{tab:reader-level-primary}). Diagnostic performance improved across levels of experience, with all 10 radiologists achieving higher macro balanced accuracy and mean gains of 8.4 percentage points among junior radiologists and 5.6 percentage points among senior radiologists (Fig.~\ref{fig:reader}c). The observed performance gap between junior and senior radiologists narrowed from 5.4 to 2.6 percentage points (Fig.~\ref{fig:reader}c; Supplementary Table~\ref{tab:reader-secondary-outcomes}).

\SmartXFigure{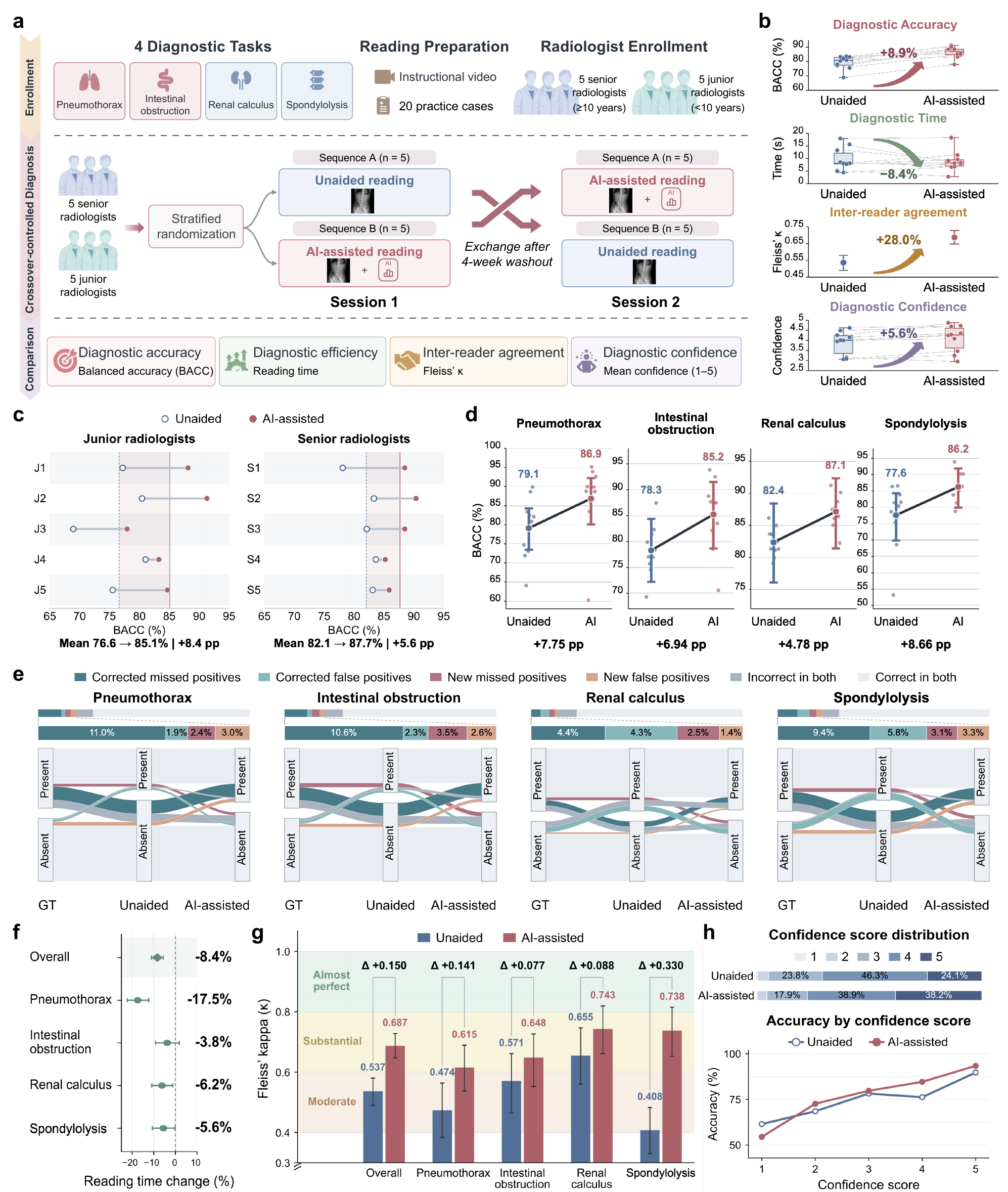}{%
\textbf{Radiologist diagnostic assessment with SmartX assistance.}
\textbf{a,} Randomized crossover study involving 10 radiologists (5 junior and 5 senior) across 4 diagnostic tasks.
\textbf{b,} Macro balanced accuracy (BACC), interpretation time, inter-reader agreement and confidence. BACC was averaged across the 4 diagnostic tasks within each radiologist. Points denote radiologists except for agreement, which shows Fleiss' \(\kappa\) with 95\% confidence intervals. Boxes show medians and interquartile ranges; whiskers span reader values. Time points are reader-specific geometric means. Annotations show relative changes, with the time estimate adjusted using a mixed-effects model.
\textbf{c,} Paired macro BACC by experience group; vertical lines indicate group means and annotations show percentage-point gains.
\textbf{d,} Disease-specific BACC. Small points denote radiologists; larger points show means with 95\% confidence intervals.
\textbf{e,} Diagnostic-decision changes from reference labels (GT) through unaided to assisted judgments. Colors distinguish corrected and newly introduced errors; percentages use all paired judgments for each task as the denominator.
\textbf{f,} Adjusted changes in interpretation time with mixed-model 95\% confidence intervals; negative values indicate shorter times.
\textbf{g,} Overall and disease-specific Fleiss' \(\kappa\), with 95\% confidence intervals and absolute changes.
\textbf{h,} Confidence distributions on a 5-point scale (upper) and observed accuracy at each confidence level (lower), pooled across radiologists and tasks.
Blue denotes unaided and red AI-assisted results in \textbf{b--d,g,h}. Confidence intervals in \textbf{d} were obtained from 1,000 bootstrap resamples of readers and cases; those for agreement in \textbf{b} and \textbf{g} used 1,000 bootstrap resamples of cases.
}{fig:reader}

These gains extended across all 4 diagnostic tasks, with higher mean balanced accuracy observed for each task (Fig.~\ref{fig:reader}d; Supplementary Table~\ref{tab:reader-disease-performance}). Overall sensitivity increased from 70.2\% to 82.3\%, indicating fewer missed findings, while specificity remained high at 90.5\% with assistance compared with 88.5\% without assistance (Supplementary Table~\ref{tab:reader-secondary-outcomes}). Examination of changes in individual diagnostic judgments showed that \ours{} assistance helped radiologists correct both missed findings and false-positive judgments, with more errors corrected than newly introduced across all 4 tasks (Fig.~\ref{fig:reader}e).
Alongside improvements in diagnostic accuracy, \ours{} assistance reduced interpretation time by 8.4\% (95\% CI, 5.6--11.0\%; Fig.~\ref{fig:reader}f). Efficiency gains were observed across all 4 diagnostic tasks (Supplementary Table~\ref{tab:reader-secondary-outcomes}).

In addition to improving diagnostic accuracy and efficiency, \ours{} assistance increased agreement among radiologists. Fleiss' $\kappa$ increased from 0.537 to 0.687, a gain of 0.150 (95\% CI, 0.109--0.186), with increases observed across all 4 diagnostic tasks (Fig.~\ref{fig:reader}g).

We also examined radiologists' diagnostic confidence and its relationship to accuracy. Radiologists' mean diagnostic confidence increased from 3.88 to 4.10 (Fig.~\ref{fig:reader}b,h; Supplementary Table~\ref{tab:reader-secondary-outcomes}). With \ours{} assistance, diagnostic accuracy increased more consistently across successive confidence levels, suggesting closer correspondence between radiologists' confidence and the correctness of their judgments (Fig.~\ref{fig:reader}h).

Post-study feedback provided a complementary assessment of radiologists' experience with the assistance. In a post-study survey, all 10 radiologists found the AI outputs helpful and indicated willingness to use a similar system, although half of the radiologists expressed concerns about over-reliance (Supplementary Table~\ref{tab:reader-survey}). Overall, these findings support \ours{}'s potential to help radiologists make more accurate and consistent diagnostic judgments while requiring less interpretation time.

%% file: sections/discussions.tex
\section{Discussion}\label{sec:discussions}

\ours{} extends the scope of radiographic foundation models across multiple anatomical regions and diverse interpretation tasks. Its diagnostic advantages across external and prospective cohorts, together with the benefits of \ours{} assistance for radiologists' interpretation, demonstrate its clinical utility for the varied examinations of diverse anatomical regions encountered in routine radiography. These findings suggest that \ours{} can support radiographic interpretation across the breadth and complexity of clinical practice while strengthening radiologists' diagnostic assessment.

\ours{}'s strong performance across classification, detection, report generation and image--text retrieval supports the broad utility of its visual and cross-modal representations. Nevertheless, on several benchmarks, \ours{} and strong comparators achieved near-ceiling AUROCs, leaving limited room for further numerical gains. Meanwhile, the concentration of available benchmarks on chest imaging limits the breadth of anatomical assessment. These observations motivate broader evaluation across anatomical regions and clinical settings. This study takes a step in this direction through multi-region, multicenter clinical evaluation.

Routine radiographic interpretation requires assessment across anatomical regions~\cite{Mettler2020PatientExposure,Yaseen2025RejectAnalysis,Mizrahi2018SkeletalRadiography} as well as recognition of coexisting abnormalities within individual examinations. \ours{}'s broad anatomical coverage and consistent diagnostic advantages across these settings support its potential to meet the diverse and complex demands of clinical practice. Its predictions identified coexisting abnormalities more completely with fewer false positives, suggesting that \ours{} could support a more comprehensive assessment of each examination while limiting unnecessary alerts.

The potential clinical value of these capabilities also depends on how well diagnostic performance generalizes beyond the development center. \ours{} maintained its diagnostic advantages in external and prospective cohorts without center-specific retraining, supporting its potential applicability across institutions and over time. These gains persisted when comparisons were restricted to diagnostic tasks evaluable in both periods, controlling for differences in task composition and strengthening the evidence for temporal generalization. The disease-level findings further support the clinical relevance of this generalization, showing that the overall advantages extend to disease-specific assessment across cohorts.

Beyond performance across institutions and over time, the operating-point analyses offer insight into how model predictions could guide diagnostic attention. For rule-out assessment, \ours{} could help identify a substantial proportion of examinations unlikely to contain a specified disease while minimizing missed positive cases. For prioritized review, \ours{}'s rule-in predictions could concentrate disease-positive examinations into smaller groups encompassing a majority of positive cases, with a higher diagnostic yield. Across representative diseases from multiple anatomical regions, these results in external retrospective and prospective cohorts strengthen the evidence for \ours{}'s potential to guide clinical review priorities.

Complementing these potential uses of model predictions, the reader study provides evidence that \ours{} could support radiologists' interpretation, representing a step towards translating its multi-anatomy capabilities into clinical value. The concurrent improvements in accuracy and inter-reader agreement suggest that \ours{} could promote more reliable diagnostic judgments while reducing variation among radiologists. Benefits among both junior and senior readers, together with the observed narrowing of the performance gap between these groups, indicate that \ours{} could support radiologists across levels of experience and help reduce experience-related disparities in diagnostic performance. Shorter interpretation times alongside improved diagnostic performance highlight the potential of \ours{} assistance to help reconcile the demands for accuracy and efficiency in radiographic practice. The closer correspondence between confidence and correctness suggests that increased confidence was accompanied by more reliable self-assessment of diagnostic judgments. Taken together, these findings underscore the value of \ours{} assistance in empowering radiologists to support clinical decision-making.

Further work could help clarify how these benefits might translate into routine clinical practice. First, radiographic interpretation often requires clinical information and prior imaging alongside the current examination. Developing a system with \ours{} as its backbone to incorporate these complementary inputs could support more context-aware interpretation and assessment of changes in patient status over time. Second, although the reader study demonstrated benefits from \ours{} assistance, how best to deliver this assistance remains to be established. Future studies should examine how the presentation of model predictions, the timing of assistance and opportunities for interaction influence radiologists' use of AI, with the aim of enabling more effective and efficient collaboration. Third, \ours{} has yet to be evaluated through deployment in routine clinical workflows that encompass examinations from multiple anatomical regions. Prospective implementation studies could help establish whether the observed benefits are sustained in daily practice and how its use affects review workload, subsequent clinical decisions and patient care.

In summary, \ours{} could support radiographic interpretation across multiple anatomical regions, with diagnostic advantages that persist in external and prospective cohorts, alongside demonstrated benefits for radiologists' interpretation. These findings provide a foundation for translating broadly generalizable radiographic models into clinically meaningful support for diagnostic assessment.

%% file: sections/methods.tex
\section*{Methods}\label{sec:methods}

\subsection*{Study cohorts}
Pretraining data were assembled from Center-A, CheXpert-Plus~\cite{chexpertplus2024dataset,chambon2024chexpertplus}, MIMIC-CXR~\cite{MIMIC_CXR}, PadChest~\cite{PadChest} and ReXGradient-160K~\cite{zhang2025rexgradient}. Center-A contributed radiograph--report records spanning 10 anatomical regions, complemented by public chest radiograph--report datasets. The training partitions contained 2,659,030 radiographs used for model optimization. All test samples used for downstream benchmarking and clinical evaluation were excluded from pretraining. Source-specific counts and data partitions are provided in Supplementary Table~\ref{tab:pretraining-datasets}.

Downstream benchmarking included 28 classification datasets evaluated under both linear-probe and zero-shot protocols, 7 detection datasets, 3 image--text retrieval datasets and 2 report-generation datasets. Classification datasets comprised 27 public datasets and a private pneumoconiosis staging dataset from Centers-C and -K. Official data partitions were retained where available; otherwise, partitions were defined using the highest available grouping level---patient, case or image. Dataset descriptions and split details are provided in Supplementary Table~\ref{tab:public-downstream-datasets}.

Multi-region clinical evaluation used retrospective cohorts from 15 centers (Center-A for internal evaluation and Centers-B--O for external evaluation) and prospective cohorts from Centers-A, B, D, E and N. At Centers-A, B, D, E and N, retrospective examinations were acquired through December 2024, and prospective examinations from January 2025 onward. Within each anatomical region at Center-A, training, validation and test partitions were mutually exclusive at the patient level. For prospective evaluation at Center-A, examinations from patients appearing in its training, validation or retrospective test partitions were excluded. Cohort characteristics are provided in Supplementary Table~\ref{tab:private-downstream-cohorts}.

Clinical cohorts included adults aged 18 years or older undergoing examinations of the 10 prespecified anatomical regions. Each case comprised an X-ray examination with readable radiographs and an associated radiology report. Examinations were excluded if age information was missing or unresolved. Duplicate evaluation records were removed before analysis.

\subsection*{Data preparation}
Private clinical DICOM images were converted to 8-bit grayscale PNG files, and images were processed using each visual encoder's preprocessing configuration consistently across training and evaluation. Chinese findings and diagnosis fields from Center-A were translated into English using MedGemma-4B~\cite{sellergren2025medgemma} for pretraining.

Public benchmarks used their released annotations. For multi-region clinical evaluation, radiologists defined region-specific abnormality lists, and DeepSeek-V4-Pro~\cite{deepseek2026v4} mapped the original report impressions to these labels. Radiologists reviewed 200 randomly sampled cases spanning all 10 anatomical regions to assess label-extraction accuracy. The extracted labels achieved 97.0\% examination-level exact agreement with radiologist-reviewed labels and a label-level micro-F1 of 0.9916.

\subsection*{Model development}
\ours{} is a dual-encoder vision--language model (305.9 million parameters in total) comprising a Swin-L visual encoder~\cite{liu2021swin} (195.2 million parameters) initialized from Ark$^{+}$~\cite{ark_plus}, a PubMedBERT text encoder~\cite{gu2021pubmedbert} (109.5 million parameters) and linear projection heads. Radiographs were processed at \(768\times768\) resolution. Image and report-unit features were projected into a shared 512-dimensional space and \(\ell_2\)-normalized to obtain embeddings \(\mathbf{v}\) and \(\mathbf{t}\). Image--text similarity was computed as \(\alpha\mathbf{v}^{\top}\mathbf{t}+b\), where \(\alpha\) and \(b\) are a learnable positive scale and bias.

Each pretraining case comprised its radiographs and report units, defined as sentence-like segments from the findings or impression section. \ours{} used progressive global-to-local alignment: each radiograph was first aligned with the pooled report and subsequently with dynamically selected, image-relevant report units.

During the first epoch, the encoders were frozen, with updates limited to the projection heads, logit scale and bias. The encoders were then unfrozen, with global alignment continuing through epoch 5, followed by 45 epochs of local alignment. Both stages used the same sigmoid-pairwise contrastive objective. For batches of embeddings \(\{\mathbf{a}_i\}_{i=1}^{B}\) and \(\{\mathbf{b}_i\}_{i=1}^{B}\),
\begin{equation}
  L_{\mathrm{sig}}(\mathbf{a},\mathbf{b}) =
  -\frac{1}{B^2} \sum_{i=1}^{B} \sum_{j=1}^{B}
  \log \sigma\!\left(z_{ij}\,\bigl(\alpha\,\mathbf{a}_i^{\top}\mathbf{b}_j + b\bigr)\right),
  \label{eq:siglip}
\end{equation}
where \(B\) is the global batch size, \(\sigma\) is the sigmoid function, and \(z_{ij}=+1\) for matched pairs and \(z_{ij}=-1\) otherwise.

During global pooled-report alignment, each radiograph was aligned with the mean embedding of all \(n\) valid report units from the same case, with the pooled representation and loss defined as
\(\mathbf{t}^{\mathrm{pool}}=n^{-1}\sum_{j=1}^{n}\mathbf{t}_j\) and
\(L_{\mathrm{pool}}=L_{\mathrm{sig}}(\mathbf{v},\mathbf{t}^{\mathrm{pool}})\).

During local alignment, image-relevant report units were selected to form the text target for each radiograph. For image embedding \(\mathbf{v}\) and report-unit embeddings \(\mathbf{t}_1,\ldots,\mathbf{t}_n\) from the same case, candidate report units were scored and normalized as
\begin{equation}
  a_j=\sigma\!\left(\alpha\,\mathbf{v}^{\top}\mathbf{t}_j+b\right),
  \qquad
  p_j=\frac{a_j}{\sum_{k=1}^{n}a_k}.
  \label{eq:text-relevance}
\end{equation}
After sorting report units by decreasing \(p_j\), the smallest prefix whose cumulative mass reached \(\rho\) was selected:
\begin{equation}
  K = \min \left\{k:\sum_{j=1}^{k} p_{(j)} \geq \rho\right\},
  \label{eq:topk-selection}
\end{equation}
where parentheses denote the sorted order. The selected text target was the mean of these \(K\) report-unit embeddings,
\begin{equation}
  \mathbf{t}^{\mathrm{sel}} = \frac{1}{K}\sum_{j=1}^{K}\mathbf{t}_{(j)},
  \qquad
  L_{\mathrm{sel}} = L_{\mathrm{sig}}\!\left(\mathbf{v},\mathbf{t}^{\mathrm{sel}}\right).
  \label{eq:selected-loss}
\end{equation}

Pretraining used AdamW on 16 NVIDIA H800 GPUs with a global batch size of 1,152 and FP16 mixed precision. The visual and text encoders used learning rates of \(2\times10^{-4}\) and \(7\times10^{-4}\), respectively, with warm-up and cosine decay. The final-epoch checkpoint was used for downstream evaluation. Additional analyses of pretraining configurations are provided in Supplementary Table~\ref{tab:pretraining-configurations}.

\subsection*{Benchmark evaluation}
\ours{} was compared with Ark$^{+}$~\cite{ark_plus}, RAD-DINO~\cite{rad_dino}, CheSS~\cite{chess}, BiomedCLIP~\cite{BiomedCLIP}, MaCo~\cite{maco}, CheXzero~\cite{CheXzero} and GLoRIA~\cite{GLoRIA} using their recommended preprocessing. Within each task, frozen visual encoders were evaluated using a common task-specific training protocol where adaptation was required. Zero-shot classification and image--text retrieval were evaluated without task-specific training, with comparisons against the vision--language models BiomedCLIP, MaCo, CheXzero and GLoRIA.

\subsubsection*{Classification}
For linear-probe classification~\cite{alain2016understanding}, a linear classifier was trained on features extracted from each frozen visual encoder. Cross-entropy loss was used for multiclass tasks and binary cross-entropy for binary and multilabel tasks. Classifiers were trained for 100 epochs using AdamW, and the checkpoint with the highest validation macro AUROC was selected for test evaluation.

For zero-shot classification, positive and negative class prototypes were constructed by averaging text embeddings from 5 positive and 5 negative prompt templates, respectively, following CLIP prompt ensembling~\cite{CLIP} (Supplementary Figure~\ref{fig:zeroshot-prompt-templates}). Classification scores were computed as the difference between image--text similarities to the positive and negative prototypes. These scores were transformed using a sigmoid for binary and multilabel tasks or a softmax for multiclass tasks.

Classification performance was assessed using macro-averaged AUROC and average precision, together with sensitivity, specificity, balanced accuracy, F1 and Matthews correlation coefficient. Decision thresholds were selected by maximizing Youden's \(J\) on the validation set and applied unchanged to the test set. Classes with only one observed outcome were excluded from AUROC calculation.

\subsubsection*{Object detection}
Object detection used Faster R-CNN implemented in Detectron2 following the ViTDet framework~\cite{li2022vitdet}. Each pretrained visual encoder was frozen and paired with a feature pyramid adapted to its architecture; only the feature pyramid and detection heads were trained. Images were resized to each encoder's native input resolution. All detectors were trained using AdamW for 5,600 iterations, and the checkpoint with the highest validation bounding-box AP was selected for test evaluation. All models used the same dataset splits, training schedule and evaluation criteria.

Detection performance was assessed using COCO-style AP~\cite{lin2014microsoft}, AP\(_{50}\) and AP\(_{25}\), with the latter two corresponding to intersection-over-union thresholds of 0.50 and 0.25. Models were ranked by AP\(_{50}\) within each dataset.

\subsubsection*{Image--text retrieval}
Image--text retrieval was evaluated without additional training. For each examination, cosine similarities between its radiographs and each candidate report were averaged to obtain an examination-level retrieval score. Image-to-text and text-to-image retrieval were evaluated over the full test set of each dataset using the same scoring and ranking procedure across models. Performance was measured by Recall@\(K\), the proportion of queries whose paired match appeared among the top \(K\) candidates, for \(K\in\{1,5,10,50,100\}\).

\subsubsection*{Report generation}
Report generation used a common LLaVA-Rad framework~\cite{zambranochaves2025llavarad} with Vicuna-7B-v1.5~\cite{zheng2023judging} as the language-model backbone, initialized by merging the released LLaVA-Rad adapter weights into Vicuna. Visual encoders were exchanged while the language-model backbone, two-stage training procedure, learning rates and LoRA configuration were kept consistent. The visual encoder remained frozen throughout training. A multimodal projector was first trained for 1 epoch with the language model frozen, followed by 3 epochs of joint training of the projector and language-model LoRA adapters. Models were trained separately on MIMIC-CXR and IU X-Ray and evaluated using deterministic decoding.

Generated reports were evaluated using CheXbert micro- and macro-F1 over 14 labels~\cite{smit2020chexbert}, RadGraph entity--relation F1 with partial matching~\cite{jain2021radgraph}, BERTScore-F1~\cite{zhang2020bertscore}, GREEN~\cite{ostmeier-etal-2024-green}, BLEU-4~\cite{papineni-etal-2002-bleu} and ROUGE-L~\cite{lin-2004-rouge}. For CheXbert F1 calculation, positive and uncertain findings were treated as positive, whereas negative and unmentioned findings were treated as negative in both generated and reference reports, following the LLaVA-Rad evaluation convention~\cite{zambranochaves2025llavarad}.

\subsection*{Multi-region clinical evaluation}
To assess examination-level abnormality recognition across anatomical regions, radiographs from each X-ray examination were encoded individually using a frozen visual encoder. A region-specific, CLAM-style multiple-instance learning (MIL) head~\cite{lu2021clam} assigned class-specific attention weights to the image features and pooled them into a separate examination-level representation for each abnormality. Class-specific classifiers then produced probabilities for the findings in that anatomical region, allowing multiple abnormalities to be predicted within the same examination. All models used the same MIL architecture and training settings, with input dimensions adapted to each encoder. MIL heads were trained on the Center-A training partition for 50 epochs using AdamW and binary cross-entropy. For each encoder, the MIL checkpoint with the highest validation macro AUROC within each anatomical region was selected for subsequent evaluation.

The abnormalities evaluated in each anatomical region are listed in Supplementary Table~\ref{tab:mil_disease_endpoints}. Examination-level abnormality recognition was evaluated using AUROC, average precision and the thresholded metrics described above. Class-specific classification thresholds were selected by maximizing Youden's \(J\) using predictions from the selected checkpoint on the Center-A validation set. Abnormalities with only positive or only negative cases in a cohort were excluded from abnormality-level and regional AUROC analyses. Internal abnormality-level comparisons selected the strongest baseline by AUROC for each endpoint. ROC comparisons selected comparators separately for specificity at 95\% sensitivity and sensitivity at 95\% specificity.

Multi-abnormality analyses included internal retrospective examinations with at least 2 positive labels from the regional abnormality lists, using Center-A validation-derived thresholds. Outcomes included micro label recall and precision, false-positive labels per examination, recovery of all positive labels and the proportions missing at least 1, 2 or 3 positive labels. Complete abnormality identification was defined as identifying all annotated abnormalities within an examination.

\subsubsection*{Multicenter and prospective validation}
Selected models and validation-derived thresholds were applied unchanged to external retrospective cohorts and prospective cohorts at both the internal and external centers. Model weights, MIL heads and decision thresholds were locked before prospective validation. Prospective data were not used for fitting, threshold selection or model selection.

Center-level AUROC was calculated by averaging abnormality-level AUROCs within each anatomical region and then averaging equally across regions. External summaries weighted centers equally. To ensure comparable task composition across retrospective and prospective periods, matched analyses included only abnormalities evaluable for all models in both periods within each center. Comparisons of individual abnormalities across periods were restricted to the same evaluable external centers.

\subsection*{Disease-specific operating points}
Disease-specific thresholds were selected on the Center-A validation set to target 98\% sensitivity for rule-out assessment or 95\% specificity for rule-in assessment, and applied unchanged to retrospective and prospective evaluation cohorts. Scores below the rule-out threshold defined the low-score group, whereas examinations with scores above the rule-in threshold were flagged for prioritized review.

For each disease, examinations from external centers were pooled for analysis, separately for retrospective and prospective cohorts. Coverage was defined as the proportion of evaluated examinations selected for rule-out or prioritized review. Rule-out performance was assessed using negative predictive value (NPV) and retained sensitivity. NPV was the proportion of reference-negative examinations within the low-score group. Retained sensitivity was the proportion of all reference-positive examinations outside that group. Rule-in performance was assessed using positive predictive value (PPV), positive capture and enrichment. PPV was the proportion of reference-positive examinations among those flagged for prioritized review. Positive capture was the proportion of all reference-positive examinations flagged for prioritized review. Enrichment was calculated as PPV minus disease prevalence in the corresponding pooled cohort, expressed in percentage points.

\subsection*{Reader study}
We conducted a randomized crossover reader study involving 10 radiologists from 2 centers: 5 junior readers with fewer than 10 years of experience and 5 senior readers with at least 10 years of experience. Randomization stratified by institution and seniority assigned 5 readers to each sequence of unaided and AI-assisted interpretation, separated by a 4-week washout. Each reader interpreted the same cases in both sessions, with reading order randomized for each session. Readers were blinded to reference labels, institutional source and other readers' interpretations.

The reading set comprised 320 case--disease items across 4 tasks: pneumothorax, intestinal obstruction, renal calculus and spondylolysis. Pneumothorax cases and reference labels came from the public SIIM-ACR dataset. Cases for the other 3 tasks came from retrospective cohorts at 2 private centers (Center-A and Center-C). After all readers had completed both reading sessions, radiologists established the final reference standard through consensus review.

During AI-assisted interpretation, readers saw the model's binary decision, predicted probability and disease-specific decision threshold. Readers recorded a binary diagnosis, a 5-point confidence score (1, very unconfident; 5, very confident) and diagnostic reading time. Diagnostic reading time was measured from case presentation to submission of the diagnostic decision, excluding time spent rating confidence. The primary analysis compared macro balanced accuracy between conditions across the 4 tasks. Additional outcomes included sensitivity, specificity, disease-specific performance, reading time, confidence, inter-reader agreement and differences by seniority. All 10 readers completed a post-study questionnaire on perceived usefulness and willingness to use AI assistance.

\subsection*{Statistical analysis}
Confidence intervals were reported at the 95\% level; bootstrap intervals used the percentile method with 1,000 resamples. Statistical significance was defined as \(P<0.05\), with Benjamini--Hochberg false-discovery-rate adjustment for the comparison families specified below.

Overall model comparisons used Friedman tests, followed by pairwise testing when significant (Supplementary Tables~\ref{tab:friedman_results} and \ref{tab:wilcoxon_results}). Paired Wilcoxon signed-rank tests assessed model differences both across datasets or anatomical regions and within individual datasets or cohorts. Benjamini--Hochberg adjustment was applied within each comparison family.

Abnormality-level metrics and ROC curves used class-stratified case bootstrap resampling. Regional macro metrics resampled examinations with all abnormality labels retained. Multi-abnormality analyses resampled examinations within anatomical regions and pooled the sampled counts. Center-specific summary intervals resampled anatomical regions, whereas intervals for averages across external centers resampled centers. Matched retrospective--prospective comparisons resampled the same regions or centers jointly across periods.

For overall comparisons, diagnostic metrics were averaged across the 4 tasks for each reader under each condition, with paired comparisons between assisted and unaided reading. Balanced-accuracy and confidence-score differences used exact sign-flip tests, with Benjamini--Hochberg adjustment across diseases for disease-specific comparisons. Confidence intervals for diagnostic performance and confidence scores used paired two-way bootstrap resampling of readers within seniority groups and cases within disease and reference-label strata. Inter-reader agreement was assessed using Fleiss' \(\kappa\)~\cite{fleiss1971agreement}, with confidence intervals and standard errors for Wald tests obtained by paired case-bootstrap resampling stratified by disease and reference label. Reading time was analyzed using a log-scale mixed-effects model with fixed effects for assistance, period, sequence, center, seniority and disease. Crossed random intercepts were included for reader and case; disease-specific models omitted the disease term. Reading-time effects were reported as AI-assisted-to-unaided time ratios with 95\% confidence intervals.

%% file: sections/appendix.tex
\section*{Supplementary Information}\label{sec:supplementary-information}
\setcounter{figure}{0}
\setcounter{table}{0}
\renewcommand{\thefigure}{\arabic{figure}}
\renewcommand{\thetable}{\arabic{table}}
\renewcommand{\theHfigure}{suppfigure.\arabic{figure}}
\renewcommand{\theHtable}{supptable.\arabic{table}}
\captionsetup[figure]{name=Supplementary Figure}
\captionsetup[table]{name=Supplementary Table}

\subsection*{Study cohorts and datasets}
\input{tables/datasets}

\FloatBarrier

\subsection*{Benchmark results}
\subsubsection*{Linear-probe classification}\label{supp:lp-notes}
Metrics are macro-averaged over labels, with values shown as point estimates and 95\% bootstrap CIs based on 1,000 resamples. The best and second-best results in each column are shown in \textbf{bold} and \underline{underlined}, respectively. Benjamini--Hochberg FDR-adjusted $P$ values compare \ours{} with the best-performing baseline in each column. ``--'' indicates that \ours{} does not outperform the best-performing baseline numerically.
\input{tables/LinearProbe}

\FloatBarrier

\subsubsection*{Zero-shot classification}\label{supp:zs-notes}
Metrics are macro-averaged over labels, with values shown as point estimates and 95\% bootstrap CIs based on 1,000 resamples. The best and second-best results in each column are shown in \textbf{bold} and \underline{underlined}, respectively. Benjamini--Hochberg FDR-adjusted $P$ values compare \ours{} with the best-performing baseline in each column. ``--'' indicates that \ours{} does not outperform the best-performing baseline numerically.
\input{tables/ZeroShotTemplates}

\input{tables/ZeroShot}

\FloatBarrier

\subsubsection*{Detection}\label{supp:det-notes}
Metrics are average precision percentages, with values shown as point estimates and 95\% bootstrap CIs based on 1,000 resamples. The best and second-best results in each column are shown in \textbf{bold} and \underline{underlined}, respectively. Benjamini--Hochberg FDR-adjusted $P$ values compare \ours{} with the best-performing baseline in each column. ``\textit{n.s.}'' indicates a numerical improvement that is not statistically significant; ``--'' indicates that \ours{} does not outperform the best-performing baseline numerically.
\input{tables/Detection}

\FloatBarrier

\subsubsection*{Image--text retrieval}
\input{tables/Retrieval}
\FloatBarrier

\subsubsection*{Report generation}
\input{tables/ReportGeneration}
\FloatBarrier

\clearpage
\subsection*{Multi-region clinical evaluation}
\input{tables/MILDiseaseEndpoints}
\clearpage

\input{tables/MIL_retrospective}
\clearpage

\input{tables/MIL_prospective}
\FloatBarrier
\input{tables/Fig5RegionalGainIntervals}
\FloatBarrier

\input{tables/ClinicalOperatingPoints}
\FloatBarrier

\subsection*{Reader study}
\input{tables/ReaderStudyPrimaryOutcomes}
\FloatBarrier
\input{tables/ReaderStudyDiseasePerformance}
\FloatBarrier
\input{tables/ReaderStudySecondaryOutcomes}
\input{tables/ReaderStudySurvey}
\FloatBarrier

\subsection*{Additional analyses of pretraining configurations}
Additional analyses compared alignment strategies, anatomical scope and model configurations (Supplementary Table~\ref{tab:pretraining-configurations}). For these supplementary analyses, \ours{}-Base denotes a smaller configuration with an 86.7-million-parameter Swin-B visual encoder at \(224 \times 224\) resolution (\(d_{\mathrm{v}}=1024\)), the same 109.5-million-parameter PubMedBERT-base text encoder and 197.1 million parameters in total. It was pretrained on 8 NVIDIA H800 GPUs with a per-GPU batch size of 592 (global batch size, \(4{,}736\)). \ours{}-Large denotes the \ours{} model reported in the main text. \ours{}-Base served as the reference configuration throughout, with \ours{}-Large additionally evaluated for the model-configuration comparison. To support fair comparison, pretraining variants used matched optimization budgets and otherwise consistent training settings, except where changes were required by model scale.

\input{tables/PretrainingConfigurations}
\FloatBarrier

\subsection*{Encoding efficiency}
For \ours{}-Large, encoding one \(768 \times 768\) radiograph on a single NVIDIA RTX 4090 D GPU with 24 GB of memory took a median of 37 ms after model loading. This encoding speed supports the potential for processing large volumes of radiographs in clinical practice.

\subsection*{Overall model comparisons}
\input{tables/StatisticalTest}
\FloatBarrier

%% file: tables/datasets.tex
\begin{table}[!htbp]
    \centering
    \caption{\textbf{Pretraining radiograph--report datasets.} Eligible counts after preprocessing are reported for the datasets used to train \ours{}. Patient counts represent unique individuals. Examination and image columns report totals followed by train/validation/test counts in parentheses. Each examination comprises one or more radiographs with an associated report. The total row sums the counts in each column, except that patients with examinations of different anatomical regions at Center-A are counted only once. Dashes indicate entries that are not applicable.}
    \label{tab:pretraining-datasets}
    \scriptsize
    \setlength{\tabcolsep}{2.2pt}
    \renewcommand{\arraystretch}{1.10}
    \begin{tabular}{@{}p{0.14\textwidth}p{0.07\textwidth}p{0.12\textwidth}p{0.10\textwidth}p{0.26\textwidth}p{0.26\textwidth}@{}}
    \toprule
    \textbf{Dataset} & \textbf{Type} & \textbf{Anatomy} & \textbf{Patients} & \textbf{Examinations (train/val/test)} & \textbf{Images (train/val/test)} \\
    \midrule
    \multirow{10}{*}{Center-A} & \multirow{10}{*}{Private} & Chest & 541,516 & 750,124 (742,485/2,495/5,144) & 892,111 (873,755/6,083/12,273) \\
     &  & Lumbar spine & 60,179 & 75,600 (71,870/1,252/2,478) & 246,219 (232,728/4,526/8,965) \\
     &  & Cervical spine & 42,689 & 49,340 (45,848/1,157/2,335) & 160,442 (148,813/3,865/7,764) \\
     &  & Knee & 29,573 & 42,510 (38,222/1,447/2,841) & 126,439 (113,042/4,571/8,826) \\
     &  & Abdomen & 23,318 & 41,557 (36,171/1,803/3,583) & 67,018 (58,308/2,946/5,764) \\
     &  & Ankle & 23,893 & 33,912 (29,710/1,420/2,782) & 104,383 (90,955/4,526/8,902) \\
     &  & Pelvis & 19,922 & 32,234 (27,334/1,680/3,220) & 102,338 (86,388/5,436/10,514) \\
     &  & Foot & 17,947 & 22,559 (18,817/1,225/2,517) & 63,493 (52,823/3,512/7,158) \\
     &  & Wrist & 12,093 & 19,533 (14,723/1,550/3,260) & 53,877 (40,476/4,308/9,093) \\
     &  & Hand & 10,792 & 14,512 (10,498/1,325/2,689) & 40,674 (29,435/3,700/7,539) \\
    \midrule
    CheXpert-Plus~\cite{chexpertplus2024dataset,chambon2024chexpertplus} & Public & Chest & 64,411 & 186,057 (185,858/199/--) & 221,465 (221,233/232/--) \\
    MIMIC-CXR~\cite{MIMIC_CXR} & Public & Chest & 62,499 & 188,455 (184,732/1,505/2,218) & 321,118 (314,852/2,551/3,715) \\
    PadChest~\cite{PadChest} & Public & Chest & 67,607 & 108,962 (105,925/--/3,037) & 160,805 (157,254/--/3,551) \\
    ReXGradient-160K~\cite{zhang2025rexgradient} & Public & Chest & 109,487 & 160,000 (140,000/10,000/10,000) & 273,004 (238,968/17,007/17,029) \\
    \midrule
    \rowcolor{gray!15}
    Total & -- & 10 Regions & 996,893 & 1,725,355 (1,652,193/27,058/46,104) & 2,833,386 (2,659,030/63,263/111,093) \\
    \bottomrule
    \end{tabular}
\end{table}
    
\begin{table}[!htbp]
\centering
\caption{\textbf{Public downstream benchmarks.} Public datasets used for linear-probe classification (LP), zero-shot classification (ZS), object detection (Det.), image--text retrieval (Retrieval) and report generation (RG). The LP and Det. columns show train/validation/test image counts, the ZS column shows held-out evaluation images, the Retrieval column shows held-out evaluation cases, and the RG column shows train/validation/test image--report pair counts. Dashes indicate unavailable splits or tasks not evaluated for that dataset.}
\label{tab:public-downstream-datasets}
\label{tab:pretraining-downstream-datasets}
\scriptsize
\setlength{\tabcolsep}{0.8pt}
\renewcommand{\arraystretch}{1.08}
\begin{tabular*}{\textwidth}{@{\extracolsep{\fill}}>{\raggedright\arraybackslash}p{0.15\textwidth}>{\raggedright\arraybackslash}p{0.325\textwidth}>{\raggedright\arraybackslash}p{0.14\textwidth}>{\raggedright\arraybackslash}p{0.055\textwidth}>{\raggedright\arraybackslash}p{0.14\textwidth}>{\raggedright\arraybackslash}p{0.07\textwidth}>{\raggedright\arraybackslash}p{0.055\textwidth}@{}}
\toprule
\textbf{Dataset} & \textbf{Task / reference standard} & \textbf{LP} & \textbf{ZS} & \textbf{Det.} & \textbf{Retrieval} & \textbf{RG pairs} \\
\midrule
\rowcolor{gray!12}
\multicolumn{7}{@{}l}{\textbf{Image--text benchmarks}} \\
MIMIC-CXR~\cite{MIMIC_CXR} & 14-label CheXpert-style thoracic multi-label classification; paired radiology reports for retrieval and report generation & 368,960/2,991/5,159 & 5,159 & -- & 3,269 & 301,681/--/2,461 \\
CheXpert-Plus~\cite{chexpertplus2024dataset,chambon2024chexpertplus} & Paired chest radiograph--report matching for image--text retrieval & -- & -- & -- & 200 & -- \\
IU X-Ray~\cite{demnerfushman2016openi} & Paired chest radiograph--report matching for retrieval; reference reports for report generation & -- & -- & -- & 3,826 & 2,314/--/993 \\
\midrule
\rowcolor{gray!12}
\multicolumn{7}{@{}l}{\textbf{Thoracic multi-label classification}} \\
ChestXray14 (NIH)~\cite{wang2017chestxray8} & 14-label thoracic multi-label classification: atelectasis, cardiomegaly, effusion, infiltration, mass, nodule, pneumonia, pneumothorax, consolidation, edema, emphysema, fibrosis, pleural thickening and hernia; report-derived labels & 75,312/11,212/25,596 & 25,596 & -- & -- & -- \\
CheXpert~\cite{CheXpert} & 14-label thoracic multi-label classification using CheXpert observations with uncertainty labels & 201,072/22,342/234 & 234 & -- & -- & -- \\
BRAX~\cite{reis2022brax} & 14-label thoracic multi-label classification with report-derived labels & 28,675/4,097/8,193 & 8,193 & -- & -- & -- \\
ChestDR (MedFMC)~\cite{wang2023real} & 19-label thoracic multi-label classification & 783/196/3,869 & 3,869 & -- & -- & -- \\
VinDr-CXR~\cite{nguyen2022vindr} & Thoracic multi-label classification & 15,000/1,500/3,000 & 3,000 & -- & -- & -- \\
\midrule
\rowcolor{gray!12}
\multicolumn{7}{@{}l}{\textbf{Chest devices and foreign objects}} \\
RANZCR-CLiP~\cite{tang2021clip} & 11-label catheter and line-position multi-label classification & 21,058/3,008/6,017 & 6,017 & -- & -- & -- \\
Object-CXR~\cite{jfhealthcare2020objectcxr} & Foreign-object bounding boxes on chest radiographs & -- & -- & 8,000/1,000/1,000 & -- & -- \\
\midrule
\rowcolor{gray!12}
\multicolumn{7}{@{}l}{\textbf{Disease-focused chest radiography}} \\
RSNA Pneumonia~\cite{shih2019augmenting} & Three-class classification (normal, abnormal without lung opacity, and lung opacity) and opacity boxes for detection & 21,295/2,680/2,709 & 2,709 & 21,295/2,680/2,709 & -- & -- \\
SIIM-ACR Pneumothorax~\cite{abedalla2024siim} & Binary pneumothorax classification derived from segmentation masks & 9,607/1,068/1,372 & 1,372 & -- & -- & -- \\
CXR-Cell Pneumonia~\cite{kermany2018identifying} & Binary pediatric pneumonia classification: normal versus pneumonia & 5,216/16/624 & 624 & -- & -- & -- \\
TBX11K~\cite{liu2023revisiting} & Tuberculosis classification and tuberculosis lesion boxes for detection & 5,940/660/1,800 & 1,800 & 5,940/660/1,800 & -- & -- \\
Shenzhen~\cite{jaeger2014two} & Binary tuberculosis classification: normal versus tuberculosis & 463/65/134 & 134 & -- & -- & -- \\
DA~\cite{chauhan2014role} & Binary tuberculosis classification & 94/10/52 & 52 & -- & -- & -- \\
DB~\cite{chauhan2014role} & Binary tuberculosis classification & 65/7/50 & 50 & -- & -- & -- \\
NODE21~\cite{sogancioglu2024node21} & Binary lung-nodule classification & 1,378/196/396 & 396 & -- & -- & -- \\
JSRT~\cite{shiraishi2000development} & Binary lung-nodule classification: nodule versus no nodule & 173/24/50 & 50 & -- & -- & -- \\
\midrule
\rowcolor{gray!12}
\multicolumn{7}{@{}l}{\textbf{COVID-19 chest radiography}} \\
COVIDxCXR-4~\cite{wu2023covidxcxr4} & COVID-19 classification on chest radiographs & 67,863/8,473/8,482 & 8,482 & -- & -- & -- \\
POLCOVID~\cite{palczewski2023polcovid} & Three-class chest classification: normal, pneumonia and COVID-19 & 3,365/721/723 & 723 & -- & -- & -- \\
COVIDGR~\cite{tabik2020covidgr} & Multi-class COVID-19 severity classification & 614/68/169 & 169 & -- & -- & -- \\
COVID-19 Radiography Database~\cite{chowdhury2020can,rahman2021exploring} & Four-class chest classification: COVID-19, lung opacity, normal and viral pneumonia & 14,814/2,115/4,236 & 4,236 & -- & -- & -- \\
\midrule
\rowcolor{gray!12}
\multicolumn{7}{@{}l}{\textbf{Non-thoracic classification and detection}} \\
MURA~\cite{rajpurkar2017mura} & Binary upper-extremity musculoskeletal abnormality classification across shoulder, humerus, elbow, forearm, wrist, hand and finger examinations & 10,765/2,692/1,199 & 1,199 & -- & -- & -- \\
LERA~\cite{stanford2023lera} & Binary lower-extremity abnormality classification & 900/122/275 & 275 & -- & -- & -- \\
VinDr-SpineXR~\cite{pham2021vindr} & Seven-label spine lesion classification and lesion boxes for detection & 7,876/1,653/2,077 & 2,077 & 7,876/1,653/2,077 & -- & -- \\
FracAtlas~\cite{abedeen2023fracatlas} & Binary fracture classification and fracture boxes for detection & 3,269/467/347 & 347 & 574/82/61 & -- & -- \\
BTXRD~\cite{yao2025btxrd} & Nine-class bone-tumor subtype classification and lesion boxes for detection & 1,307/186/374 & 374 & 1,307/186/374 & -- & -- \\
Pesplanus~\cite{gul2023pesplanus} & Binary pes-planus classification on foot radiographs & 589/84/169 & 169 & -- & -- & -- \\
Knee OA~\cite{chen2018kneeoa,lester2008oai,antony2017kneeoa} & Five-class Kellgren--Lawrence osteoarthritis grading and knee-region boxes for detection & 5,778/826/1,656 & 1,656 & 2,889/413/828 & -- & -- \\
\bottomrule
\end{tabular*}
\end{table}

\begin{table}[!htbp]
\centering
\caption{\textbf{Private downstream evaluation cohorts.} Retrospective (ret.) counts for Center-A and the private pneumoconiosis dataset are presented as training/validation/test counts; all other case counts refer to test sets. Region counts indicate the number of evaluable anatomical regions in the retrospective and prospective (pro.) cohorts. Dashes indicate entries that are not applicable.}
\label{tab:private-downstream-cohorts}
\scriptsize
\setlength{\tabcolsep}{4.2pt}
\renewcommand{\arraystretch}{1.06}
\begin{tabular*}{\textwidth}{@{\extracolsep{\fill}}llllr@{}}
\toprule
\textbf{Center/dataset} & \textbf{Evaluation setting} & \textbf{Retrospective cases} & \textbf{Prospective cases} & \textbf{Evaluable regions (ret./pro.)} \\
\midrule
Center-A & Internal multi-region & 948,317/11,653/23,001 & 3,198 & 10/10 \\
Center-B & External multi-region & 4,192 & 447 & 10/10 \\
Center-C & External multi-region & 871 & -- & 10/-- \\
Center-D & External multi-region & 875 & 948 & 10/10 \\
Center-E & External multi-region & 2,051 & 1,831 & 10/10 \\
Center-F & External multi-region & 917 & -- & 10/-- \\
Center-G & External multi-region & 892 & -- & 10/-- \\
Center-H & External multi-region & 791 & -- & 10/-- \\
Center-I & External multi-region & 945 & -- & 10/-- \\
Center-J & External multi-region & 284 & -- & 5/-- \\
Center-K & External multi-region & 902 & -- & 10/-- \\
Center-L & External multi-region & 710 & -- & 10/-- \\
Center-M & External multi-region & 883 & -- & 10/-- \\
Center-N & External multi-region & 1,176 & 1,133 & 10/10 \\
Center-O & External multi-region & 827 & -- & 9/-- \\
Private pneumoconiosis & Pneumoconiosis staging & 391/56/113 & -- & 1/-- \\
\bottomrule
\end{tabular*}

\end{table}

%% file: tables/LinearProbe.tex
\begingroup
\begin{table}[!htbp]
    \centering
    \caption{Linear-probe classification on MURA. Values are point estimates with 95\% CIs. Table conventions are described in \hyperref[supp:lp-notes]{Linear-probe classification} above.}
    \label{tab:lp_mura}
    \SmartXFitTable{\textwidth}{
\begin{tabular}{lccccc}
        \toprule
        \textbf{Model} & \textbf{Macro AUROC} & \textbf{Macro AP} & \textbf{Macro F1} & \textbf{Macro MCC} & \textbf{Macro BACC} \\
        \midrule
        Ark$^{+}$~\cite{ark_plus} & $\underline{0.8586}_{\scriptstyle(0.8364, 0.8794)}$ & $\underline{0.8459}_{\scriptstyle(0.8175, 0.8737)}$ & $\underline{0.7557}_{\scriptstyle(0.7224, 0.7849)}$ & $\underline{0.5825}_{\scriptstyle(0.5299, 0.6295)}$ & $\underline{0.7862}_{\scriptstyle(0.7593, 0.8100)}$ \\
        RAD-DINO~\cite{rad_dino} & $0.7816_{\scriptstyle(0.7536, 0.8063)}$ & $0.7445_{\scriptstyle(0.7041, 0.7834)}$ & $0.6765_{\scriptstyle(0.6433, 0.7075)}$ & $0.4106_{\scriptstyle(0.3563, 0.4609)}$ & $0.7055_{\scriptstyle(0.6783, 0.7305)}$ \\
        CheSS~\cite{chess} & $0.7085_{\scriptstyle(0.6809, 0.7367)}$ & $0.6570_{\scriptstyle(0.6173, 0.6982)}$ & $0.6351_{\scriptstyle(0.6027, 0.6661)}$ & $0.3081_{\scriptstyle(0.2566, 0.3604)}$ & $0.6549_{\scriptstyle(0.6293, 0.6810)}$ \\
        BiomedCLIP~\cite{BiomedCLIP} & $0.7885_{\scriptstyle(0.7623, 0.8159)}$ & $0.7823_{\scriptstyle(0.7514, 0.8151)}$ & $0.6734_{\scriptstyle(0.6398, 0.7084)}$ & $0.4504_{\scriptstyle(0.3979, 0.5059)}$ & $0.7196_{\scriptstyle(0.6940, 0.7460)}$ \\
        MaCo~\cite{maco} & $0.8028_{\scriptstyle(0.7768, 0.8280)}$ & $0.7792_{\scriptstyle(0.7457, 0.8156)}$ & $0.6780_{\scriptstyle(0.6460, 0.7103)}$ & $0.4555_{\scriptstyle(0.4044, 0.5087)}$ & $0.7226_{\scriptstyle(0.6974, 0.7494)}$ \\
        CheXzero~\cite{CheXzero} & $0.7367_{\scriptstyle(0.7092, 0.7649)}$ & $0.7228_{\scriptstyle(0.6869, 0.7582)}$ & $0.6462_{\scriptstyle(0.6131, 0.6781)}$ & $0.3578_{\scriptstyle(0.3040, 0.4081)}$ & $0.6789_{\scriptstyle(0.6519, 0.7043)}$ \\
        GLoRIA~\cite{GLoRIA} & $0.7558_{\scriptstyle(0.7277, 0.7803)}$ & $0.7231_{\scriptstyle(0.6852, 0.7627)}$ & $0.6788_{\scriptstyle(0.6485, 0.7070)}$ & $0.3875_{\scriptstyle(0.3333, 0.4364)}$ & $0.6947_{\scriptstyle(0.6677, 0.7193)}$ \\
\bottomrule
\end{tabular}
    }
\end{table}
\endgroup

\begingroup
\begin{table}[!htbp]
    \centering
    \caption{Linear-probe classification on LERA. Values are point estimates with 95\% CIs. Table conventions are described in \hyperref[supp:lp-notes]{Linear-probe classification} above.}
    \label{tab:lp_lera}
    \SmartXFitTable{\textwidth}{
\begin{tabular}{lccccc}
        \toprule
        \textbf{Model} & \textbf{Macro AUROC} & \textbf{Macro AP} & \textbf{Macro F1} & \textbf{Macro MCC} & \textbf{Macro BACC} \\
        \midrule
        Ark$^{+}$~\cite{ark_plus} & $\underline{0.8119}_{\scriptstyle(0.7589, 0.8551)}$ & $\underline{0.8659}_{\scriptstyle(0.8191, 0.9013)}$ & $0.5963_{\scriptstyle(0.5178, 0.6636)}$ & $\underline{0.4649}_{\scriptstyle(0.3811, 0.5445)}$ & $\underline{0.7022}_{\scriptstyle(0.6597, 0.7431)}$ \\
        RAD-DINO~\cite{rad_dino} & $0.5670_{\scriptstyle(0.4993, 0.6345)}$ & $0.6659_{\scriptstyle(0.5942, 0.7402)}$ & $\underline{0.6777}_{\scriptstyle(0.6227, 0.7357)}$ & $0.1239_{\scriptstyle(0.0047, 0.2508)}$ & $0.5516_{\scriptstyle(0.5020, 0.6054)}$ \\
        CheSS~\cite{chess} & $0.5433_{\scriptstyle(0.4756, 0.6127)}$ & $0.5551_{\scriptstyle(0.4897, 0.6406)}$ & $0.6196_{\scriptstyle(0.5551, 0.6790)}$ & $0.0777_{\scriptstyle(-0.0372, 0.1976)}$ & $0.5373_{\scriptstyle(0.4819, 0.5949)}$ \\
        BiomedCLIP~\cite{BiomedCLIP} & $0.6684_{\scriptstyle(0.6062, 0.7331)}$ & $0.7387_{\scriptstyle(0.6708, 0.8066)}$ & $0.6523_{\scriptstyle(0.5895, 0.7176)}$ & $0.3006_{\scriptstyle(0.1959, 0.4176)}$ & $0.6506_{\scriptstyle(0.5982, 0.7085)}$ \\
        MaCo~\cite{maco} & $0.5651_{\scriptstyle(0.4893, 0.6342)}$ & $0.6222_{\scriptstyle(0.5404, 0.7123)}$ & $0.5849_{\scriptstyle(0.5145, 0.6447)}$ & $0.0215_{\scriptstyle(-0.1080, 0.1366)}$ & $0.5105_{\scriptstyle(0.4470, 0.5669)}$ \\
        CheXzero~\cite{CheXzero} & $0.5254_{\scriptstyle(0.4547, 0.5905)}$ & $0.6508_{\scriptstyle(0.5767, 0.7200)}$ & $0.4351_{\scriptstyle(0.3534, 0.5059)}$ & $0.0503_{\scriptstyle(-0.0661, 0.1649)}$ & $0.5237_{\scriptstyle(0.4685, 0.5769)}$ \\
        GLoRIA~\cite{GLoRIA} & $0.5894_{\scriptstyle(0.5256, 0.6594)}$ & $0.6119_{\scriptstyle(0.5377, 0.6965)}$ & $0.5890_{\scriptstyle(0.5270, 0.6526)}$ & $0.0638_{\scriptstyle(-0.0482, 0.1942)}$ & $0.5316_{\scriptstyle(0.4763, 0.5961)}$ \\
\bottomrule
\end{tabular}
    }
\end{table}
\endgroup

\begingroup
\begin{table}[!htbp]
    \centering
    \caption{Linear-probe classification on VinDr-SpineXR. Values are point estimates with 95\% CIs. Table conventions are described in \hyperref[supp:lp-notes]{Linear-probe classification} above.}
    \label{tab:lp_vindr_spinexr}
    \SmartXFitTable{\textwidth}{
\begin{tabular}{lccccc}
        \toprule
        \textbf{Model} & \textbf{Macro AUROC} & \textbf{Macro AP} & \textbf{Macro F1} & \textbf{Macro MCC} & \textbf{Macro BACC} \\
        \midrule
        Ark$^{+}$~\cite{ark_plus} & $\underline{0.8639}_{\scriptstyle(0.8491, 0.8775)}$ & $\underline{0.4123}_{\scriptstyle(0.3894, 0.4513)}$ & $\underline{0.3969}_{\scriptstyle(0.3737, 0.4158)}$ & $\underline{0.3754}_{\scriptstyle(0.3504, 0.3964)}$ & $0.7788_{\scriptstyle(0.7593, 0.7980)}$ \\
        RAD-DINO~\cite{rad_dino} & $0.8574_{\scriptstyle(0.8430, 0.8713)}$ & $0.3703_{\scriptstyle(0.3491, 0.4058)}$ & $0.3545_{\scriptstyle(0.3312, 0.3745)}$ & $0.3419_{\scriptstyle(0.3187, 0.3619)}$ & $0.7838_{\scriptstyle(0.7649, 0.8017)}$ \\
        CheSS~\cite{chess} & $0.8031_{\scriptstyle(0.7873, 0.8195)}$ & $0.2394_{\scriptstyle(0.2224, 0.2728)}$ & $0.2593_{\scriptstyle(0.2413, 0.2785)}$ & $0.2335_{\scriptstyle(0.2138, 0.2531)}$ & $0.7196_{\scriptstyle(0.7029, 0.7370)}$ \\
        BiomedCLIP~\cite{BiomedCLIP} & $0.8461_{\scriptstyle(0.8315, 0.8600)}$ & $0.3688_{\scriptstyle(0.3462, 0.4016)}$ & $0.3570_{\scriptstyle(0.3379, 0.3751)}$ & $0.3402_{\scriptstyle(0.3190, 0.3594)}$ & $0.7723_{\scriptstyle(0.7539, 0.7897)}$ \\
        MaCo~\cite{maco} & $0.8634_{\scriptstyle(0.8503, 0.8780)}$ & $0.3716_{\scriptstyle(0.3541, 0.4033)}$ & $0.3623_{\scriptstyle(0.3400, 0.3836)}$ & $0.3514_{\scriptstyle(0.3287, 0.3737)}$ & $\underline{0.7945}_{\scriptstyle(0.7771, 0.8118)}$ \\
        CheXzero~\cite{CheXzero} & $0.8204_{\scriptstyle(0.8035, 0.8362)}$ & $0.2622_{\scriptstyle(0.2415, 0.2963)}$ & $0.2727_{\scriptstyle(0.2545, 0.2905)}$ & $0.2557_{\scriptstyle(0.2351, 0.2767)}$ & $0.7453_{\scriptstyle(0.7255, 0.7647)}$ \\
        GLoRIA~\cite{GLoRIA} & $0.8397_{\scriptstyle(0.8239, 0.8547)}$ & $0.3220_{\scriptstyle(0.3002, 0.3529)}$ & $0.3392_{\scriptstyle(0.3150, 0.3579)}$ & $0.3170_{\scriptstyle(0.2922, 0.3371)}$ & $0.7538_{\scriptstyle(0.7358, 0.7713)}$ \\
\bottomrule
\end{tabular}
    }
\end{table}
\endgroup

\begingroup
\begin{table}[!htbp]
    \centering
    \caption{Linear-probe classification on FracAtlas. Values are point estimates with 95\% CIs. Table conventions are described in \hyperref[supp:lp-notes]{Linear-probe classification} above.}
    \label{tab:lp_fracatlas}
    \SmartXFitTable{\textwidth}{
\begin{tabular}{lccccc}
        \toprule
        \textbf{Model} & \textbf{Macro AUROC} & \textbf{Macro AP} & \textbf{Macro F1} & \textbf{Macro MCC} & \textbf{Macro BACC} \\
        \midrule
        Ark$^{+}$~\cite{ark_plus} & $\underline{0.8406}_{\scriptstyle(0.7681, 0.8971)}$ & $\underline{0.6916}_{\scriptstyle(0.5831, 0.7886)}$ & $0.5652_{\scriptstyle(0.4601, 0.6625)}$ & $0.4640_{\scriptstyle(0.3455, 0.5779)}$ & $0.7532_{\scriptstyle(0.6890, 0.8194)}$ \\
        RAD-DINO~\cite{rad_dino} & $0.8069_{\scriptstyle(0.7388, 0.8750)}$ & $0.5890_{\scriptstyle(0.4777, 0.7032)}$ & $0.5342_{\scriptstyle(0.4381, 0.6203)}$ & $0.4235_{\scriptstyle(0.3122, 0.5285)}$ & $0.7393_{\scriptstyle(0.6763, 0.8017)}$ \\
        CheSS~\cite{chess} & $0.7156_{\scriptstyle(0.6393, 0.7854)}$ & $0.4351_{\scriptstyle(0.3122, 0.5508)}$ & $0.4145_{\scriptstyle(0.3246, 0.5000)}$ & $0.2619_{\scriptstyle(0.1577, 0.3671)}$ & $0.6670_{\scriptstyle(0.6006, 0.7302)}$ \\
        BiomedCLIP~\cite{BiomedCLIP} & $0.8274_{\scriptstyle(0.7594, 0.8835)}$ & $0.6166_{\scriptstyle(0.4998, 0.7320)}$ & $\underline{0.5697}_{\scriptstyle(0.4713, 0.6539)}$ & $\underline{0.4746}_{\scriptstyle(0.3680, 0.5704)}$ & $\underline{0.7856}_{\scriptstyle(0.7273, 0.8414)}$ \\
        MaCo~\cite{maco} & $0.8219_{\scriptstyle(0.7641, 0.8821)}$ & $0.6323_{\scriptstyle(0.5191, 0.7352)}$ & $0.5175_{\scriptstyle(0.4255, 0.6100)}$ & $0.4025_{\scriptstyle(0.2931, 0.5187)}$ & $0.7246_{\scriptstyle(0.6623, 0.7902)}$ \\
        CheXzero~\cite{CheXzero} & $0.7713_{\scriptstyle(0.7009, 0.8344)}$ & $0.5000_{\scriptstyle(0.3671, 0.6219)}$ & $0.4458_{\scriptstyle(0.3478, 0.5333)}$ & $0.3056_{\scriptstyle(0.1975, 0.4103)}$ & $0.6844_{\scriptstyle(0.6197, 0.7510)}$ \\
        GLoRIA~\cite{GLoRIA} & $0.8195_{\scriptstyle(0.7556, 0.8767)}$ & $0.5918_{\scriptstyle(0.4789, 0.7055)}$ & $0.5000_{\scriptstyle(0.4157, 0.5822)}$ & $0.3878_{\scriptstyle(0.2898, 0.4904)}$ & $0.7454_{\scriptstyle(0.6862, 0.8033)}$ \\
\bottomrule
\end{tabular}
    }
\end{table}
\endgroup

\begingroup
\begin{table}[!htbp]
    \centering
    \caption{Linear-probe classification on Knee OA. Values are point estimates with 95\% CIs. Table conventions are described in \hyperref[supp:lp-notes]{Linear-probe classification} above.}
    \label{tab:lp_knee_oa}
    \SmartXFitTable{\textwidth}{
\begin{tabular}{lccccc}
        \toprule
        \textbf{Model} & \textbf{Macro AUROC} & \textbf{Macro AP} & \textbf{Macro F1} & \textbf{Macro MCC} & \textbf{Macro BACC} \\
        \midrule
        Ark$^{+}$~\cite{ark_plus} & $\underline{0.8061}_{\scriptstyle(0.7929, 0.8187)}$ & $\underline{0.5034}_{\scriptstyle(0.4708, 0.5376)}$ & $\underline{0.4994}_{\scriptstyle(0.4795, 0.5186)}$ & $\underline{0.3634}_{\scriptstyle(0.3382, 0.3873)}$ & $\underline{0.7290}_{\scriptstyle(0.7125, 0.7437)}$ \\
        RAD-DINO~\cite{rad_dino} & $0.7606_{\scriptstyle(0.7449, 0.7759)}$ & $0.4246_{\scriptstyle(0.3997, 0.4591)}$ & $0.4161_{\scriptstyle(0.4004, 0.4306)}$ & $0.2741_{\scriptstyle(0.2503, 0.2959)}$ & $0.6921_{\scriptstyle(0.6768, 0.7055)}$ \\
        CheSS~\cite{chess} & $0.7029_{\scriptstyle(0.6847, 0.7192)}$ & $0.3716_{\scriptstyle(0.3453, 0.4027)}$ & $0.3749_{\scriptstyle(0.3554, 0.3937)}$ & $0.2091_{\scriptstyle(0.1822, 0.2338)}$ & $0.6454_{\scriptstyle(0.6259, 0.6627)}$ \\
        BiomedCLIP~\cite{BiomedCLIP} & $0.7623_{\scriptstyle(0.7469, 0.7752)}$ & $0.4222_{\scriptstyle(0.3983, 0.4560)}$ & $0.4472_{\scriptstyle(0.4273, 0.4641)}$ & $0.2972_{\scriptstyle(0.2716, 0.3195)}$ & $0.7010_{\scriptstyle(0.6850, 0.7154)}$ \\
        MaCo~\cite{maco} & $0.7738_{\scriptstyle(0.7602, 0.7869)}$ & $0.4556_{\scriptstyle(0.4289, 0.4935)}$ & $0.4481_{\scriptstyle(0.4305, 0.4658)}$ & $0.3030_{\scriptstyle(0.2790, 0.3268)}$ & $0.7057_{\scriptstyle(0.6899, 0.7219)}$ \\
        CheXzero~\cite{CheXzero} & $0.7444_{\scriptstyle(0.7296, 0.7597)}$ & $0.3988_{\scriptstyle(0.3730, 0.4348)}$ & $0.4328_{\scriptstyle(0.4108, 0.4548)}$ & $0.2729_{\scriptstyle(0.2453, 0.3004)}$ & $0.6666_{\scriptstyle(0.6498, 0.6841)}$ \\
        GLoRIA~\cite{GLoRIA} & $0.7403_{\scriptstyle(0.7232, 0.7563)}$ & $0.3891_{\scriptstyle(0.3678, 0.4212)}$ & $0.4256_{\scriptstyle(0.4069, 0.4421)}$ & $0.2682_{\scriptstyle(0.2415, 0.2924)}$ & $0.6795_{\scriptstyle(0.6608, 0.6961)}$ \\
\bottomrule
\end{tabular}
    }
\end{table}
\endgroup

\begingroup
\begin{table}[!htbp]
    \centering
    \caption{Linear-probe classification on BTXRD. Values are point estimates with 95\% CIs. Table conventions are described in \hyperref[supp:lp-notes]{Linear-probe classification} above.}
    \label{tab:lp_bone_tumor}
    \SmartXFitTable{\textwidth}{
\begin{tabular}{lccccc}
        \toprule
        \textbf{Model} & \textbf{Macro AUROC} & \textbf{Macro AP} & \textbf{Macro F1} & \textbf{Macro MCC} & \textbf{Macro BACC} \\
        \midrule
        Ark$^{+}$~\cite{ark_plus} & $\underline{0.9049}_{\scriptstyle(0.8777, 0.9264)}$ & $\underline{0.5493}_{\scriptstyle(0.5043, 0.6280)}$ & $\underline{0.4437}_{\scriptstyle(0.4003, 0.4798)}$ & $\underline{0.4387}_{\scriptstyle(0.3905, 0.4793)}$ & $\mathbf{0.8292}_{\scriptstyle(0.7953, 0.8590)}$ \\
        RAD-DINO~\cite{rad_dino} & $0.8127_{\scriptstyle(0.7712, 0.8510)}$ & $0.3422_{\scriptstyle(0.3135, 0.4106)}$ & $0.3380_{\scriptstyle(0.3066, 0.3670)}$ & $0.3016_{\scriptstyle(0.2591, 0.3395)}$ & $0.7359_{\scriptstyle(0.6951, 0.7717)}$ \\
        CheSS~\cite{chess} & $0.7364_{\scriptstyle(0.7021, 0.7689)}$ & $0.2615_{\scriptstyle(0.2366, 0.3158)}$ & $0.2624_{\scriptstyle(0.2384, 0.2851)}$ & $0.1903_{\scriptstyle(0.1559, 0.2251)}$ & $0.6527_{\scriptstyle(0.6155, 0.6924)}$ \\
        BiomedCLIP~\cite{BiomedCLIP} & $0.8106_{\scriptstyle(0.7806, 0.8426)}$ & $0.3669_{\scriptstyle(0.3342, 0.4488)}$ & $0.3294_{\scriptstyle(0.2861, 0.3658)}$ & $0.2755_{\scriptstyle(0.2295, 0.3212)}$ & $0.6886_{\scriptstyle(0.6549, 0.7249)}$ \\
        MaCo~\cite{maco} & $0.8056_{\scriptstyle(0.7710, 0.8379)}$ & $0.3628_{\scriptstyle(0.3279, 0.4295)}$ & $0.3356_{\scriptstyle(0.2931, 0.3796)}$ & $0.2955_{\scriptstyle(0.2396, 0.3464)}$ & $0.7101_{\scriptstyle(0.6749, 0.7431)}$ \\
        CheXzero~\cite{CheXzero} & $0.7778_{\scriptstyle(0.7441, 0.8076)}$ & $0.2971_{\scriptstyle(0.2701, 0.3534)}$ & $0.2927_{\scriptstyle(0.2631, 0.3176)}$ & $0.2417_{\scriptstyle(0.1985, 0.2760)}$ & $0.6918_{\scriptstyle(0.6487, 0.7269)}$ \\
        GLoRIA~\cite{GLoRIA} & $0.8242_{\scriptstyle(0.7933, 0.8506)}$ & $0.3619_{\scriptstyle(0.3267, 0.4357)}$ & $0.3505_{\scriptstyle(0.3137, 0.3848)}$ & $0.3059_{\scriptstyle(0.2602, 0.3497)}$ & $0.7332_{\scriptstyle(0.6971, 0.7660)}$ \\
\bottomrule
\end{tabular}
    }
\end{table}
\endgroup

\begingroup
\begin{table}[!htbp]
    \centering
    \caption{Linear-probe classification on Pesplanus. Values are point estimates with 95\% CIs. Table conventions are described in \hyperref[supp:lp-notes]{Linear-probe classification} above.}
    \label{tab:lp_pesplanus}
    \SmartXFitTable{\textwidth}{
\begin{tabular}{lccccc}
        \toprule
        \textbf{Model} & \textbf{Macro AUROC} & \textbf{Macro AP} & \textbf{Macro F1} & \textbf{Macro MCC} & \textbf{Macro BACC} \\
        \midrule
        Ark$^{+}$~\cite{ark_plus} & $\mathbf{0.9185}_{\scriptstyle(0.8698, 0.9592)}$ & $\underline{0.9130}_{\scriptstyle(0.8504, 0.9595)}$ & $\mathbf{0.8555}_{\scriptstyle(0.7922, 0.9101)}$ & $\mathbf{0.7112}_{\scriptstyle(0.6006, 0.8147)}$ & $\mathbf{0.8545}_{\scriptstyle(0.8000, 0.9075)}$ \\
        RAD-DINO~\cite{rad_dino} & $0.9029_{\scriptstyle(0.8537, 0.9455)}$ & $0.9036_{\scriptstyle(0.8443, 0.9504)}$ & $\underline{0.8214}_{\scriptstyle(0.7532, 0.8750)}$ & $\underline{0.6470}_{\scriptstyle(0.5284, 0.7530)}$ & $\underline{0.8237}_{\scriptstyle(0.7659, 0.8783)}$ \\
        CheSS~\cite{chess} & $0.7028_{\scriptstyle(0.6155, 0.7824)}$ & $0.7024_{\scriptstyle(0.5981, 0.8004)}$ & $0.6460_{\scriptstyle(0.5581, 0.7284)}$ & $0.3240_{\scriptstyle(0.1771, 0.4685)}$ & $0.6619_{\scriptstyle(0.5880, 0.7339)}$ \\
        BiomedCLIP~\cite{BiomedCLIP} & $0.8413_{\scriptstyle(0.7777, 0.8977)}$ & $0.8261_{\scriptstyle(0.7359, 0.8993)}$ & $0.7578_{\scriptstyle(0.6714, 0.8287)}$ & $0.5375_{\scriptstyle(0.4086, 0.6609)}$ & $0.7686_{\scriptstyle(0.7042, 0.8288)}$ \\
        MaCo~\cite{maco} & $0.8120_{\scriptstyle(0.7401, 0.8746)}$ & $0.8181_{\scriptstyle(0.7386, 0.8925)}$ & $0.7261_{\scriptstyle(0.6438, 0.8047)}$ & $0.4899_{\scriptstyle(0.3584, 0.6269)}$ & $0.7439_{\scriptstyle(0.6777, 0.8128)}$ \\
        CheXzero~\cite{CheXzero} & $0.7685_{\scriptstyle(0.6959, 0.8373)}$ & $0.7810_{\scriptstyle(0.6983, 0.8596)}$ & $0.6015_{\scriptstyle(0.5000, 0.6923)}$ & $0.3869_{\scriptstyle(0.2533, 0.5201)}$ & $0.6787_{\scriptstyle(0.6141, 0.7424)}$ \\
        GLoRIA~\cite{GLoRIA} & $0.7962_{\scriptstyle(0.7245, 0.8600)}$ & $0.7879_{\scriptstyle(0.6939, 0.8670)}$ & $0.7385_{\scriptstyle(0.6701, 0.8038)}$ & $0.4389_{\scriptstyle(0.3060, 0.5618)}$ & $0.7058_{\scriptstyle(0.6417, 0.7693)}$ \\
\bottomrule
\end{tabular}
    }
\end{table}
\endgroup

\begingroup
\begin{table}[!htbp]
    \centering
    \caption{Linear-probe classification on ChestXray14. Values are point estimates with 95\% CIs. Table conventions are described in \hyperref[supp:lp-notes]{Linear-probe classification} above.}
    \label{tab:lp_cxr14}
    \SmartXFitTable{\textwidth}{
\begin{tabular}{lccccc}
        \toprule
        \textbf{Model} & \textbf{Macro AUROC} & \textbf{Macro AP} & \textbf{Macro F1} & \textbf{Macro MCC} & \textbf{Macro BACC} \\
        \midrule
        Ark$^{+}$~\cite{ark_plus} & $\underline{0.8336}_{\scriptstyle(0.8292, 0.8375)}$ & $\underline{0.3131}_{\scriptstyle(0.3043, 0.3232)}$ & $\underline{0.2521}_{\scriptstyle(0.2492, 0.2550)}$ & $\underline{0.2440}_{\scriptstyle(0.2407, 0.2473)}$ & $\underline{0.7490}_{\scriptstyle(0.7445, 0.7530)}$ \\
        RAD-DINO~\cite{rad_dino} & $0.7874_{\scriptstyle(0.7826, 0.7918)}$ & $0.2450_{\scriptstyle(0.2383, 0.2548)}$ & $0.2274_{\scriptstyle(0.2247, 0.2301)}$ & $0.2053_{\scriptstyle(0.2022, 0.2090)}$ & $0.7121_{\scriptstyle(0.7073, 0.7170)}$ \\
        CheSS~\cite{chess} & $0.7376_{\scriptstyle(0.7330, 0.7419)}$ & $0.1769_{\scriptstyle(0.1738, 0.1823)}$ & $0.1944_{\scriptstyle(0.1920, 0.1969)}$ & $0.1552_{\scriptstyle(0.1523, 0.1582)}$ & $0.6660_{\scriptstyle(0.6612, 0.6706)}$ \\
        BiomedCLIP~\cite{BiomedCLIP} & $0.7400_{\scriptstyle(0.7346, 0.7451)}$ & $0.1883_{\scriptstyle(0.1851, 0.1934)}$ & $0.1975_{\scriptstyle(0.1949, 0.1996)}$ & $0.1614_{\scriptstyle(0.1584, 0.1642)}$ & $0.6698_{\scriptstyle(0.6651, 0.6743)}$ \\
        MaCo~\cite{maco} & $0.8072_{\scriptstyle(0.8034, 0.8108)}$ & $0.2782_{\scriptstyle(0.2701, 0.2887)}$ & $0.2283_{\scriptstyle(0.2255, 0.2310)}$ & $0.2115_{\scriptstyle(0.2083, 0.2147)}$ & $0.7219_{\scriptstyle(0.7178, 0.7258)}$ \\
        CheXzero~\cite{CheXzero} & $0.7492_{\scriptstyle(0.7441, 0.7538)}$ & $0.1862_{\scriptstyle(0.1829, 0.1915)}$ & $0.1955_{\scriptstyle(0.1931, 0.1978)}$ & $0.1602_{\scriptstyle(0.1570, 0.1635)}$ & $0.6739_{\scriptstyle(0.6694, 0.6784)}$ \\
        GLoRIA~\cite{GLoRIA} & $0.7801_{\scriptstyle(0.7759, 0.7842)}$ & $0.2389_{\scriptstyle(0.2332, 0.2478)}$ & $0.2205_{\scriptstyle(0.2179, 0.2232)}$ & $0.1951_{\scriptstyle(0.1917, 0.1986)}$ & $0.6967_{\scriptstyle(0.6920, 0.7017)}$ \\
\bottomrule
\end{tabular}
    }
\end{table}
\endgroup

\begingroup
\begin{table}[!htbp]
    \centering
    \caption{Linear-probe classification on CheXpert. Values are point estimates with 95\% CIs. Table conventions are described in \hyperref[supp:lp-notes]{Linear-probe classification} above.}
    \label{tab:lp_chexpert}
    \SmartXFitTable{\textwidth}{
\begin{tabular}{lccccc}
        \toprule
        \textbf{Model} & \textbf{Macro AUROC} & \textbf{Macro AP} & \textbf{Macro F1} & \textbf{Macro MCC} & \textbf{Macro BACC} \\
        \midrule
        Ark$^{+}$~\cite{ark_plus} & $\underline{0.8057}_{\scriptstyle(0.7826, 0.8732)}$ & $\underline{0.5430}_{\scriptstyle(0.5263, 0.6679)}$ & $\mathbf{0.5058}_{\scriptstyle(0.4845, 0.6068)}$ & $\mathbf{0.4132}_{\scriptstyle(0.3855, 0.5014)}$ & $\mathbf{0.7590}_{\scriptstyle(0.7349, 0.8104)}$ \\
        RAD-DINO~\cite{rad_dino} & $0.7764_{\scriptstyle(0.7526, 0.8540)}$ & $0.5075_{\scriptstyle(0.4961, 0.6197)}$ & $0.4713_{\scriptstyle(0.4520, 0.5663)}$ & $0.3614_{\scriptstyle(0.3380, 0.4401)}$ & $0.7294_{\scriptstyle(0.7042, 0.7821)}$ \\
        CheSS~\cite{chess} & $0.7795_{\scriptstyle(0.7477, 0.8310)}$ & $0.4829_{\scriptstyle(0.4664, 0.5889)}$ & $0.4314_{\scriptstyle(0.4086, 0.5146)}$ & $0.3082_{\scriptstyle(0.2807, 0.3755)}$ & $0.7037_{\scriptstyle(0.6724, 0.7518)}$ \\
        BiomedCLIP~\cite{BiomedCLIP} & $0.7805_{\scriptstyle(0.7584, 0.8268)}$ & $0.4950_{\scriptstyle(0.4786, 0.6083)}$ & $0.4450_{\scriptstyle(0.4242, 0.5291)}$ & $0.3286_{\scriptstyle(0.3000, 0.3962)}$ & $0.7168_{\scriptstyle(0.6866, 0.7666)}$ \\
        MaCo~\cite{maco} & $0.7986_{\scriptstyle(0.7781, 0.8620)}$ & $0.5191_{\scriptstyle(0.5025, 0.6316)}$ & $0.4836_{\scriptstyle(0.4619, 0.5790)}$ & $0.3893_{\scriptstyle(0.3616, 0.4731)}$ & $0.7410_{\scriptstyle(0.7141, 0.7900)}$ \\
        CheXzero~\cite{CheXzero} & $0.7641_{\scriptstyle(0.7345, 0.8267)}$ & $0.4788_{\scriptstyle(0.4653, 0.5833)}$ & $0.4324_{\scriptstyle(0.4109, 0.5223)}$ & $0.3071_{\scriptstyle(0.2798, 0.3791)}$ & $0.6903_{\scriptstyle(0.6632, 0.7436)}$ \\
        GLoRIA~\cite{GLoRIA} & $0.7807_{\scriptstyle(0.7543, 0.8492)}$ & $0.5165_{\scriptstyle(0.4990, 0.6429)}$ & $0.4662_{\scriptstyle(0.4461, 0.5612)}$ & $0.3676_{\scriptstyle(0.3404, 0.4486)}$ & $0.7279_{\scriptstyle(0.6978, 0.7829)}$ \\
\bottomrule
\end{tabular}
    }
\end{table}
\endgroup

\begingroup
\begin{table}[!htbp]
    \centering
    \caption{Linear-probe classification on MIMIC-CXR. Values are point estimates with 95\% CIs. Table conventions are described in \hyperref[supp:lp-notes]{Linear-probe classification} above.}
    \label{tab:lp_mimic_cxr}
    \SmartXFitTable{\textwidth}{
\begin{tabular}{lccccc}
        \toprule
        \textbf{Model} & \textbf{Macro AUROC} & \textbf{Macro AP} & \textbf{Macro F1} & \textbf{Macro MCC} & \textbf{Macro BACC} \\
        \midrule
        Ark$^{+}$~\cite{ark_plus} & $\mathbf{0.8062}_{\scriptstyle(0.7996, 0.8134)}$ & $\mathbf{0.4046}_{\scriptstyle(0.3955, 0.4184)}$ & $\mathbf{0.3794}_{\scriptstyle(0.3729, 0.3860)}$ & $\mathbf{0.3047}_{\scriptstyle(0.2967, 0.3130)}$ & $\mathbf{0.7176}_{\scriptstyle(0.7116, 0.7242)}$ \\
        RAD-DINO~\cite{rad_dino} & $0.7570_{\scriptstyle(0.7494, 0.7650)}$ & $0.3351_{\scriptstyle(0.3279, 0.3471)}$ & $0.3394_{\scriptstyle(0.3342, 0.3452)}$ & $0.2517_{\scriptstyle(0.2446, 0.2589)}$ & $0.6860_{\scriptstyle(0.6797, 0.6925)}$ \\
        CheSS~\cite{chess} & $0.7167_{\scriptstyle(0.7082, 0.7244)}$ & $0.2937_{\scriptstyle(0.2883, 0.3032)}$ & $0.3159_{\scriptstyle(0.3109, 0.3210)}$ & $0.2074_{\scriptstyle(0.2001, 0.2142)}$ & $0.6471_{\scriptstyle(0.6400, 0.6535)}$ \\
        BiomedCLIP~\cite{BiomedCLIP} & $0.7071_{\scriptstyle(0.6987, 0.7151)}$ & $0.2848_{\scriptstyle(0.2793, 0.2935)}$ & $0.3096_{\scriptstyle(0.3042, 0.3146)}$ & $0.1995_{\scriptstyle(0.1924, 0.2068)}$ & $0.6409_{\scriptstyle(0.6344, 0.6474)}$ \\
        MaCo~\cite{maco} & $0.7885_{\scriptstyle(0.7815, 0.7955)}$ & $0.3698_{\scriptstyle(0.3623, 0.3811)}$ & $0.3590_{\scriptstyle(0.3531, 0.3645)}$ & $0.2812_{\scriptstyle(0.2736, 0.2883)}$ & $0.7049_{\scriptstyle(0.6985, 0.7109)}$ \\
        CheXzero~\cite{CheXzero} & $0.7278_{\scriptstyle(0.7201, 0.7358)}$ & $0.3024_{\scriptstyle(0.2971, 0.3111)}$ & $0.3259_{\scriptstyle(0.3202, 0.3311)}$ & $0.2246_{\scriptstyle(0.2174, 0.2319)}$ & $0.6603_{\scriptstyle(0.6535, 0.6674)}$ \\
        GLoRIA~\cite{GLoRIA} & $0.7476_{\scriptstyle(0.7402, 0.7565)}$ & $0.3334_{\scriptstyle(0.3260, 0.3443)}$ & $0.3373_{\scriptstyle(0.3320, 0.3430)}$ & $0.2487_{\scriptstyle(0.2417, 0.2559)}$ & $0.6797_{\scriptstyle(0.6733, 0.6867)}$ \\
\bottomrule
\end{tabular}
    }
\end{table}
\endgroup

\begingroup
\begin{table}[!htbp]
    \centering
    \caption{Linear-probe classification on BRAX. Values are point estimates with 95\% CIs. Table conventions are described in \hyperref[supp:lp-notes]{Linear-probe classification} above.}
    \label{tab:lp_brax}
    \SmartXFitTable{\textwidth}{
\begin{tabular}{lccccc}
        \toprule
        \textbf{Model} & \textbf{Macro AUROC} & \textbf{Macro AP} & \textbf{Macro F1} & \textbf{Macro MCC} & \textbf{Macro BACC} \\
        \midrule
        Ark$^{+}$~\cite{ark_plus} & $\underline{0.8677}_{\scriptstyle(0.8580, 0.8768)}$ & $\underline{0.3520}_{\scriptstyle(0.3372, 0.3763)}$ & $\underline{0.2833}_{\scriptstyle(0.2760, 0.2919)}$ & $\underline{0.2759}_{\scriptstyle(0.2661, 0.2857)}$ & $\underline{0.7828}_{\scriptstyle(0.7674, 0.7978)}$ \\
        RAD-DINO~\cite{rad_dino} & $0.8074_{\scriptstyle(0.7886, 0.8271)}$ & $0.2840_{\scriptstyle(0.2728, 0.3029)}$ & $0.2518_{\scriptstyle(0.2464, 0.2576)}$ & $0.2292_{\scriptstyle(0.2222, 0.2365)}$ & $0.7395_{\scriptstyle(0.7232, 0.7563)}$ \\
        CheSS~\cite{chess} & $0.7832_{\scriptstyle(0.7646, 0.7984)}$ & $0.2416_{\scriptstyle(0.2344, 0.2569)}$ & $0.2322_{\scriptstyle(0.2270, 0.2377)}$ & $0.2039_{\scriptstyle(0.1959, 0.2113)}$ & $0.7223_{\scriptstyle(0.7060, 0.7373)}$ \\
        BiomedCLIP~\cite{BiomedCLIP} & $0.7697_{\scriptstyle(0.7523, 0.7858)}$ & $0.2306_{\scriptstyle(0.2242, 0.2436)}$ & $0.2253_{\scriptstyle(0.2195, 0.2306)}$ & $0.1874_{\scriptstyle(0.1789, 0.1949)}$ & $0.7063_{\scriptstyle(0.6879, 0.7213)}$ \\
        MaCo~\cite{maco} & $0.8382_{\scriptstyle(0.8269, 0.8488)}$ & $0.3081_{\scriptstyle(0.2948, 0.3293)}$ & $0.2750_{\scriptstyle(0.2676, 0.2823)}$ & $0.2565_{\scriptstyle(0.2473, 0.2655)}$ & $0.7649_{\scriptstyle(0.7530, 0.7762)}$ \\
        CheXzero~\cite{CheXzero} & $0.7854_{\scriptstyle(0.7724, 0.7988)}$ & $0.2366_{\scriptstyle(0.2295, 0.2518)}$ & $0.2332_{\scriptstyle(0.2278, 0.2385)}$ & $0.2006_{\scriptstyle(0.1927, 0.2080)}$ & $0.7206_{\scriptstyle(0.7079, 0.7337)}$ \\
        GLoRIA~\cite{GLoRIA} & $0.7915_{\scriptstyle(0.7753, 0.8067)}$ & $0.2645_{\scriptstyle(0.2541, 0.2828)}$ & $0.2442_{\scriptstyle(0.2380, 0.2503)}$ & $0.2118_{\scriptstyle(0.2029, 0.2203)}$ & $0.7073_{\scriptstyle(0.6901, 0.7258)}$ \\
\bottomrule
\end{tabular}
    }
\end{table}
\endgroup

\begingroup
\begin{table}[!htbp]
    \centering
    \caption{Linear-probe classification on ChestDR. Values are point estimates with 95\% CIs. Table conventions are described in \hyperref[supp:lp-notes]{Linear-probe classification} above.}
    \label{tab:lp_chestdr}
    \SmartXFitTable{\textwidth}{
\begin{tabular}{lccccc}
        \toprule
        \textbf{Model} & \textbf{Macro AUROC} & \textbf{Macro AP} & \textbf{Macro F1} & \textbf{Macro MCC} & \textbf{Macro BACC} \\
        \midrule
        Ark$^{+}$~\cite{ark_plus} & $\underline{0.8541}_{\scriptstyle(0.8453, 0.8628)}$ & $\underline{0.4230}_{\scriptstyle(0.4137, 0.4392)}$ & $\underline{0.3847}_{\scriptstyle(0.3766, 0.3921)}$ & $\underline{0.3532}_{\scriptstyle(0.3437, 0.3618)}$ & $\underline{0.7672}_{\scriptstyle(0.7566, 0.7776)}$ \\
        RAD-DINO~\cite{rad_dino} & $0.7892_{\scriptstyle(0.7785, 0.7993)}$ & $0.3124_{\scriptstyle(0.3045, 0.3282)}$ & $0.3231_{\scriptstyle(0.3133, 0.3327)}$ & $0.2704_{\scriptstyle(0.2593, 0.2815)}$ & $0.6918_{\scriptstyle(0.6814, 0.7028)}$ \\
        CheSS~\cite{chess} & $0.7269_{\scriptstyle(0.7147, 0.7389)}$ & $0.2372_{\scriptstyle(0.2293, 0.2499)}$ & $0.2717_{\scriptstyle(0.2631, 0.2792)}$ & $0.2031_{\scriptstyle(0.1927, 0.2123)}$ & $0.6578_{\scriptstyle(0.6461, 0.6698)}$ \\
        BiomedCLIP~\cite{BiomedCLIP} & $0.7354_{\scriptstyle(0.7219, 0.7472)}$ & $0.2674_{\scriptstyle(0.2599, 0.2819)}$ & $0.2744_{\scriptstyle(0.2672, 0.2818)}$ & $0.2099_{\scriptstyle(0.2011, 0.2185)}$ & $0.6583_{\scriptstyle(0.6476, 0.6689)}$ \\
        MaCo~\cite{maco} & $0.8185_{\scriptstyle(0.8094, 0.8267)}$ & $0.3360_{\scriptstyle(0.3283, 0.3510)}$ & $0.3189_{\scriptstyle(0.3120, 0.3256)}$ & $0.2812_{\scriptstyle(0.2723, 0.2892)}$ & $0.7282_{\scriptstyle(0.7175, 0.7385)}$ \\
        CheXzero~\cite{CheXzero} & $0.7483_{\scriptstyle(0.7373, 0.7583)}$ & $0.2428_{\scriptstyle(0.2372, 0.2580)}$ & $0.2613_{\scriptstyle(0.2544, 0.2680)}$ & $0.2046_{\scriptstyle(0.1961, 0.2122)}$ & $0.6807_{\scriptstyle(0.6721, 0.6885)}$ \\
        GLoRIA~\cite{GLoRIA} & $0.7778_{\scriptstyle(0.7675, 0.7885)}$ & $0.2966_{\scriptstyle(0.2900, 0.3114)}$ & $0.2958_{\scriptstyle(0.2866, 0.3048)}$ & $0.2450_{\scriptstyle(0.2342, 0.2557)}$ & $0.6908_{\scriptstyle(0.6812, 0.7004)}$ \\
\bottomrule
\end{tabular}
    }
\end{table}
\endgroup

\begingroup
\begin{table}[!htbp]
    \centering
    \caption{Linear-probe classification on VinDr-CXR. Values are point estimates with 95\% CIs. Table conventions are described in \hyperref[supp:lp-notes]{Linear-probe classification} above.}
    \label{tab:lp_vindr_cxr}
    \SmartXFitTable{\textwidth}{
\begin{tabular}{lccccc}
        \toprule
        \textbf{Model} & \textbf{Macro AUROC} & \textbf{Macro AP} & \textbf{Macro F1} & \textbf{Macro MCC} & \textbf{Macro BACC} \\
        \midrule
        Ark$^{+}$~\cite{ark_plus} & $\underline{0.9394}_{\scriptstyle(0.9300, 0.9471)}$ & $\underline{0.7152}_{\scriptstyle(0.6913, 0.7418)}$ & $\mathbf{0.6575}_{\scriptstyle(0.6387, 0.6769)}$ & $\mathbf{0.6080}_{\scriptstyle(0.5872, 0.6284)}$ & $\underline{0.8499}_{\scriptstyle(0.8367, 0.8626)}$ \\
        RAD-DINO~\cite{rad_dino} & $0.8981_{\scriptstyle(0.8868, 0.9089)}$ & $0.5764_{\scriptstyle(0.5528, 0.6053)}$ & $0.5083_{\scriptstyle(0.4930, 0.5242)}$ & $0.4556_{\scriptstyle(0.4370, 0.4745)}$ & $0.8077_{\scriptstyle(0.7932, 0.8229)}$ \\
        CheSS~\cite{chess} & $0.7983_{\scriptstyle(0.7806, 0.8140)}$ & $0.4002_{\scriptstyle(0.3835, 0.4264)}$ & $0.3939_{\scriptstyle(0.3784, 0.4088)}$ & $0.3053_{\scriptstyle(0.2852, 0.3265)}$ & $0.7078_{\scriptstyle(0.6911, 0.7248)}$ \\
        BiomedCLIP~\cite{BiomedCLIP} & $0.8291_{\scriptstyle(0.8130, 0.8444)}$ & $0.4807_{\scriptstyle(0.4570, 0.5114)}$ & $0.4111_{\scriptstyle(0.3972, 0.4248)}$ & $0.3438_{\scriptstyle(0.3258, 0.3618)}$ & $0.7582_{\scriptstyle(0.7436, 0.7738)}$ \\
        MaCo~\cite{maco} & $0.9117_{\scriptstyle(0.9013, 0.9213)}$ & $0.6112_{\scriptstyle(0.5883, 0.6375)}$ & $0.4824_{\scriptstyle(0.4688, 0.4973)}$ & $0.4455_{\scriptstyle(0.4287, 0.4634)}$ & $0.8224_{\scriptstyle(0.8095, 0.8351)}$ \\
        CheXzero~\cite{CheXzero} & $0.8498_{\scriptstyle(0.8357, 0.8638)}$ & $0.4521_{\scriptstyle(0.4337, 0.4779)}$ & $0.4085_{\scriptstyle(0.3943, 0.4222)}$ & $0.3495_{\scriptstyle(0.3306, 0.3674)}$ & $0.7688_{\scriptstyle(0.7531, 0.7835)}$ \\
        GLoRIA~\cite{GLoRIA} & $0.8742_{\scriptstyle(0.8602, 0.8869)}$ & $0.5432_{\scriptstyle(0.5189, 0.5701)}$ & $0.4518_{\scriptstyle(0.4350, 0.4674)}$ & $0.3997_{\scriptstyle(0.3789, 0.4180)}$ & $0.7896_{\scriptstyle(0.7740, 0.8044)}$ \\
\bottomrule
\end{tabular}
    }
\end{table}
\endgroup

\begingroup
\begin{table}[!htbp]
    \centering
    \caption{Linear-probe classification on RSNA. Values are point estimates with 95\% CIs. Table conventions are described in \hyperref[supp:lp-notes]{Linear-probe classification} above.}
    \label{tab:lp_rsna}
    \SmartXFitTable{\textwidth}{
\begin{tabular}{lccccc}
        \toprule
        \textbf{Model} & \textbf{Macro AUROC} & \textbf{Macro AP} & \textbf{Macro F1} & \textbf{Macro MCC} & \textbf{Macro BACC} \\
        \midrule
        Ark$^{+}$~\cite{ark_plus} & $\underline{0.8963}_{\scriptstyle(0.8873, 0.9060)}$ & $\underline{0.8108}_{\scriptstyle(0.7948, 0.8289)}$ & $\mathbf{0.7447}_{\scriptstyle(0.7335, 0.7564)}$ & $\mathbf{0.6059}_{\scriptstyle(0.5874, 0.6253)}$ & $\mathbf{0.8231}_{\scriptstyle(0.8136, 0.8333)}$ \\
        RAD-DINO~\cite{rad_dino} & $0.8739_{\scriptstyle(0.8631, 0.8837)}$ & $0.7711_{\scriptstyle(0.7525, 0.7880)}$ & $0.7222_{\scriptstyle(0.7101, 0.7338)}$ & $0.5606_{\scriptstyle(0.5401, 0.5806)}$ & $0.7958_{\scriptstyle(0.7853, 0.8064)}$ \\
        CheSS~\cite{chess} & $0.8477_{\scriptstyle(0.8360, 0.8584)}$ & $0.7322_{\scriptstyle(0.7140, 0.7510)}$ & $0.6896_{\scriptstyle(0.6763, 0.7012)}$ & $0.5049_{\scriptstyle(0.4826, 0.5245)}$ & $0.7693_{\scriptstyle(0.7580, 0.7797)}$ \\
        BiomedCLIP~\cite{BiomedCLIP} & $0.8551_{\scriptstyle(0.8443, 0.8657)}$ & $0.7442_{\scriptstyle(0.7260, 0.7632)}$ & $0.6931_{\scriptstyle(0.6787, 0.7064)}$ & $0.5221_{\scriptstyle(0.4979, 0.5437)}$ & $0.7781_{\scriptstyle(0.7660, 0.7894)}$ \\
        MaCo~\cite{maco} & $0.8886_{\scriptstyle(0.8793, 0.8972)}$ & $0.7973_{\scriptstyle(0.7798, 0.8131)}$ & $0.7279_{\scriptstyle(0.7147, 0.7407)}$ & $0.5804_{\scriptstyle(0.5587, 0.6003)}$ & $0.8078_{\scriptstyle(0.7967, 0.8180)}$ \\
        CheXzero~\cite{CheXzero} & $0.8566_{\scriptstyle(0.8468, 0.8673)}$ & $0.7478_{\scriptstyle(0.7307, 0.7664)}$ & $0.6988_{\scriptstyle(0.6847, 0.7125)}$ & $0.5258_{\scriptstyle(0.5041, 0.5490)}$ & $0.7769_{\scriptstyle(0.7656, 0.7890)}$ \\
        GLoRIA~\cite{GLoRIA} & $0.8758_{\scriptstyle(0.8668, 0.8854)}$ & $0.7767_{\scriptstyle(0.7604, 0.7941)}$ & $0.7213_{\scriptstyle(0.7084, 0.7342)}$ & $0.5620_{\scriptstyle(0.5413, 0.5837)}$ & $0.7971_{\scriptstyle(0.7862, 0.8084)}$ \\
\bottomrule
\end{tabular}
    }
\end{table}
\endgroup

\begingroup
\begin{table}[!htbp]
    \centering
    \caption{Linear-probe classification on SIIM-ACR. Values are point estimates with 95\% CIs. Table conventions are described in \hyperref[supp:lp-notes]{Linear-probe classification} above.}
    \label{tab:lp_siim_acr}
    \SmartXFitTable{\textwidth}{
\begin{tabular}{lccccc}
        \toprule
        \textbf{Model} & \textbf{Macro AUROC} & \textbf{Macro AP} & \textbf{Macro F1} & \textbf{Macro MCC} & \textbf{Macro BACC} \\
        \midrule
        Ark$^{+}$~\cite{ark_plus} & $\underline{0.9720}_{\scriptstyle(0.9631, 0.9806)}$ & $\mathbf{0.9160}_{\scriptstyle(0.8896, 0.9410)}$ & $\mathbf{0.7994}_{\scriptstyle(0.7650, 0.8318)}$ & $\mathbf{0.7458}_{\scriptstyle(0.7057, 0.7855)}$ & $\underline{0.9029}_{\scriptstyle(0.8839, 0.9222)}$ \\
        RAD-DINO~\cite{rad_dino} & $0.9242_{\scriptstyle(0.9089, 0.9396)}$ & $0.7690_{\scriptstyle(0.7208, 0.8145)}$ & $0.6844_{\scriptstyle(0.6462, 0.7218)}$ & $0.5976_{\scriptstyle(0.5538, 0.6417)}$ & $0.8380_{\scriptstyle(0.8146, 0.8611)}$ \\
        CheSS~\cite{chess} & $0.8573_{\scriptstyle(0.8330, 0.8769)}$ & $0.5942_{\scriptstyle(0.5346, 0.6536)}$ & $0.5905_{\scriptstyle(0.5506, 0.6268)}$ & $0.4847_{\scriptstyle(0.4418, 0.5247)}$ & $0.7930_{\scriptstyle(0.7695, 0.8151)}$ \\
        BiomedCLIP~\cite{BiomedCLIP} & $0.8746_{\scriptstyle(0.8522, 0.8940)}$ & $0.6773_{\scriptstyle(0.6227, 0.7289)}$ & $0.6045_{\scriptstyle(0.5637, 0.6432)}$ & $0.4943_{\scriptstyle(0.4459, 0.5380)}$ & $0.7918_{\scriptstyle(0.7660, 0.8166)}$ \\
        MaCo~\cite{maco} & $0.9319_{\scriptstyle(0.9176, 0.9448)}$ & $0.7699_{\scriptstyle(0.7209, 0.8221)}$ & $0.6845_{\scriptstyle(0.6459, 0.7213)}$ & $0.6100_{\scriptstyle(0.5681, 0.6494)}$ & $0.8589_{\scriptstyle(0.8384, 0.8766)}$ \\
        CheXzero~\cite{CheXzero} & $0.8740_{\scriptstyle(0.8527, 0.8952)}$ & $0.6374_{\scriptstyle(0.5777, 0.6947)}$ & $0.5958_{\scriptstyle(0.5547, 0.6337)}$ & $0.4928_{\scriptstyle(0.4480, 0.5344)}$ & $0.7979_{\scriptstyle(0.7751, 0.8202)}$ \\
        GLoRIA~\cite{GLoRIA} & $0.9290_{\scriptstyle(0.9130, 0.9437)}$ & $0.7681_{\scriptstyle(0.7180, 0.8173)}$ & $0.6980_{\scriptstyle(0.6582, 0.7340)}$ & $0.6251_{\scriptstyle(0.5820, 0.6662)}$ & $0.8642_{\scriptstyle(0.8438, 0.8837)}$ \\
\bottomrule
\end{tabular}
    }
\end{table}
\endgroup

\begingroup
\begin{table}[!htbp]
    \centering
    \caption{Linear-probe classification on TBX11K. Values are point estimates with 95\% CIs. Table conventions are described in \hyperref[supp:lp-notes]{Linear-probe classification} above.}
    \label{tab:lp_tbx11k}
    \SmartXFitTable{\textwidth}{
\begin{tabular}{lccccc}
        \toprule
        \textbf{Model} & \textbf{Macro AUROC} & \textbf{Macro AP} & \textbf{Macro F1} & \textbf{Macro MCC} & \textbf{Macro BACC} \\
        \midrule
        Ark$^{+}$~\cite{ark_plus} & $0.9990_{\scriptstyle(0.9979, 0.9997)}$ & $0.9964_{\scriptstyle(0.9927, 0.9988)}$ & $0.9631_{\scriptstyle(0.9527, 0.9732)}$ & $0.9536_{\scriptstyle(0.9414, 0.9659)}$ & $\underline{0.9858}_{\scriptstyle(0.9805, 0.9904)}$ \\
        RAD-DINO~\cite{rad_dino} & $0.9970_{\scriptstyle(0.9946, 0.9985)}$ & $0.9896_{\scriptstyle(0.9835, 0.9940)}$ & $0.9511_{\scriptstyle(0.9387, 0.9616)}$ & $0.9381_{\scriptstyle(0.9233, 0.9509)}$ & $0.9795_{\scriptstyle(0.9727, 0.9852)}$ \\
        CheSS~\cite{chess} & $0.9957_{\scriptstyle(0.9937, 0.9973)}$ & $0.9828_{\scriptstyle(0.9751, 0.9891)}$ & $0.9050_{\scriptstyle(0.8905, 0.9197)}$ & $0.8890_{\scriptstyle(0.8730, 0.9047)}$ & $0.9694_{\scriptstyle(0.9624, 0.9755)}$ \\
        BiomedCLIP~\cite{BiomedCLIP} & $0.9893_{\scriptstyle(0.9858, 0.9925)}$ & $0.9579_{\scriptstyle(0.9452, 0.9694)}$ & $0.8909_{\scriptstyle(0.8750, 0.9069)}$ & $0.8622_{\scriptstyle(0.8429, 0.8823)}$ & $0.9495_{\scriptstyle(0.9399, 0.9592)}$ \\
        MaCo~\cite{maco} & $\underline{0.9992}_{\scriptstyle(0.9986, 0.9996)}$ & $\underline{0.9965}_{\scriptstyle(0.9940, 0.9983)}$ & $\underline{0.9671}_{\scriptstyle(0.9559, 0.9769)}$ & $\underline{0.9577}_{\scriptstyle(0.9444, 0.9699)}$ & $0.9852_{\scriptstyle(0.9794, 0.9901)}$ \\
        CheXzero~\cite{CheXzero} & $0.9866_{\scriptstyle(0.9819, 0.9904)}$ & $0.9526_{\scriptstyle(0.9390, 0.9645)}$ & $0.8802_{\scriptstyle(0.8642, 0.8947)}$ & $0.8495_{\scriptstyle(0.8313, 0.8663)}$ & $0.9489_{\scriptstyle(0.9397, 0.9570)}$ \\
        GLoRIA~\cite{GLoRIA} & $0.9939_{\scriptstyle(0.9910, 0.9964)}$ & $0.9760_{\scriptstyle(0.9648, 0.9842)}$ & $0.9386_{\scriptstyle(0.9248, 0.9511)}$ & $0.9212_{\scriptstyle(0.9038, 0.9368)}$ & $0.9692_{\scriptstyle(0.9603, 0.9771)}$ \\
\bottomrule
\end{tabular}
    }
\end{table}
\endgroup

\begingroup
\begin{table}[!htbp]
    \centering
    \caption{Linear-probe classification on Shenzhen. Values are point estimates with 95\% CIs. Table conventions are described in \hyperref[supp:lp-notes]{Linear-probe classification} above.}
    \label{tab:lp_shenzhen}
    \SmartXFitTable{\textwidth}{
\begin{tabular}{lccccc}
        \toprule
        \textbf{Model} & \textbf{Macro AUROC} & \textbf{Macro AP} & \textbf{Macro F1} & \textbf{Macro MCC} & \textbf{Macro BACC} \\
        \midrule
        Ark$^{+}$~\cite{ark_plus} & $\underline{0.9869}_{\scriptstyle(0.9658, 0.9982)}$ & $\underline{0.9896}_{\scriptstyle(0.9734, 0.9983)}$ & $\underline{0.9457}_{\scriptstyle(0.8983, 0.9811)}$ & $\mathbf{0.9006}_{\scriptstyle(0.8304, 0.9693)}$ & $\mathbf{0.9485}_{\scriptstyle(0.9077, 0.9815)}$ \\
        RAD-DINO~\cite{rad_dino} & $0.9608_{\scriptstyle(0.9296, 0.9848)}$ & $0.9689_{\scriptstyle(0.9443, 0.9878)}$ & $0.8824_{\scriptstyle(0.8201, 0.9353)}$ & $0.7611_{\scriptstyle(0.6431, 0.8652)}$ & $0.8806_{\scriptstyle(0.8234, 0.9322)}$ \\
        CheSS~\cite{chess} & $0.8830_{\scriptstyle(0.8179, 0.9331)}$ & $0.8939_{\scriptstyle(0.8260, 0.9478)}$ & $0.8060_{\scriptstyle(0.7170, 0.8696)}$ & $0.6123_{\scriptstyle(0.4639, 0.7327)}$ & $0.8061_{\scriptstyle(0.7317, 0.8686)}$ \\
        BiomedCLIP~\cite{BiomedCLIP} & $0.9303_{\scriptstyle(0.8794, 0.9712)}$ & $0.9434_{\scriptstyle(0.8969, 0.9764)}$ & $0.8067_{\scriptstyle(0.7156, 0.8781)}$ & $0.6800_{\scriptstyle(0.5600, 0.7868)}$ & $0.8302_{\scriptstyle(0.7658, 0.8881)}$ \\
        MaCo~\cite{maco} & $0.9568_{\scriptstyle(0.9214, 0.9855)}$ & $0.9636_{\scriptstyle(0.9309, 0.9880)}$ & $0.8986_{\scriptstyle(0.8397, 0.9500)}$ & $0.7913_{\scriptstyle(0.6860, 0.8948)}$ & $0.8953_{\scriptstyle(0.8420, 0.9472)}$ \\
        CheXzero~\cite{CheXzero} & $0.9355_{\scriptstyle(0.8915, 0.9708)}$ & $0.9408_{\scriptstyle(0.8955, 0.9760)}$ & $0.8759_{\scriptstyle(0.8174, 0.9276)}$ & $0.7462_{\scriptstyle(0.6418, 0.8510)}$ & $0.8730_{\scriptstyle(0.8210, 0.9254)}$ \\
        GLoRIA~\cite{GLoRIA} & $0.9486_{\scriptstyle(0.9095, 0.9788)}$ & $0.9541_{\scriptstyle(0.9198, 0.9813)}$ & $0.8889_{\scriptstyle(0.8281, 0.9385)}$ & $0.7762_{\scriptstyle(0.6702, 0.8784)}$ & $0.8881_{\scriptstyle(0.8349, 0.9368)}$ \\
\bottomrule
\end{tabular}
    }
\end{table}
\endgroup

\begingroup
\begin{table}[!htbp]
    \centering
    \caption{Linear-probe classification on NODE21. Values are point estimates with 95\% CIs. Table conventions are described in \hyperref[supp:lp-notes]{Linear-probe classification} above.}
    \label{tab:lp_node21}
    \SmartXFitTable{\textwidth}{
\begin{tabular}{lccccc}
        \toprule
        \textbf{Model} & \textbf{Macro AUROC} & \textbf{Macro AP} & \textbf{Macro F1} & \textbf{Macro MCC} & \textbf{Macro BACC} \\
        \midrule
        Ark$^{+}$~\cite{ark_plus} & $\underline{0.9529}_{\scriptstyle(0.9322, 0.9710)}$ & $\underline{0.9618}_{\scriptstyle(0.9443, 0.9769)}$ & $\underline{0.8844}_{\scriptstyle(0.8511, 0.9160)}$ & $\underline{0.7677}_{\scriptstyle(0.7071, 0.8285)}$ & $\underline{0.8838}_{\scriptstyle(0.8537, 0.9142)}$ \\
        RAD-DINO~\cite{rad_dino} & $0.8358_{\scriptstyle(0.7958, 0.8757)}$ & $0.8570_{\scriptstyle(0.8117, 0.8968)}$ & $0.7647_{\scriptstyle(0.7159, 0.8115)}$ & $0.5590_{\scriptstyle(0.4794, 0.6379)}$ & $0.7778_{\scriptstyle(0.7369, 0.8180)}$ \\
        CheSS~\cite{chess} & $0.7125_{\scriptstyle(0.6613, 0.7613)}$ & $0.6861_{\scriptstyle(0.6205, 0.7600)}$ & $0.6283_{\scriptstyle(0.5692, 0.6862)}$ & $0.2835_{\scriptstyle(0.1873, 0.3812)}$ & $0.6414_{\scriptstyle(0.5936, 0.6898)}$ \\
        BiomedCLIP~\cite{BiomedCLIP} & $0.7298_{\scriptstyle(0.6777, 0.7754)}$ & $0.7355_{\scriptstyle(0.6690, 0.7921)}$ & $0.6154_{\scriptstyle(0.5558, 0.6684)}$ & $0.2968_{\scriptstyle(0.1967, 0.3824)}$ & $0.6465_{\scriptstyle(0.5966, 0.6889)}$ \\
        MaCo~\cite{maco} & $0.8130_{\scriptstyle(0.7686, 0.8552)}$ & $0.8108_{\scriptstyle(0.7557, 0.8645)}$ & $0.6847_{\scriptstyle(0.6241, 0.7383)}$ & $0.4954_{\scriptstyle(0.4132, 0.5714)}$ & $0.7348_{\scriptstyle(0.6949, 0.7741)}$ \\
        CheXzero~\cite{CheXzero} & $0.7377_{\scriptstyle(0.6896, 0.7830)}$ & $0.7159_{\scriptstyle(0.6517, 0.7853)}$ & $0.6911_{\scriptstyle(0.6327, 0.7409)}$ & $0.4051_{\scriptstyle(0.3177, 0.4871)}$ & $0.7020_{\scriptstyle(0.6578, 0.7418)}$ \\
        GLoRIA~\cite{GLoRIA} & $0.7594_{\scriptstyle(0.7098, 0.8031)}$ & $0.7768_{\scriptstyle(0.7147, 0.8303)}$ & $0.6878_{\scriptstyle(0.6321, 0.7374)}$ & $0.4057_{\scriptstyle(0.3158, 0.4876)}$ & $0.7020_{\scriptstyle(0.6570, 0.7426)}$ \\
\bottomrule
\end{tabular}
    }
\end{table}
\endgroup

\begingroup
\begin{table}[!htbp]
    \centering
    \caption{Linear-probe classification on JSRT. Values are point estimates with 95\% CIs. Table conventions are described in \hyperref[supp:lp-notes]{Linear-probe classification} above.}
    \label{tab:lp_jsrt}
    \SmartXFitTable{\textwidth}{
\begin{tabular}{lccccc}
        \toprule
        \textbf{Model} & \textbf{Macro AUROC} & \textbf{Macro AP} & \textbf{Macro F1} & \textbf{Macro MCC} & \textbf{Macro BACC} \\
        \midrule
        Ark$^{+}$~\cite{ark_plus} & $0.9015_{\scriptstyle(0.7931, 0.9861)}$ & $0.9298_{\scriptstyle(0.8275, 0.9921)}$ & $\underline{0.8923}_{\scriptstyle(0.8000, 0.9565)}$ & $\underline{0.6996}_{\scriptstyle(0.4731, 0.8722)}$ & $\underline{0.8362}_{\scriptstyle(0.7224, 0.9312)}$ \\
        RAD-DINO~\cite{rad_dino} & $\underline{0.9117}_{\scriptstyle(0.8177, 0.9726)}$ & $\underline{0.9491}_{\scriptstyle(0.8859, 0.9880)}$ & $0.7778_{\scriptstyle(0.6530, 0.8929)}$ & $0.5572_{\scriptstyle(0.3245, 0.7624)}$ & $0.7861_{\scriptstyle(0.6709, 0.8900)}$ \\
        CheSS~\cite{chess} & $0.5637_{\scriptstyle(0.4034, 0.7327)}$ & $0.7014_{\scriptstyle(0.5391, 0.8680)}$ & $0.6230_{\scriptstyle(0.4705, 0.7500)}$ & $0.0336_{\scriptstyle(-0.2181, 0.3181)}$ & $0.5170_{\scriptstyle(0.3881, 0.6601)}$ \\
        BiomedCLIP~\cite{BiomedCLIP} & $0.7284_{\scriptstyle(0.5599, 0.8810)}$ & $0.7906_{\scriptstyle(0.6345, 0.9354)}$ & $0.8125_{\scriptstyle(0.6897, 0.9118)}$ & $0.4819_{\scriptstyle(0.2204, 0.7346)}$ & $0.7351_{\scriptstyle(0.6048, 0.8663)}$ \\
        MaCo~\cite{maco} & $0.5925_{\scriptstyle(0.4253, 0.7521)}$ & $0.6842_{\scriptstyle(0.5359, 0.8553)}$ & $0.3721_{\scriptstyle(0.1817, 0.5417)}$ & $0.0540_{\scriptstyle(-0.2366, 0.3092)}$ & $0.5238_{\scriptstyle(0.3944, 0.6373)}$ \\
        CheXzero~\cite{CheXzero} & $0.6367_{\scriptstyle(0.4871, 0.7866)}$ & $0.7719_{\scriptstyle(0.6311, 0.9000)}$ & $0.6885_{\scriptstyle(0.5357, 0.8116)}$ & $0.2019_{\scriptstyle(-0.0796, 0.4696)}$ & $0.6019_{\scriptstyle(0.4563, 0.7388)}$ \\
        GLoRIA~\cite{GLoRIA} & $0.6902_{\scriptstyle(0.5409, 0.8419)}$ & $0.8140_{\scriptstyle(0.6742, 0.9254)}$ & $0.4651_{\scriptstyle(0.2439, 0.6275)}$ & $0.2470_{\scriptstyle(-0.0201, 0.4588)}$ & $0.6087_{\scriptstyle(0.4916, 0.7110)}$ \\
\bottomrule
\end{tabular}
    }
\end{table}
\endgroup

\begingroup
\begin{table}[!htbp]
    \centering
    \caption{Linear-probe classification on RANZCR-CLiP. Values are point estimates with 95\% CIs. Table conventions are described in \hyperref[supp:lp-notes]{Linear-probe classification} above.}
    \label{tab:lp_ranzcr_clip}
    \SmartXFitTable{\textwidth}{
\begin{tabular}{lccccc}
        \toprule
        \textbf{Model} & \textbf{Macro AUROC} & \textbf{Macro AP} & \textbf{Macro F1} & \textbf{Macro MCC} & \textbf{Macro BACC} \\
        \midrule
        Ark$^{+}$~\cite{ark_plus} & $\underline{0.8674}_{\scriptstyle(0.8564, 0.8761)}$ & $\underline{0.4939}_{\scriptstyle(0.4847, 0.5104)}$ & $\underline{0.4457}_{\scriptstyle(0.4385, 0.4519)}$ & $\underline{0.3901}_{\scriptstyle(0.3803, 0.3992)}$ & $\underline{0.7984}_{\scriptstyle(0.7818, 0.8141)}$ \\
        RAD-DINO~\cite{rad_dino} & $0.8437_{\scriptstyle(0.8358, 0.8510)}$ & $0.4497_{\scriptstyle(0.4401, 0.4638)}$ & $0.4030_{\scriptstyle(0.3970, 0.4091)}$ & $0.3409_{\scriptstyle(0.3328, 0.3484)}$ & $0.7818_{\scriptstyle(0.7655, 0.7935)}$ \\
        CheSS~\cite{chess} & $0.7940_{\scriptstyle(0.7813, 0.8057)}$ & $0.3499_{\scriptstyle(0.3400, 0.3658)}$ & $0.3147_{\scriptstyle(0.3081, 0.3200)}$ & $0.2433_{\scriptstyle(0.2349, 0.2504)}$ & $0.7239_{\scriptstyle(0.7076, 0.7398)}$ \\
        BiomedCLIP~\cite{BiomedCLIP} & $0.7910_{\scriptstyle(0.7745, 0.8049)}$ & $0.3434_{\scriptstyle(0.3351, 0.3577)}$ & $0.3188_{\scriptstyle(0.3136, 0.3241)}$ & $0.2485_{\scriptstyle(0.2408, 0.2558)}$ & $0.7254_{\scriptstyle(0.7093, 0.7422)}$ \\
        MaCo~\cite{maco} & $0.8504_{\scriptstyle(0.8374, 0.8604)}$ & $0.4645_{\scriptstyle(0.4573, 0.4775)}$ & $0.4341_{\scriptstyle(0.4287, 0.4394)}$ & $0.3697_{\scriptstyle(0.3625, 0.3764)}$ & $0.7935_{\scriptstyle(0.7774, 0.8076)}$ \\
        CheXzero~\cite{CheXzero} & $0.8065_{\scriptstyle(0.7959, 0.8167)}$ & $0.3662_{\scriptstyle(0.3580, 0.3805)}$ & $0.3542_{\scriptstyle(0.3477, 0.3609)}$ & $0.2743_{\scriptstyle(0.2656, 0.2827)}$ & $0.7400_{\scriptstyle(0.7223, 0.7562)}$ \\
        GLoRIA~\cite{GLoRIA} & $0.8451_{\scriptstyle(0.8255, 0.8596)}$ & $0.4560_{\scriptstyle(0.4489, 0.4743)}$ & $0.4081_{\scriptstyle(0.4018, 0.4147)}$ & $0.3489_{\scriptstyle(0.3406, 0.3577)}$ & $0.7699_{\scriptstyle(0.7574, 0.7859)}$ \\
\bottomrule
\end{tabular}
    }
\end{table}
\endgroup

\begingroup
\begin{table}[!htbp]
    \centering
    \caption{Linear-probe classification on the private pneumoconiosis dataset. Values are point estimates with 95\% CIs. Table conventions are described in \hyperref[supp:lp-notes]{Linear-probe classification} above.}
    \label{tab:lp_pneumoconiosis_jiangxi}
    \SmartXFitTable{\textwidth}{
\begin{tabular}{lccccc}
        \toprule
        \textbf{Model} & \textbf{Macro AUROC} & \textbf{Macro AP} & \textbf{Macro F1} & \textbf{Macro MCC} & \textbf{Macro BACC} \\
        \midrule
        Ark$^{+}$~\cite{ark_plus} & $\underline{0.8598}_{\scriptstyle(0.7349, 0.9452)}$ & $0.6592_{\scriptstyle(0.5210, 0.8512)}$ & $\underline{0.5904}_{\scriptstyle(0.4908, 0.7014)}$ & $\underline{0.4892}_{\scriptstyle(0.3588, 0.6073)}$ & $\mathbf{0.8311}_{\scriptstyle(0.7464, 0.8979)}$ \\
        RAD-DINO~\cite{rad_dino} & $0.7953_{\scriptstyle(0.6677, 0.9432)}$ & $0.6493_{\scriptstyle(0.5429, 0.8394)}$ & $0.5723_{\scriptstyle(0.4866, 0.6797)}$ & $0.4544_{\scriptstyle(0.3379, 0.6002)}$ & $0.7704_{\scriptstyle(0.7086, 0.8702)}$ \\
        CheSS~\cite{chess} & $0.7891_{\scriptstyle(0.6703, 0.9075)}$ & $0.6046_{\scriptstyle(0.5430, 0.6754)}$ & $\mathbf{0.6223}_{\scriptstyle(0.5665, 0.6666)}$ & $\mathbf{0.5138}_{\scriptstyle(0.4004, 0.6153)}$ & $0.7686_{\scriptstyle(0.6781, 0.8603)}$ \\
        BiomedCLIP~\cite{BiomedCLIP} & $0.8240_{\scriptstyle(0.6897, 0.9322)}$ & $0.6202_{\scriptstyle(0.5467, 0.7612)}$ & $0.5474_{\scriptstyle(0.4617, 0.6265)}$ & $0.4011_{\scriptstyle(0.2609, 0.5178)}$ & $0.7483_{\scriptstyle(0.6364, 0.8457)}$ \\
        MaCo~\cite{maco} & $0.7950_{\scriptstyle(0.6608, 0.9019)}$ & $0.5645_{\scriptstyle(0.4663, 0.7524)}$ & $0.4630_{\scriptstyle(0.3881, 0.5437)}$ & $0.3436_{\scriptstyle(0.2487, 0.4438)}$ & $0.7485_{\scriptstyle(0.6621, 0.8148)}$ \\
        CheXzero~\cite{CheXzero} & $0.7998_{\scriptstyle(0.7152, 0.8737)}$ & $0.5074_{\scriptstyle(0.4466, 0.6528)}$ & $0.5463_{\scriptstyle(0.4375, 0.6483)}$ & $0.3884_{\scriptstyle(0.2400, 0.5120)}$ & $0.7586_{\scriptstyle(0.6541, 0.8584)}$ \\
        GLoRIA~\cite{GLoRIA} & $0.8316_{\scriptstyle(0.7002, 0.9266)}$ & $\underline{0.6626}_{\scriptstyle(0.5454, 0.8227)}$ & $0.5065_{\scriptstyle(0.4271, 0.5889)}$ & $0.3951_{\scriptstyle(0.2974, 0.4872)}$ & $0.7705_{\scriptstyle(0.6784, 0.8513)}$ \\
\bottomrule
\end{tabular}
    }
\end{table}
\endgroup

\begingroup
\begin{table}[!htbp]
    \centering
    \caption{Linear-probe classification on POLCOVID. Values are point estimates with 95\% CIs. Table conventions are described in \hyperref[supp:lp-notes]{Linear-probe classification} above.}
    \label{tab:lp_polcovid}
    \SmartXFitTable{\textwidth}{
\begin{tabular}{lccccc}
        \toprule
        \textbf{Model} & \textbf{Macro AUROC} & \textbf{Macro AP} & \textbf{Macro F1} & \textbf{Macro MCC} & \textbf{Macro BACC} \\
        \midrule
        Ark$^{+}$~\cite{ark_plus} & $\underline{0.9351}_{\scriptstyle(0.9207, 0.9491)}$ & $\underline{0.8653}_{\scriptstyle(0.8359, 0.8937)}$ & $\underline{0.7946}_{\scriptstyle(0.7688, 0.8196)}$ & $\mathbf{0.7014}_{\scriptstyle(0.6641, 0.7394)}$ & $\underline{0.8625}_{\scriptstyle(0.8426, 0.8824)}$ \\
        RAD-DINO~\cite{rad_dino} & $0.9006_{\scriptstyle(0.8822, 0.9183)}$ & $0.8184_{\scriptstyle(0.7860, 0.8519)}$ & $0.7508_{\scriptstyle(0.7192, 0.7787)}$ & $0.6300_{\scriptstyle(0.5848, 0.6707)}$ & $0.8251_{\scriptstyle(0.8032, 0.8471)}$ \\
        CheSS~\cite{chess} & $0.8737_{\scriptstyle(0.8525, 0.8924)}$ & $0.7540_{\scriptstyle(0.7175, 0.7909)}$ & $0.7198_{\scriptstyle(0.6918, 0.7454)}$ & $0.5790_{\scriptstyle(0.5367, 0.6189)}$ & $0.8044_{\scriptstyle(0.7821, 0.8260)}$ \\
        BiomedCLIP~\cite{BiomedCLIP} & $0.8633_{\scriptstyle(0.8439, 0.8841)}$ & $0.7517_{\scriptstyle(0.7149, 0.7900)}$ & $0.6760_{\scriptstyle(0.6487, 0.7027)}$ & $0.5209_{\scriptstyle(0.4789, 0.5616)}$ & $0.7771_{\scriptstyle(0.7554, 0.7989)}$ \\
        MaCo~\cite{maco} & $0.9114_{\scriptstyle(0.8935, 0.9280)}$ & $0.8154_{\scriptstyle(0.7802, 0.8500)}$ & $0.7509_{\scriptstyle(0.7253, 0.7747)}$ & $0.6337_{\scriptstyle(0.5950, 0.6727)}$ & $0.8349_{\scriptstyle(0.8147, 0.8550)}$ \\
        CheXzero~\cite{CheXzero} & $0.8764_{\scriptstyle(0.8555, 0.8962)}$ & $0.7710_{\scriptstyle(0.7350, 0.8082)}$ & $0.6960_{\scriptstyle(0.6671, 0.7226)}$ & $0.5479_{\scriptstyle(0.5046, 0.5905)}$ & $0.7917_{\scriptstyle(0.7684, 0.8143)}$ \\
        GLoRIA~\cite{GLoRIA} & $0.9055_{\scriptstyle(0.8872, 0.9246)}$ & $0.8275_{\scriptstyle(0.7948, 0.8607)}$ & $0.7339_{\scriptstyle(0.7062, 0.7580)}$ & $0.6120_{\scriptstyle(0.5711, 0.6491)}$ & $0.8222_{\scriptstyle(0.8012, 0.8426)}$ \\
\bottomrule
\end{tabular}
    }
\end{table}
\endgroup

\begingroup
\begin{table}[!htbp]
    \centering
    \caption{Linear-probe classification on COVIDGR. Values are point estimates with 95\% CIs. Table conventions are described in \hyperref[supp:lp-notes]{Linear-probe classification} above.}
    \label{tab:lp_covidgr}
    \SmartXFitTable{\textwidth}{
\begin{tabular}{lccccc}
        \toprule
        \textbf{Model} & \textbf{Macro AUROC} & \textbf{Macro AP} & \textbf{Macro F1} & \textbf{Macro MCC} & \textbf{Macro BACC} \\
        \midrule
        Ark$^{+}$~\cite{ark_plus} & $\underline{0.8438}_{\scriptstyle(0.8091, 0.8775)}$ & $\underline{0.5514}_{\scriptstyle(0.4908, 0.6325)}$ & $\underline{0.5383}_{\scriptstyle(0.4806, 0.5846)}$ & $\underline{0.4446}_{\scriptstyle(0.3708, 0.5125)}$ & $\underline{0.7617}_{\scriptstyle(0.7105, 0.8100)}$ \\
        RAD-DINO~\cite{rad_dino} & $0.7771_{\scriptstyle(0.7297, 0.8261)}$ & $0.4903_{\scriptstyle(0.4352, 0.5739)}$ & $0.5015_{\scriptstyle(0.4430, 0.5503)}$ & $0.3824_{\scriptstyle(0.3036, 0.4599)}$ & $0.7112_{\scriptstyle(0.6639, 0.7598)}$ \\
        CheSS~\cite{chess} & $0.7137_{\scriptstyle(0.6597, 0.7650)}$ & $0.3984_{\scriptstyle(0.3523, 0.4669)}$ & $0.3764_{\scriptstyle(0.3122, 0.4362)}$ & $0.2310_{\scriptstyle(0.1507, 0.3157)}$ & $0.6235_{\scriptstyle(0.5729, 0.6753)}$ \\
        BiomedCLIP~\cite{BiomedCLIP} & $0.7785_{\scriptstyle(0.7299, 0.8259)}$ & $0.4701_{\scriptstyle(0.4199, 0.5552)}$ & $0.4640_{\scriptstyle(0.4147, 0.5007)}$ & $0.3491_{\scriptstyle(0.2794, 0.4054)}$ & $0.7157_{\scriptstyle(0.6674, 0.7555)}$ \\
        MaCo~\cite{maco} & $0.8089_{\scriptstyle(0.7650, 0.8501)}$ & $0.5307_{\scriptstyle(0.4740, 0.6224)}$ & $0.4890_{\scriptstyle(0.4262, 0.5399)}$ & $0.3931_{\scriptstyle(0.3192, 0.4595)}$ & $0.7122_{\scriptstyle(0.6641, 0.7579)}$ \\
        CheXzero~\cite{CheXzero} & $0.7596_{\scriptstyle(0.7102, 0.8126)}$ & $0.4310_{\scriptstyle(0.3849, 0.5169)}$ & $0.4222_{\scriptstyle(0.3691, 0.4679)}$ & $0.2847_{\scriptstyle(0.2110, 0.3532)}$ & $0.6583_{\scriptstyle(0.6128, 0.7040)}$ \\
        GLoRIA~\cite{GLoRIA} & $0.7856_{\scriptstyle(0.7401, 0.8283)}$ & $0.4408_{\scriptstyle(0.3992, 0.5328)}$ & $0.4284_{\scriptstyle(0.3632, 0.4831)}$ & $0.3115_{\scriptstyle(0.2362, 0.3802)}$ & $0.6733_{\scriptstyle(0.6301, 0.7146)}$ \\
\bottomrule
\end{tabular}
    }
\end{table}
\endgroup

\begingroup
\begin{table}[!htbp]
    \centering
    \caption{Linear-probe classification on COVID-19. Values are point estimates with 95\% CIs. Table conventions are described in \hyperref[supp:lp-notes]{Linear-probe classification} above.}
    \label{tab:lp_covid_19}
    \SmartXFitTable{\textwidth}{
\begin{tabular}{lccccc}
        \toprule
        \textbf{Model} & \textbf{Macro AUROC} & \textbf{Macro AP} & \textbf{Macro F1} & \textbf{Macro MCC} & \textbf{Macro BACC} \\
        \midrule
        Ark$^{+}$~\cite{ark_plus} & $\mathbf{0.9959}_{\scriptstyle(0.9948, 0.9970)}$ & $\mathbf{0.9911}_{\scriptstyle(0.9889, 0.9933)}$ & $\mathbf{0.9473}_{\scriptstyle(0.9408, 0.9537)}$ & $\mathbf{0.9289}_{\scriptstyle(0.9205, 0.9371)}$ & $\mathbf{0.9747}_{\scriptstyle(0.9714, 0.9779)}$ \\
        RAD-DINO~\cite{rad_dino} & $0.9947_{\scriptstyle(0.9934, 0.9958)}$ & $0.9883_{\scriptstyle(0.9853, 0.9909)}$ & $0.9212_{\scriptstyle(0.9118, 0.9287)}$ & $0.8988_{\scriptstyle(0.8874, 0.9083)}$ & $0.9690_{\scriptstyle(0.9654, 0.9723)}$ \\
        CheSS~\cite{chess} & $0.9826_{\scriptstyle(0.9796, 0.9852)}$ & $0.9620_{\scriptstyle(0.9559, 0.9675)}$ & $0.8828_{\scriptstyle(0.8726, 0.8914)}$ & $0.8411_{\scriptstyle(0.8285, 0.8523)}$ & $0.9417_{\scriptstyle(0.9362, 0.9462)}$ \\
        BiomedCLIP~\cite{BiomedCLIP} & $0.9830_{\scriptstyle(0.9804, 0.9857)}$ & $0.9618_{\scriptstyle(0.9562, 0.9676)}$ & $0.8748_{\scriptstyle(0.8641, 0.8846)}$ & $0.8355_{\scriptstyle(0.8228, 0.8483)}$ & $0.9397_{\scriptstyle(0.9342, 0.9454)}$ \\
        MaCo~\cite{maco} & $0.9939_{\scriptstyle(0.9925, 0.9953)}$ & $0.9873_{\scriptstyle(0.9844, 0.9900)}$ & $\underline{0.9396}_{\scriptstyle(0.9311, 0.9475)}$ & $\underline{0.9195}_{\scriptstyle(0.9091, 0.9295)}$ & $0.9687_{\scriptstyle(0.9643, 0.9730)}$ \\
        CheXzero~\cite{CheXzero} & $0.9806_{\scriptstyle(0.9779, 0.9834)}$ & $0.9547_{\scriptstyle(0.9484, 0.9608)}$ & $0.8499_{\scriptstyle(0.8395, 0.8601)}$ & $0.8055_{\scriptstyle(0.7931, 0.8179)}$ & $0.9335_{\scriptstyle(0.9280, 0.9388)}$ \\
        GLoRIA~\cite{GLoRIA} & $0.9899_{\scriptstyle(0.9879, 0.9916)}$ & $0.9762_{\scriptstyle(0.9718, 0.9801)}$ & $0.8836_{\scriptstyle(0.8732, 0.8934)}$ & $0.8530_{\scriptstyle(0.8414, 0.8638)}$ & $0.9533_{\scriptstyle(0.9488, 0.9572)}$ \\
\bottomrule
\end{tabular}
    }
\end{table}
\endgroup

\begingroup
\begin{table}[!htbp]
    \centering
    \caption{Linear-probe classification on COVIDxCXR-4. Values are point estimates with 95\% CIs. Table conventions are described in \hyperref[supp:lp-notes]{Linear-probe classification} above.}
    \label{tab:lp_covidxcxr_4}
    \SmartXFitTable{\textwidth}{
\begin{tabular}{lccccc}
        \toprule
        \textbf{Model} & \textbf{Macro AUROC} & \textbf{Macro AP} & \textbf{Macro F1} & \textbf{Macro MCC} & \textbf{Macro BACC} \\
        \midrule
        Ark$^{+}$~\cite{ark_plus} & $0.7204_{\scriptstyle(0.7090, 0.7315)}$ & $0.7033_{\scriptstyle(0.6880, 0.7181)}$ & $0.6846_{\scriptstyle(0.6755, 0.6944)}$ & $0.1929_{\scriptstyle(0.1770, 0.2086)}$ & $0.5465_{\scriptstyle(0.5419, 0.5513)}$ \\
        RAD-DINO~\cite{rad_dino} & $\underline{0.7356}_{\scriptstyle(0.7243, 0.7458)}$ & $\underline{0.7286}_{\scriptstyle(0.7147, 0.7421)}$ & $\mathbf{0.6936}_{\scriptstyle(0.6839, 0.7024)}$ & $\underline{0.2368}_{\scriptstyle(0.2193, 0.2553)}$ & $0.5753_{\scriptstyle(0.5684, 0.5821)}$ \\
        CheSS~\cite{chess} & $0.7188_{\scriptstyle(0.7082, 0.7293)}$ & $0.7191_{\scriptstyle(0.7056, 0.7328)}$ & $0.6916_{\scriptstyle(0.6828, 0.7009)}$ & $0.2332_{\scriptstyle(0.2149, 0.2521)}$ & $\underline{0.5818}_{\scriptstyle(0.5748, 0.5894)}$ \\
        BiomedCLIP~\cite{BiomedCLIP} & $0.6178_{\scriptstyle(0.6053, 0.6291)}$ & $0.5843_{\scriptstyle(0.5695, 0.6007)}$ & $0.6799_{\scriptstyle(0.6698, 0.6894)}$ & $0.1823_{\scriptstyle(0.1622, 0.2020)}$ & $0.5611_{\scriptstyle(0.5538, 0.5683)}$ \\
        MaCo~\cite{maco} & $0.6975_{\scriptstyle(0.6862, 0.7090)}$ & $0.6717_{\scriptstyle(0.6569, 0.6859)}$ & $0.6920_{\scriptstyle(0.6824, 0.7009)}$ & $0.2292_{\scriptstyle(0.2106, 0.2472)}$ & $0.5700_{\scriptstyle(0.5635, 0.5764)}$ \\
        CheXzero~\cite{CheXzero} & $0.6173_{\scriptstyle(0.6051, 0.6292)}$ & $0.5857_{\scriptstyle(0.5702, 0.6013)}$ & $0.6724_{\scriptstyle(0.6627, 0.6818)}$ & $0.1726_{\scriptstyle(0.1520, 0.1926)}$ & $0.5653_{\scriptstyle(0.5572, 0.5733)}$ \\
        GLoRIA~\cite{GLoRIA} & $0.7140_{\scriptstyle(0.7026, 0.7250)}$ & $0.7045_{\scriptstyle(0.6903, 0.7188)}$ & $\underline{0.6921}_{\scriptstyle(0.6822, 0.7019)}$ & $\mathbf{0.2379}_{\scriptstyle(0.2188, 0.2566)}$ & $\mathbf{0.5868}_{\scriptstyle(0.5792, 0.5942)}$ \\
\bottomrule
\end{tabular}
    }
\end{table}
\endgroup

\begingroup
\begin{table}[!htbp]
    \centering
    \caption{Linear-probe classification on CXR-Cell. Values are point estimates with 95\% CIs. Table conventions are described in \hyperref[supp:lp-notes]{Linear-probe classification} above.}
    \label{tab:lp_cxr_cell}
    \SmartXFitTable{\textwidth}{
%
    }
\end{table}
\endgroup

\begingroup
\begin{table}[!htbp]
    \centering
    \caption{Linear-probe classification on DA. Values are point estimates with 95\% CIs. Table conventions are described in \hyperref[supp:lp-notes]{Linear-probe classification} above.}
    \label{tab:lp_da}
    \SmartXFitTable{\textwidth}{
%
    }
\end{table}
\endgroup

\begingroup
\begin{table}[!htbp]
    \centering
    \caption{Linear-probe classification on DB. Values are point estimates with 95\% CIs. Table conventions are described in \hyperref[supp:lp-notes]{Linear-probe classification} above.}
    \label{tab:lp_db}
    \SmartXFitTable{\textwidth}{
%
    }
\end{table}
\endgroup

%% file: tables/ZeroShotTemplates.tex
\begingroup
\captionsetup{hypcap=false}
\begin{center}
\begin{tcolorbox}[
    breakable,
    width=\linewidth,
    colback=white,
    colframe=blue!70!black,
    colbacktitle=blue!70!black,
    coltitle=white,
    boxrule=0.5pt,
    arc=2pt,
    left=6pt, right=6pt, top=6pt, bottom=6pt,
    fonttitle=\bfseries,
    title={Zero-shot Classification Prompt Templates}]
\begin{Verbatim}[breaklines=true, breakanywhere=true, fontsize=\small]
positive_templates:
  - "This X-ray demonstrates {class_name}."
  - "The radiograph shows evidence of {class_name}."
  - "This X-ray image reveals {class_name}."
  - "The radiograph indicates {class_name}."
  - "This is an X-ray with {class_name}."

negative_templates:
  - "This X-ray does not show {class_name}."
  - "The radiograph shows no evidence of {class_name}."
  - "This X-ray image is free of {class_name}."
  - "The radiograph indicates no {class_name}."
  - "This is an X-ray without {class_name}."
\end{Verbatim}
\end{tcolorbox}
\captionof{figure}{Zero-shot classification prompt templates. Each downstream class name was substituted for \texttt{\{class\_name\}}, and the resulting prompts were encoded with the text encoder. Positive and negative prompt embeddings were averaged separately to form class prototypes for binary, multilabel and multiclass classification.}
\label{fig:zeroshot-prompt-templates}
\end{center}
\endgroup

%% file: tables/ZeroShot.tex
\begingroup
\begin{table}[!htbp]
    \centering
    \caption{Zero-shot classification on MURA. Values are point estimates with 95\% CIs. Table conventions are described in \hyperref[supp:zs-notes]{Zero-shot classification} above.}
    \label{tab:zs_mura}
    \SmartXFitTable{\textwidth}{

    }
\end{table}
\endgroup

\begingroup
\begin{table}[!htbp]
    \centering
    \caption{Zero-shot classification on LERA. Values are point estimates with 95\% CIs. Table conventions are described in \hyperref[supp:zs-notes]{Zero-shot classification} above.}
    \label{tab:zs_lera}
    \SmartXFitTable{\textwidth}{
%
    }
\end{table}
\endgroup

\begingroup
\begin{table}[!htbp]
    \centering
    \caption{Zero-shot classification on VinDr-SpineXR. Values are point estimates with 95\% CIs. Table conventions are described in \hyperref[supp:zs-notes]{Zero-shot classification} above.}
    \label{tab:zs_vindr_spinexr}
    \SmartXFitTable{\textwidth}{
%
    }
\end{table}
\endgroup

\begingroup
\begin{table}[!htbp]
    \centering
    \caption{Zero-shot classification on FracAtlas. Values are point estimates with 95\% CIs. Table conventions are described in \hyperref[supp:zs-notes]{Zero-shot classification} above.}
    \label{tab:zs_fracatlas}
    \SmartXFitTable{\textwidth}{
%
    }
\end{table}
\endgroup

\begingroup
\begin{table}[!htbp]
    \centering
    \caption{Zero-shot classification on Knee OA. Values are point estimates with 95\% CIs. Table conventions are described in \hyperref[supp:zs-notes]{Zero-shot classification} above.}
    \label{tab:zs_knee_oa}
    \SmartXFitTable{\textwidth}{
%
    }
\end{table}
\endgroup

\begingroup
\begin{table}[!htbp]
    \centering
    \caption{Zero-shot classification on BTXRD. Values are point estimates with 95\% CIs. Table conventions are described in \hyperref[supp:zs-notes]{Zero-shot classification} above.}
    \label{tab:zs_bone_tumor}
    \SmartXFitTable{\textwidth}{
%
    }
\end{table}
\endgroup

\begingroup
\begin{table}[!htbp]
    \centering
    \caption{Zero-shot classification on Pesplanus. Values are point estimates with 95\% CIs. Table conventions are described in \hyperref[supp:zs-notes]{Zero-shot classification} above.}
    \label{tab:zs_pesplanus}
    \SmartXFitTable{\textwidth}{
%
    }
\end{table}
\endgroup

\begingroup
\begin{table}[!htbp]
    \centering
    \caption{Zero-shot classification on ChestXray14. Values are point estimates with 95\% CIs. Table conventions are described in \hyperref[supp:zs-notes]{Zero-shot classification} above.}
    \label{tab:zs_cxr14}
    \SmartXFitTable{\textwidth}{
%
    }
\end{table}
\endgroup

\begingroup
\begin{table}[!htbp]
    \centering
    \caption{Zero-shot classification on CheXpert. Values are point estimates with 95\% CIs. Table conventions are described in \hyperref[supp:zs-notes]{Zero-shot classification} above.}
    \label{tab:zs_chexpert}
    \SmartXFitTable{\textwidth}{
%
    }
\end{table}
\endgroup

\begingroup
\begin{table}[!htbp]
    \centering
    \caption{Zero-shot classification on MIMIC-CXR. Values are point estimates with 95\% CIs. Table conventions are described in \hyperref[supp:zs-notes]{Zero-shot classification} above.}
    \label{tab:zs_mimic_cxr}
    \SmartXFitTable{\textwidth}{
%
    }
\end{table}
\endgroup

\begingroup
\begin{table}[!htbp]
    \centering
    \caption{Zero-shot classification on BRAX. Values are point estimates with 95\% CIs. Table conventions are described in \hyperref[supp:zs-notes]{Zero-shot classification} above.}
    \label{tab:zs_brax}
    \SmartXFitTable{\textwidth}{
%
    }
\end{table}
\endgroup

\begingroup
\begin{table}[!htbp]
    \centering
    \caption{Zero-shot classification on ChestDR. Values are point estimates with 95\% CIs. Table conventions are described in \hyperref[supp:zs-notes]{Zero-shot classification} above.}
    \label{tab:zs_chestdr}
    \SmartXFitTable{\textwidth}{
%
    }
\end{table}
\endgroup

\begingroup
\begin{table}[!htbp]
    \centering
    \caption{Zero-shot classification on VinDr-CXR. Values are point estimates with 95\% CIs. Table conventions are described in \hyperref[supp:zs-notes]{Zero-shot classification} above.}
    \label{tab:zs_vindr_cxr}
    \SmartXFitTable{\textwidth}{
%
    }
\end{table}
\endgroup

\begingroup
\begin{table}[!htbp]
    \centering
    \caption{Zero-shot classification on RSNA. Values are point estimates with 95\% CIs. Table conventions are described in \hyperref[supp:zs-notes]{Zero-shot classification} above.}
    \label{tab:zs_rsna}
    \SmartXFitTable{\textwidth}{
%
    }
\end{table}
\endgroup

\begingroup
\begin{table}[!htbp]
    \centering
    \caption{Zero-shot classification on SIIM-ACR. Values are point estimates with 95\% CIs. Table conventions are described in \hyperref[supp:zs-notes]{Zero-shot classification} above.}
    \label{tab:zs_siim_acr}
    \SmartXFitTable{\textwidth}{
%
    }
\end{table}
\endgroup

\begingroup
\begin{table}[!htbp]
    \centering
    \caption{Zero-shot classification on TBX11K. Values are point estimates with 95\% CIs. Table conventions are described in \hyperref[supp:zs-notes]{Zero-shot classification} above.}
    \label{tab:zs_tbx11k}
    \SmartXFitTable{\textwidth}{
%
    }
\end{table}
\endgroup

\begingroup
\begin{table}[!htbp]
    \centering
    \caption{Zero-shot classification on Shenzhen. Values are point estimates with 95\% CIs. Table conventions are described in \hyperref[supp:zs-notes]{Zero-shot classification} above.}
    \label{tab:zs_shenzhen}
    \SmartXFitTable{\textwidth}{
%
    }
\end{table}
\endgroup

\begingroup
\begin{table}[!htbp]
    \centering
    \caption{Zero-shot classification on NODE21. Values are point estimates with 95\% CIs. Table conventions are described in \hyperref[supp:zs-notes]{Zero-shot classification} above.}
    \label{tab:zs_node21}
    \SmartXFitTable{\textwidth}{
%
    }
\end{table}
\endgroup

\begingroup
\begin{table}[!htbp]
    \centering
    \caption{Zero-shot classification on JSRT. Values are point estimates with 95\% CIs. Table conventions are described in \hyperref[supp:zs-notes]{Zero-shot classification} above.}
    \label{tab:zs_jsrt}
    \SmartXFitTable{\textwidth}{
%
    }
\end{table}
\endgroup

\begingroup
\begin{table}[!htbp]
    \centering
    \caption{Zero-shot classification on RANZCR-CLiP. Values are point estimates with 95\% CIs. Table conventions are described in \hyperref[supp:zs-notes]{Zero-shot classification} above.}
    \label{tab:zs_ranzcr_clip}
    \SmartXFitTable{\textwidth}{
%
    }
\end{table}
\endgroup

\begingroup
\begin{table}[!htbp]
    \centering
    \caption{Zero-shot classification on the private pneumoconiosis dataset. Values are point estimates with 95\% CIs. Table conventions are described in \hyperref[supp:zs-notes]{Zero-shot classification} above.}
    \label{tab:zs_pneumoconiosis_jiangxi}
    \SmartXFitTable{\textwidth}{
%
    }
\end{table}
\endgroup

\begingroup
\begin{table}[!htbp]
    \centering
    \caption{Zero-shot classification on POLCOVID. Values are point estimates with 95\% CIs. Table conventions are described in \hyperref[supp:zs-notes]{Zero-shot classification} above.}
    \label{tab:zs_polcovid}
    \SmartXFitTable{\textwidth}{
%
    }
\end{table}
\endgroup

\begingroup
\begin{table}[!htbp]
    \centering
    \caption{Zero-shot classification on COVIDGR. Values are point estimates with 95\% CIs. Table conventions are described in \hyperref[supp:zs-notes]{Zero-shot classification} above.}
    \label{tab:zs_covidgr}
    \SmartXFitTable{\textwidth}{
%
    }
\end{table}
\endgroup

\begingroup
\begin{table}[!htbp]
    \centering
    \caption{Zero-shot classification on COVID-19. Values are point estimates with 95\% CIs. Table conventions are described in \hyperref[supp:zs-notes]{Zero-shot classification} above.}
    \label{tab:zs_covid_19}
    \SmartXFitTable{\textwidth}{
%
    }
\end{table}
\endgroup

\begingroup
\begin{table}[!htbp]
    \centering
    \caption{Zero-shot classification on COVIDxCXR-4. Values are point estimates with 95\% CIs. Table conventions are described in \hyperref[supp:zs-notes]{Zero-shot classification} above.}
    \label{tab:zs_covidxcxr_4}
    \SmartXFitTable{\textwidth}{
%
    }
\end{table}
\endgroup

\begingroup
\begin{table}[!htbp]
    \centering
    \caption{Zero-shot classification on CXR-Cell. Values are point estimates with 95\% CIs. Table conventions are described in \hyperref[supp:zs-notes]{Zero-shot classification} above.}
    \label{tab:zs_cxr_cell}
    \SmartXFitTable{\textwidth}{
%
    }
\end{table}
\endgroup

\begingroup
\begin{table}[!htbp]
    \centering
    \caption{Zero-shot classification on DA. Values are point estimates with 95\% CIs. Table conventions are described in \hyperref[supp:zs-notes]{Zero-shot classification} above.}
    \label{tab:zs_da}
    \SmartXFitTable{\textwidth}{
%
    }
\end{table}
\endgroup

\begingroup
\begin{table}[!htbp]
    \centering
    \caption{Zero-shot classification on DB. Values are point estimates with 95\% CIs. Table conventions are described in \hyperref[supp:zs-notes]{Zero-shot classification} above.}
    \label{tab:zs_db}
    \SmartXFitTable{\textwidth}{
%
    }
\end{table}
\endgroup

%% file: tables/Detection.tex
\begingroup
\begin{table}[!htbp]
    \centering
    \caption{Detection on BTXRD. Values are point estimates with 95\% CIs. Table conventions are described in \hyperref[supp:det-notes]{Detection} above.}
    \label{tab:detection_bone_tumor}
    \SmartXFitTable{0.5\textwidth}{
\begin{tabular}{lccc}
        \toprule
        \textbf{Model} & \textbf{AP50} & \textbf{AP25} & \textbf{COCO AP} \\
        \midrule
        Ark$^{+}$~\cite{ark_plus} & $\underline{23.70}_{\scriptstyle(20.68, 28.06)}$ & $\underline{35.99}_{\scriptstyle(31.70, 42.31)}$ & $\underline{10.07}_{\scriptstyle(8.73, 12.65)}$ \\
        RAD-DINO~\cite{rad_dino} & $11.85_{\scriptstyle(8.91, 15.51)}$ & $19.88_{\scriptstyle(16.17, 24.86)}$ & $3.66_{\scriptstyle(2.78, 5.23)}$ \\
        CheSS~\cite{chess} & $10.70_{\scriptstyle(8.53, 13.85)}$ & $15.25_{\scriptstyle(12.72, 19.53)}$ & $4.43_{\scriptstyle(3.55, 6.02)}$ \\
        BiomedCLIP~\cite{BiomedCLIP} & $13.22_{\scriptstyle(10.87, 16.43)}$ & $21.26_{\scriptstyle(18.10, 25.83)}$ & $4.55_{\scriptstyle(3.78, 6.05)}$ \\
        MaCo~\cite{maco} & $12.18_{\scriptstyle(10.42, 15.34)}$ & $22.00_{\scriptstyle(19.08, 27.02)}$ & $5.50_{\scriptstyle(4.43, 7.47)}$ \\
        CheXzero~\cite{CheXzero} & $1.29_{\scriptstyle(0.76, 2.62)}$ & $5.38_{\scriptstyle(4.14, 7.91)}$ & $0.28_{\scriptstyle(0.18, 0.59)}$ \\
        GLoRIA~\cite{GLoRIA} & $16.52_{\scriptstyle(14.06, 20.07)}$ & $23.41_{\scriptstyle(20.13, 28.04)}$ & $7.17_{\scriptstyle(5.89, 9.40)}$ \\
        \grayrow
        \ours{} & $\mathbf{26.50}_{\scriptstyle(23.42, 31.03)}$ & $\mathbf{36.66}_{\scriptstyle(32.84, 42.10)}$ & $\mathbf{12.22}_{\scriptstyle(10.64, 15.09)}$ \\
        \midrule
        $P$ value & $<0.01$ & $<0.01$ & $<0.01$ \\
        \bottomrule
\end{tabular}
    }
\end{table}
\endgroup

\begingroup
\begin{table}[!htbp]
    \centering
    \caption{Detection on VinDr-SpineXR. Values are point estimates with 95\% CIs. Table conventions are described in \hyperref[supp:det-notes]{Detection} above.}
    \label{tab:detection_vindr_spinexr}
    \SmartXFitTable{0.5\textwidth}{
\begin{tabular}{lccc}
        \toprule
        \textbf{Model} & \textbf{AP50} & \textbf{AP25} & \textbf{COCO AP} \\
        \midrule
        Ark$^{+}$~\cite{ark_plus} & $\underline{17.28}_{\scriptstyle(15.20, 20.85)}$ & $\underline{26.65}_{\scriptstyle(24.27, 30.09)}$ & $\underline{6.30}_{\scriptstyle(5.58, 8.04)}$ \\
        RAD-DINO~\cite{rad_dino} & $1.37_{\scriptstyle(0.86, 2.40)}$ & $7.73_{\scriptstyle(6.99, 9.25)}$ & $0.32_{\scriptstyle(0.19, 0.65)}$ \\
        CheSS~\cite{chess} & $10.16_{\scriptstyle(8.46, 13.04)}$ & $16.00_{\scriptstyle(14.12, 18.97)}$ & $3.57_{\scriptstyle(2.95, 4.75)}$ \\
        BiomedCLIP~\cite{BiomedCLIP} & $3.41_{\scriptstyle(2.42, 4.80)}$ & $8.50_{\scriptstyle(7.39, 10.15)}$ & $0.93_{\scriptstyle(0.64, 1.45)}$ \\
        MaCo~\cite{maco} & $5.10_{\scriptstyle(4.19, 6.79)}$ & $10.18_{\scriptstyle(9.22, 12.09)}$ & $2.27_{\scriptstyle(1.68, 3.13)}$ \\
        CheXzero~\cite{CheXzero} & $0.69_{\scriptstyle(0.31, 1.48)}$ & $3.19_{\scriptstyle(2.48, 4.28)}$ & $0.13_{\scriptstyle(0.06, 0.34)}$ \\
        GLoRIA~\cite{GLoRIA} & $2.13_{\scriptstyle(1.45, 3.02)}$ & $4.97_{\scriptstyle(4.21, 6.39)}$ & $0.61_{\scriptstyle(0.36, 1.01)}$ \\
        \grayrow
        \ours{} & $\mathbf{19.18}_{\scriptstyle(17.06, 23.25)}$ & $\mathbf{29.45}_{\scriptstyle(27.17, 33.71)}$ & $\mathbf{6.93}_{\scriptstyle(6.10, 8.70)}$ \\
        \midrule
        $P$ value & $<0.01$ & $<0.01$ & $<0.01$ \\
        \bottomrule
\end{tabular}
    }
\end{table}
\endgroup

\begingroup
\begin{table}[!htbp]
    \centering
    \caption{Detection on Object-CXR. Values are point estimates with 95\% CIs. Table conventions are described in \hyperref[supp:det-notes]{Detection} above.}
    \label{tab:detection_object_cxr}
    \SmartXFitTable{0.5\textwidth}{
\begin{tabular}{lccc}
        \toprule
        \textbf{Model} & \textbf{AP50} & \textbf{AP25} & \textbf{COCO AP} \\
        \midrule
        Ark$^{+}$~\cite{ark_plus} & $\underline{63.34}_{\scriptstyle(59.58, 66.92)}$ & $\underline{72.72}_{\scriptstyle(69.63, 75.67)}$ & $\underline{29.24}_{\scriptstyle(26.95, 31.48)}$ \\
        RAD-DINO~\cite{rad_dino} & $42.34_{\scriptstyle(38.78, 45.76)}$ & $60.86_{\scriptstyle(57.47, 64.06)}$ & $15.94_{\scriptstyle(14.14, 17.69)}$ \\
        CheSS~\cite{chess} & $48.22_{\scriptstyle(44.34, 51.91)}$ & $58.19_{\scriptstyle(54.69, 61.71)}$ & $20.54_{\scriptstyle(18.62, 22.77)}$ \\
        BiomedCLIP~\cite{BiomedCLIP} & $39.95_{\scriptstyle(36.03, 43.70)}$ & $52.61_{\scriptstyle(48.75, 56.24)}$ & $15.19_{\scriptstyle(13.36, 17.13)}$ \\
        MaCo~\cite{maco} & $52.27_{\scriptstyle(48.13, 56.05)}$ & $63.60_{\scriptstyle(60.02, 66.95)}$ & $21.55_{\scriptstyle(19.38, 23.73)}$ \\
        CheXzero~\cite{CheXzero} & $8.61_{\scriptstyle(6.83, 10.38)}$ & $18.55_{\scriptstyle(16.32, 20.80)}$ & $2.71_{\scriptstyle(2.09, 3.42)}$ \\
        GLoRIA~\cite{GLoRIA} & $35.22_{\scriptstyle(31.62, 39.06)}$ & $47.27_{\scriptstyle(43.61, 51.16)}$ & $14.44_{\scriptstyle(12.66, 16.35)}$ \\
        \grayrow
        \ours{} & $\mathbf{64.49}_{\scriptstyle(60.81, 68.29)}$ & $\mathbf{73.52}_{\scriptstyle(70.19, 76.63)}$ & $\mathbf{29.34}_{\scriptstyle(27.11, 31.62)}$ \\
        \midrule
        $P$ value & $<0.01$ & $<0.01$ & $<0.01$ \\
        \bottomrule
\end{tabular}
    }
\end{table}
\endgroup

\begingroup
\begin{table}[!htbp]
    \centering
    \caption{Detection on RSNA. Values are point estimates with 95\% CIs. Table conventions are described in \hyperref[supp:det-notes]{Detection} above.}
    \label{tab:detection_rsna}
    \SmartXFitTable{0.5\textwidth}{
\begin{tabular}{lccc}
        \toprule
        \textbf{Model} & \textbf{AP50} & \textbf{AP25} & \textbf{COCO AP} \\
        \midrule
        Ark$^{+}$~\cite{ark_plus} & $40.77_{\scriptstyle(37.11, 45.06)}$ & $57.18_{\scriptstyle(53.76, 61.11)}$ & $14.25_{\scriptstyle(12.72, 16.21)}$ \\
        RAD-DINO~\cite{rad_dino} & $38.24_{\scriptstyle(34.23, 42.55)}$ & $58.27_{\scriptstyle(54.58, 62.02)}$ & $12.93_{\scriptstyle(11.39, 14.78)}$ \\
        CheSS~\cite{chess} & $35.36_{\scriptstyle(31.78, 39.39)}$ & $53.90_{\scriptstyle(50.24, 57.64)}$ & $12.12_{\scriptstyle(10.62, 13.86)}$ \\
        BiomedCLIP~\cite{BiomedCLIP} & $37.74_{\scriptstyle(33.88, 41.98)}$ & $57.04_{\scriptstyle(53.57, 60.88)}$ & $12.68_{\scriptstyle(11.13, 14.57)}$ \\
        MaCo~\cite{maco} & $\underline{41.13}_{\scriptstyle(36.88, 45.47)}$ & $\mathbf{59.00}_{\scriptstyle(55.66, 63.00)}$ & $\underline{14.43}_{\scriptstyle(12.67, 16.53)}$ \\
        CheXzero~\cite{CheXzero} & $32.73_{\scriptstyle(29.04, 36.73)}$ & $52.98_{\scriptstyle(49.39, 57.00)}$ & $9.76_{\scriptstyle(8.48, 11.30)}$ \\
        GLoRIA~\cite{GLoRIA} & $27.97_{\scriptstyle(24.50, 31.59)}$ & $45.40_{\scriptstyle(41.58, 49.31)}$ & $8.85_{\scriptstyle(7.59, 10.29)}$ \\
        \grayrow
        \ours{} & $\mathbf{41.16}_{\scriptstyle(37.28, 45.42)}$ & $\underline{58.85}_{\scriptstyle(55.59, 62.56)}$ & $\mathbf{14.60}_{\scriptstyle(12.87, 16.43)}$ \\
        \midrule
        $P$ value & $<0.01$ & -- & $<0.01$ \\
        \bottomrule
\end{tabular}
    }
\end{table}
\endgroup

\begingroup
\begin{table}[!htbp]
    \centering
    \caption{Detection on TBX11K. Values are point estimates with 95\% CIs. Table conventions are described in \hyperref[supp:det-notes]{Detection} above.}
    \label{tab:detection_tbx11k}
    \SmartXFitTable{0.5\textwidth}{
\begin{tabular}{lccc}
        \toprule
        \textbf{Model} & \textbf{AP50} & \textbf{AP25} & \textbf{COCO AP} \\
        \midrule
        Ark$^{+}$~\cite{ark_plus} & $\underline{43.57}_{\scriptstyle(38.80, 50.40)}$ & $\mathbf{54.32}_{\scriptstyle(47.76, 62.59)}$ & $\underline{18.89}_{\scriptstyle(16.68, 22.11)}$ \\
        RAD-DINO~\cite{rad_dino} & $37.31_{\scriptstyle(33.23, 43.63)}$ & $46.21_{\scriptstyle(41.94, 52.47)}$ & $14.42_{\scriptstyle(12.68, 17.14)}$ \\
        CheSS~\cite{chess} & $30.63_{\scriptstyle(27.21, 36.22)}$ & $40.21_{\scriptstyle(35.90, 45.90)}$ & $11.72_{\scriptstyle(10.05, 14.03)}$ \\
        BiomedCLIP~\cite{BiomedCLIP} & $32.01_{\scriptstyle(27.75, 37.71)}$ & $41.31_{\scriptstyle(37.56, 47.25)}$ & $12.55_{\scriptstyle(10.77, 15.11)}$ \\
        MaCo~\cite{maco} & $34.09_{\scriptstyle(30.82, 38.47)}$ & $42.01_{\scriptstyle(39.24, 46.41)}$ & $14.26_{\scriptstyle(12.42, 16.59)}$ \\
        CheXzero~\cite{CheXzero} & $24.36_{\scriptstyle(20.74, 29.09)}$ & $36.29_{\scriptstyle(32.45, 42.19)}$ & $8.26_{\scriptstyle(6.89, 10.36)}$ \\
        GLoRIA~\cite{GLoRIA} & $20.21_{\scriptstyle(17.25, 24.97)}$ & $29.02_{\scriptstyle(25.49, 34.31)}$ & $6.95_{\scriptstyle(5.87, 8.90)}$ \\
        \grayrow
        \ours{} & $\mathbf{43.60}_{\scriptstyle(37.72, 51.56)}$ & $\underline{53.63}_{\scriptstyle(46.77, 61.73)}$ & $\mathbf{19.59}_{\scriptstyle(16.94, 23.32)}$ \\
        \midrule
        $P$ value & \textit{n.s.} & -- & $<0.01$ \\
        \bottomrule
\end{tabular}
    }
\end{table}
\endgroup

\begingroup
\begin{table}[!htbp]
    \centering
    \caption{Detection on FracAtlas. Values are point estimates with 95\% CIs. Table conventions are described in \hyperref[supp:det-notes]{Detection} above.}
    \label{tab:detection_fracatlas}
    \SmartXFitTable{0.5\textwidth}{
\begin{tabular}{lccc}
        \toprule
        \textbf{Model} & \textbf{AP50} & \textbf{AP25} & \textbf{COCO AP} \\
        \midrule
        Ark$^{+}$~\cite{ark_plus} & $\mathbf{44.19}_{\scriptstyle(30.11, 57.92)}$ & $\mathbf{59.18}_{\scriptstyle(44.73, 71.67)}$ & $\underline{13.82}_{\scriptstyle(9.17, 19.54)}$ \\
        RAD-DINO~\cite{rad_dino} & $10.94_{\scriptstyle(4.13, 20.67)}$ & $22.53_{\scriptstyle(13.31, 33.97)}$ & $2.78_{\scriptstyle(0.97, 5.89)}$ \\
        CheSS~\cite{chess} & $24.66_{\scriptstyle(13.71, 35.56)}$ & $38.03_{\scriptstyle(25.01, 50.86)}$ & $7.46_{\scriptstyle(3.88, 12.06)}$ \\
        BiomedCLIP~\cite{BiomedCLIP} & $10.03_{\scriptstyle(3.95, 20.73)}$ & $36.91_{\scriptstyle(25.39, 51.79)}$ & $2.77_{\scriptstyle(0.97, 6.14)}$ \\
        MaCo~\cite{maco} & $22.54_{\scriptstyle(12.01, 34.66)}$ & $41.11_{\scriptstyle(27.91, 54.54)}$ & $6.48_{\scriptstyle(3.16, 11.44)}$ \\
        CheXzero~\cite{CheXzero} & $2.96_{\scriptstyle(1.02, 8.25)}$ & $26.37_{\scriptstyle(16.13, 38.84)}$ & $0.50_{\scriptstyle(0.18, 1.49)}$ \\
        GLoRIA~\cite{GLoRIA} & $31.93_{\scriptstyle(20.80, 43.92)}$ & $44.62_{\scriptstyle(32.16, 56.39)}$ & $9.59_{\scriptstyle(5.71, 14.55)}$ \\
        \grayrow
        \ours{} & $\underline{43.98}_{\scriptstyle(30.23, 57.36)}$ & $\underline{57.27}_{\scriptstyle(43.49, 69.14)}$ & $\mathbf{14.98}_{\scriptstyle(9.88, 21.26)}$ \\
        \midrule
        $P$ value & -- & -- & $<0.01$ \\
        \bottomrule
\end{tabular}
    }
\end{table}
\endgroup

\begingroup
\begin{table}[!htbp]
    \centering
    \caption{Detection on Knee OA. Values are point estimates with 95\% CIs. Table conventions are described in \hyperref[supp:det-notes]{Detection} above.}
    \label{tab:detection_knee_oa}
    \SmartXFitTable{0.5\textwidth}{
\begin{tabular}{lccc}
        \toprule
        \textbf{Model} & \textbf{AP50} & \textbf{AP25} & \textbf{COCO AP} \\
        \midrule
        Ark$^{+}$~\cite{ark_plus} & $98.96_{\scriptstyle(98.95, 99.01)}$ & $98.96_{\scriptstyle(98.95, 99.01)}$ & $\mathbf{73.26}_{\scriptstyle(72.65, 74.26)}$ \\
        RAD-DINO~\cite{rad_dino} & $98.97_{\scriptstyle(98.95, 99.01)}$ & $98.97_{\scriptstyle(98.95, 99.01)}$ & $66.03_{\scriptstyle(65.35, 67.05)}$ \\
        CheSS~\cite{chess} & $98.99_{\scriptstyle(98.95, 99.01)}$ & $98.99_{\scriptstyle(98.95, 99.01)}$ & $69.71_{\scriptstyle(68.94, 70.59)}$ \\
        BiomedCLIP~\cite{BiomedCLIP} & $98.98_{\scriptstyle(98.95, 99.01)}$ & $98.98_{\scriptstyle(98.95, 99.01)}$ & $68.43_{\scriptstyle(67.80, 69.29)}$ \\
        MaCo~\cite{maco} & $\underline{99.00}_{\scriptstyle(98.95, 99.01)}$ & $\underline{99.00}_{\scriptstyle(98.95, 99.01)}$ & $70.76_{\scriptstyle(70.06, 71.62)}$ \\
        CheXzero~\cite{CheXzero} & $99.00_{\scriptstyle(98.95, 99.01)}$ & $99.00_{\scriptstyle(98.95, 99.01)}$ & $60.46_{\scriptstyle(59.71, 61.40)}$ \\
        GLoRIA~\cite{GLoRIA} & $99.00_{\scriptstyle(98.95, 99.01)}$ & $99.00_{\scriptstyle(98.95, 99.01)}$ & $71.23_{\scriptstyle(70.50, 72.25)}$ \\
        \grayrow
        \ours{} & $\mathbf{99.00}_{\scriptstyle(98.95, 99.01)}$ & $\mathbf{99.00}_{\scriptstyle(98.95, 99.01)}$ & $\underline{72.53}_{\scriptstyle(71.67, 73.23)}$ \\
        \midrule
        $P$ value & \textit{n.s.} & \textit{n.s.} & -- \\
        \bottomrule
\end{tabular}
    }
\end{table}
\endgroup

%% file: tables/Retrieval.tex
\begingroup
\begin{table}[!htbp]
    \centering
    \caption{Image--text retrieval on CheXpert-Plus ($n=200$). Metrics are recall at 1, 5, 10, 50 and 100 (R@1, R@5, R@10, R@50 and R@100) for image-to-text and text-to-image retrieval, expressed as percentages. Values are shown as point estimates and 95\% bootstrap CIs based on 1,000 resamples. The best and second-best results in each column are shown in \textbf{bold} and \underline{underlined}, respectively. Benjamini--Hochberg FDR-adjusted $P$ values compare \ours{} with the best-performing baseline in each column. ``\textit{n.s.}'' indicates a numerical improvement that is not statistically significant.}
    \label{tab:ret_chexpert}
    \SmartXFitTable{\textwidth}{
\begin{tabular*}{\textwidth}{@{\extracolsep{\fill}}lccccc@{}}
        \toprule
        \textbf{Model} & \textbf{R@1} & \textbf{R@5} & \textbf{R@10} & \textbf{R@50} & \textbf{R@100} \\
        \midrule
        \multicolumn{6}{c}{\textbf{Image-to-text}} \\
        \midrule
        BiomedCLIP~\cite{BiomedCLIP} & $4.50_{\scriptstyle(2.00, 7.50)}$ & $10.00_{\scriptstyle(6.00, 14.50)}$ & $16.00_{\scriptstyle(11.50, 21.00)}$ & $46.00_{\scriptstyle(39.00, 53.00)}$ & $71.50_{\scriptstyle(65.50, 77.51)}$ \\
        MaCo~\cite{maco} & $0.50_{\scriptstyle(0.00, 1.50)}$ & $3.00_{\scriptstyle(1.00, 5.50)}$ & $6.00_{\scriptstyle(3.00, 9.50)}$ & $31.00_{\scriptstyle(24.50, 37.51)}$ & $53.00_{\scriptstyle(46.00, 60.00)}$ \\
        CheXzero~\cite{CheXzero} & $6.50_{\scriptstyle(3.50, 10.00)}$ & $20.50_{\scriptstyle(15.50, 26.00)}$ & $28.50_{\scriptstyle(23.00, 35.00)}$ & $68.00_{\scriptstyle(61.00, 74.50)}$ & $86.50_{\scriptstyle(81.99, 91.00)}$ \\
        GLoRIA~\cite{GLoRIA} & $\underline{35.50}_{\scriptstyle(29.00, 42.50)}$ & $\underline{65.00}_{\scriptstyle(58.50, 72.00)}$ & $\underline{78.00}_{\scriptstyle(72.50, 84.00)}$ & $\underline{96.50}_{\scriptstyle(94.00, 98.51)}$ & $\underline{99.00}_{\scriptstyle(97.50, 100.00)}$ \\
        \grayrow
        \ours{} & $\mathbf{54.50}_{\scriptstyle(47.50, 62.00)}$ & $\mathbf{84.50}_{\scriptstyle(79.49, 89.00)}$ & $\mathbf{91.50}_{\scriptstyle(87.50, 95.50)}$ & $\mathbf{99.50}_{\scriptstyle(98.50, 100.00)}$ & $\mathbf{100.00}_{\scriptstyle(100.00, 100.00)}$ \\
        \midrule
        $P$ value & $<0.01$ & $<0.01$ & $<0.01$ & $0.0169$ & \textit{n.s.} \\
        \midrule
        \addlinespace[0.5em]
        \multicolumn{6}{c}{\textbf{Text-to-image}} \\
        \midrule
        BiomedCLIP~\cite{BiomedCLIP} & $3.50_{\scriptstyle(1.00, 6.00)}$ & $9.00_{\scriptstyle(5.00, 13.00)}$ & $13.00_{\scriptstyle(8.50, 17.50)}$ & $45.50_{\scriptstyle(38.99, 52.00)}$ & $74.00_{\scriptstyle(68.00, 80.50)}$ \\
        MaCo~\cite{maco} & $1.00_{\scriptstyle(0.00, 2.50)}$ & $4.50_{\scriptstyle(1.99, 7.50)}$ & $11.50_{\scriptstyle(7.50, 16.50)}$ & $28.50_{\scriptstyle(22.00, 35.00)}$ & $52.50_{\scriptstyle(46.00, 59.00)}$ \\
        CheXzero~\cite{CheXzero} & $6.50_{\scriptstyle(3.50, 10.00)}$ & $19.00_{\scriptstyle(13.50, 25.00)}$ & $30.50_{\scriptstyle(24.49, 37.00)}$ & $67.00_{\scriptstyle(60.50, 73.50)}$ & $84.50_{\scriptstyle(78.50, 89.50)}$ \\
        GLoRIA~\cite{GLoRIA} & $\underline{34.00}_{\scriptstyle(27.50, 40.50)}$ & $\underline{60.50}_{\scriptstyle(54.00, 67.50)}$ & $\underline{77.00}_{\scriptstyle(71.50, 82.50)}$ & $\underline{96.00}_{\scriptstyle(93.00, 98.50)}$ & $\underline{98.00}_{\scriptstyle(96.00, 99.50)}$ \\
        \grayrow
        \ours{} & $\mathbf{51.50}_{\scriptstyle(44.49, 58.01)}$ & $\mathbf{76.50}_{\scriptstyle(70.50, 82.50)}$ & $\mathbf{85.50}_{\scriptstyle(81.00, 90.00)}$ & $\mathbf{98.50}_{\scriptstyle(96.99, 100.00)}$ & $\mathbf{100.00}_{\scriptstyle(100.00, 100.00)}$ \\
        \midrule
        $P$ value & $<0.01$ & $<0.01$ & $<0.01$ & $0.0478$ & $0.0228$ \\
        \bottomrule
\end{tabular*}
    }
\end{table}
\endgroup

\begingroup
\begin{table}[!htbp]
    \centering
    \caption{Image--text retrieval on MIMIC-CXR ($n=3,269$). Metrics are recall at 1, 5, 10, 50 and 100 (R@1, R@5, R@10, R@50 and R@100) for image-to-text and text-to-image retrieval, expressed as percentages. Values are shown as point estimates and 95\% bootstrap CIs based on 1,000 resamples. The best and second-best results in each column are shown in \textbf{bold} and \underline{underlined}, respectively. Benjamini--Hochberg FDR-adjusted $P$ values compare \ours{} with the best-performing baseline in each column.}
    \label{tab:ret_mimic}
    \SmartXFitTable{\textwidth}{
\begin{tabular*}{\textwidth}{@{\extracolsep{\fill}}lccccc@{}}
        \toprule
        \textbf{Model} & \textbf{R@1} & \textbf{R@5} & \textbf{R@10} & \textbf{R@50} & \textbf{R@100} \\
        \midrule
        \multicolumn{6}{c}{\textbf{Image-to-text}} \\
        \midrule
        BiomedCLIP~\cite{BiomedCLIP} & $0.64_{\scriptstyle(0.37, 0.95)}$ & $2.45_{\scriptstyle(1.93, 2.97)}$ & $3.33_{\scriptstyle(2.75, 3.89)}$ & $10.98_{\scriptstyle(9.97, 11.99)}$ & $17.38_{\scriptstyle(16.12, 18.63)}$ \\
        MaCo~\cite{maco} & $0.09_{\scriptstyle(0.00, 0.21)}$ & $0.21_{\scriptstyle(0.06, 0.40)}$ & $0.31_{\scriptstyle(0.12, 0.52)}$ & $1.53_{\scriptstyle(1.10, 1.99)}$ & $3.70_{\scriptstyle(3.09, 4.38)}$ \\
        CheXzero~\cite{CheXzero} & $1.59_{\scriptstyle(1.19, 2.05)}$ & $5.60_{\scriptstyle(4.80, 6.39)}$ & $9.42_{\scriptstyle(8.44, 10.43)}$ & $24.93_{\scriptstyle(23.49, 26.31)}$ & $36.25_{\scriptstyle(34.54, 37.78)}$ \\
        GLoRIA~\cite{GLoRIA} & $\underline{3.85}_{\scriptstyle(3.21, 4.53)}$ & $\underline{12.08}_{\scriptstyle(10.98, 13.22)}$ & $\underline{18.29}_{\scriptstyle(17.01, 19.70)}$ & $\underline{41.63}_{\scriptstyle(39.92, 43.35)}$ & $\underline{55.06}_{\scriptstyle(53.41, 56.71)}$ \\
        \grayrow
        \ours{} & $\mathbf{14.59}_{\scriptstyle(13.34, 15.91)}$ & $\mathbf{35.42}_{\scriptstyle(33.65, 37.01)}$ & $\mathbf{46.25}_{\scriptstyle(44.51, 48.03)}$ & $\mathbf{71.64}_{\scriptstyle(70.14, 73.17)}$ & $\mathbf{80.76}_{\scriptstyle(79.38, 82.26)}$ \\
        \midrule
        $P$ value & $<0.01$ & $<0.01$ & $<0.01$ & $<0.01$ & $<0.01$ \\
        \midrule
        \addlinespace[0.5em]
        \multicolumn{6}{c}{\textbf{Text-to-image}} \\
        \midrule
        BiomedCLIP~\cite{BiomedCLIP} & $0.31_{\scriptstyle(0.12, 0.49)}$ & $1.01_{\scriptstyle(0.67, 1.38)}$ & $1.59_{\scriptstyle(1.19, 2.05)}$ & $5.60_{\scriptstyle(4.80, 6.39)}$ & $9.67_{\scriptstyle(8.60, 10.68)}$ \\
        MaCo~\cite{maco} & $0.09_{\scriptstyle(0.00, 0.21)}$ & $0.15_{\scriptstyle(0.03, 0.31)}$ & $0.28_{\scriptstyle(0.12, 0.46)}$ & $1.84_{\scriptstyle(1.41, 2.32)}$ & $3.43_{\scriptstyle(2.84, 4.07)}$ \\
        CheXzero~\cite{CheXzero} & $1.10_{\scriptstyle(0.76, 1.47)}$ & $5.20_{\scriptstyle(4.53, 6.00)}$ & $8.47_{\scriptstyle(7.49, 9.45)}$ & $23.16_{\scriptstyle(21.72, 24.56)}$ & $34.87_{\scriptstyle(33.22, 36.40)}$ \\
        GLoRIA~\cite{GLoRIA} & $\underline{3.98}_{\scriptstyle(3.30, 4.65)}$ & $\underline{12.17}_{\scriptstyle(11.04, 13.18)}$ & $\underline{19.39}_{\scriptstyle(18.05, 20.71)}$ & $\underline{41.48}_{\scriptstyle(39.89, 43.07)}$ & $\underline{55.98}_{\scriptstyle(54.30, 57.57)}$ \\
        \grayrow
        \ours{} & $\mathbf{15.88}_{\scriptstyle(14.68, 17.19)}$ & $\mathbf{41.11}_{\scriptstyle(39.43, 42.89)}$ & $\mathbf{53.17}_{\scriptstyle(51.48, 54.94)}$ & $\mathbf{76.97}_{\scriptstyle(75.50, 78.34)}$ & $\mathbf{85.38}_{\scriptstyle(84.06, 86.57)}$ \\
        \midrule
        $P$ value & $<0.01$ & $<0.01$ & $<0.01$ & $<0.01$ & $<0.01$ \\
        \bottomrule
\end{tabular*}
    }
\end{table}
\endgroup

\begingroup
\begin{table}[!htbp]
    \centering
    \caption{Image--text retrieval on IU X-Ray ($n=3,826$). Metrics are recall at 1, 5, 10, 50 and 100 (R@1, R@5, R@10, R@50 and R@100) for image-to-text and text-to-image retrieval, expressed as percentages. Values are shown as point estimates and 95\% bootstrap CIs based on 1,000 resamples. The best and second-best results in each column are shown in \textbf{bold} and \underline{underlined}, respectively. Benjamini--Hochberg FDR-adjusted $P$ values compare \ours{} with the best-performing baseline in each column.}
    \label{tab:ret_openi}
    \SmartXFitTable{\textwidth}{
\begin{tabular*}{\textwidth}{@{\extracolsep{\fill}}lccccc@{}}
        \toprule
        \textbf{Model} & \textbf{R@1} & \textbf{R@5} & \textbf{R@10} & \textbf{R@50} & \textbf{R@100} \\
        \midrule
        \multicolumn{6}{c}{\textbf{Image-to-text}} \\
        \midrule
        BiomedCLIP~\cite{BiomedCLIP} & $0.10_{\scriptstyle(0.03, 0.21)}$ & $0.26_{\scriptstyle(0.10, 0.42)}$ & $0.55_{\scriptstyle(0.31, 0.78)}$ & $2.88_{\scriptstyle(2.38, 3.42)}$ & $5.10_{\scriptstyle(4.47, 5.78)}$ \\
        MaCo~\cite{maco} & $0.03_{\scriptstyle(0.00, 0.08)}$ & $0.21_{\scriptstyle(0.08, 0.39)}$ & $0.31_{\scriptstyle(0.16, 0.52)}$ & $1.23_{\scriptstyle(0.89, 1.62)}$ & $2.27_{\scriptstyle(1.80, 2.80)}$ \\
        CheXzero~\cite{CheXzero} & $\underline{1.10}_{\scriptstyle(0.76, 1.41)}$ & $\underline{3.24}_{\scriptstyle(2.67, 3.79)}$ & $\underline{5.02}_{\scriptstyle(4.34, 5.67)}$ & $\underline{12.68}_{\scriptstyle(11.63, 13.80)}$ & $\underline{17.72}_{\scriptstyle(16.49, 19.03)}$ \\
        GLoRIA~\cite{GLoRIA} & $0.78_{\scriptstyle(0.50, 1.07)}$ & $2.30_{\scriptstyle(1.86, 2.77)}$ & $3.40_{\scriptstyle(2.82, 3.97)}$ & $9.30_{\scriptstyle(8.34, 10.25)}$ & $14.27_{\scriptstyle(13.17, 15.37)}$ \\
        \grayrow
        \ours{} & $\mathbf{4.29}_{\scriptstyle(3.66, 4.94)}$ & $\mathbf{9.96}_{\scriptstyle(8.99, 10.93)}$ & $\mathbf{13.98}_{\scriptstyle(12.89, 15.05)}$ & $\mathbf{27.65}_{\scriptstyle(26.37, 28.99)}$ & $\mathbf{35.05}_{\scriptstyle(33.59, 36.59)}$ \\
        \midrule
        $P$ value & $<0.01$ & $<0.01$ & $<0.01$ & $<0.01$ & $<0.01$ \\
        \midrule
        \addlinespace[0.5em]
        \multicolumn{6}{c}{\textbf{Text-to-image}} \\
        \midrule
        BiomedCLIP~\cite{BiomedCLIP} & $0.10_{\scriptstyle(0.03, 0.21)}$ & $0.50_{\scriptstyle(0.29, 0.71)}$ & $0.81_{\scriptstyle(0.52, 1.10)}$ & $3.37_{\scriptstyle(2.80, 3.95)}$ & $5.59_{\scriptstyle(4.94, 6.30)}$ \\
        MaCo~\cite{maco} & $0.03_{\scriptstyle(0.00, 0.08)}$ & $0.16_{\scriptstyle(0.05, 0.29)}$ & $0.31_{\scriptstyle(0.16, 0.52)}$ & $0.99_{\scriptstyle(0.68, 1.31)}$ & $1.99_{\scriptstyle(1.54, 2.43)}$ \\
        CheXzero~\cite{CheXzero} & $0.91_{\scriptstyle(0.63, 1.23)}$ & $3.16_{\scriptstyle(2.56, 3.74)}$ & $\underline{5.04}_{\scriptstyle(4.36, 5.78)}$ & $12.57_{\scriptstyle(11.55, 13.62)}$ & $17.96_{\scriptstyle(16.70, 19.11)}$ \\
        GLoRIA~\cite{GLoRIA} & $\underline{1.15}_{\scriptstyle(0.84, 1.49)}$ & $\underline{3.19}_{\scriptstyle(2.61, 3.74)}$ & $5.02_{\scriptstyle(4.34, 5.70)}$ & $\underline{12.99}_{\scriptstyle(11.97, 14.04)}$ & $\underline{18.37}_{\scriptstyle(17.17, 19.63)}$ \\
        \grayrow
        \ours{} & $\mathbf{4.99}_{\scriptstyle(4.31, 5.67)}$ & $\mathbf{11.81}_{\scriptstyle(10.74, 12.86)}$ & $\mathbf{15.79}_{\scriptstyle(14.61, 17.02)}$ & $\mathbf{28.57}_{\scriptstyle(27.18, 30.06)}$ & $\mathbf{36.28}_{\scriptstyle(34.71, 37.87)}$ \\
        \midrule
        $P$ value & $<0.01$ & $<0.01$ & $<0.01$ & $<0.01$ & $<0.01$ \\
        \bottomrule
\end{tabular*}
    }
\end{table}
\endgroup

%% file: tables/ReportGeneration.tex
\begingroup
\begin{table}[!htbp]
    \centering
    \caption{Report generation on MIMIC-CXR ($n=2,461$ image--report pairs). Scores are reported on a 0--100 scale as point estimates with 95\% bootstrap CIs based on 1,000 image--report pair resamples. The best and second-best results in each column are shown in \textbf{bold} and \underline{underlined}, respectively. Benjamini--Hochberg FDR-adjusted $P$ values compare \ours{} with the best-performing baseline in each column.}
    \label{tab:report_generation_mimic}
    \SmartXFitTable{\textwidth}{
\begin{tabular}{lccccccc}
        \toprule
        \textbf{Model} & \textbf{\makecell[c]{CheXbert\\micro-F1}} & \textbf{\makecell[c]{CheXbert\\macro-F1}} & \textbf{RadGraph F1} & \textbf{\makecell[c]{BERTScore\\F1}} & \textbf{GREEN} & \textbf{BLEU-4} & \textbf{ROUGE-L} \\
        \midrule
        Ark$^{+}$~\cite{ark_plus} & $\underline{54.15}_{\scriptstyle(53.01, 55.23)}$ & $\underline{40.40}_{\scriptstyle(39.02, 41.76)}$ & $23.55_{\scriptstyle(23.08, 24.06)}$ & $39.14_{\scriptstyle(38.69, 39.57)}$ & $29.79_{\scriptstyle(29.04, 30.56)}$ & $8.61_{\scriptstyle(8.27, 8.95)}$ & $23.95_{\scriptstyle(23.60, 24.34)}$ \\
        RAD-DINO~\cite{rad_dino} & $53.26_{\scriptstyle(52.24, 54.29)}$ & $39.39_{\scriptstyle(38.16, 40.84)}$ & $\underline{23.83}_{\scriptstyle(23.30, 24.34)}$ & $39.31_{\scriptstyle(38.88, 39.76)}$ & $30.07_{\scriptstyle(29.32, 30.80)}$ & $8.71_{\scriptstyle(8.32, 9.10)}$ & $24.02_{\scriptstyle(23.66, 24.43)}$ \\
        CheSS~\cite{chess} & $44.45_{\scriptstyle(43.30, 45.53)}$ & $30.41_{\scriptstyle(29.24, 31.61)}$ & $19.55_{\scriptstyle(19.10, 20.05)}$ & $36.27_{\scriptstyle(35.85, 36.69)}$ & $24.11_{\scriptstyle(23.37, 24.86)}$ & $6.71_{\scriptstyle(6.43, 6.99)}$ & $21.50_{\scriptstyle(21.18, 21.83)}$ \\
        BiomedCLIP~\cite{BiomedCLIP} & $48.02_{\scriptstyle(46.76, 49.11)}$ & $32.10_{\scriptstyle(30.96, 33.24)}$ & $21.43_{\scriptstyle(20.91, 21.93)}$ & $38.04_{\scriptstyle(37.58, 38.46)}$ & $26.84_{\scriptstyle(26.14, 27.57)}$ & $8.03_{\scriptstyle(7.67, 8.38)}$ & $23.06_{\scriptstyle(22.67, 23.44)}$ \\
        MaCo~\cite{maco} & $52.96_{\scriptstyle(51.87, 54.00)}$ & $38.49_{\scriptstyle(37.18, 40.04)}$ & $23.68_{\scriptstyle(23.19, 24.17)}$ & $\underline{39.44}_{\scriptstyle(38.98, 39.90)}$ & $\underline{30.21}_{\scriptstyle(29.43, 30.97)}$ & $\underline{9.03}_{\scriptstyle(8.66, 9.43)}$ & $\underline{24.08}_{\scriptstyle(23.75, 24.45)}$ \\
        CheXzero~\cite{CheXzero} & $45.67_{\scriptstyle(44.58, 46.81)}$ & $30.32_{\scriptstyle(29.21, 31.51)}$ & $20.77_{\scriptstyle(20.26, 21.23)}$ & $37.32_{\scriptstyle(36.88, 37.77)}$ & $25.90_{\scriptstyle(25.11, 26.63)}$ & $7.55_{\scriptstyle(7.22, 7.86)}$ & $22.58_{\scriptstyle(22.20, 22.95)}$ \\
        GLoRIA~\cite{GLoRIA} & $43.80_{\scriptstyle(42.67, 45.00)}$ & $30.49_{\scriptstyle(29.33, 31.78)}$ & $20.48_{\scriptstyle(19.93, 20.94)}$ & $37.19_{\scriptstyle(36.73, 37.61)}$ & $25.35_{\scriptstyle(24.59, 26.12)}$ & $6.68_{\scriptstyle(6.40, 6.96)}$ & $22.21_{\scriptstyle(21.85, 22.56)}$ \\
        \grayrow
        \ours{} & $\mathbf{54.89}_{\scriptstyle(53.86, 55.86)}$ & $\mathbf{41.41}_{\scriptstyle(39.93, 43.01)}$ & $\mathbf{24.83}_{\scriptstyle(24.33, 25.34)}$ & $\mathbf{40.83}_{\scriptstyle(40.40, 41.27)}$ & $\mathbf{31.98}_{\scriptstyle(31.24, 32.76)}$ & $\mathbf{9.47}_{\scriptstyle(9.08, 9.85)}$ & $\mathbf{25.27}_{\scriptstyle(24.85, 25.66)}$ \\
        \midrule
        $P$ value & $<0.01$ & $<0.01$ & $<0.01$ & $<0.01$ & $<0.01$ & $<0.01$ & $<0.01$ \\
        \bottomrule
\end{tabular}
    }
\end{table}
\endgroup

\begingroup
\begin{table}[!htbp]
    \centering
    \caption{Report generation on IU X-Ray ($n=993$ image--report pairs). Scores are reported on a 0--100 scale as point estimates with 95\% bootstrap CIs based on 1,000 image--report pair resamples. The best and second-best results in each column are shown in \textbf{bold} and \underline{underlined}, respectively. Benjamini--Hochberg FDR-adjusted $P$ values compare \ours{} with the best-performing baseline in each column.}
    \label{tab:report_generation_openi}
    \SmartXFitTable{\textwidth}{
\begin{tabular}{lccccccc}
        \toprule
        \textbf{Model} & \textbf{\makecell[c]{CheXbert\\micro-F1}} & \textbf{\makecell[c]{CheXbert\\macro-F1}} & \textbf{RadGraph F1} & \textbf{\makecell[c]{BERTScore\\F1}} & \textbf{GREEN} & \textbf{BLEU-4} & \textbf{ROUGE-L} \\
        \midrule
        Ark$^{+}$~\cite{ark_plus} & $\underline{45.57}_{\scriptstyle(42.51, 48.52)}$ & $18.56_{\scriptstyle(14.98, 21.69)}$ & $36.44_{\scriptstyle(35.07, 37.85)}$ & $51.08_{\scriptstyle(49.93, 52.28)}$ & $57.65_{\scriptstyle(55.85, 59.40)}$ & $21.27_{\scriptstyle(19.60, 22.86)}$ & $35.62_{\scriptstyle(34.32, 37.02)}$ \\
        RAD-DINO~\cite{rad_dino} & $40.87_{\scriptstyle(37.76, 44.12)}$ & $14.94_{\scriptstyle(11.62, 18.50)}$ & $36.76_{\scriptstyle(35.34, 38.09)}$ & $50.90_{\scriptstyle(49.79, 52.14)}$ & $56.26_{\scriptstyle(54.42, 58.03)}$ & $20.66_{\scriptstyle(19.07, 22.16)}$ & $35.63_{\scriptstyle(34.25, 37.08)}$ \\
        CheSS~\cite{chess} & $38.99_{\scriptstyle(35.43, 42.32)}$ & $9.89_{\scriptstyle(6.67, 13.14)}$ & $36.55_{\scriptstyle(35.27, 37.99)}$ & $50.88_{\scriptstyle(49.78, 52.04)}$ & $56.98_{\scriptstyle(55.07, 58.68)}$ & $20.28_{\scriptstyle(18.66, 21.81)}$ & $35.57_{\scriptstyle(34.39, 36.95)}$ \\
        BiomedCLIP~\cite{BiomedCLIP} & $40.38_{\scriptstyle(36.81, 43.69)}$ & $10.51_{\scriptstyle(6.88, 14.47)}$ & $\underline{37.28}_{\scriptstyle(35.78, 38.81)}$ & $\underline{51.67}_{\scriptstyle(50.56, 52.95)}$ & $\underline{57.76}_{\scriptstyle(55.78, 59.57)}$ & $21.30_{\scriptstyle(19.67, 22.85)}$ & $\underline{36.68}_{\scriptstyle(35.35, 38.14)}$ \\
        MaCo~\cite{maco} & $45.36_{\scriptstyle(42.45, 48.32)}$ & $\underline{21.32}_{\scriptstyle(17.56, 25.53)}$ & $36.61_{\scriptstyle(35.15, 37.87)}$ & $51.15_{\scriptstyle(49.99, 52.30)}$ & $57.21_{\scriptstyle(55.36, 58.89)}$ & $\underline{21.89}_{\scriptstyle(20.30, 23.46)}$ & $36.05_{\scriptstyle(34.75, 37.31)}$ \\
        CheXzero~\cite{CheXzero} & $42.26_{\scriptstyle(38.96, 45.34)}$ & $16.20_{\scriptstyle(12.61, 19.58)}$ & $36.91_{\scriptstyle(35.34, 38.39)}$ & $51.40_{\scriptstyle(50.25, 52.61)}$ & $57.73_{\scriptstyle(56.01, 59.50)}$ & $21.71_{\scriptstyle(20.05, 23.24)}$ & $35.92_{\scriptstyle(34.55, 37.24)}$ \\
        GLoRIA~\cite{GLoRIA} & $40.21_{\scriptstyle(36.59, 43.37)}$ & $10.92_{\scriptstyle(7.98, 14.33)}$ & $36.84_{\scriptstyle(35.32, 38.31)}$ & $50.72_{\scriptstyle(49.63, 51.89)}$ & $56.77_{\scriptstyle(54.92, 58.56)}$ & $20.59_{\scriptstyle(18.97, 22.19)}$ & $35.85_{\scriptstyle(34.45, 37.20)}$ \\
        \grayrow
        \ours{} & $\mathbf{51.22}_{\scriptstyle(48.18, 53.79)}$ & $\mathbf{29.30}_{\scriptstyle(25.13, 33.96)}$ & $\mathbf{37.99}_{\scriptstyle(36.40, 39.29)}$ & $\mathbf{52.58}_{\scriptstyle(51.47, 53.71)}$ & $\mathbf{58.20}_{\scriptstyle(56.44, 59.87)}$ & $\mathbf{22.50}_{\scriptstyle(20.81, 24.11)}$ & $\mathbf{36.95}_{\scriptstyle(35.44, 38.20)}$ \\
        \midrule
        $P$ value & $<0.01$ & $<0.01$ & $<0.01$ & $<0.01$ & $<0.01$ & $<0.01$ & $<0.01$ \\
        \bottomrule
\end{tabular}
    }
\end{table}
\endgroup

%% file: tables/MILDiseaseEndpoints.tex
\begingroup
\footnotesize
\captionsetup{justification=raggedright,singlelinecheck=false}
\setlength{\tabcolsep}{3.5pt}
\renewcommand{\arraystretch}{1.18}
\begin{table}[!htbp]
\centering
\caption{Region-specific abnormality lists for examination-level abnormality classification.}
\label{tab:mil_disease_endpoints}
\begin{tabular}{@{}>{\raggedright\arraybackslash}m{0.12\textwidth}>{\centering\arraybackslash}m{0.12\textwidth}>{\raggedright\arraybackslash}m{0.72\textwidth}@{}}
\toprule
\textbf{Region} & \textbf{\makecell[c]{Number of\\abnormalities}} & \multicolumn{1}{c}{\textbf{Abnormality list}} \\
\midrule
Chest & 18 & degenerative change; aortic arteriosclerosis; osteoporosis; scoliosis; fracture; osteoproliferation; pneumonia; fibrotic focus; cardiomegaly; pulmonary edema; pulmonary consolidation; atelectasis; pneumothorax; pleural thickening; pleural effusion; mediastinal widening; metallic foreign body; status post fixation \\
\addlinespace[0.4em]
Abdomen & 12 & degenerative change; aortic arteriosclerosis; osteoporosis; scoliosis; fracture; osteoproliferation; renal calculus; urinary tract calculus; intestinal obstruction; pelvic phlebolith; metallic foreign body; status post fixation \\
\addlinespace[0.4em]
Pelvis & 19 & degenerative change; osteoporosis; intervertebral disc disorder; intervertebral disc space narrowing; spondylolisthesis; scoliosis; fracture; arthritis; ankylosing spondylitis; osteoproliferation; joint dislocation; osteochondroma; osteoarthritis; sacralization; femoroacetabular impingement; urinary tract calculus; pelvic phlebolith; metallic foreign body; status post fixation \\
\addlinespace[0.4em]
Cervical spine & 12 & degenerative change; osteoporosis; intervertebral disc disorder; intervertebral disc space narrowing; spondylolisthesis; scoliosis; fracture; endplate inflammation; osteoproliferation; cervical instability; cervical kyphosis; status post fixation \\
\addlinespace[0.4em]
Lumbar spine & 17 & degenerative change; aortic arteriosclerosis; osteoporosis; intervertebral disc disorder; intervertebral disc space narrowing; spondylolisthesis; scoliosis; fracture; endplate inflammation; arthritis; ankylosing spondylitis; osteoproliferation; spondylolysis; spina bifida occulta; sacralization; metallic foreign body; status post fixation \\
\addlinespace[0.4em]
Wrist & 12 & degenerative change; osteoporosis; fracture; arthritis; osteoproliferation; joint dislocation; soft tissue injury; osteochondroma; accessory bone; ossification; metallic foreign body; status post fixation \\
\addlinespace[0.4em]
Hand & 9 & degenerative change; osteoporosis; fracture; arthritis; osteoproliferation; joint dislocation; soft tissue injury; metallic foreign body; status post fixation \\
\addlinespace[0.4em]
Knee & 12 & degenerative change; osteoporosis; fracture; arthritis; osteoproliferation; joint dislocation; soft tissue injury; osteochondroma; osteoarthritis; ossification; metallic foreign body; status post fixation \\
\addlinespace[0.4em]
Ankle & 14 & degenerative change; osteoporosis; fracture; arthritis; osteoproliferation; joint dislocation; soft tissue injury; osteochondroma; osteoarthritis; accessory bone; osteophyte; ossification; metallic foreign body; status post fixation \\
\addlinespace[0.4em]
Foot & 14 & degenerative change; osteoporosis; fracture; arthritis; osteoproliferation; joint dislocation; soft tissue injury; osteochondroma; accessory bone; hallux valgus; osteophyte; ossification; metallic foreign body; status post fixation \\
\bottomrule
\end{tabular}
\end{table}
\endgroup

%% file: tables/MIL_prospective.tex
\begingroup
\begin{table}[!htbp]
\subsubsection*{Prospective validation}
    \centering
    \captionsetup{font=small,skip=2pt}
    \caption{Examination-level abnormality classification on the Center-A prospective cohort. Metrics are macro-averaged across abnormalities within each anatomical region and reported as point estimates with 95\% CIs. The best and second-best results for each metric within each region are shown in \textbf{bold} and \underline{underlined}, respectively. The final row of each region reports FDR-adjusted $P$ values comparing \ours{} with the best-performing baseline for each metric. Within each anatomical region, $P$ values were adjusted across baselines separately for each metric using the Benjamini--Hochberg procedure. ``\textit{n.s.}'' indicates a numerical improvement that is not statistically significant; ``--'' indicates that \ours{} was not numerically better.}
    \label{tab:mil_center_a_prospective}
    \fontsize{6.2}{6.4}\selectfont
    \setlength{\tabcolsep}{1.8pt}
    \renewcommand{\arraystretch}{0.56}
    \begin{tabular}{@{}>{\raggedright\arraybackslash}p{2.20cm}>{\raggedright\arraybackslash}p{1.65cm}*{5}{>{\centering\arraybackslash}p{\dimexpr(\textwidth-3.85cm-12\tabcolsep)/5\relax}}@{}}
        \toprule
        \textbf{Region} & \textbf{Model} & \textbf{Mean AUROC} & \textbf{Mean AP} & \textbf{Mean F1} & \textbf{Mean MCC} & \textbf{Mean BACC} \\
        \midrule
\multirow[c]{9}{*}[-1.8ex]{\textbf{Chest}} & Ark$^{+}$ & \underline{0.949} (0.927, 0.967) & 0.442 (0.424, 0.613) & \underline{0.296} (0.267, 0.400) & \underline{0.332} (0.298, 0.435) & 0.807 (0.762, 0.873) \\
 & RAD-DINO & 0.911 (0.857, 0.945) & 0.419 (0.399, 0.589) & 0.244 (0.211, 0.343) & 0.265 (0.225, 0.366) & 0.751 (0.689, 0.826) \\
 & CheSS & 0.921 (0.875, 0.952) & 0.403 (0.366, 0.576) & 0.252 (0.232, 0.339) & 0.289 (0.257, 0.375) & 0.787 (0.728, 0.857) \\
 & BiomedCLIP & 0.905 (0.857, 0.940) & 0.375 (0.347, 0.551) & 0.273 (0.232, 0.372) & 0.294 (0.245, 0.391) & 0.745 (0.681, 0.819) \\
 & MaCo & 0.936 (0.889, 0.970) & \underline{0.504} (0.436, 0.662) & 0.292 (0.262, 0.405) & 0.326 (0.290, 0.433) & 0.802 (0.750, 0.878) \\
 & CheXzero & 0.919 (0.865, 0.953) & 0.436 (0.385, 0.587) & 0.284 (0.255, 0.387) & 0.322 (0.286, 0.416) & \textbf{0.817} (0.748, 0.873) \\
 & GLoRIA & 0.934 (0.891, 0.962) & 0.443 (0.388, 0.610) & 0.272 (0.255, 0.373) & 0.314 (0.288, 0.416) & 0.810 (0.760, 0.889) \\
 & \cellcolor[gray]{.95}\ours{} & \cellcolor[gray]{.95}\textbf{0.967} (0.942, 0.983) & \cellcolor[gray]{.95}\textbf{0.580} (0.548, 0.769) & \cellcolor[gray]{.95}\textbf{0.360} (0.323, 0.486) & \cellcolor[gray]{.95}\textbf{0.400} (0.355, 0.515) & \cellcolor[gray]{.95}\underline{0.816} (0.768, 0.880) \\
\cmidrule{2-7}
 & \textit{$P$ value} & $<0.01$ & $<0.01$ & $<0.01$ & $<0.01$ & -- \\
        \midrule
\multirow[c]{9}{*}[-1.8ex]{\textbf{Abdomen}} & Ark$^{+}$ & \underline{0.827} (0.783, 0.859) & \underline{0.450} (0.415, 0.552) & \textbf{0.381} (0.348, 0.439) & \underline{0.317} (0.278, 0.366) & \underline{0.727} (0.681, 0.757) \\
 & RAD-DINO & 0.761 (0.719, 0.789) & 0.353 (0.334, 0.422) & 0.326 (0.308, 0.369) & 0.238 (0.213, 0.272) & 0.698 (0.660, 0.719) \\
 & CheSS & 0.718 (0.668, 0.757) & 0.299 (0.285, 0.362) & 0.296 (0.277, 0.340) & 0.186 (0.158, 0.222) & 0.656 (0.606, 0.695) \\
 & BiomedCLIP & 0.747 (0.697, 0.779) & 0.397 (0.361, 0.482) & 0.306 (0.288, 0.347) & 0.201 (0.173, 0.235) & 0.671 (0.628, 0.693) \\
 & MaCo & 0.750 (0.699, 0.787) & 0.345 (0.324, 0.411) & 0.335 (0.310, 0.383) & 0.242 (0.210, 0.283) & 0.702 (0.657, 0.733) \\
 & CheXzero & 0.728 (0.668, 0.768) & 0.321 (0.302, 0.394) & 0.291 (0.271, 0.331) & 0.181 (0.152, 0.218) & 0.650 (0.599, 0.684) \\
 & GLoRIA & 0.749 (0.713, 0.778) & 0.337 (0.317, 0.407) & 0.319 (0.300, 0.363) & 0.218 (0.192, 0.254) & 0.678 (0.637, 0.701) \\
 & \cellcolor[gray]{.95}\ours{} & \cellcolor[gray]{.95}\textbf{0.871} (0.836, 0.894) & \cellcolor[gray]{.95}\textbf{0.502} (0.462, 0.612) & \cellcolor[gray]{.95}\underline{0.379} (0.354, 0.432) & \cellcolor[gray]{.95}\textbf{0.337} (0.305, 0.383) & \cellcolor[gray]{.95}\textbf{0.790} (0.750, 0.817) \\
\cmidrule{2-7}
 & \textit{$P$ value} & $<0.01$ & $<0.01$ & -- & $<0.01$ & $<0.01$ \\
        \midrule
\multirow[c]{9}{*}[-1.8ex]{\textbf{Pelvis}} & Ark$^{+}$ & 0.757 (0.687, 0.799) & 0.317 (0.280, 0.434) & 0.222 (0.204, 0.292) & 0.156 (0.128, 0.217) & 0.603 (0.555, 0.664) \\
 & RAD-DINO & 0.702 (0.623, 0.760) & 0.271 (0.244, 0.389) & 0.239 (0.202, 0.320) & 0.191 (0.132, 0.262) & 0.669 (0.590, 0.718) \\
 & CheSS & 0.626 (0.516, 0.682) & 0.198 (0.184, 0.292) & 0.184 (0.164, 0.238) & 0.078 (0.029, 0.128) & 0.585 (0.494, 0.630) \\
 & BiomedCLIP & \underline{0.791} (0.718, 0.831) & \underline{0.373} (0.324, 0.500) & \underline{0.272} (0.233, 0.353) & \underline{0.238} (0.182, 0.306) & \textbf{0.701} (0.625, 0.745) \\
 & MaCo & 0.593 (0.523, 0.671) & 0.234 (0.212, 0.341) & 0.183 (0.157, 0.251) & 0.107 (0.075, 0.166) & 0.552 (0.519, 0.607) \\
 & CheXzero & 0.630 (0.527, 0.697) & 0.222 (0.196, 0.323) & 0.209 (0.182, 0.271) & 0.124 (0.067, 0.179) & 0.621 (0.540, 0.671) \\
 & GLoRIA & 0.670 (0.592, 0.719) & 0.250 (0.228, 0.349) & 0.240 (0.210, 0.315) & 0.170 (0.117, 0.241) & 0.628 (0.551, 0.682) \\
 & \cellcolor[gray]{.95}\ours{} & \cellcolor[gray]{.95}\textbf{0.839} (0.786, 0.870) & \cellcolor[gray]{.95}\textbf{0.401} (0.372, 0.534) & \cellcolor[gray]{.95}\textbf{0.283} (0.247, 0.378) & \cellcolor[gray]{.95}\textbf{0.256} (0.208, 0.334) & \cellcolor[gray]{.95}\underline{0.694} (0.645, 0.747) \\
\cmidrule{2-7}
 & \textit{$P$ value} & $<0.01$ & $<0.01$ & $<0.01$ & $<0.01$ & -- \\
        \midrule
\multirow[c]{9}{*}[-1.8ex]{\textbf{Cervical spine}} & Ark$^{+}$ & 0.781 (0.741, 0.819) & 0.466 (0.403, 0.565) & 0.363 (0.336, 0.423) & 0.279 (0.243, 0.337) & 0.666 (0.622, 0.719) \\
 & RAD-DINO & \underline{0.789} (0.745, 0.819) & 0.473 (0.413, 0.578) & \underline{0.372} (0.352, 0.432) & \underline{0.297} (0.269, 0.340) & \textbf{0.740} (0.704, 0.771) \\
 & CheSS & 0.691 (0.629, 0.744) & 0.335 (0.296, 0.459) & 0.298 (0.278, 0.347) & 0.159 (0.126, 0.202) & 0.634 (0.581, 0.683) \\
 & BiomedCLIP & 0.752 (0.702, 0.791) & 0.487 (0.409, 0.589) & 0.359 (0.336, 0.419) & 0.256 (0.224, 0.307) & 0.683 (0.631, 0.731) \\
 & MaCo & 0.747 (0.694, 0.782) & \underline{0.494} (0.420, 0.565) & 0.341 (0.323, 0.395) & 0.236 (0.207, 0.281) & 0.682 (0.637, 0.716) \\
 & CheXzero & 0.719 (0.668, 0.751) & 0.405 (0.334, 0.501) & 0.309 (0.291, 0.361) & 0.173 (0.144, 0.214) & 0.634 (0.581, 0.674) \\
 & GLoRIA & 0.764 (0.711, 0.810) & 0.423 (0.393, 0.538) & 0.360 (0.341, 0.418) & 0.256 (0.225, 0.301) & 0.694 (0.649, 0.738) \\
 & \cellcolor[gray]{.95}\ours{} & \cellcolor[gray]{.95}\textbf{0.823} (0.784, 0.850) & \cellcolor[gray]{.95}\textbf{0.535} (0.480, 0.635) & \cellcolor[gray]{.95}\textbf{0.405} (0.389, 0.471) & \cellcolor[gray]{.95}\textbf{0.326} (0.303, 0.380) & \cellcolor[gray]{.95}\underline{0.724} (0.691, 0.766) \\
\cmidrule{2-7}
 & \textit{$P$ value} & $<0.01$ & $<0.01$ & $<0.01$ & $<0.01$ & -- \\
        \midrule
\multirow[c]{9}{*}[-1.8ex]{\textbf{Lumbar spine}} & Ark$^{+}$ & \underline{0.787} (0.759, 0.810) & \underline{0.420} (0.404, 0.472) & 0.370 (0.350, 0.400) & 0.293 (0.267, 0.323) & \underline{0.713} (0.688, 0.734) \\
 & RAD-DINO & 0.769 (0.746, 0.798) & 0.416 (0.394, 0.472) & \underline{0.396} (0.376, 0.431) & \underline{0.303} (0.278, 0.335) & 0.704 (0.678, 0.731) \\
 & CheSS & 0.701 (0.670, 0.740) & 0.351 (0.335, 0.403) & 0.340 (0.317, 0.373) & 0.212 (0.182, 0.244) & 0.642 (0.613, 0.675) \\
 & BiomedCLIP & 0.719 (0.693, 0.755) & 0.382 (0.368, 0.432) & 0.366 (0.348, 0.398) & 0.259 (0.237, 0.290) & 0.662 (0.644, 0.691) \\
 & MaCo & 0.691 (0.670, 0.732) & 0.376 (0.362, 0.428) & 0.354 (0.333, 0.387) & 0.231 (0.204, 0.265) & 0.630 (0.608, 0.667) \\
 & CheXzero & 0.688 (0.664, 0.725) & 0.348 (0.337, 0.398) & 0.352 (0.331, 0.384) & 0.223 (0.196, 0.253) & 0.643 (0.620, 0.674) \\
 & GLoRIA & 0.713 (0.689, 0.749) & 0.376 (0.359, 0.428) & 0.367 (0.344, 0.402) & 0.258 (0.231, 0.291) & 0.665 (0.645, 0.693) \\
 & \cellcolor[gray]{.95}\ours{} & \cellcolor[gray]{.95}\textbf{0.839} (0.818, 0.865) & \cellcolor[gray]{.95}\textbf{0.530} (0.505, 0.597) & \cellcolor[gray]{.95}\textbf{0.448} (0.427, 0.487) & \cellcolor[gray]{.95}\textbf{0.387} (0.362, 0.422) & \cellcolor[gray]{.95}\textbf{0.773} (0.753, 0.794) \\
\cmidrule{2-7}
 & \textit{$P$ value} & $<0.01$ & $<0.01$ & $<0.01$ & $<0.01$ & $<0.01$ \\
        \midrule
\multirow[c]{9}{*}[-1.8ex]{\textbf{Wrist}} & Ark$^{+}$ & 0.713 (0.669, 0.789) & 0.303 (0.283, 0.395) & 0.283 (0.260, 0.352) & 0.238 (0.208, 0.307) & 0.671 (0.630, 0.747) \\
 & RAD-DINO & 0.707 (0.650, 0.771) & 0.279 (0.261, 0.380) & 0.262 (0.240, 0.325) & 0.197 (0.166, 0.252) & 0.650 (0.585, 0.707) \\
 & CheSS & 0.586 (0.519, 0.650) & 0.221 (0.201, 0.292) & 0.182 (0.168, 0.227) & 0.090 (0.065, 0.132) & 0.548 (0.506, 0.599) \\
 & BiomedCLIP & \underline{0.755} (0.696, 0.825) & \underline{0.309} (0.288, 0.420) & \textbf{0.298} (0.267, 0.373) & \underline{0.257} (0.217, 0.336) & \underline{0.680} (0.631, 0.770) \\
 & MaCo & 0.625 (0.558, 0.741) & 0.259 (0.246, 0.344) & 0.240 (0.216, 0.300) & 0.173 (0.142, 0.229) & 0.617 (0.566, 0.681) \\
 & CheXzero & 0.632 (0.578, 0.724) & 0.255 (0.242, 0.335) & 0.237 (0.218, 0.295) & 0.163 (0.134, 0.217) & 0.603 (0.568, 0.670) \\
 & GLoRIA & 0.733 (0.668, 0.781) & 0.289 (0.272, 0.386) & 0.265 (0.241, 0.329) & 0.221 (0.189, 0.279) & \textbf{0.680} (0.631, 0.724) \\
 & \cellcolor[gray]{.95}\ours{} & \cellcolor[gray]{.95}\textbf{0.785} (0.735, 0.843) & \cellcolor[gray]{.95}\textbf{0.357} (0.331, 0.464) & \cellcolor[gray]{.95}\underline{0.293} (0.256, 0.370) & \cellcolor[gray]{.95}\textbf{0.260} (0.217, 0.335) & \cellcolor[gray]{.95}0.672 (0.632, 0.732) \\
\cmidrule{2-7}
 & \textit{$P$ value} & $<0.01$ & $<0.01$ & -- & $<0.01$ & -- \\
        \midrule
\multirow[c]{9}{*}[-1.8ex]{\textbf{Hand}} & Ark$^{+}$ & \underline{0.712} (0.605, 0.802) & \underline{0.396} (0.331, 0.536) & \underline{0.299} (0.266, 0.362) & \underline{0.237} (0.191, 0.295) & \underline{0.657} (0.601, 0.711) \\
 & RAD-DINO & 0.687 (0.574, 0.785) & 0.303 (0.277, 0.402) & 0.260 (0.234, 0.309) & 0.147 (0.100, 0.194) & 0.646 (0.578, 0.703) \\
 & CheSS & 0.450 (0.363, 0.541) & 0.169 (0.154, 0.223) & 0.152 (0.126, 0.187) & 0.011 (-0.039, 0.054) & 0.527 (0.481, 0.580) \\
 & BiomedCLIP & 0.707 (0.615, 0.785) & 0.313 (0.292, 0.399) & 0.287 (0.253, 0.349) & 0.215 (0.168, 0.277) & 0.638 (0.581, 0.713) \\
 & MaCo & 0.574 (0.505, 0.653) & 0.249 (0.224, 0.322) & 0.202 (0.175, 0.244) & 0.065 (0.017, 0.120) & 0.535 (0.449, 0.612) \\
 & CheXzero & 0.565 (0.479, 0.663) & 0.236 (0.220, 0.298) & 0.238 (0.211, 0.286) & 0.084 (0.036, 0.137) & 0.562 (0.482, 0.645) \\
 & GLoRIA & 0.592 (0.483, 0.703) & 0.230 (0.210, 0.309) & 0.194 (0.162, 0.233) & 0.083 (0.031, 0.136) & 0.562 (0.476, 0.638) \\
 & \cellcolor[gray]{.95}\ours{} & \cellcolor[gray]{.95}\textbf{0.821} (0.729, 0.906) & \cellcolor[gray]{.95}\textbf{0.490} (0.408, 0.650) & \cellcolor[gray]{.95}\textbf{0.386} (0.349, 0.464) & \cellcolor[gray]{.95}\textbf{0.372} (0.324, 0.450) & \cellcolor[gray]{.95}\textbf{0.775} (0.702, 0.844) \\
\cmidrule{2-7}
 & \textit{$P$ value} & $<0.01$ & $<0.01$ & $<0.01$ & $<0.01$ & $<0.01$ \\
        \midrule
\multirow[c]{9}{*}[-1.8ex]{\textbf{Knee}} & Ark$^{+}$ & \underline{0.749} (0.700, 0.843) & 0.335 (0.319, 0.453) & 0.238 (0.222, 0.301) & 0.226 (0.202, 0.291) & 0.676 (0.630, 0.745) \\
 & RAD-DINO & 0.705 (0.645, 0.804) & 0.315 (0.297, 0.420) & 0.251 (0.231, 0.317) & 0.221 (0.193, 0.278) & 0.687 (0.637, 0.736) \\
 & CheSS & 0.650 (0.591, 0.734) & 0.269 (0.238, 0.372) & 0.209 (0.195, 0.266) & 0.153 (0.131, 0.198) & 0.653 (0.617, 0.697) \\
 & BiomedCLIP & 0.727 (0.681, 0.818) & \underline{0.344} (0.322, 0.471) & \underline{0.251} (0.235, 0.312) & \underline{0.235} (0.210, 0.291) & \underline{0.705} (0.659, 0.750) \\
 & MaCo & 0.690 (0.624, 0.787) & 0.313 (0.296, 0.415) & 0.240 (0.224, 0.301) & 0.221 (0.195, 0.275) & 0.685 (0.632, 0.732) \\
 & CheXzero & 0.693 (0.635, 0.801) & 0.295 (0.273, 0.410) & 0.230 (0.210, 0.294) & 0.198 (0.168, 0.253) & 0.670 (0.618, 0.714) \\
 & GLoRIA & 0.693 (0.639, 0.787) & 0.304 (0.287, 0.408) & 0.238 (0.222, 0.303) & 0.201 (0.176, 0.253) & 0.678 (0.628, 0.720) \\
 & \cellcolor[gray]{.95}\ours{} & \cellcolor[gray]{.95}\textbf{0.786} (0.738, 0.889) & \cellcolor[gray]{.95}\textbf{0.404} (0.382, 0.539) & \cellcolor[gray]{.95}\textbf{0.303} (0.283, 0.381) & \cellcolor[gray]{.95}\textbf{0.295} (0.272, 0.364) & \cellcolor[gray]{.95}\textbf{0.747} (0.707, 0.798) \\
\cmidrule{2-7}
 & \textit{$P$ value} & $<0.01$ & $<0.01$ & $<0.01$ & $<0.01$ & $<0.01$ \\
        \midrule
\multirow[c]{9}{*}[-1.8ex]{\textbf{Ankle}} & Ark$^{+}$ & \underline{0.788} (0.764, 0.812) & \underline{0.429} (0.391, 0.490) & \underline{0.368} (0.334, 0.396) & \underline{0.301} (0.266, 0.334) & \underline{0.710} (0.682, 0.737) \\
 & RAD-DINO & 0.715 (0.679, 0.745) & 0.317 (0.296, 0.367) & 0.289 (0.256, 0.318) & 0.215 (0.177, 0.249) & 0.655 (0.622, 0.683) \\
 & CheSS & 0.607 (0.562, 0.651) & 0.238 (0.226, 0.273) & 0.240 (0.211, 0.266) & 0.124 (0.090, 0.157) & 0.582 (0.553, 0.612) \\
 & BiomedCLIP & 0.777 (0.750, 0.801) & 0.412 (0.374, 0.480) & 0.333 (0.304, 0.360) & 0.270 (0.235, 0.301) & 0.690 (0.662, 0.715) \\
 & MaCo & 0.730 (0.697, 0.762) & 0.335 (0.307, 0.401) & 0.295 (0.267, 0.320) & 0.208 (0.174, 0.241) & 0.656 (0.626, 0.690) \\
 & CheXzero & 0.678 (0.648, 0.710) & 0.301 (0.280, 0.345) & 0.259 (0.233, 0.284) & 0.157 (0.126, 0.189) & 0.609 (0.584, 0.636) \\
 & GLoRIA & 0.752 (0.719, 0.784) & 0.356 (0.332, 0.405) & 0.336 (0.307, 0.362) & 0.250 (0.213, 0.285) & 0.689 (0.656, 0.721) \\
 & \cellcolor[gray]{.95}\ours{} & \cellcolor[gray]{.95}\textbf{0.855} (0.835, 0.875) & \cellcolor[gray]{.95}\textbf{0.540} (0.500, 0.592) & \cellcolor[gray]{.95}\textbf{0.446} (0.412, 0.475) & \cellcolor[gray]{.95}\textbf{0.402} (0.367, 0.433) & \cellcolor[gray]{.95}\textbf{0.781} (0.762, 0.800) \\
\cmidrule{2-7}
 & \textit{$P$ value} & $<0.01$ & $<0.01$ & $<0.01$ & $<0.01$ & $<0.01$ \\
        \midrule
\multirow[c]{9}{*}[-1.8ex]{\textbf{Foot}} & Ark$^{+}$ & \underline{0.710} (0.651, 0.768) & 0.265 (0.248, 0.334) & \underline{0.214} (0.195, 0.242) & 0.149 (0.122, 0.180) & 0.624 (0.588, 0.659) \\
 & RAD-DINO & 0.663 (0.610, 0.710) & 0.212 (0.198, 0.259) & 0.197 (0.178, 0.223) & 0.121 (0.097, 0.148) & 0.610 (0.585, 0.637) \\
 & CheSS & 0.538 (0.469, 0.608) & 0.120 (0.113, 0.154) & 0.134 (0.113, 0.159) & 0.032 (-0.007, 0.068) & 0.546 (0.488, 0.600) \\
 & BiomedCLIP & 0.693 (0.637, 0.748) & \underline{0.319} (0.261, 0.398) & 0.204 (0.183, 0.235) & \underline{0.159} (0.128, 0.194) & \underline{0.648} (0.607, 0.695) \\
 & MaCo & 0.646 (0.594, 0.700) & 0.189 (0.174, 0.243) & 0.168 (0.150, 0.193) & 0.081 (0.054, 0.110) & 0.579 (0.547, 0.620) \\
 & CheXzero & 0.574 (0.510, 0.634) & 0.147 (0.135, 0.198) & 0.114 (0.090, 0.140) & 0.023 (-0.005, 0.052) & 0.513 (0.490, 0.537) \\
 & GLoRIA & 0.640 (0.577, 0.708) & 0.228 (0.199, 0.298) & 0.193 (0.174, 0.219) & 0.105 (0.078, 0.136) & 0.599 (0.556, 0.641) \\
 & \cellcolor[gray]{.95}\ours{} & \cellcolor[gray]{.95}\textbf{0.804} (0.757, 0.845) & \cellcolor[gray]{.95}\textbf{0.423} (0.389, 0.507) & \cellcolor[gray]{.95}\textbf{0.328} (0.291, 0.370) & \cellcolor[gray]{.95}\textbf{0.304} (0.261, 0.349) & \cellcolor[gray]{.95}\textbf{0.733} (0.694, 0.775) \\
\cmidrule{2-7}
 & \textit{$P$ value} & $<0.01$ & $<0.01$ & $<0.01$ & $<0.01$ & $<0.01$ \\
        \bottomrule
    \end{tabular}
\end{table}
\endgroup

\clearpage

\begingroup
\begin{table}[!htbp]
    \centering
    \captionsetup{font=small,skip=2pt}
    \caption{Examination-level abnormality classification on the Center-B prospective cohort. Metrics are macro-averaged across abnormalities within each anatomical region and reported as point estimates with 95\% CIs. The best and second-best results for each metric within each region are shown in \textbf{bold} and \underline{underlined}, respectively. The final row of each region reports FDR-adjusted $P$ values comparing \ours{} with the best-performing baseline for each metric. Within each anatomical region, $P$ values were adjusted across baselines separately for each metric using the Benjamini--Hochberg procedure. ``\textit{n.s.}'' indicates a numerical improvement that is not statistically significant; ``--'' indicates that \ours{} was not numerically better.}
    \label{tab:mil_center_b_prospective}
    \fontsize{6.2}{6.4}\selectfont
    \setlength{\tabcolsep}{1.8pt}
    \renewcommand{\arraystretch}{0.64}
    \begin{tabular}{@{}>{\raggedright\arraybackslash}p{2.20cm}>{\raggedright\arraybackslash}p{1.65cm}*{5}{>{\centering\arraybackslash}p{\dimexpr(\textwidth-3.85cm-12\tabcolsep)/5\relax}}@{}}
        \toprule
        \textbf{Region} & \textbf{Model} & \textbf{Mean AUROC} & \textbf{Mean AP} & \textbf{Mean F1} & \textbf{Mean MCC} & \textbf{Mean BACC} \\
        \midrule
\multirow[c]{9}{*}[-1.8ex]{\textbf{Chest}} & Ark$^{+}$ & \textbf{0.918} (0.825, 0.986) & \textbf{0.706} (0.561, 0.891) & \underline{0.360} (0.286, 0.586) & \textbf{0.377} (0.296, 0.601) & \textbf{0.823} (0.743, 0.934) \\
 & RAD-DINO & \underline{0.866} (0.745, 0.968) & 0.467 (0.374, 0.802) & 0.309 (0.227, 0.522) & 0.290 (0.194, 0.515) & 0.710 (0.629, 0.840) \\
 & CheSS & 0.733 (0.628, 0.932) & 0.406 (0.279, 0.760) & 0.299 (0.204, 0.499) & 0.295 (0.183, 0.501) & 0.732 (0.645, 0.859) \\
 & BiomedCLIP & 0.794 (0.648, 0.940) & 0.439 (0.359, 0.743) & \textbf{0.366} (0.222, 0.594) & \underline{0.354} (0.188, 0.577) & 0.712 (0.607, 0.837) \\
 & MaCo & 0.731 (0.586, 0.930) & 0.389 (0.315, 0.681) & 0.313 (0.200, 0.509) & 0.276 (0.106, 0.498) & 0.683 (0.522, 0.831) \\
 & CheXzero & 0.731 (0.611, 0.919) & 0.349 (0.265, 0.674) & 0.258 (0.170, 0.445) & 0.209 (0.086, 0.410) & 0.663 (0.529, 0.814) \\
 & GLoRIA & 0.755 (0.599, 0.961) & 0.462 (0.378, 0.758) & 0.264 (0.205, 0.452) & 0.255 (0.184, 0.441) & 0.714 (0.641, 0.832) \\
 & \cellcolor[gray]{.95}\ours{} & \cellcolor[gray]{.95}0.865 (0.744, 0.962) & \cellcolor[gray]{.95}\underline{0.542} (0.441, 0.796) & \cellcolor[gray]{.95}0.309 (0.236, 0.518) & \cellcolor[gray]{.95}0.325 (0.237, 0.521) & \cellcolor[gray]{.95}\underline{0.783} (0.695, 0.879) \\
\cmidrule{2-7}
 & \textit{$P$ value} & -- & -- & -- & -- & -- \\
        \midrule
\multirow[c]{9}{*}[-1.8ex]{\textbf{Abdomen}} & Ark$^{+}$ & \textbf{0.688} (0.601, 0.774) & 0.522 (0.450, 0.666) & \underline{0.518} (0.417, 0.604) & \textbf{0.263} (0.124, 0.410) & \textbf{0.647} (0.569, 0.729) \\
 & RAD-DINO & 0.644 (0.543, 0.738) & 0.510 (0.426, 0.662) & 0.515 (0.424, 0.593) & \underline{0.212} (0.089, 0.340) & \underline{0.611} (0.540, 0.683) \\
 & CheSS & 0.599 (0.516, 0.674) & 0.458 (0.403, 0.558) & 0.433 (0.340, 0.513) & 0.064 (-0.063, 0.188) & 0.538 (0.479, 0.595) \\
 & BiomedCLIP & \underline{0.680} (0.604, 0.750) & 0.519 (0.453, 0.645) & \textbf{0.524} (0.448, 0.588) & 0.176 (0.047, 0.280) & 0.577 (0.524, 0.626) \\
 & MaCo & 0.576 (0.495, 0.660) & 0.458 (0.398, 0.578) & 0.416 (0.342, 0.475) & 0.054 (-0.066, 0.154) & 0.525 (0.468, 0.573) \\
 & CheXzero & 0.612 (0.534, 0.692) & 0.473 (0.416, 0.585) & 0.504 (0.426, 0.577) & 0.187 (0.069, 0.295) & 0.591 (0.528, 0.657) \\
 & GLoRIA & 0.648 (0.547, 0.743) & \underline{0.577} (0.487, 0.691) & 0.482 (0.379, 0.561) & 0.128 (0.003, 0.260) & 0.576 (0.507, 0.644) \\
 & \cellcolor[gray]{.95}\ours{} & \cellcolor[gray]{.95}0.653 (0.549, 0.757) & \cellcolor[gray]{.95}\textbf{0.584} (0.483, 0.710) & \cellcolor[gray]{.95}0.459 (0.355, 0.540) & \cellcolor[gray]{.95}0.164 (0.023, 0.303) & \cellcolor[gray]{.95}0.590 (0.512, 0.669) \\
\cmidrule{2-7}
 & \textit{$P$ value} & -- & \textit{n.s.} & -- & -- & -- \\
        \midrule
\multirow[c]{9}{*}[-1.8ex]{\textbf{Pelvis}} & Ark$^{+}$ & 0.613 (0.514, 0.694) & 0.301 (0.248, 0.490) & 0.280 (0.206, 0.396) & 0.068 (-0.038, 0.192) & 0.542 (0.471, 0.632) \\
 & RAD-DINO & 0.593 (0.503, 0.731) & 0.295 (0.263, 0.488) & 0.270 (0.183, 0.394) & 0.097 (-0.012, 0.231) & 0.546 (0.474, 0.656) \\
 & CheSS & 0.563 (0.454, 0.667) & 0.238 (0.204, 0.409) & 0.314 (0.259, 0.418) & 0.129 (-0.003, 0.215) & 0.590 (0.505, 0.626) \\
 & BiomedCLIP & \underline{0.618} (0.529, 0.696) & \underline{0.309} (0.256, 0.482) & 0.235 (0.159, 0.330) & 0.068 (-0.058, 0.179) & 0.543 (0.448, 0.617) \\
 & MaCo & 0.533 (0.438, 0.655) & 0.278 (0.249, 0.435) & 0.273 (0.160, 0.407) & 0.045 (-0.103, 0.198) & 0.517 (0.438, 0.620) \\
 & CheXzero & 0.489 (0.396, 0.601) & 0.264 (0.239, 0.410) & 0.275 (0.201, 0.377) & 0.022 (-0.132, 0.153) & 0.508 (0.402, 0.603) \\
 & GLoRIA & 0.576 (0.457, 0.717) & 0.270 (0.234, 0.443) & \underline{0.325} (0.230, 0.448) & \underline{0.144} (-0.026, 0.290) & \underline{0.591} (0.482, 0.684) \\
 & \cellcolor[gray]{.95}\ours{} & \cellcolor[gray]{.95}\textbf{0.769} (0.666, 0.855) & \cellcolor[gray]{.95}\textbf{0.370} (0.315, 0.608) & \cellcolor[gray]{.95}\textbf{0.436} (0.327, 0.605) & \cellcolor[gray]{.95}\textbf{0.344} (0.227, 0.522) & \cellcolor[gray]{.95}\textbf{0.693} (0.627, 0.805) \\
\cmidrule{2-7}
 & \textit{$P$ value} & $<0.01$ & $<0.01$ & $<0.01$ & $<0.01$ & $<0.01$ \\
        \midrule
\multirow[c]{9}{*}[-1.8ex]{\textbf{Cervical spine}} & Ark$^{+}$ & 0.772 (0.675, 0.835) & \underline{0.672} (0.558, 0.772) & \underline{0.532} (0.436, 0.610) & \underline{0.365} (0.242, 0.458) & 0.702 (0.615, 0.755) \\
 & RAD-DINO & \underline{0.795} (0.722, 0.846) & 0.634 (0.549, 0.749) & 0.505 (0.429, 0.579) & 0.350 (0.249, 0.445) & \underline{0.736} (0.675, 0.782) \\
 & CheSS & 0.715 (0.627, 0.783) & 0.416 (0.374, 0.571) & 0.360 (0.287, 0.435) & 0.188 (0.084, 0.282) & 0.626 (0.555, 0.675) \\
 & BiomedCLIP & 0.767 (0.687, 0.825) & 0.593 (0.488, 0.720) & 0.489 (0.403, 0.576) & 0.326 (0.212, 0.432) & 0.710 (0.641, 0.763) \\
 & MaCo & 0.730 (0.636, 0.799) & 0.497 (0.407, 0.673) & 0.403 (0.319, 0.487) & 0.222 (0.108, 0.326) & 0.653 (0.576, 0.710) \\
 & CheXzero & 0.689 (0.600, 0.762) & 0.473 (0.399, 0.615) & 0.428 (0.329, 0.515) & 0.249 (0.120, 0.363) & 0.666 (0.583, 0.737) \\
 & GLoRIA & 0.747 (0.653, 0.807) & 0.593 (0.475, 0.712) & 0.451 (0.376, 0.518) & 0.242 (0.122, 0.336) & 0.675 (0.593, 0.723) \\
 & \cellcolor[gray]{.95}\ours{} & \cellcolor[gray]{.95}\textbf{0.821} (0.754, 0.868) & \cellcolor[gray]{.95}\textbf{0.721} (0.638, 0.800) & \cellcolor[gray]{.95}\textbf{0.571} (0.499, 0.652) & \cellcolor[gray]{.95}\textbf{0.435} (0.347, 0.522) & \cellcolor[gray]{.95}\textbf{0.764} (0.708, 0.807) \\
\cmidrule{2-7}
 & \textit{$P$ value} & $<0.01$ & $<0.01$ & $<0.01$ & $<0.01$ & $<0.01$ \\
        \midrule
\multirow[c]{9}{*}[-1.8ex]{\textbf{Lumbar spine}} & Ark$^{+}$ & 0.679 (0.615, 0.774) & 0.374 (0.347, 0.539) & \underline{0.338} (0.288, 0.465) & 0.228 (0.150, 0.360) & 0.635 (0.585, 0.729) \\
 & RAD-DINO & \underline{0.764} (0.709, 0.816) & 0.375 (0.362, 0.535) & 0.336 (0.294, 0.458) & \underline{0.259} (0.204, 0.377) & 0.685 (0.645, 0.754) \\
 & CheSS & 0.564 (0.485, 0.660) & 0.270 (0.255, 0.412) & 0.225 (0.184, 0.323) & 0.077 (0.000, 0.165) & 0.561 (0.488, 0.636) \\
 & BiomedCLIP & 0.671 (0.623, 0.762) & 0.314 (0.301, 0.491) & 0.305 (0.280, 0.404) & 0.207 (0.162, 0.293) & 0.656 (0.618, 0.718) \\
 & MaCo & 0.722 (0.656, 0.784) & \underline{0.382} (0.365, 0.542) & 0.318 (0.285, 0.425) & 0.223 (0.160, 0.317) & \underline{0.688} (0.623, 0.745) \\
 & CheXzero & 0.596 (0.537, 0.695) & 0.317 (0.293, 0.470) & 0.247 (0.214, 0.355) & 0.071 (0.011, 0.150) & 0.551 (0.511, 0.625) \\
 & GLoRIA & 0.689 (0.611, 0.754) & 0.371 (0.344, 0.530) & 0.301 (0.260, 0.411) & 0.183 (0.100, 0.269) & 0.666 (0.596, 0.707) \\
 & \cellcolor[gray]{.95}\ours{} & \cellcolor[gray]{.95}\textbf{0.817} (0.777, 0.879) & \cellcolor[gray]{.95}\textbf{0.519} (0.469, 0.689) & \cellcolor[gray]{.95}\textbf{0.389} (0.340, 0.525) & \cellcolor[gray]{.95}\textbf{0.304} (0.237, 0.448) & \cellcolor[gray]{.95}\textbf{0.688} (0.647, 0.784) \\
\cmidrule{2-7}
 & \textit{$P$ value} & $<0.01$ & $<0.01$ & $<0.01$ & $<0.01$ & $<0.01$ \\
        \midrule
\multirow[c]{9}{*}[-1.8ex]{\textbf{Wrist}} & Ark$^{+}$ & \underline{0.788} (0.698, 0.852) & \underline{0.482} (0.426, 0.714) & \underline{0.293} (0.243, 0.499) & \underline{0.213} (0.136, 0.386) & 0.624 (0.575, 0.699) \\
 & RAD-DINO & 0.745 (0.607, 0.833) & 0.397 (0.302, 0.741) & 0.281 (0.240, 0.453) & 0.173 (0.082, 0.311) & 0.604 (0.549, 0.661) \\
 & CheSS & 0.526 (0.405, 0.647) & 0.227 (0.209, 0.415) & 0.164 (0.130, 0.272) & -0.095 (-0.202, 0.089) & 0.452 (0.400, 0.533) \\
 & BiomedCLIP & 0.710 (0.589, 0.797) & 0.348 (0.305, 0.599) & 0.228 (0.198, 0.345) & 0.162 (0.093, 0.269) & \underline{0.641} (0.577, 0.689) \\
 & MaCo & 0.651 (0.494, 0.761) & 0.367 (0.277, 0.645) & 0.221 (0.135, 0.373) & 0.085 (-0.057, 0.227) & 0.553 (0.461, 0.623) \\
 & CheXzero & 0.656 (0.511, 0.752) & 0.279 (0.225, 0.531) & 0.166 (0.109, 0.271) & 0.104 (-0.029, 0.223) & 0.612 (0.504, 0.655) \\
 & GLoRIA & 0.593 (0.527, 0.771) & 0.366 (0.324, 0.637) & 0.207 (0.161, 0.369) & 0.094 (0.024, 0.270) & 0.522 (0.495, 0.624) \\
 & \cellcolor[gray]{.95}\ours{} & \cellcolor[gray]{.95}\textbf{0.812} (0.695, 0.910) & \cellcolor[gray]{.95}\textbf{0.653} (0.520, 0.829) & \cellcolor[gray]{.95}\textbf{0.362} (0.309, 0.574) & \cellcolor[gray]{.95}\textbf{0.309} (0.223, 0.510) & \cellcolor[gray]{.95}\textbf{0.703} (0.639, 0.782) \\
\cmidrule{2-7}
 & \textit{$P$ value} & $<0.01$ & $<0.01$ & $<0.01$ & $<0.01$ & $<0.01$ \\
        \midrule
\multirow[c]{9}{*}[-1.8ex]{\textbf{Hand}} & Ark$^{+}$ & 0.542 (0.445, 0.640) & \underline{0.442} (0.375, 0.574) & 0.526 (0.454, 0.588) & 0.052 (-0.046, 0.146) & 0.523 (0.475, 0.571) \\
 & RAD-DINO & 0.550 (0.462, 0.645) & 0.427 (0.356, 0.580) & 0.528 (0.457, 0.588) & 0.010 (-0.085, 0.096) & 0.502 (0.467, 0.532) \\
 & CheSS & 0.525 (0.434, 0.609) & 0.430 (0.386, 0.540) & 0.438 (0.357, 0.500) & -0.022 (-0.150, 0.101) & 0.484 (0.414, 0.549) \\
 & BiomedCLIP & \textbf{0.567} (0.467, 0.667) & \textbf{0.483} (0.412, 0.616) & \underline{0.545} (0.455, 0.630) & 0.043 (-0.072, 0.156) & 0.526 (0.465, 0.585) \\
 & MaCo & \underline{0.550} (0.462, 0.637) & 0.438 (0.358, 0.591) & 0.521 (0.454, 0.578) & 0.027 (-0.044, 0.089) & 0.512 (0.481, 0.538) \\
 & CheXzero & 0.534 (0.443, 0.625) & 0.423 (0.358, 0.559) & 0.452 (0.344, 0.544) & \underline{0.078} (-0.065, 0.220) & \textbf{0.544} (0.466, 0.620) \\
 & GLoRIA & 0.431 (0.345, 0.509) & 0.375 (0.318, 0.494) & 0.349 (0.231, 0.445) & -0.057 (-0.193, 0.076) & 0.463 (0.394, 0.529) \\
 & \cellcolor[gray]{.95}\ours{} & \cellcolor[gray]{.95}0.508 (0.415, 0.603) & \cellcolor[gray]{.95}0.432 (0.376, 0.536) & \cellcolor[gray]{.95}\textbf{0.546} (0.480, 0.605) & \cellcolor[gray]{.95}\textbf{0.116} (0.032, 0.197) & \cellcolor[gray]{.95}\underline{0.534} (0.509, 0.566) \\
\cmidrule{2-7}
 & \textit{$P$ value} & -- & -- & $0.0440$ & $<0.01$ & -- \\
        \midrule
\multirow[c]{9}{*}[-1.8ex]{\textbf{Knee}} & Ark$^{+}$ & \underline{0.777} (0.690, 0.832) & \underline{0.482} (0.450, 0.740) & 0.365 (0.310, 0.565) & 0.218 (0.099, 0.381) & 0.663 (0.573, 0.754) \\
 & RAD-DINO & 0.771 (0.636, 0.844) & 0.433 (0.401, 0.677) & \textbf{0.424} (0.393, 0.629) & \textbf{0.245} (0.149, 0.365) & \underline{0.680} (0.600, 0.740) \\
 & CheSS & 0.559 (0.423, 0.675) & 0.425 (0.374, 0.685) & 0.372 (0.347, 0.557) & -0.018 (-0.141, 0.077) & 0.506 (0.452, 0.529) \\
 & BiomedCLIP & 0.663 (0.589, 0.794) & 0.472 (0.421, 0.734) & 0.341 (0.292, 0.518) & 0.109 (-0.010, 0.277) & 0.581 (0.484, 0.704) \\
 & MaCo & 0.662 (0.526, 0.767) & 0.403 (0.347, 0.675) & 0.373 (0.325, 0.554) & 0.165 (0.015, 0.310) & 0.639 (0.517, 0.715) \\
 & CheXzero & 0.414 (0.345, 0.572) & 0.307 (0.285, 0.515) & 0.362 (0.324, 0.556) & 0.032 (-0.043, 0.093) & 0.547 (0.484, 0.582) \\
 & GLoRIA & 0.593 (0.492, 0.753) & 0.452 (0.379, 0.756) & 0.376 (0.343, 0.567) & 0.005 (-0.115, 0.167) & 0.493 (0.405, 0.618) \\
 & \cellcolor[gray]{.95}\ours{} & \cellcolor[gray]{.95}\textbf{0.794} (0.684, 0.861) & \cellcolor[gray]{.95}\textbf{0.545} (0.480, 0.800) & \cellcolor[gray]{.95}\underline{0.402} (0.363, 0.585) & \cellcolor[gray]{.95}\underline{0.239} (0.109, 0.367) & \cellcolor[gray]{.95}\textbf{0.680} (0.582, 0.743) \\
\cmidrule{2-7}
 & \textit{$P$ value} & $<0.01$ & $<0.01$ & -- & -- & $<0.01$ \\
        \midrule
\multirow[c]{9}{*}[-1.8ex]{\textbf{Ankle}} & Ark$^{+}$ & 0.745 (0.695, 0.876) & \underline{0.496} (0.461, 0.710) & \textbf{0.555} (0.462, 0.704) & \textbf{0.498} (0.414, 0.652) & \textbf{0.778} (0.727, 0.871) \\
 & RAD-DINO & 0.639 (0.562, 0.787) & 0.413 (0.356, 0.614) & 0.289 (0.192, 0.432) & 0.213 (0.098, 0.364) & 0.580 (0.517, 0.671) \\
 & CheSS & 0.572 (0.458, 0.772) & 0.307 (0.231, 0.549) & 0.284 (0.190, 0.417) & 0.135 (0.014, 0.286) & 0.575 (0.488, 0.689) \\
 & BiomedCLIP & \underline{0.797} (0.754, 0.876) & 0.483 (0.441, 0.698) & 0.457 (0.373, 0.596) & \underline{0.425} (0.339, 0.553) & 0.770 (0.713, 0.826) \\
 & MaCo & 0.660 (0.594, 0.782) & 0.437 (0.381, 0.621) & 0.325 (0.237, 0.454) & 0.181 (0.085, 0.319) & 0.587 (0.546, 0.678) \\
 & CheXzero & 0.701 (0.625, 0.809) & 0.420 (0.336, 0.615) & 0.300 (0.180, 0.473) & 0.219 (0.097, 0.411) & 0.609 (0.543, 0.720) \\
 & GLoRIA & 0.722 (0.657, 0.858) & 0.471 (0.393, 0.695) & 0.402 (0.284, 0.549) & 0.287 (0.149, 0.457) & 0.644 (0.557, 0.767) \\
 & \cellcolor[gray]{.95}\ours{} & \cellcolor[gray]{.95}\textbf{0.881} (0.843, 0.926) & \cellcolor[gray]{.95}\textbf{0.656} (0.611, 0.840) & \cellcolor[gray]{.95}\underline{0.459} (0.383, 0.575) & \cellcolor[gray]{.95}0.417 (0.343, 0.526) & \cellcolor[gray]{.95}\underline{0.775} (0.715, 0.828) \\
\cmidrule{2-7}
 & \textit{$P$ value} & $<0.01$ & $<0.01$ & -- & -- & -- \\
        \midrule
\multirow[c]{9}{*}[-1.8ex]{\textbf{Foot}} & Ark$^{+}$ & 0.561 (0.439, 0.677) & 0.225 (0.173, 0.423) & 0.183 (0.084, 0.308) & 0.127 (-0.012, 0.254) & 0.570 (0.486, 0.650) \\
 & RAD-DINO & 0.530 (0.430, 0.647) & 0.214 (0.163, 0.394) & 0.175 (0.114, 0.281) & 0.027 (-0.075, 0.151) & 0.514 (0.431, 0.617) \\
 & CheSS & 0.489 (0.353, 0.614) & 0.261 (0.163, 0.424) & 0.101 (0.067, 0.162) & -0.042 (-0.146, 0.049) & 0.478 (0.394, 0.538) \\
 & BiomedCLIP & \underline{0.683} (0.585, 0.751) & \textbf{0.336} (0.247, 0.500) & \underline{0.233} (0.167, 0.341) & \underline{0.182} (0.092, 0.297) & \underline{0.644} (0.561, 0.723) \\
 & MaCo & 0.479 (0.368, 0.587) & 0.169 (0.128, 0.303) & 0.152 (0.111, 0.245) & -0.013 (-0.106, 0.118) & 0.505 (0.433, 0.590) \\
 & CheXzero & 0.382 (0.309, 0.526) & 0.184 (0.138, 0.346) & 0.075 (0.053, 0.120) & -0.021 (-0.037, 0.000) & 0.492 (0.484, 0.500) \\
 & GLoRIA & 0.411 (0.314, 0.554) & 0.130 (0.126, 0.230) & 0.149 (0.105, 0.229) & 0.050 (-0.020, 0.129) & 0.539 (0.477, 0.598) \\
 & \cellcolor[gray]{.95}\ours{} & \cellcolor[gray]{.95}\textbf{0.768} (0.675, 0.854) & \cellcolor[gray]{.95}\underline{0.323} (0.266, 0.537) & \cellcolor[gray]{.95}\textbf{0.293} (0.209, 0.431) & \cellcolor[gray]{.95}\textbf{0.271} (0.167, 0.395) & \cellcolor[gray]{.95}\textbf{0.686} (0.609, 0.751) \\
\cmidrule{2-7}
 & \textit{$P$ value} & $<0.01$ & -- & $<0.01$ & $<0.01$ & $<0.01$ \\
        \bottomrule
    \end{tabular}
\end{table}
\endgroup

\clearpage

\begingroup
\begin{table}[!htbp]
    \centering
    \captionsetup{font=small,skip=2pt}
    \caption{Examination-level abnormality classification on the Center-D prospective cohort. Metrics are macro-averaged across abnormalities within each anatomical region and reported as point estimates with 95\% CIs. The best and second-best results for each metric within each region are shown in \textbf{bold} and \underline{underlined}, respectively. The final row of each region reports FDR-adjusted $P$ values comparing \ours{} with the best-performing baseline for each metric. Within each anatomical region, $P$ values were adjusted across baselines separately for each metric using the Benjamini--Hochberg procedure. ``\textit{n.s.}'' indicates a numerical improvement that is not statistically significant; ``--'' indicates that \ours{} was not numerically better.}
    \label{tab:mil_center_d_prospective}
    \fontsize{6.2}{6.4}\selectfont
    \setlength{\tabcolsep}{1.8pt}
    \renewcommand{\arraystretch}{0.64}
    \begin{tabular}{@{}>{\raggedright\arraybackslash}p{2.20cm}>{\raggedright\arraybackslash}p{1.65cm}*{5}{>{\centering\arraybackslash}p{\dimexpr(\textwidth-3.85cm-12\tabcolsep)/5\relax}}@{}}
        \toprule
        \textbf{Region} & \textbf{Model} & \textbf{Mean AUROC} & \textbf{Mean AP} & \textbf{Mean F1} & \textbf{Mean MCC} & \textbf{Mean BACC} \\
        \midrule
\multirow[c]{9}{*}[-1.8ex]{\textbf{Chest}} & Ark$^{+}$ & 0.838 (0.800, 0.866) & 0.628 (0.559, 0.733) & \underline{0.452} (0.378, 0.519) & \underline{0.313} (0.228, 0.377) & \underline{0.682} (0.646, 0.722) \\
 & RAD-DINO & 0.794 (0.749, 0.828) & 0.539 (0.492, 0.639) & 0.397 (0.362, 0.454) & 0.255 (0.211, 0.313) & 0.645 (0.617, 0.679) \\
 & CheSS & 0.739 (0.693, 0.780) & 0.465 (0.430, 0.569) & 0.352 (0.321, 0.403) & 0.162 (0.110, 0.216) & 0.602 (0.567, 0.634) \\
 & BiomedCLIP & 0.736 (0.666, 0.798) & 0.516 (0.472, 0.605) & 0.374 (0.335, 0.427) & 0.215 (0.168, 0.270) & 0.620 (0.590, 0.656) \\
 & MaCo & \underline{0.840} (0.802, 0.869) & \underline{0.629} (0.579, 0.728) & 0.432 (0.403, 0.488) & 0.286 (0.243, 0.339) & 0.674 (0.647, 0.704) \\
 & CheXzero & 0.757 (0.694, 0.801) & 0.508 (0.466, 0.604) & 0.411 (0.383, 0.465) & 0.241 (0.190, 0.295) & 0.637 (0.606, 0.670) \\
 & GLoRIA & 0.805 (0.759, 0.840) & 0.619 (0.556, 0.712) & 0.418 (0.385, 0.480) & 0.257 (0.209, 0.317) & 0.667 (0.638, 0.700) \\
 & \cellcolor[gray]{.95}\ours{} & \cellcolor[gray]{.95}\textbf{0.861} (0.829, 0.882) & \cellcolor[gray]{.95}\textbf{0.679} (0.628, 0.761) & \cellcolor[gray]{.95}\textbf{0.472} (0.397, 0.542) & \cellcolor[gray]{.95}\textbf{0.353} (0.276, 0.418) & \cellcolor[gray]{.95}\textbf{0.692} (0.660, 0.731) \\
\cmidrule{2-7}
 & \textit{$P$ value} & $<0.01$ & $<0.01$ & $<0.01$ & $<0.01$ & $<0.01$ \\
        \midrule
\multirow[c]{9}{*}[-1.8ex]{\textbf{Abdomen}} & Ark$^{+}$ & 0.760 (0.691, 0.824) & 0.448 (0.367, 0.604) & 0.296 (0.194, 0.416) & 0.254 (0.135, 0.358) & 0.687 (0.604, 0.754) \\
 & RAD-DINO & 0.776 (0.715, 0.847) & \underline{0.471} (0.399, 0.641) & 0.257 (0.222, 0.372) & 0.196 (0.146, 0.295) & 0.661 (0.603, 0.755) \\
 & CheSS & 0.662 (0.569, 0.782) & 0.303 (0.237, 0.470) & 0.316 (0.239, 0.438) & 0.242 (0.139, 0.343) & 0.669 (0.601, 0.741) \\
 & BiomedCLIP & 0.743 (0.659, 0.833) & 0.441 (0.353, 0.627) & 0.286 (0.222, 0.411) & 0.193 (0.094, 0.305) & 0.627 (0.550, 0.730) \\
 & MaCo & 0.751 (0.684, 0.850) & 0.376 (0.300, 0.562) & 0.317 (0.243, 0.442) & 0.247 (0.141, 0.370) & 0.684 (0.608, 0.788) \\
 & CheXzero & 0.727 (0.637, 0.805) & 0.322 (0.243, 0.466) & 0.255 (0.196, 0.363) & 0.187 (0.104, 0.284) & 0.666 (0.587, 0.736) \\
 & GLoRIA & \underline{0.791} (0.721, 0.843) & 0.448 (0.373, 0.595) & \textbf{0.334} (0.265, 0.448) & \underline{0.286} (0.192, 0.381) & \underline{0.738} (0.670, 0.801) \\
 & \cellcolor[gray]{.95}\ours{} & \cellcolor[gray]{.95}\textbf{0.847} (0.782, 0.889) & \cellcolor[gray]{.95}\textbf{0.533} (0.445, 0.691) & \cellcolor[gray]{.95}\underline{0.331} (0.281, 0.451) & \cellcolor[gray]{.95}\textbf{0.316} (0.250, 0.403) & \cellcolor[gray]{.95}\textbf{0.801} (0.736, 0.827) \\
\cmidrule{2-7}
 & \textit{$P$ value} & $<0.01$ & $<0.01$ & -- & $<0.01$ & $<0.01$ \\
        \midrule
\multirow[c]{9}{*}[-1.8ex]{\textbf{Pelvis}} & Ark$^{+}$ & 0.645 (0.575, 0.725) & 0.281 (0.268, 0.438) & \underline{0.230} (0.223, 0.338) & 0.166 (0.137, 0.248) & 0.636 (0.576, 0.687) \\
 & RAD-DINO & 0.633 (0.549, 0.704) & 0.234 (0.218, 0.372) & 0.175 (0.158, 0.263) & 0.097 (0.051, 0.175) & 0.565 (0.493, 0.633) \\
 & CheSS & 0.521 (0.411, 0.618) & 0.235 (0.189, 0.339) & 0.167 (0.161, 0.249) & 0.015 (-0.052, 0.099) & 0.517 (0.458, 0.580) \\
 & BiomedCLIP & \underline{0.707} (0.621, 0.775) & \underline{0.320} (0.295, 0.486) & 0.216 (0.212, 0.310) & \underline{0.173} (0.145, 0.247) & \underline{0.651} (0.583, 0.696) \\
 & MaCo & 0.601 (0.483, 0.712) & 0.285 (0.262, 0.439) & 0.170 (0.157, 0.255) & 0.100 (0.056, 0.172) & 0.577 (0.497, 0.626) \\
 & CheXzero & 0.549 (0.461, 0.641) & 0.210 (0.206, 0.334) & 0.160 (0.149, 0.242) & 0.062 (0.012, 0.138) & 0.546 (0.476, 0.600) \\
 & GLoRIA & 0.572 (0.486, 0.677) & 0.233 (0.218, 0.365) & 0.164 (0.148, 0.255) & 0.071 (0.025, 0.159) & 0.522 (0.452, 0.611) \\
 & \cellcolor[gray]{.95}\ours{} & \cellcolor[gray]{.95}\textbf{0.792} (0.718, 0.861) & \cellcolor[gray]{.95}\textbf{0.402} (0.377, 0.594) & \cellcolor[gray]{.95}\textbf{0.287} (0.252, 0.417) & \cellcolor[gray]{.95}\textbf{0.255} (0.210, 0.361) & \cellcolor[gray]{.95}\textbf{0.693} (0.643, 0.747) \\
\cmidrule{2-7}
 & \textit{$P$ value} & $<0.01$ & $<0.01$ & $<0.01$ & $<0.01$ & $<0.01$ \\
        \midrule
\multirow[c]{9}{*}[-1.8ex]{\textbf{Cervical spine}} & Ark$^{+}$ & 0.736 (0.633, 0.800) & 0.594 (0.530, 0.744) & 0.414 (0.384, 0.577) & 0.198 (0.140, 0.306) & 0.667 (0.596, 0.738) \\
 & RAD-DINO & \underline{0.793} (0.663, 0.831) & \textbf{0.681} (0.556, 0.794) & \underline{0.476} (0.446, 0.624) & \underline{0.268} (0.158, 0.372) & \underline{0.759} (0.629, 0.787) \\
 & CheSS & 0.595 (0.465, 0.668) & 0.528 (0.407, 0.670) & 0.297 (0.273, 0.420) & 0.043 (-0.023, 0.104) & 0.561 (0.478, 0.612) \\
 & BiomedCLIP & 0.755 (0.592, 0.836) & 0.593 (0.528, 0.788) & 0.428 (0.410, 0.570) & 0.222 (0.156, 0.318) & 0.689 (0.547, 0.760) \\
 & MaCo & 0.710 (0.605, 0.772) & 0.445 (0.427, 0.642) & 0.434 (0.408, 0.604) & 0.169 (0.104, 0.255) & 0.667 (0.595, 0.713) \\
 & CheXzero & 0.630 (0.536, 0.681) & 0.520 (0.445, 0.644) & 0.315 (0.296, 0.433) & 0.060 (-0.011, 0.123) & 0.579 (0.503, 0.615) \\
 & GLoRIA & 0.722 (0.636, 0.781) & 0.579 (0.511, 0.726) & 0.339 (0.311, 0.481) & 0.134 (0.079, 0.229) & 0.630 (0.562, 0.702) \\
 & \cellcolor[gray]{.95}\ours{} & \cellcolor[gray]{.95}\textbf{0.855} (0.757, 0.890) & \cellcolor[gray]{.95}\underline{0.675} (0.607, 0.834) & \cellcolor[gray]{.95}\textbf{0.501} (0.485, 0.679) & \cellcolor[gray]{.95}\textbf{0.345} (0.300, 0.464) & \cellcolor[gray]{.95}\textbf{0.794} (0.722, 0.822) \\
\cmidrule{2-7}
 & \textit{$P$ value} & $<0.01$ & -- & $<0.01$ & $<0.01$ & $<0.01$ \\
        \midrule
\multirow[c]{9}{*}[-1.8ex]{\textbf{Lumbar spine}} & Ark$^{+}$ & \underline{0.743} (0.704, 0.786) & \underline{0.500} (0.473, 0.595) & 0.444 (0.412, 0.507) & \underline{0.302} (0.266, 0.359) & \underline{0.688} (0.667, 0.724) \\
 & RAD-DINO & 0.732 (0.685, 0.769) & 0.487 (0.466, 0.572) & \underline{0.444} (0.405, 0.504) & 0.256 (0.199, 0.315) & 0.659 (0.613, 0.686) \\
 & CheSS & 0.564 (0.523, 0.605) & 0.372 (0.349, 0.443) & 0.311 (0.272, 0.363) & 0.061 (0.011, 0.119) & 0.529 (0.498, 0.564) \\
 & BiomedCLIP & 0.688 (0.637, 0.724) & 0.443 (0.428, 0.518) & 0.363 (0.324, 0.417) & 0.201 (0.154, 0.250) & 0.628 (0.593, 0.655) \\
 & MaCo & 0.703 (0.643, 0.741) & 0.470 (0.447, 0.546) & 0.371 (0.345, 0.421) & 0.172 (0.130, 0.226) & 0.591 (0.563, 0.625) \\
 & CheXzero & 0.655 (0.612, 0.698) & 0.418 (0.399, 0.496) & 0.372 (0.337, 0.426) & 0.154 (0.098, 0.213) & 0.578 (0.545, 0.618) \\
 & GLoRIA & 0.657 (0.595, 0.697) & 0.467 (0.437, 0.542) & 0.388 (0.361, 0.437) & 0.168 (0.110, 0.226) & 0.613 (0.558, 0.647) \\
 & \cellcolor[gray]{.95}\ours{} & \cellcolor[gray]{.95}\textbf{0.801} (0.754, 0.845) & \cellcolor[gray]{.95}\textbf{0.593} (0.561, 0.688) & \cellcolor[gray]{.95}\textbf{0.476} (0.440, 0.537) & \cellcolor[gray]{.95}\textbf{0.343} (0.295, 0.406) & \cellcolor[gray]{.95}\textbf{0.728} (0.690, 0.761) \\
\cmidrule{2-7}
 & \textit{$P$ value} & $<0.01$ & $<0.01$ & $<0.01$ & $<0.01$ & $<0.01$ \\
        \midrule
\multirow[c]{9}{*}[-1.8ex]{\textbf{Wrist}} & Ark$^{+}$ & \underline{0.725} (0.684, 0.805) & \underline{0.434} (0.412, 0.611) & \textbf{0.389} (0.356, 0.536) & \underline{0.303} (0.255, 0.431) & \underline{0.711} (0.663, 0.787) \\
 & RAD-DINO & 0.627 (0.569, 0.742) & 0.330 (0.308, 0.487) & 0.307 (0.273, 0.424) & 0.196 (0.141, 0.282) & 0.646 (0.603, 0.694) \\
 & CheSS & 0.621 (0.551, 0.673) & 0.246 (0.238, 0.360) & 0.185 (0.166, 0.257) & 0.070 (0.051, 0.103) & 0.533 (0.518, 0.550) \\
 & BiomedCLIP & 0.722 (0.669, 0.792) & 0.399 (0.372, 0.575) & 0.343 (0.303, 0.478) & 0.213 (0.159, 0.319) & 0.637 (0.588, 0.705) \\
 & MaCo & 0.566 (0.506, 0.680) & 0.319 (0.294, 0.462) & 0.242 (0.220, 0.335) & 0.055 (-0.012, 0.122) & 0.549 (0.476, 0.601) \\
 & CheXzero & 0.545 (0.462, 0.658) & 0.257 (0.245, 0.379) & 0.217 (0.177, 0.306) & 0.076 (0.016, 0.150) & 0.544 (0.486, 0.605) \\
 & GLoRIA & 0.681 (0.628, 0.757) & 0.326 (0.308, 0.470) & 0.281 (0.239, 0.395) & 0.193 (0.143, 0.279) & 0.618 (0.575, 0.667) \\
 & \cellcolor[gray]{.95}\ours{} & \cellcolor[gray]{.95}\textbf{0.852} (0.777, 0.908) & \cellcolor[gray]{.95}\textbf{0.592} (0.512, 0.720) & \cellcolor[gray]{.95}\underline{0.361} (0.330, 0.486) & \cellcolor[gray]{.95}\textbf{0.314} (0.274, 0.410) & \cellcolor[gray]{.95}\textbf{0.738} (0.690, 0.777) \\
\cmidrule{2-7}
 & \textit{$P$ value} & $<0.01$ & $<0.01$ & -- & $<0.01$ & $<0.01$ \\
        \midrule
\multirow[c]{9}{*}[-1.8ex]{\textbf{Hand}} & Ark$^{+}$ & \underline{0.666} (0.616, 0.794) & \underline{0.397} (0.336, 0.572) & \underline{0.333} (0.265, 0.446) & \underline{0.268} (0.191, 0.372) & \underline{0.664} (0.616, 0.723) \\
 & RAD-DINO & 0.586 (0.513, 0.685) & 0.277 (0.226, 0.408) & 0.196 (0.171, 0.260) & 0.050 (0.005, 0.102) & 0.520 (0.483, 0.565) \\
 & CheSS & 0.534 (0.456, 0.607) & 0.182 (0.159, 0.283) & 0.188 (0.166, 0.247) & 0.009 (-0.028, 0.042) & 0.514 (0.471, 0.552) \\
 & BiomedCLIP & 0.617 (0.566, 0.727) & 0.320 (0.269, 0.464) & 0.216 (0.134, 0.322) & 0.166 (0.084, 0.280) & 0.571 (0.528, 0.622) \\
 & MaCo & 0.494 (0.437, 0.592) & 0.192 (0.172, 0.304) & 0.181 (0.160, 0.237) & -0.009 (-0.051, 0.030) & 0.495 (0.473, 0.514) \\
 & CheXzero & 0.491 (0.412, 0.580) & 0.177 (0.159, 0.284) & 0.127 (0.103, 0.174) & -0.032 (-0.087, 0.023) & 0.457 (0.393, 0.535) \\
 & GLoRIA & 0.505 (0.427, 0.624) & 0.179 (0.165, 0.284) & 0.192 (0.166, 0.256) & 0.047 (0.006, 0.104) & 0.540 (0.500, 0.576) \\
 & \cellcolor[gray]{.95}\ours{} & \cellcolor[gray]{.95}\textbf{0.761} (0.693, 0.908) & \cellcolor[gray]{.95}\textbf{0.476} (0.434, 0.663) & \cellcolor[gray]{.95}\textbf{0.418} (0.345, 0.558) & \cellcolor[gray]{.95}\textbf{0.360} (0.277, 0.514) & \cellcolor[gray]{.95}\textbf{0.690} (0.637, 0.818) \\
\cmidrule{2-7}
 & \textit{$P$ value} & $<0.01$ & $<0.01$ & $<0.01$ & $<0.01$ & $<0.01$ \\
        \midrule
\multirow[c]{9}{*}[-1.8ex]{\textbf{Knee}} & Ark$^{+}$ & \underline{0.739} (0.641, 0.784) & \underline{0.359} (0.334, 0.495) & \underline{0.271} (0.237, 0.366) & \underline{0.157} (0.106, 0.234) & \underline{0.607} (0.564, 0.659) \\
 & RAD-DINO & 0.595 (0.516, 0.711) & 0.311 (0.291, 0.442) & 0.244 (0.212, 0.332) & 0.101 (0.034, 0.182) & 0.580 (0.520, 0.636) \\
 & CheSS & 0.620 (0.528, 0.690) & 0.283 (0.244, 0.423) & 0.218 (0.201, 0.291) & 0.023 (-0.014, 0.082) & 0.511 (0.494, 0.529) \\
 & BiomedCLIP & 0.634 (0.574, 0.692) & 0.290 (0.268, 0.424) & 0.252 (0.220, 0.344) & 0.121 (0.072, 0.202) & 0.559 (0.514, 0.617) \\
 & MaCo & 0.617 (0.554, 0.688) & 0.275 (0.263, 0.403) & 0.268 (0.235, 0.361) & 0.152 (0.099, 0.224) & 0.606 (0.553, 0.650) \\
 & CheXzero & 0.603 (0.520, 0.687) & 0.280 (0.258, 0.414) & 0.242 (0.212, 0.330) & 0.114 (0.066, 0.182) & 0.570 (0.524, 0.618) \\
 & GLoRIA & 0.631 (0.564, 0.708) & 0.313 (0.292, 0.436) & 0.265 (0.234, 0.357) & 0.155 (0.108, 0.239) & 0.605 (0.562, 0.658) \\
 & \cellcolor[gray]{.95}\ours{} & \cellcolor[gray]{.95}\textbf{0.781} (0.706, 0.814) & \cellcolor[gray]{.95}\textbf{0.472} (0.403, 0.581) & \cellcolor[gray]{.95}\textbf{0.311} (0.279, 0.418) & \cellcolor[gray]{.95}\textbf{0.217} (0.165, 0.315) & \cellcolor[gray]{.95}\textbf{0.643} (0.602, 0.703) \\
\cmidrule{2-7}
 & \textit{$P$ value} & $<0.01$ & $<0.01$ & $<0.01$ & $<0.01$ & $<0.01$ \\
        \midrule
\multirow[c]{9}{*}[-1.8ex]{\textbf{Ankle}} & Ark$^{+}$ & \underline{0.741} (0.687, 0.811) & \underline{0.495} (0.406, 0.628) & \underline{0.384} (0.309, 0.469) & \underline{0.307} (0.225, 0.404) & 0.670 (0.607, 0.747) \\
 & RAD-DINO & 0.691 (0.605, 0.779) & 0.354 (0.317, 0.467) & 0.271 (0.216, 0.339) & 0.218 (0.162, 0.280) & 0.623 (0.583, 0.662) \\
 & CheSS & 0.620 (0.560, 0.705) & 0.308 (0.279, 0.424) & 0.218 (0.177, 0.281) & 0.089 (0.037, 0.162) & 0.534 (0.489, 0.598) \\
 & BiomedCLIP & 0.739 (0.679, 0.805) & 0.433 (0.381, 0.550) & 0.282 (0.226, 0.358) & 0.234 (0.174, 0.310) & 0.673 (0.619, 0.734) \\
 & MaCo & 0.697 (0.631, 0.763) & 0.417 (0.374, 0.531) & 0.282 (0.222, 0.357) & 0.250 (0.191, 0.323) & \underline{0.674} (0.623, 0.725) \\
 & CheXzero & 0.705 (0.619, 0.789) & 0.375 (0.331, 0.510) & 0.233 (0.163, 0.308) & 0.184 (0.098, 0.276) & 0.617 (0.557, 0.681) \\
 & GLoRIA & 0.674 (0.591, 0.765) & 0.401 (0.335, 0.536) & 0.350 (0.283, 0.436) & 0.276 (0.197, 0.365) & 0.668 (0.606, 0.732) \\
 & \cellcolor[gray]{.95}\ours{} & \cellcolor[gray]{.95}\textbf{0.899} (0.865, 0.936) & \cellcolor[gray]{.95}\textbf{0.646} (0.596, 0.763) & \cellcolor[gray]{.95}\textbf{0.457} (0.384, 0.535) & \cellcolor[gray]{.95}\textbf{0.432} (0.361, 0.512) & \cellcolor[gray]{.95}\textbf{0.785} (0.739, 0.838) \\
\cmidrule{2-7}
 & \textit{$P$ value} & $<0.01$ & $<0.01$ & $<0.01$ & $<0.01$ & $<0.01$ \\
        \midrule
\multirow[c]{9}{*}[-1.8ex]{\textbf{Foot}} & Ark$^{+}$ & \underline{0.685} (0.595, 0.765) & \underline{0.325} (0.278, 0.466) & \underline{0.207} (0.161, 0.301) & \underline{0.135} (0.080, 0.225) & \underline{0.592} (0.545, 0.650) \\
 & RAD-DINO & 0.597 (0.537, 0.662) & 0.245 (0.195, 0.370) & 0.108 (0.077, 0.157) & 0.036 (-0.017, 0.090) & 0.543 (0.502, 0.575) \\
 & CheSS & 0.555 (0.478, 0.653) & 0.177 (0.158, 0.290) & 0.121 (0.081, 0.188) & 0.020 (-0.035, 0.086) & 0.504 (0.459, 0.554) \\
 & BiomedCLIP & 0.599 (0.462, 0.710) & 0.290 (0.252, 0.434) & 0.132 (0.098, 0.196) & 0.010 (-0.074, 0.086) & 0.507 (0.411, 0.592) \\
 & MaCo & 0.626 (0.520, 0.704) & 0.259 (0.214, 0.381) & 0.146 (0.125, 0.200) & 0.031 (0.007, 0.061) & 0.515 (0.503, 0.532) \\
 & CheXzero & 0.540 (0.475, 0.636) & 0.175 (0.158, 0.280) & 0.104 (0.079, 0.148) & 0.017 (-0.025, 0.054) & 0.503 (0.462, 0.544) \\
 & GLoRIA & 0.462 (0.409, 0.579) & 0.224 (0.184, 0.350) & 0.160 (0.124, 0.237) & 0.013 (-0.041, 0.084) & 0.474 (0.440, 0.563) \\
 & \cellcolor[gray]{.95}\ours{} & \cellcolor[gray]{.95}\textbf{0.865} (0.800, 0.909) & \cellcolor[gray]{.95}\textbf{0.558} (0.409, 0.702) & \cellcolor[gray]{.95}\textbf{0.322} (0.279, 0.426) & \cellcolor[gray]{.95}\textbf{0.310} (0.265, 0.400) & \cellcolor[gray]{.95}\textbf{0.760} (0.696, 0.817) \\
\cmidrule{2-7}
 & \textit{$P$ value} & $<0.01$ & $<0.01$ & $<0.01$ & $<0.01$ & $<0.01$ \\
        \bottomrule
    \end{tabular}
\end{table}
\endgroup

\clearpage

\begingroup
\begin{table}[!htbp]
    \centering
    \captionsetup{font=small,skip=2pt}
    \caption{Examination-level abnormality classification on the Center-E prospective cohort. Metrics are macro-averaged across abnormalities within each anatomical region and reported as point estimates with 95\% CIs. The best and second-best results for each metric within each region are shown in \textbf{bold} and \underline{underlined}, respectively. The final row of each region reports FDR-adjusted $P$ values comparing \ours{} with the best-performing baseline for each metric. Within each anatomical region, $P$ values were adjusted across baselines separately for each metric using the Benjamini--Hochberg procedure. ``\textit{n.s.}'' indicates a numerical improvement that is not statistically significant; ``--'' indicates that \ours{} was not numerically better.}
    \label{tab:mil_center_e_prospective}
    \fontsize{6.2}{6.4}\selectfont
    \setlength{\tabcolsep}{1.8pt}
    \renewcommand{\arraystretch}{0.64}
    \begin{tabular}{@{}>{\raggedright\arraybackslash}p{2.20cm}>{\raggedright\arraybackslash}p{1.65cm}*{5}{>{\centering\arraybackslash}p{\dimexpr(\textwidth-3.85cm-12\tabcolsep)/5\relax}}@{}}
        \toprule
        \textbf{Region} & \textbf{Model} & \textbf{Mean AUROC} & \textbf{Mean AP} & \textbf{Mean F1} & \textbf{Mean MCC} & \textbf{Mean BACC} \\
        \midrule
\multirow[c]{9}{*}[-1.8ex]{\textbf{Chest}} & Ark$^{+}$ & 0.861 (0.825, 0.898) & \underline{0.488} (0.443, 0.589) & \underline{0.284} (0.237, 0.334) & \underline{0.280} (0.226, 0.327) & \underline{0.712} (0.678, 0.744) \\
 & RAD-DINO & \underline{0.862} (0.833, 0.888) & 0.408 (0.381, 0.494) & 0.256 (0.230, 0.296) & 0.240 (0.212, 0.281) & 0.688 (0.667, 0.718) \\
 & CheSS & 0.798 (0.758, 0.832) & 0.325 (0.283, 0.408) & 0.209 (0.189, 0.240) & 0.175 (0.152, 0.209) & 0.651 (0.620, 0.683) \\
 & BiomedCLIP & 0.827 (0.794, 0.857) & 0.430 (0.372, 0.523) & 0.230 (0.202, 0.269) & 0.204 (0.167, 0.248) & 0.659 (0.621, 0.700) \\
 & MaCo & 0.854 (0.817, 0.890) & 0.440 (0.409, 0.530) & 0.260 (0.237, 0.298) & 0.235 (0.206, 0.277) & 0.683 (0.647, 0.726) \\
 & CheXzero & 0.791 (0.748, 0.828) & 0.327 (0.288, 0.412) & 0.227 (0.208, 0.260) & 0.193 (0.167, 0.228) & 0.660 (0.627, 0.694) \\
 & GLoRIA & 0.847 (0.816, 0.880) & 0.432 (0.396, 0.512) & 0.234 (0.210, 0.273) & 0.213 (0.183, 0.252) & 0.674 (0.641, 0.708) \\
 & \cellcolor[gray]{.95}\ours{} & \cellcolor[gray]{.95}\textbf{0.907} (0.888, 0.925) & \cellcolor[gray]{.95}\textbf{0.528} (0.486, 0.624) & \cellcolor[gray]{.95}\textbf{0.332} (0.275, 0.384) & \cellcolor[gray]{.95}\textbf{0.336} (0.271, 0.381) & \cellcolor[gray]{.95}\textbf{0.732} (0.703, 0.760) \\
\cmidrule{2-7}
 & \textit{$P$ value} & $<0.01$ & $<0.01$ & $<0.01$ & $<0.01$ & $<0.01$ \\
        \midrule
\multirow[c]{9}{*}[-1.8ex]{\textbf{Abdomen}} & Ark$^{+}$ & \underline{0.853} (0.811, 0.897) & \underline{0.437} (0.405, 0.543) & \underline{0.336} (0.307, 0.399) & \underline{0.326} (0.286, 0.387) & \underline{0.770} (0.718, 0.826) \\
 & RAD-DINO & 0.769 (0.716, 0.834) & 0.365 (0.331, 0.462) & 0.249 (0.224, 0.301) & 0.210 (0.182, 0.263) & 0.674 (0.626, 0.733) \\
 & CheSS & 0.722 (0.648, 0.791) & 0.238 (0.217, 0.318) & 0.241 (0.214, 0.289) & 0.189 (0.152, 0.235) & 0.652 (0.594, 0.711) \\
 & BiomedCLIP & 0.773 (0.717, 0.848) & 0.371 (0.346, 0.462) & 0.273 (0.247, 0.328) & 0.247 (0.218, 0.304) & 0.698 (0.662, 0.761) \\
 & MaCo & 0.727 (0.665, 0.801) & 0.305 (0.285, 0.385) & 0.283 (0.255, 0.336) & 0.251 (0.217, 0.299) & 0.705 (0.650, 0.760) \\
 & CheXzero & 0.741 (0.688, 0.805) & 0.241 (0.224, 0.318) & 0.268 (0.241, 0.320) & 0.227 (0.195, 0.281) & 0.668 (0.628, 0.728) \\
 & GLoRIA & 0.788 (0.743, 0.842) & 0.350 (0.328, 0.449) & 0.259 (0.235, 0.313) & 0.224 (0.195, 0.274) & 0.675 (0.639, 0.723) \\
 & \cellcolor[gray]{.95}\ours{} & \cellcolor[gray]{.95}\textbf{0.897} (0.864, 0.931) & \cellcolor[gray]{.95}\textbf{0.516} (0.487, 0.620) & \cellcolor[gray]{.95}\textbf{0.361} (0.332, 0.424) & \cellcolor[gray]{.95}\textbf{0.358} (0.321, 0.419) & \cellcolor[gray]{.95}\textbf{0.773} (0.716, 0.828) \\
\cmidrule{2-7}
 & \textit{$P$ value} & $<0.01$ & $<0.01$ & $<0.01$ & $<0.01$ & $<0.01$ \\
        \midrule
\multirow[c]{9}{*}[-1.8ex]{\textbf{Pelvis}} & Ark$^{+}$ & \underline{0.817} (0.749, 0.847) & \underline{0.379} (0.357, 0.533) & \underline{0.282} (0.263, 0.369) & \underline{0.248} (0.219, 0.310) & \underline{0.733} (0.682, 0.760) \\
 & RAD-DINO & 0.707 (0.640, 0.756) & 0.307 (0.277, 0.431) & 0.213 (0.195, 0.280) & 0.144 (0.094, 0.205) & 0.631 (0.554, 0.676) \\
 & CheSS & 0.620 (0.553, 0.660) & 0.179 (0.172, 0.261) & 0.184 (0.175, 0.242) & 0.070 (0.033, 0.106) & 0.564 (0.534, 0.581) \\
 & BiomedCLIP & 0.754 (0.687, 0.801) & 0.354 (0.316, 0.481) & 0.259 (0.242, 0.340) & 0.188 (0.143, 0.259) & 0.662 (0.594, 0.713) \\
 & MaCo & 0.686 (0.608, 0.760) & 0.313 (0.269, 0.438) & 0.207 (0.184, 0.274) & 0.141 (0.092, 0.203) & 0.618 (0.545, 0.677) \\
 & CheXzero & 0.646 (0.572, 0.712) & 0.261 (0.225, 0.385) & 0.184 (0.167, 0.243) & 0.097 (0.061, 0.149) & 0.572 (0.532, 0.614) \\
 & GLoRIA & 0.669 (0.600, 0.736) & 0.292 (0.251, 0.431) & 0.231 (0.216, 0.302) & 0.172 (0.136, 0.230) & 0.647 (0.600, 0.692) \\
 & \cellcolor[gray]{.95}\ours{} & \cellcolor[gray]{.95}\textbf{0.895} (0.854, 0.921) & \cellcolor[gray]{.95}\textbf{0.543} (0.494, 0.686) & \cellcolor[gray]{.95}\textbf{0.360} (0.347, 0.452) & \cellcolor[gray]{.95}\textbf{0.365} (0.335, 0.434) & \cellcolor[gray]{.95}\textbf{0.819} (0.764, 0.844) \\
\cmidrule{2-7}
 & \textit{$P$ value} & $<0.01$ & $<0.01$ & $<0.01$ & $<0.01$ & $<0.01$ \\
        \midrule
\multirow[c]{9}{*}[-1.8ex]{\textbf{Cervical spine}} & Ark$^{+}$ & 0.794 (0.754, 0.838) & 0.355 (0.324, 0.424) & \underline{0.291} (0.254, 0.330) & \underline{0.266} (0.223, 0.305) & 0.740 (0.702, 0.773) \\
 & RAD-DINO & \underline{0.806} (0.753, 0.854) & \underline{0.371} (0.313, 0.472) & 0.263 (0.235, 0.296) & 0.250 (0.212, 0.282) & \underline{0.750} (0.713, 0.785) \\
 & CheSS & 0.719 (0.659, 0.773) & 0.196 (0.180, 0.263) & 0.209 (0.182, 0.237) & 0.167 (0.121, 0.203) & 0.674 (0.618, 0.723) \\
 & BiomedCLIP & 0.775 (0.722, 0.821) & 0.309 (0.273, 0.381) & 0.270 (0.242, 0.304) & 0.247 (0.205, 0.284) & 0.724 (0.672, 0.770) \\
 & MaCo & 0.733 (0.675, 0.782) & 0.295 (0.263, 0.373) & 0.248 (0.218, 0.280) & 0.200 (0.156, 0.243) & 0.666 (0.609, 0.719) \\
 & CheXzero & 0.708 (0.647, 0.767) & 0.223 (0.189, 0.308) & 0.192 (0.168, 0.219) & 0.126 (0.088, 0.165) & 0.638 (0.588, 0.689) \\
 & GLoRIA & 0.747 (0.696, 0.799) & 0.284 (0.254, 0.363) & 0.223 (0.195, 0.254) & 0.173 (0.135, 0.209) & 0.661 (0.626, 0.697) \\
 & \cellcolor[gray]{.95}\ours{} & \cellcolor[gray]{.95}\textbf{0.843} (0.802, 0.878) & \cellcolor[gray]{.95}\textbf{0.486} (0.422, 0.578) & \cellcolor[gray]{.95}\textbf{0.299} (0.265, 0.334) & \cellcolor[gray]{.95}\textbf{0.291} (0.249, 0.326) & \cellcolor[gray]{.95}\textbf{0.758} (0.724, 0.789) \\
\cmidrule{2-7}
 & \textit{$P$ value} & $<0.01$ & $<0.01$ & $<0.01$ & $<0.01$ & $<0.01$ \\
        \midrule
\multirow[c]{9}{*}[-1.8ex]{\textbf{Lumbar spine}} & Ark$^{+}$ & 0.766 (0.715, 0.798) & \underline{0.328} (0.319, 0.406) & 0.263 (0.246, 0.311) & 0.202 (0.178, 0.245) & 0.655 (0.622, 0.685) \\
 & RAD-DINO & \underline{0.772} (0.731, 0.801) & 0.319 (0.310, 0.406) & \underline{0.285} (0.268, 0.332) & \underline{0.241} (0.219, 0.283) & \underline{0.702} (0.659, 0.728) \\
 & CheSS & 0.654 (0.586, 0.688) & 0.261 (0.241, 0.340) & 0.210 (0.187, 0.256) & 0.098 (0.059, 0.138) & 0.572 (0.527, 0.603) \\
 & BiomedCLIP & 0.716 (0.667, 0.745) & 0.277 (0.267, 0.346) & 0.260 (0.240, 0.309) & 0.198 (0.173, 0.239) & 0.670 (0.631, 0.694) \\
 & MaCo & 0.709 (0.658, 0.744) & 0.288 (0.272, 0.363) & 0.275 (0.254, 0.324) & 0.213 (0.184, 0.253) & 0.677 (0.631, 0.701) \\
 & CheXzero & 0.679 (0.612, 0.716) & 0.271 (0.257, 0.355) & 0.234 (0.218, 0.276) & 0.157 (0.133, 0.190) & 0.636 (0.593, 0.659) \\
 & GLoRIA & 0.720 (0.665, 0.747) & 0.277 (0.267, 0.352) & 0.232 (0.214, 0.272) & 0.154 (0.130, 0.189) & 0.630 (0.584, 0.648) \\
 & \cellcolor[gray]{.95}\ours{} & \cellcolor[gray]{.95}\textbf{0.861} (0.834, 0.886) & \cellcolor[gray]{.95}\textbf{0.446} (0.434, 0.544) & \cellcolor[gray]{.95}\textbf{0.333} (0.315, 0.388) & \cellcolor[gray]{.95}\textbf{0.322} (0.302, 0.368) & \cellcolor[gray]{.95}\textbf{0.772} (0.739, 0.791) \\
\cmidrule{2-7}
 & \textit{$P$ value} & $<0.01$ & $<0.01$ & $<0.01$ & $<0.01$ & $<0.01$ \\
        \midrule
\multirow[c]{9}{*}[-1.8ex]{\textbf{Wrist}} & Ark$^{+}$ & \underline{0.696} (0.657, 0.761) & \underline{0.392} (0.353, 0.480) & \underline{0.327} (0.292, 0.383) & \underline{0.227} (0.179, 0.291) & \underline{0.625} (0.575, 0.684) \\
 & RAD-DINO & 0.693 (0.647, 0.748) & 0.362 (0.330, 0.449) & 0.314 (0.284, 0.365) & 0.210 (0.170, 0.256) & 0.622 (0.591, 0.655) \\
 & CheSS & 0.615 (0.558, 0.672) & 0.276 (0.241, 0.352) & 0.213 (0.176, 0.259) & 0.088 (0.044, 0.135) & 0.552 (0.521, 0.585) \\
 & BiomedCLIP & 0.682 (0.630, 0.736) & 0.347 (0.320, 0.426) & 0.309 (0.270, 0.366) & 0.206 (0.157, 0.265) & 0.621 (0.573, 0.674) \\
 & MaCo & 0.664 (0.617, 0.722) & 0.301 (0.283, 0.381) & 0.268 (0.232, 0.318) & 0.166 (0.123, 0.219) & 0.600 (0.571, 0.637) \\
 & CheXzero & 0.581 (0.542, 0.664) & 0.241 (0.216, 0.318) & 0.236 (0.197, 0.285) & 0.099 (0.053, 0.160) & 0.533 (0.502, 0.601) \\
 & GLoRIA & 0.661 (0.610, 0.711) & 0.319 (0.293, 0.392) & 0.270 (0.229, 0.319) & 0.179 (0.139, 0.220) & 0.605 (0.577, 0.629) \\
 & \cellcolor[gray]{.95}\ours{} & \cellcolor[gray]{.95}\textbf{0.804} (0.769, 0.852) & \cellcolor[gray]{.95}\textbf{0.521} (0.475, 0.624) & \cellcolor[gray]{.95}\textbf{0.376} (0.346, 0.437) & \cellcolor[gray]{.95}\textbf{0.318} (0.282, 0.377) & \cellcolor[gray]{.95}\textbf{0.706} (0.677, 0.745) \\
\cmidrule{2-7}
 & \textit{$P$ value} & $<0.01$ & $<0.01$ & $<0.01$ & $<0.01$ & $<0.01$ \\
        \midrule
\multirow[c]{9}{*}[-1.8ex]{\textbf{Hand}} & Ark$^{+}$ & \underline{0.629} (0.561, 0.685) & \underline{0.217} (0.188, 0.321) & \underline{0.218} (0.183, 0.294) & \underline{0.115} (0.057, 0.180) & 0.562 (0.507, 0.622) \\
 & RAD-DINO & 0.571 (0.493, 0.642) & 0.192 (0.165, 0.286) & 0.193 (0.170, 0.261) & 0.063 (0.019, 0.117) & 0.537 (0.485, 0.592) \\
 & CheSS & 0.371 (0.317, 0.471) & 0.115 (0.106, 0.167) & 0.122 (0.107, 0.168) & -0.069 (-0.109, -0.035) & 0.457 (0.429, 0.477) \\
 & BiomedCLIP & 0.622 (0.566, 0.682) & 0.214 (0.185, 0.317) & 0.171 (0.129, 0.243) & 0.078 (0.025, 0.148) & 0.534 (0.496, 0.601) \\
 & MaCo & 0.600 (0.496, 0.669) & 0.160 (0.151, 0.237) & 0.189 (0.168, 0.253) & 0.085 (0.042, 0.139) & \underline{0.563} (0.503, 0.617) \\
 & CheXzero & 0.617 (0.515, 0.680) & 0.178 (0.156, 0.264) & 0.182 (0.161, 0.246) & 0.040 (-0.023, 0.091) & 0.562 (0.469, 0.615) \\
 & GLoRIA & 0.563 (0.476, 0.614) & 0.148 (0.138, 0.214) & 0.162 (0.140, 0.217) & 0.021 (-0.040, 0.075) & 0.535 (0.472, 0.571) \\
 & \cellcolor[gray]{.95}\ours{} & \cellcolor[gray]{.95}\textbf{0.765} (0.673, 0.824) & \cellcolor[gray]{.95}\textbf{0.370} (0.326, 0.513) & \cellcolor[gray]{.95}\textbf{0.301} (0.265, 0.398) & \cellcolor[gray]{.95}\textbf{0.233} (0.188, 0.313) & \cellcolor[gray]{.95}\textbf{0.653} (0.610, 0.704) \\
\cmidrule{2-7}
 & \textit{$P$ value} & $<0.01$ & $<0.01$ & $<0.01$ & $<0.01$ & $<0.01$ \\
        \midrule
\multirow[c]{9}{*}[-1.8ex]{\textbf{Knee}} & Ark$^{+}$ & \underline{0.789} (0.746, 0.827) & \underline{0.387} (0.363, 0.484) & 0.289 (0.260, 0.340) & 0.253 (0.216, 0.302) & \underline{0.707} (0.663, 0.735) \\
 & RAD-DINO & 0.690 (0.649, 0.758) & 0.300 (0.274, 0.393) & 0.246 (0.217, 0.290) & 0.203 (0.163, 0.253) & 0.658 (0.620, 0.699) \\
 & CheSS & 0.635 (0.591, 0.697) & 0.195 (0.182, 0.271) & 0.173 (0.153, 0.205) & 0.089 (0.052, 0.126) & 0.588 (0.554, 0.613) \\
 & BiomedCLIP & 0.764 (0.718, 0.802) & 0.381 (0.346, 0.477) & \underline{0.306} (0.282, 0.353) & \underline{0.260} (0.227, 0.308) & 0.701 (0.657, 0.733) \\
 & MaCo & 0.687 (0.641, 0.752) & 0.300 (0.284, 0.384) & 0.265 (0.237, 0.309) & 0.235 (0.202, 0.281) & 0.660 (0.625, 0.693) \\
 & CheXzero & 0.679 (0.638, 0.735) & 0.276 (0.244, 0.363) & 0.231 (0.196, 0.280) & 0.188 (0.145, 0.241) & 0.644 (0.607, 0.684) \\
 & GLoRIA & 0.709 (0.669, 0.748) & 0.298 (0.281, 0.373) & 0.252 (0.220, 0.299) & 0.197 (0.156, 0.246) & 0.654 (0.618, 0.693) \\
 & \cellcolor[gray]{.95}\ours{} & \cellcolor[gray]{.95}\textbf{0.876} (0.836, 0.903) & \cellcolor[gray]{.95}\textbf{0.555} (0.516, 0.658) & \cellcolor[gray]{.95}\textbf{0.345} (0.315, 0.400) & \cellcolor[gray]{.95}\textbf{0.326} (0.296, 0.380) & \cellcolor[gray]{.95}\textbf{0.739} (0.708, 0.771) \\
\cmidrule{2-7}
 & \textit{$P$ value} & $<0.01$ & $<0.01$ & $<0.01$ & $<0.01$ & $<0.01$ \\
        \midrule
\multirow[c]{9}{*}[-1.8ex]{\textbf{Ankle}} & Ark$^{+}$ & \underline{0.700} (0.626, 0.789) & \underline{0.290} (0.256, 0.421) & \underline{0.237} (0.189, 0.318) & \underline{0.179} (0.120, 0.270) & 0.616 (0.558, 0.694) \\
 & RAD-DINO & 0.601 (0.528, 0.666) & 0.220 (0.193, 0.338) & 0.200 (0.163, 0.262) & 0.140 (0.093, 0.202) & 0.612 (0.553, 0.651) \\
 & CheSS & 0.585 (0.516, 0.660) & 0.179 (0.150, 0.260) & 0.187 (0.144, 0.247) & 0.109 (0.046, 0.173) & 0.576 (0.497, 0.638) \\
 & BiomedCLIP & 0.633 (0.569, 0.708) & 0.250 (0.199, 0.382) & 0.204 (0.154, 0.284) & 0.118 (0.054, 0.202) & 0.568 (0.517, 0.639) \\
 & MaCo & 0.643 (0.576, 0.720) & 0.241 (0.201, 0.349) & 0.210 (0.173, 0.276) & 0.145 (0.095, 0.210) & 0.610 (0.547, 0.668) \\
 & CheXzero & 0.625 (0.553, 0.696) & 0.191 (0.165, 0.282) & 0.162 (0.106, 0.230) & 0.112 (0.048, 0.177) & 0.576 (0.531, 0.632) \\
 & GLoRIA & 0.632 (0.555, 0.698) & 0.224 (0.181, 0.330) & 0.213 (0.172, 0.282) & 0.155 (0.093, 0.223) & \underline{0.635} (0.566, 0.684) \\
 & \cellcolor[gray]{.95}\ours{} & \cellcolor[gray]{.95}\textbf{0.832} (0.788, 0.900) & \cellcolor[gray]{.95}\textbf{0.437} (0.401, 0.599) & \cellcolor[gray]{.95}\textbf{0.283} (0.242, 0.369) & \cellcolor[gray]{.95}\textbf{0.268} (0.224, 0.352) & \cellcolor[gray]{.95}\textbf{0.709} (0.672, 0.765) \\
\cmidrule{2-7}
 & \textit{$P$ value} & $<0.01$ & $<0.01$ & $<0.01$ & $<0.01$ & $<0.01$ \\
        \midrule
\multirow[c]{9}{*}[-1.8ex]{\textbf{Foot}} & Ark$^{+}$ & 0.699 (0.655, 0.732) & 0.257 (0.239, 0.334) & 0.222 (0.200, 0.259) & 0.165 (0.141, 0.198) & 0.616 (0.600, 0.637) \\
 & RAD-DINO & 0.687 (0.648, 0.725) & 0.247 (0.227, 0.332) & 0.210 (0.187, 0.247) & 0.148 (0.115, 0.183) & 0.634 (0.597, 0.659) \\
 & CheSS & 0.543 (0.491, 0.587) & 0.124 (0.116, 0.178) & 0.143 (0.120, 0.173) & 0.018 (-0.021, 0.055) & 0.526 (0.493, 0.556) \\
 & BiomedCLIP & \underline{0.737} (0.703, 0.778) & \underline{0.263} (0.246, 0.352) & \underline{0.239} (0.212, 0.278) & \underline{0.197} (0.163, 0.238) & \underline{0.667} (0.637, 0.697) \\
 & MaCo & 0.629 (0.574, 0.665) & 0.163 (0.150, 0.219) & 0.158 (0.139, 0.188) & 0.046 (0.019, 0.071) & 0.543 (0.513, 0.561) \\
 & CheXzero & 0.558 (0.514, 0.594) & 0.119 (0.114, 0.163) & 0.148 (0.132, 0.174) & 0.023 (-0.014, 0.055) & 0.517 (0.489, 0.539) \\
 & GLoRIA & 0.609 (0.566, 0.642) & 0.193 (0.172, 0.254) & 0.178 (0.157, 0.211) & 0.072 (0.035, 0.110) & 0.552 (0.527, 0.580) \\
 & \cellcolor[gray]{.95}\ours{} & \cellcolor[gray]{.95}\textbf{0.786} (0.757, 0.829) & \cellcolor[gray]{.95}\textbf{0.430} (0.401, 0.522) & \cellcolor[gray]{.95}\textbf{0.293} (0.261, 0.341) & \cellcolor[gray]{.95}\textbf{0.255} (0.222, 0.303) & \cellcolor[gray]{.95}\textbf{0.682} (0.653, 0.707) \\
\cmidrule{2-7}
 & \textit{$P$ value} & $<0.01$ & $<0.01$ & $<0.01$ & $<0.01$ & $<0.01$ \\
        \bottomrule
    \end{tabular}
\end{table}
\endgroup

\clearpage

\begingroup
\begin{table}[!htbp]
    \centering
    \captionsetup{font=small,skip=2pt}
    \caption{Examination-level abnormality classification on the Center-N prospective cohort. Metrics are macro-averaged across abnormalities within each anatomical region and reported as point estimates with 95\% CIs. The best and second-best results for each metric within each region are shown in \textbf{bold} and \underline{underlined}, respectively. The final row of each region reports FDR-adjusted $P$ values comparing \ours{} with the best-performing baseline for each metric. Within each anatomical region, $P$ values were adjusted across baselines separately for each metric using the Benjamini--Hochberg procedure. ``\textit{n.s.}'' indicates a numerical improvement that is not statistically significant; ``--'' indicates that \ours{} was not numerically better.}
    \label{tab:mil_center_n_prospective}
    \fontsize{6.2}{6.4}\selectfont
    \setlength{\tabcolsep}{1.8pt}
    \renewcommand{\arraystretch}{0.64}
    \begin{tabular}{@{}>{\raggedright\arraybackslash}p{2.20cm}>{\raggedright\arraybackslash}p{1.65cm}*{5}{>{\centering\arraybackslash}p{\dimexpr(\textwidth-3.85cm-12\tabcolsep)/5\relax}}@{}}
        \toprule
        \textbf{Region} & \textbf{Model} & \textbf{Mean AUROC} & \textbf{Mean AP} & \textbf{Mean F1} & \textbf{Mean MCC} & \textbf{Mean BACC} \\
        \midrule
\multirow[c]{9}{*}[-1.8ex]{\textbf{Chest}} & Ark$^{+}$ & 0.803 (0.773, 0.848) & 0.488 (0.460, 0.574) & 0.347 (0.306, 0.399) & 0.298 (0.254, 0.349) & 0.671 (0.649, 0.708) \\
 & RAD-DINO & 0.806 (0.773, 0.852) & 0.475 (0.444, 0.580) & 0.350 (0.306, 0.404) & 0.309 (0.258, 0.356) & 0.700 (0.671, 0.728) \\
 & CheSS & 0.833 (0.797, 0.864) & 0.462 (0.443, 0.552) & 0.326 (0.302, 0.357) & 0.281 (0.247, 0.316) & 0.712 (0.675, 0.736) \\
 & BiomedCLIP & 0.802 (0.769, 0.855) & 0.476 (0.446, 0.572) & 0.318 (0.283, 0.364) & 0.246 (0.206, 0.302) & 0.642 (0.611, 0.690) \\
 & MaCo & \textbf{0.888} (0.861, 0.914) & \underline{0.583} (0.544, 0.671) & \underline{0.353} (0.315, 0.396) & \underline{0.314} (0.272, 0.357) & \textbf{0.717} (0.690, 0.745) \\
 & CheXzero & 0.769 (0.734, 0.824) & 0.411 (0.374, 0.506) & 0.288 (0.264, 0.328) & 0.218 (0.188, 0.263) & 0.641 (0.611, 0.682) \\
 & GLoRIA & 0.855 (0.826, 0.887) & 0.521 (0.494, 0.606) & 0.346 (0.303, 0.395) & 0.304 (0.255, 0.350) & 0.700 (0.663, 0.731) \\
 & \cellcolor[gray]{.95}\ours{} & \cellcolor[gray]{.95}\underline{0.882} (0.855, 0.911) & \cellcolor[gray]{.95}\textbf{0.591} (0.553, 0.680) & \cellcolor[gray]{.95}\textbf{0.372} (0.326, 0.428) & \cellcolor[gray]{.95}\textbf{0.346} (0.295, 0.398) & \cellcolor[gray]{.95}\underline{0.713} (0.685, 0.741) \\
\cmidrule{2-7}
 & \textit{$P$ value} & -- & $<0.01$ & $<0.01$ & $<0.01$ & -- \\
        \midrule
\multirow[c]{9}{*}[-1.8ex]{\textbf{Abdomen}} & Ark$^{+}$ & 0.799 (0.715, 0.856) & 0.359 (0.289, 0.530) & \underline{0.272} (0.201, 0.359) & 0.225 (0.138, 0.308) & 0.692 (0.600, 0.755) \\
 & RAD-DINO & 0.794 (0.733, 0.843) & 0.322 (0.271, 0.471) & 0.260 (0.206, 0.336) & 0.234 (0.183, 0.295) & 0.720 (0.664, 0.764) \\
 & CheSS & 0.704 (0.609, 0.778) & 0.204 (0.171, 0.320) & 0.218 (0.159, 0.301) & 0.157 (0.076, 0.243) & 0.648 (0.555, 0.718) \\
 & BiomedCLIP & \underline{0.802} (0.723, 0.860) & \underline{0.378} (0.329, 0.513) & 0.251 (0.194, 0.332) & 0.222 (0.151, 0.300) & 0.717 (0.638, 0.773) \\
 & MaCo & 0.762 (0.662, 0.821) & 0.278 (0.233, 0.401) & 0.259 (0.206, 0.341) & \underline{0.245} (0.192, 0.314) & \underline{0.732} (0.675, 0.775) \\
 & CheXzero & 0.745 (0.669, 0.807) & 0.258 (0.213, 0.408) & 0.204 (0.156, 0.269) & 0.138 (0.076, 0.199) & 0.635 (0.553, 0.695) \\
 & GLoRIA & 0.778 (0.685, 0.834) & 0.344 (0.291, 0.484) & 0.263 (0.207, 0.335) & 0.236 (0.172, 0.302) & 0.718 (0.644, 0.768) \\
 & \cellcolor[gray]{.95}\ours{} & \cellcolor[gray]{.95}\textbf{0.873} (0.808, 0.915) & \cellcolor[gray]{.95}\textbf{0.566} (0.453, 0.682) & \cellcolor[gray]{.95}\textbf{0.332} (0.276, 0.424) & \cellcolor[gray]{.95}\textbf{0.308} (0.245, 0.386) & \cellcolor[gray]{.95}\textbf{0.745} (0.679, 0.795) \\
\cmidrule{2-7}
 & \textit{$P$ value} & $<0.01$ & $<0.01$ & $<0.01$ & $<0.01$ & $<0.01$ \\
        \midrule
\multirow[c]{9}{*}[-1.8ex]{\textbf{Pelvis}} & Ark$^{+}$ & \underline{0.670} (0.595, 0.748) & \underline{0.324} (0.284, 0.444) & \underline{0.267} (0.212, 0.319) & \underline{0.198} (0.133, 0.259) & \underline{0.621} (0.575, 0.671) \\
 & RAD-DINO & 0.592 (0.522, 0.663) & 0.287 (0.258, 0.399) & 0.225 (0.170, 0.276) & 0.140 (0.074, 0.207) & 0.580 (0.533, 0.633) \\
 & CheSS & 0.551 (0.491, 0.610) & 0.176 (0.162, 0.264) & 0.190 (0.161, 0.224) & 0.030 (-0.014, 0.079) & 0.516 (0.470, 0.563) \\
 & BiomedCLIP & 0.616 (0.552, 0.681) & 0.282 (0.257, 0.375) & 0.227 (0.163, 0.285) & 0.124 (0.044, 0.201) & 0.560 (0.508, 0.616) \\
 & MaCo & 0.579 (0.526, 0.638) & 0.234 (0.223, 0.312) & 0.162 (0.121, 0.202) & 0.075 (0.026, 0.119) & 0.541 (0.502, 0.577) \\
 & CheXzero & 0.523 (0.457, 0.589) & 0.180 (0.172, 0.255) & 0.159 (0.129, 0.190) & 0.004 (-0.038, 0.056) & 0.500 (0.457, 0.544) \\
 & GLoRIA & 0.588 (0.525, 0.658) & 0.220 (0.204, 0.318) & 0.188 (0.140, 0.237) & 0.080 (0.024, 0.130) & 0.533 (0.501, 0.566) \\
 & \cellcolor[gray]{.95}\ours{} & \cellcolor[gray]{.95}\textbf{0.767} (0.713, 0.825) & \cellcolor[gray]{.95}\textbf{0.452} (0.411, 0.564) & \cellcolor[gray]{.95}\textbf{0.312} (0.265, 0.366) & \cellcolor[gray]{.95}\textbf{0.249} (0.192, 0.313) & \cellcolor[gray]{.95}\textbf{0.655} (0.606, 0.711) \\
\cmidrule{2-7}
 & \textit{$P$ value} & $<0.01$ & $<0.01$ & $<0.01$ & $<0.01$ & $<0.01$ \\
        \midrule
\multirow[c]{9}{*}[-1.8ex]{\textbf{Cervical spine}} & Ark$^{+}$ & 0.790 (0.736, 0.849) & 0.347 (0.308, 0.458) & \underline{0.299} (0.242, 0.356) & \underline{0.259} (0.193, 0.326) & 0.705 (0.650, 0.767) \\
 & RAD-DINO & \underline{0.791} (0.723, 0.861) & \underline{0.411} (0.345, 0.526) & 0.272 (0.220, 0.320) & 0.246 (0.187, 0.295) & \underline{0.724} (0.673, 0.781) \\
 & CheSS & 0.702 (0.646, 0.760) & 0.217 (0.192, 0.321) & 0.201 (0.153, 0.246) & 0.151 (0.100, 0.195) & 0.637 (0.591, 0.678) \\
 & BiomedCLIP & 0.757 (0.687, 0.816) & 0.361 (0.317, 0.479) & 0.261 (0.215, 0.304) & 0.220 (0.170, 0.266) & 0.699 (0.647, 0.746) \\
 & MaCo & 0.695 (0.633, 0.755) & 0.284 (0.218, 0.403) & 0.228 (0.177, 0.277) & 0.173 (0.119, 0.232) & 0.644 (0.595, 0.700) \\
 & CheXzero & 0.677 (0.603, 0.750) & 0.233 (0.188, 0.353) & 0.209 (0.160, 0.262) & 0.129 (0.064, 0.191) & 0.620 (0.554, 0.687) \\
 & GLoRIA & 0.750 (0.682, 0.813) & 0.384 (0.316, 0.508) & 0.239 (0.196, 0.280) & 0.200 (0.151, 0.246) & 0.673 (0.631, 0.719) \\
 & \cellcolor[gray]{.95}\ours{} & \cellcolor[gray]{.95}\textbf{0.861} (0.820, 0.898) & \cellcolor[gray]{.95}\textbf{0.556} (0.486, 0.670) & \cellcolor[gray]{.95}\textbf{0.357} (0.293, 0.411) & \cellcolor[gray]{.95}\textbf{0.355} (0.289, 0.406) & \cellcolor[gray]{.95}\textbf{0.785} (0.733, 0.828) \\
\cmidrule{2-7}
 & \textit{$P$ value} & $<0.01$ & $<0.01$ & $<0.01$ & $<0.01$ & $<0.01$ \\
        \midrule
\multirow[c]{9}{*}[-1.8ex]{\textbf{Lumbar spine}} & Ark$^{+}$ & \underline{0.818} (0.783, 0.876) & \underline{0.456} (0.423, 0.585) & \underline{0.283} (0.249, 0.346) & \underline{0.273} (0.237, 0.333) & \underline{0.713} (0.683, 0.757) \\
 & RAD-DINO & 0.790 (0.742, 0.833) & 0.369 (0.341, 0.479) & 0.261 (0.220, 0.322) & 0.233 (0.187, 0.296) & 0.682 (0.642, 0.734) \\
 & CheSS & 0.569 (0.491, 0.633) & 0.149 (0.125, 0.228) & 0.132 (0.098, 0.173) & 0.054 (0.006, 0.104) & 0.552 (0.497, 0.596) \\
 & BiomedCLIP & 0.742 (0.679, 0.792) & 0.288 (0.238, 0.407) & 0.217 (0.175, 0.278) & 0.189 (0.139, 0.244) & 0.677 (0.624, 0.719) \\
 & MaCo & 0.745 (0.694, 0.794) & 0.304 (0.283, 0.416) & 0.234 (0.189, 0.293) & 0.193 (0.142, 0.259) & 0.628 (0.581, 0.686) \\
 & CheXzero & 0.648 (0.581, 0.716) & 0.217 (0.193, 0.303) & 0.190 (0.150, 0.247) & 0.122 (0.076, 0.182) & 0.586 (0.539, 0.651) \\
 & GLoRIA & 0.598 (0.537, 0.670) & 0.196 (0.177, 0.271) & 0.206 (0.154, 0.269) & 0.142 (0.082, 0.209) & 0.572 (0.526, 0.639) \\
 & \cellcolor[gray]{.95}\ours{} & \cellcolor[gray]{.95}\textbf{0.874} (0.830, 0.913) & \cellcolor[gray]{.95}\textbf{0.507} (0.455, 0.651) & \cellcolor[gray]{.95}\textbf{0.335} (0.293, 0.405) & \cellcolor[gray]{.95}\textbf{0.338} (0.292, 0.407) & \cellcolor[gray]{.95}\textbf{0.760} (0.720, 0.800) \\
\cmidrule{2-7}
 & \textit{$P$ value} & $<0.01$ & $<0.01$ & $<0.01$ & $<0.01$ & $<0.01$ \\
        \midrule
\multirow[c]{9}{*}[-1.8ex]{\textbf{Wrist}} & Ark$^{+}$ & 0.746 (0.665, 0.825) & \underline{0.413} (0.347, 0.541) & \underline{0.339} (0.250, 0.421) & \underline{0.285} (0.189, 0.377) & 0.641 (0.570, 0.711) \\
 & RAD-DINO & 0.735 (0.659, 0.805) & 0.341 (0.281, 0.480) & 0.298 (0.241, 0.366) & 0.227 (0.165, 0.294) & 0.652 (0.607, 0.694) \\
 & CheSS & 0.568 (0.474, 0.655) & 0.231 (0.144, 0.355) & 0.187 (0.124, 0.248) & 0.061 (-0.021, 0.137) & 0.529 (0.478, 0.576) \\
 & BiomedCLIP & \underline{0.771} (0.684, 0.848) & 0.382 (0.343, 0.514) & 0.337 (0.277, 0.416) & 0.283 (0.218, 0.366) & \underline{0.674} (0.614, 0.745) \\
 & MaCo & 0.725 (0.640, 0.808) & 0.363 (0.312, 0.477) & 0.237 (0.188, 0.295) & 0.172 (0.121, 0.233) & 0.618 (0.577, 0.667) \\
 & CheXzero & 0.569 (0.486, 0.661) & 0.232 (0.180, 0.321) & 0.205 (0.151, 0.270) & 0.103 (0.033, 0.186) & 0.546 (0.482, 0.618) \\
 & GLoRIA & 0.712 (0.633, 0.788) & 0.339 (0.284, 0.463) & 0.326 (0.264, 0.396) & 0.252 (0.173, 0.334) & 0.656 (0.590, 0.719) \\
 & \cellcolor[gray]{.95}\ours{} & \cellcolor[gray]{.95}\textbf{0.828} (0.757, 0.898) & \cellcolor[gray]{.95}\textbf{0.549} (0.486, 0.695) & \cellcolor[gray]{.95}\textbf{0.407} (0.356, 0.493) & \cellcolor[gray]{.95}\textbf{0.374} (0.316, 0.465) & \cellcolor[gray]{.95}\textbf{0.719} (0.672, 0.781) \\
\cmidrule{2-7}
 & \textit{$P$ value} & $<0.01$ & $<0.01$ & $<0.01$ & $<0.01$ & $<0.01$ \\
        \midrule
\multirow[c]{9}{*}[-1.8ex]{\textbf{Hand}} & Ark$^{+}$ & \underline{0.695} (0.628, 0.752) & 0.278 (0.256, 0.377) & 0.275 (0.232, 0.348) & 0.201 (0.157, 0.268) & 0.629 (0.588, 0.678) \\
 & RAD-DINO & 0.691 (0.635, 0.789) & 0.324 (0.297, 0.429) & 0.249 (0.207, 0.318) & 0.197 (0.156, 0.259) & 0.642 (0.592, 0.688) \\
 & CheSS & 0.588 (0.528, 0.650) & 0.177 (0.141, 0.265) & 0.150 (0.104, 0.212) & 0.046 (-0.009, 0.107) & 0.534 (0.504, 0.586) \\
 & BiomedCLIP & 0.658 (0.606, 0.763) & \underline{0.349} (0.316, 0.456) & \underline{0.307} (0.254, 0.402) & \underline{0.258} (0.200, 0.351) & \underline{0.643} (0.605, 0.705) \\
 & MaCo & 0.649 (0.593, 0.772) & 0.284 (0.243, 0.429) & 0.209 (0.166, 0.274) & 0.117 (0.070, 0.193) & 0.537 (0.509, 0.623) \\
 & CheXzero & 0.596 (0.532, 0.737) & 0.242 (0.202, 0.356) & 0.234 (0.178, 0.314) & 0.153 (0.093, 0.238) & 0.584 (0.537, 0.676) \\
 & GLoRIA & 0.568 (0.464, 0.617) & 0.239 (0.198, 0.320) & 0.221 (0.175, 0.292) & 0.071 (0.005, 0.145) & 0.506 (0.450, 0.553) \\
 & \cellcolor[gray]{.95}\ours{} & \cellcolor[gray]{.95}\textbf{0.846} (0.794, 0.883) & \cellcolor[gray]{.95}\textbf{0.445} (0.413, 0.590) & \cellcolor[gray]{.95}\textbf{0.327} (0.288, 0.408) & \cellcolor[gray]{.95}\textbf{0.313} (0.275, 0.390) & \cellcolor[gray]{.95}\textbf{0.706} (0.679, 0.756) \\
\cmidrule{2-7}
 & \textit{$P$ value} & $<0.01$ & $<0.01$ & $<0.01$ & $<0.01$ & $<0.01$ \\
        \midrule
\multirow[c]{9}{*}[-1.8ex]{\textbf{Knee}} & Ark$^{+}$ & \underline{0.822} (0.760, 0.882) & \underline{0.459} (0.414, 0.574) & \underline{0.381} (0.326, 0.429) & \underline{0.361} (0.304, 0.414) & \underline{0.738} (0.693, 0.784) \\
 & RAD-DINO & 0.753 (0.679, 0.819) & 0.359 (0.314, 0.468) & 0.343 (0.268, 0.401) & 0.296 (0.221, 0.363) & 0.714 (0.659, 0.767) \\
 & CheSS & 0.551 (0.454, 0.651) & 0.214 (0.147, 0.327) & 0.167 (0.128, 0.205) & 0.043 (0.019, 0.066) & 0.521 (0.507, 0.536) \\
 & BiomedCLIP & 0.757 (0.687, 0.815) & 0.386 (0.341, 0.484) & 0.322 (0.258, 0.383) & 0.253 (0.174, 0.327) & 0.679 (0.604, 0.751) \\
 & MaCo & 0.764 (0.681, 0.833) & 0.446 (0.375, 0.542) & 0.303 (0.230, 0.360) & 0.251 (0.171, 0.327) & 0.682 (0.611, 0.748) \\
 & CheXzero & 0.758 (0.676, 0.834) & 0.367 (0.311, 0.472) & 0.311 (0.244, 0.363) & 0.257 (0.186, 0.321) & 0.704 (0.638, 0.760) \\
 & GLoRIA & 0.770 (0.706, 0.839) & 0.389 (0.341, 0.514) & 0.354 (0.294, 0.407) & 0.290 (0.222, 0.357) & 0.676 (0.622, 0.736) \\
 & \cellcolor[gray]{.95}\ours{} & \cellcolor[gray]{.95}\textbf{0.861} (0.797, 0.927) & \cellcolor[gray]{.95}\textbf{0.598} (0.530, 0.723) & \cellcolor[gray]{.95}\textbf{0.420} (0.373, 0.472) & \cellcolor[gray]{.95}\textbf{0.383} (0.324, 0.441) & \cellcolor[gray]{.95}\textbf{0.741} (0.695, 0.783) \\
\cmidrule{2-7}
 & \textit{$P$ value} & $<0.01$ & $<0.01$ & $<0.01$ & $<0.01$ & $<0.01$ \\
        \midrule
\multirow[c]{9}{*}[-1.8ex]{\textbf{Ankle}} & Ark$^{+}$ & \underline{0.774} (0.703, 0.817) & \underline{0.368} (0.319, 0.473) & \underline{0.302} (0.257, 0.358) & \underline{0.258} (0.204, 0.315) & \underline{0.687} (0.639, 0.720) \\
 & RAD-DINO & 0.581 (0.517, 0.682) & 0.240 (0.209, 0.331) & 0.200 (0.155, 0.254) & 0.099 (0.031, 0.171) & 0.548 (0.510, 0.597) \\
 & CheSS & 0.529 (0.468, 0.615) & 0.179 (0.146, 0.284) & 0.175 (0.139, 0.223) & 0.033 (-0.019, 0.097) & 0.509 (0.462, 0.578) \\
 & BiomedCLIP & 0.666 (0.606, 0.711) & 0.283 (0.243, 0.376) & 0.227 (0.186, 0.278) & 0.150 (0.097, 0.201) & 0.614 (0.559, 0.656) \\
 & MaCo & 0.671 (0.617, 0.734) & 0.265 (0.235, 0.374) & 0.251 (0.192, 0.313) & 0.183 (0.116, 0.247) & 0.635 (0.585, 0.677) \\
 & CheXzero & 0.660 (0.569, 0.725) & 0.260 (0.231, 0.347) & 0.237 (0.181, 0.296) & 0.178 (0.117, 0.246) & 0.608 (0.562, 0.660) \\
 & GLoRIA & 0.657 (0.590, 0.713) & 0.298 (0.272, 0.387) & 0.276 (0.227, 0.333) & 0.194 (0.141, 0.252) & 0.623 (0.568, 0.666) \\
 & \cellcolor[gray]{.95}\ours{} & \cellcolor[gray]{.95}\textbf{0.841} (0.793, 0.896) & \cellcolor[gray]{.95}\textbf{0.508} (0.453, 0.633) & \cellcolor[gray]{.95}\textbf{0.368} (0.330, 0.432) & \cellcolor[gray]{.95}\textbf{0.352} (0.315, 0.418) & \cellcolor[gray]{.95}\textbf{0.732} (0.709, 0.779) \\
\cmidrule{2-7}
 & \textit{$P$ value} & $<0.01$ & $<0.01$ & $<0.01$ & $<0.01$ & $<0.01$ \\
        \midrule
\multirow[c]{9}{*}[-1.8ex]{\textbf{Foot}} & Ark$^{+}$ & 0.624 (0.561, 0.686) & \underline{0.231} (0.216, 0.315) & \underline{0.227} (0.199, 0.284) & \underline{0.157} (0.116, 0.217) & \underline{0.592} (0.540, 0.646) \\
 & RAD-DINO & 0.620 (0.568, 0.699) & 0.198 (0.188, 0.292) & 0.163 (0.133, 0.214) & 0.087 (0.054, 0.133) & 0.550 (0.522, 0.583) \\
 & CheSS & 0.522 (0.447, 0.599) & 0.110 (0.091, 0.205) & 0.115 (0.091, 0.153) & 0.015 (-0.032, 0.060) & 0.525 (0.475, 0.565) \\
 & BiomedCLIP & \underline{0.660} (0.613, 0.740) & 0.222 (0.208, 0.325) & 0.191 (0.161, 0.248) & 0.130 (0.082, 0.195) & 0.580 (0.540, 0.625) \\
 & MaCo & 0.559 (0.511, 0.641) & 0.150 (0.131, 0.225) & 0.136 (0.111, 0.179) & 0.018 (-0.022, 0.062) & 0.523 (0.494, 0.549) \\
 & CheXzero & 0.592 (0.532, 0.687) & 0.186 (0.166, 0.273) & 0.143 (0.120, 0.188) & 0.046 (0.023, 0.074) & 0.525 (0.503, 0.559) \\
 & GLoRIA & 0.576 (0.507, 0.660) & 0.175 (0.160, 0.256) & 0.150 (0.121, 0.197) & 0.066 (0.021, 0.123) & 0.550 (0.501, 0.603) \\
 & \cellcolor[gray]{.95}\ours{} & \cellcolor[gray]{.95}\textbf{0.782} (0.735, 0.832) & \cellcolor[gray]{.95}\textbf{0.306} (0.291, 0.433) & \cellcolor[gray]{.95}\textbf{0.258} (0.228, 0.325) & \cellcolor[gray]{.95}\textbf{0.206} (0.168, 0.274) & \cellcolor[gray]{.95}\textbf{0.637} (0.604, 0.682) \\
\cmidrule{2-7}
 & \textit{$P$ value} & $<0.01$ & $<0.01$ & $<0.01$ & $<0.01$ & $<0.01$ \\
        \bottomrule
    \end{tabular}
\end{table}
\endgroup

%% file: tables/Fig5RegionalGainIntervals.tex
\begin{table}[htbp]
\centering
\caption{Regional mean AUROC gains across external centers. AUROC values were averaged with equal weighting across evaluable external centers. For each anatomical region and study period, the baseline with the highest mean AUROC was selected. Gains are mean paired differences between SmartX and the selected baseline, expressed in percentage points (pp). The 95\% CIs were calculated using 1,000 paired bootstrap resamples of centers, with the selected baseline held fixed.}
\label{tab:fig5-regional-gain-ci}
\small
\setlength{\tabcolsep}{4pt}
\begin{tabular}{@{}llrrrrl@{}}
\toprule
Region & Period & Centers & SmartX AUROC (\%) & Baseline AUROC (\%) & Gain (pp) & 95\% CI (pp) \\
\midrule
Chest & Retrospective & 13 & 88.6 & 85.5 & +3.1 & [+1.7, +4.9] \\
Chest & Prospective & 4 & 87.9 & 85.5 & +2.4 & [-2.8, +6.5] \\
Abdomen & Retrospective & 14 & 88.1 & 79.8 & +8.3 & [+5.6, +11.1] \\
Abdomen & Prospective & 4 & 81.8 & 77.5 & +4.2 & [-0.8, +8.4] \\
Cervical spine & Retrospective & 14 & 78.6 & 72.6 & +6.0 & [+3.5, +8.3] \\
Cervical spine & Prospective & 4 & 84.5 & 79.6 & +4.9 & [+2.9, +6.6] \\
Lumbar spine & Retrospective & 13 & 82.5 & 73.4 & +9.1 & [+6.2, +12.1] \\
Lumbar spine & Prospective & 4 & 83.8 & 76.4 & +7.4 & [+6.1, +8.7] \\
Pelvis & Retrospective & 14 & 81.4 & 71.5 & +9.9 & [+8.3, +11.4] \\
Pelvis & Prospective & 4 & 80.6 & 68.6 & +12.0 & [+8.8, +15.2] \\
Knee & Retrospective & 14 & 82.9 & 71.7 & +11.2 & [+8.5, +13.9] \\
Knee & Prospective & 4 & 82.8 & 78.2 & +4.6 & [+2.3, +7.5] \\
Ankle & Retrospective & 13 & 82.8 & 71.4 & +11.4 & [+8.4, +14.6] \\
Ankle & Prospective & 4 & 86.4 & 74.0 & +12.4 & [+8.5, +15.1] \\
Foot & Retrospective & 13 & 80.8 & 67.1 & +13.8 & [+10.1, +17.2] \\
Foot & Prospective & 4 & 80.0 & 67.0 & +13.0 & [+6.7, +22.0] \\
Hand & Retrospective & 14 & 77.3 & 68.0 & +9.3 & [+4.5, +14.5] \\
Hand & Prospective & 4 & 72.0 & 63.3 & +8.7 & [+0.9, +14.4] \\
Wrist & Retrospective & 12 & 80.1 & 73.3 & +6.8 & [+2.8, +10.9] \\
Wrist & Prospective & 4 & 82.4 & 73.9 & +8.5 & [+4.5, +11.7] \\
\bottomrule
\end{tabular}
\end{table}

%% file: tables/ClinicalOperatingPoints.tex
\begingroup
\begin{table}[!htbp]
\subsection*{Disease-specific operating points}
\captionsetup{font=small}
\centering
\caption{\textbf{Disease-specific operating points in pooled external cohorts.} Thresholds were selected using Center-A validation data to target 98\% sensitivity for rule-out or 95\% specificity for rule-in and applied unchanged to external cohorts. For each disease, examinations from external centers were pooled separately for retrospective (R) and prospective (P) analyses. Counts are shown as total examinations, with reference-positive counts in parentheses. Coverage is the proportion of examinations selected for rule-out or prioritized review. False negatives (FN) are reference-positive examinations selected for rule-out; false positives (FP) are reference-negative examinations flagged for prioritized review. Negative predictive value (NPV), positive predictive value (PPV), retained sensitivity and positive capture are reported as percentages with 95\% Wilson confidence intervals (CIs), as is coverage. Enrichment was calculated as PPV minus disease prevalence in the corresponding pooled cohort, expressed in percentage points (pp).}
\label{tab:clinical-operating-points}
\vspace{1pt}
\textbf{a. Rule-out assessment}
\vspace{1pt}

{\fontsize{8.5}{10.2}\selectfont
\setlength{\tabcolsep}{3pt}
\renewcommand{\arraystretch}{1.15}
\begin{tabular*}{\textwidth}{@{\extracolsep{\fill}}lcccccccc@{}}
\toprule
Disease & Period & Threshold & \makecell[c]{Total examinations\\(reference-positive)} & \makecell[c]{Low-score\\examinations} & FN & \makecell[c]{Coverage\\(95\% CI)} & \makecell[c]{NPV\\(95\% CI)} & \makecell[c]{Retained\\sensitivity\\(95\% CI)} \\
\midrule
\makecell[cl]{Intestinal\\obstruction} & R & 0.0026 & 1,654 (272) & 468 & 0 & \makecell[c]{28.3\\(26.2--30.5)} & \makecell[c]{100.0\\(99.2--100.0)} & \makecell[c]{100.0\\(98.6--100.0)} \\
\makecell[cl]{Intestinal\\obstruction} & P & 0.0026 & 480 (23) & 131 & 0 & \makecell[c]{27.3\\(23.5--31.4)} & \makecell[c]{100.0\\(97.2--100.0)} & \makecell[c]{100.0\\(85.7--100.0)} \\
\addlinespace[0.3em]
Pleural effusion & R & 0.0070 & 1,453 (237) & 760 & 2 & \makecell[c]{52.3\\(49.7--54.9)} & \makecell[c]{99.7\\(99.0--99.9)} & \makecell[c]{99.2\\(97.0--99.8)} \\
Pleural effusion & P & 0.0070 & 476 (104) & 267 & 4 & \makecell[c]{56.1\\(51.6--60.5)} & \makecell[c]{98.5\\(96.2--99.4)} & \makecell[c]{96.2\\(90.5--98.5)} \\
\addlinespace[0.3em]
Knee osteoarthritis & R & 0.0089 & 1,720 (105) & 477 & 0 & \makecell[c]{27.7\\(25.7--29.9)} & \makecell[c]{100.0\\(99.2--100.0)} & \makecell[c]{100.0\\(96.5--100.0)} \\
Knee osteoarthritis & P & 0.0089 & 427 (11) & 185 & 0 & \makecell[c]{43.3\\(38.7--48.1)} & \makecell[c]{100.0\\(98.0--100.0)} & \makecell[c]{100.0\\(74.1--100.0)} \\
\addlinespace[0.3em]
Ankle osteophyte & R & 0.0062 & 1,452 (121) & 551 & 2 & \makecell[c]{37.9\\(35.5--40.5)} & \makecell[c]{99.6\\(98.7--99.9)} & \makecell[c]{98.3\\(94.2--99.5)} \\
Ankle osteophyte & P & 0.0062 & 370 (48) & 157 & 1 & \makecell[c]{42.4\\(37.5--47.5)} & \makecell[c]{99.4\\(96.5--99.9)} & \makecell[c]{97.9\\(89.1--99.6)} \\
\addlinespace[0.3em]
\makecell[cl]{Aortic\\arteriosclerosis} & R & 0.0933 & 1,453 (287) & 417 & 2 & \makecell[c]{28.7\\(26.4--31.1)} & \makecell[c]{99.5\\(98.3--99.9)} & \makecell[c]{99.3\\(97.5--99.8)} \\
\makecell[cl]{Aortic\\arteriosclerosis} & P & 0.0933 & 476 (126) & 138 & 1 & \makecell[c]{29.0\\(25.1--33.2)} & \makecell[c]{99.3\\(96.0--99.9)} & \makecell[c]{99.2\\(95.6--99.9)} \\
\addlinespace[0.3em]
\bottomrule
\end{tabular*}}
\vspace{1pt}
\par\vspace{3pt}
\textbf{b. Rule-in assessment}
\vspace{1pt}

{\fontsize{8.5}{10.2}\selectfont
\setlength{\tabcolsep}{3pt}
\renewcommand{\arraystretch}{1.15}
\begin{tabular*}{\textwidth}{@{\extracolsep{\fill}}lccccccccc@{}}
\toprule
Disease & Period & Threshold & \makecell[c]{Total examinations\\(reference-positive)} & \makecell[c]{Flagged\\examinations} & FP & \makecell[c]{Coverage\\(95\% CI)} & \makecell[c]{PPV\\(95\% CI)} & \makecell[c]{Positive\\capture\\(95\% CI)} & \makecell[c]{Enrichment\\(pp)} \\
\midrule
Renal calculus & R & 0.6482 & 1,654 (658) & 435 & 42 & \makecell[c]{26.3\\(24.2--28.5)} & \makecell[c]{90.3\\(87.2--92.8)} & \makecell[c]{59.7\\(55.9--63.4)} & +50.6 \\
Renal calculus & P & 0.6482 & 480 (144) & 93 & 18 & \makecell[c]{19.4\\(16.1--23.1)} & \makecell[c]{80.6\\(71.5--87.4)} & \makecell[c]{52.1\\(44.0--60.1)} & +50.6 \\
\addlinespace[0.3em]
\makecell[cl]{Cervical degenerative\\change} & R & 0.7849 & 1,734 (1,042) & 830 & 188 & \makecell[c]{47.9\\(45.5--50.2)} & \makecell[c]{77.3\\(74.4--80.1)} & \makecell[c]{61.6\\(58.6--64.5)} & +17.3 \\
\makecell[cl]{Cervical degenerative\\change} & P & 0.7849 & 499 (280) & 213 & 15 & \makecell[c]{42.7\\(38.4--47.1)} & \makecell[c]{93.0\\(88.7--95.7)} & \makecell[c]{70.7\\(65.1--75.7)} & +36.8 \\
\addlinespace[0.3em]
Wrist fracture & R & 0.8867 & 1,359 (801) & 515 & 25 & \makecell[c]{37.9\\(35.4--40.5)} & \makecell[c]{95.1\\(92.9--96.7)} & \makecell[c]{61.2\\(57.8--64.5)} & +36.2 \\
Wrist fracture & P & 0.8867 & 429 (195) & 130 & 5 & \makecell[c]{30.3\\(26.1--34.8)} & \makecell[c]{96.2\\(91.3--98.3)} & \makecell[c]{64.1\\(57.2--70.5)} & +50.7 \\
\addlinespace[0.3em]
Ankle fracture & R & 0.6047 & 1,452 (614) & 496 & 81 & \makecell[c]{34.2\\(31.8--36.6)} & \makecell[c]{83.7\\(80.2--86.7)} & \makecell[c]{67.6\\(63.8--71.2)} & +41.4 \\
Ankle fracture & P & 0.6047 & 370 (102) & 86 & 11 & \makecell[c]{23.2\\(19.2--27.8)} & \makecell[c]{87.2\\(78.5--92.7)} & \makecell[c]{73.5\\(64.2--81.1)} & +59.6 \\
\addlinespace[0.3em]
\makecell[cl]{Lumbar degenerative\\change} & R & 0.8660 & 1,857 (1,255) & 931 & 83 & \makecell[c]{50.1\\(47.9--52.4)} & \makecell[c]{91.1\\(89.1--92.8)} & \makecell[c]{67.6\\(64.9--70.1)} & +23.5 \\
\makecell[cl]{Lumbar degenerative\\change} & P & 0.8660 & 493 (290) & 198 & 0 & \makecell[c]{40.2\\(35.9--44.5)} & \makecell[c]{100.0\\(98.1--100.0)} & \makecell[c]{68.3\\(62.7--73.4)} & +41.2 \\
\addlinespace[0.3em]
\bottomrule
\end{tabular*}}
\vspace{1pt}
\end{table}
\endgroup

%% file: tables/ReaderStudyPrimaryOutcomes.tex
\begingroup
\begin{table}[!htbp]
    \centering
    \caption{\textbf{Reader-level paired balanced accuracy in the randomized crossover reader study.} Each of the 10 readers interpreted the same 320 cases under unaided and AI-assisted conditions. Balanced accuracy was calculated for each disease and averaged across the 4 diseases for each reader under each condition. Differences are AI-assisted minus unaided values, expressed in percentage points (pp). The overall row reports means across readers. The 95\% confidence interval (CI) for the overall paired difference was calculated using 1,000 paired two-way bootstrap resamples of readers and cases.}
    \label{tab:reader-level-primary}
    \SmartXFitTable{\textwidth}{
\begin{tabular}{@{}lllccc@{}}
        \toprule
        \multirow{2}{*}{\textbf{Reader}} & \multirow{2}{*}{\textbf{Seniority}} & \multirow{2}{*}{\textbf{Sequence}} & \multicolumn{3}{c}{\textbf{Macro balanced accuracy}} \\
        \cmidrule(lr){4-6}
        & & & \textbf{Unaided} & \textbf{AI-assisted} & \textbf{Difference} \\
        \midrule
        R01 & Junior & AI $\rightarrow$ unaided & 77.2\% & 88.1\% & +10.9~pp \\
        R02 & Senior & AI $\rightarrow$ unaided & 78.1\% & 88.5\% & +10.4~pp \\
        R03 & Junior & Unaided $\rightarrow$ AI & 80.4\% & 91.3\% & +10.9~pp \\
        R04 & Senior & AI $\rightarrow$ unaided & 83.3\% & 90.4\% & +7.0~pp \\
        R05 & Junior & Unaided $\rightarrow$ AI & 68.9\% & 77.9\% & +9.0~pp \\
        R06 & Senior & Unaided $\rightarrow$ AI & 82.1\% & 88.5\% & +6.4~pp \\
        R07 & Senior & AI $\rightarrow$ unaided & 83.6\% & 85.2\% & +1.6~pp \\
        R08 & Senior & Unaided $\rightarrow$ AI & 83.1\% & 85.9\% & +2.8~pp \\
        R09 & Junior & AI $\rightarrow$ unaided & 81.0\% & 83.2\% & +2.2~pp \\
        R10 & Junior & Unaided $\rightarrow$ AI & 75.5\% & 84.7\% & +9.2~pp \\
        \midrule
        \multicolumn{3}{@{}l}{\textbf{Overall mean}} & \textbf{79.3\%} & \textbf{86.4\%} & \textbf{+7.0~pp (95\% CI, 4.1--9.9)} \\
        \bottomrule
\end{tabular}
    }
\end{table}
\endgroup

%% file: tables/ReaderStudyDiseasePerformance.tex
\begingroup
\begin{table}[!htbp]
    \centering
    \caption{\textbf{Disease-specific diagnostic performance in the randomized crossover reader study.} Values are means across the 10 readers under unaided and AI-assisted conditions, with 95\% confidence intervals (CIs) calculated using paired two-way bootstrap resampling of readers and cases. Differences are AI-assisted minus unaided values, expressed in percentage points (pp). \textit{P} values were obtained using exact sign-flip tests across the 10 readers and adjusted across the 4 diseases within each metric using the Benjamini--Hochberg false discovery rate (FDR) procedure.}
    \label{tab:reader-disease-performance}
    \SmartXFitTable{\textwidth}{
\begin{tabular}{@{}llcccc@{}}
        \toprule
        \textbf{Disease} & \textbf{Metric} & \textbf{Unaided (95\% CI)} & \textbf{AI-assisted (95\% CI)} & \textbf{Difference (95\% CI)} & \textbf{FDR-adjusted \textit{P}} \\
        \midrule
         & Balanced accuracy & \makecell[c]{79.1\%\\(73.4\%--84.3\%)} & \makecell[c]{86.9\%\\(80.1\%--92.2\%)} & \makecell[c]{+7.7~pp\\(1.5 to 13.8~pp)} & $0.018$ \\
        Pneumothorax & Sensitivity & \makecell[c]{63.8\%\\(52.3\%--74.1\%)} & \makecell[c]{81.5\%\\(67.4\%--92.1\%)} & \makecell[c]{+17.7~pp\\(6.1 to 28.2~pp)} & $0.020$ \\
         & Specificity & \makecell[c]{94.4\%\\(88.3\%--98.8\%)} & \makecell[c]{92.2\%\\(85.4\%--97.3\%)} & \makecell[c]{-2.2~pp\\(-8.5 to 3.4~pp)} & $0.302$ \\
        \midrule
         & Balanced accuracy & \makecell[c]{78.3\%\\(72.2\%--84.4\%)} & \makecell[c]{85.2\%\\(78.7\%--91.5\%)} & \makecell[c]{+6.9~pp\\(0.5 to 13.6~pp)} & $0.062$ \\
        Intestinal obstruction & Sensitivity & \makecell[c]{65.1\%\\(52.6\%--76.9\%)} & \makecell[c]{79.7\%\\(68.2\%--91.0\%)} & \makecell[c]{+14.6~pp\\(0.2 to 29.2~pp)} & $0.100$ \\
         & Specificity & \makecell[c]{91.5\%\\(83.9\%--97.3\%)} & \makecell[c]{90.7\%\\(82.7\%--96.8\%)} & \makecell[c]{-0.7~pp\\(-6.8 to 5.1~pp)} & $0.867$ \\
        \midrule
         & Balanced accuracy & \makecell[c]{82.4\%\\(76.1\%--88.4\%)} & \makecell[c]{87.1\%\\(81.4\%--92.3\%)} & \makecell[c]{+4.8~pp\\(1.0 to 9.1~pp)} & $0.016$ \\
        Renal calculus & Sensitivity & \makecell[c]{82.7\%\\(73.7\%--91.5\%)} & \makecell[c]{86.3\%\\(77.1\%--94.4\%)} & \makecell[c]{+3.7~pp\\(-2.2 to 9.8~pp)} & $0.100$ \\
         & Specificity & \makecell[c]{82.1\%\\(72.1\%--90.0\%)} & \makecell[c]{87.9\%\\(78.5\%--94.9\%)} & \makecell[c]{+5.9~pp\\(-0.3 to 12.1~pp)} & $0.156$ \\
        \midrule
         & Balanced accuracy & \makecell[c]{77.6\%\\(69.8\%--84.3\%)} & \makecell[c]{86.2\%\\(79.9\%--91.9\%)} & \makecell[c]{+8.7~pp\\(1.7 to 15.8~pp)} & $0.016$ \\
        Spondylolysis & Sensitivity & \makecell[c]{69.3\%\\(55.4\%--81.5\%)} & \makecell[c]{81.5\%\\(71.5\%--91.0\%)} & \makecell[c]{+12.2~pp\\(0.0 to 24.6~pp)} & $0.020$ \\
         & Specificity & \makecell[c]{85.9\%\\(76.1\%--92.8\%)} & \makecell[c]{91.0\%\\(83.1\%--96.7\%)} & \makecell[c]{+5.1~pp\\(-4.1 to 13.9~pp)} & $0.254$ \\
        \bottomrule
\end{tabular}
    }
\end{table}
\endgroup

%% file: tables/ReaderStudySecondaryOutcomes.tex
\begingroup
\begin{table}[!htbp]
\centering
\caption{\textbf{Additional outcomes and subgroup analyses in the randomized crossover reader study.} Diagnostic-performance estimates are reader-level macro averages. Differences are AI-assisted minus unaided values, expressed in percentage points (pp) for diagnostic performance. All confidence intervals (CIs) are 95\% intervals. Bootstrap CIs were based on 1,000 resamples. CIs for diagnostic performance and mean confidence scores used paired two-way bootstrap resampling of readers and cases; those for Fleiss' \(\kappa\) used paired case-bootstrap resampling stratified by disease and reference label. Reading-time estimates are adjusted geometric means from the mixed-effects model. Effects are reported as AI-assisted-to-unaided time ratios with model-based 95\% CIs and corresponding percentage changes. Disease-specific $P$ values were adjusted across the 4 diseases within each outcome using the Benjamini--Hochberg procedure.}
\label{tab:reader-secondary-outcomes}
\vspace{2pt}
{\fontsize{8.5}{10.2}\selectfont
\setlength{\tabcolsep}{4pt}
\renewcommand{\arraystretch}{1.0}
\newlength{\SmartXTWidthTmp}
\newlength{\SmartXTWidthA}
\newlength{\SmartXTWidthB}
\newlength{\SmartXTWidthC}
\newlength{\SmartXTWidthD}
\newlength{\SmartXTWidthE}
\newlength{\SmartXTWidthF}
\settowidth{\SmartXTWidthTmp}{\textbf{Metric (reader group)}}
\ifdim\SmartXTWidthTmp>\SmartXTWidthA\setlength{\SmartXTWidthA}{\SmartXTWidthTmp}\fi
\settowidth{\SmartXTWidthTmp}{\textbf{Unaided (\%)}}
\ifdim\SmartXTWidthTmp>\SmartXTWidthB\setlength{\SmartXTWidthB}{\SmartXTWidthTmp}\fi
\settowidth{\SmartXTWidthTmp}{\textbf{AI-assisted (\%)}}
\ifdim\SmartXTWidthTmp>\SmartXTWidthC\setlength{\SmartXTWidthC}{\SmartXTWidthTmp}\fi
\settowidth{\SmartXTWidthTmp}{\textbf{Difference (pp; 95\% CI)}}
\ifdim\SmartXTWidthTmp>\SmartXTWidthD\setlength{\SmartXTWidthD}{\SmartXTWidthTmp}\fi
\settowidth{\SmartXTWidthTmp}{\textbf{$P$ value}}
\ifdim\SmartXTWidthTmp>\SmartXTWidthF\setlength{\SmartXTWidthF}{\SmartXTWidthTmp}\fi
\settowidth{\SmartXTWidthTmp}{Macro balanced accuracy (Junior)}
\ifdim\SmartXTWidthTmp>\SmartXTWidthA\setlength{\SmartXTWidthA}{\SmartXTWidthTmp}\fi
\settowidth{\SmartXTWidthTmp}{76.6}
\ifdim\SmartXTWidthTmp>\SmartXTWidthB\setlength{\SmartXTWidthB}{\SmartXTWidthTmp}\fi
\settowidth{\SmartXTWidthTmp}{85.1}
\ifdim\SmartXTWidthTmp>\SmartXTWidthC\setlength{\SmartXTWidthC}{\SmartXTWidthTmp}\fi
\settowidth{\SmartXTWidthTmp}{+8.4 (5.3 to 10.5)}
\ifdim\SmartXTWidthTmp>\SmartXTWidthD\setlength{\SmartXTWidthD}{\SmartXTWidthTmp}\fi
\settowidth{\SmartXTWidthTmp}{$0.062$}
\ifdim\SmartXTWidthTmp>\SmartXTWidthF\setlength{\SmartXTWidthF}{\SmartXTWidthTmp}\fi
\settowidth{\SmartXTWidthTmp}{Macro balanced accuracy (Senior)}
\ifdim\SmartXTWidthTmp>\SmartXTWidthA\setlength{\SmartXTWidthA}{\SmartXTWidthTmp}\fi
\settowidth{\SmartXTWidthTmp}{82.1}
\ifdim\SmartXTWidthTmp>\SmartXTWidthB\setlength{\SmartXTWidthB}{\SmartXTWidthTmp}\fi
\settowidth{\SmartXTWidthTmp}{87.7}
\ifdim\SmartXTWidthTmp>\SmartXTWidthC\setlength{\SmartXTWidthC}{\SmartXTWidthTmp}\fi
\settowidth{\SmartXTWidthTmp}{+5.6 (2.9 to 8.2)}
\ifdim\SmartXTWidthTmp>\SmartXTWidthD\setlength{\SmartXTWidthD}{\SmartXTWidthTmp}\fi
\settowidth{\SmartXTWidthTmp}{$0.062$}
\ifdim\SmartXTWidthTmp>\SmartXTWidthF\setlength{\SmartXTWidthF}{\SmartXTWidthTmp}\fi
\settowidth{\SmartXTWidthTmp}{Macro sensitivity (All readers)}
\ifdim\SmartXTWidthTmp>\SmartXTWidthA\setlength{\SmartXTWidthA}{\SmartXTWidthTmp}\fi
\settowidth{\SmartXTWidthTmp}{70.2}
\ifdim\SmartXTWidthTmp>\SmartXTWidthB\setlength{\SmartXTWidthB}{\SmartXTWidthTmp}\fi
\settowidth{\SmartXTWidthTmp}{82.3}
\ifdim\SmartXTWidthTmp>\SmartXTWidthC\setlength{\SmartXTWidthC}{\SmartXTWidthTmp}\fi
\settowidth{\SmartXTWidthTmp}{+12.0 (7.1 to 16.8)}
\ifdim\SmartXTWidthTmp>\SmartXTWidthD\setlength{\SmartXTWidthD}{\SmartXTWidthTmp}\fi
\settowidth{\SmartXTWidthTmp}{$<0.01$}
\ifdim\SmartXTWidthTmp>\SmartXTWidthF\setlength{\SmartXTWidthF}{\SmartXTWidthTmp}\fi
\settowidth{\SmartXTWidthTmp}{Macro specificity (All readers)}
\ifdim\SmartXTWidthTmp>\SmartXTWidthA\setlength{\SmartXTWidthA}{\SmartXTWidthTmp}\fi
\settowidth{\SmartXTWidthTmp}{88.5}
\ifdim\SmartXTWidthTmp>\SmartXTWidthB\setlength{\SmartXTWidthB}{\SmartXTWidthTmp}\fi
\settowidth{\SmartXTWidthTmp}{90.5}
\ifdim\SmartXTWidthTmp>\SmartXTWidthC\setlength{\SmartXTWidthC}{\SmartXTWidthTmp}\fi
\settowidth{\SmartXTWidthTmp}{+2.0 (-1.7 to 6.4)}
\ifdim\SmartXTWidthTmp>\SmartXTWidthD\setlength{\SmartXTWidthD}{\SmartXTWidthTmp}\fi
\settowidth{\SmartXTWidthTmp}{$0.316$}
\ifdim\SmartXTWidthTmp>\SmartXTWidthF\setlength{\SmartXTWidthF}{\SmartXTWidthTmp}\fi
\settowidth{\SmartXTWidthTmp}{\textbf{Task}}
\ifdim\SmartXTWidthTmp>\SmartXTWidthA\setlength{\SmartXTWidthA}{\SmartXTWidthTmp}\fi
\settowidth{\SmartXTWidthTmp}{\textbf{Unaided (s)}}
\ifdim\SmartXTWidthTmp>\SmartXTWidthB\setlength{\SmartXTWidthB}{\SmartXTWidthTmp}\fi
\settowidth{\SmartXTWidthTmp}{\textbf{AI-assisted (s)}}
\ifdim\SmartXTWidthTmp>\SmartXTWidthC\setlength{\SmartXTWidthC}{\SmartXTWidthTmp}\fi
\settowidth{\SmartXTWidthTmp}{\textbf{Time ratio (95\% CI)}}
\ifdim\SmartXTWidthTmp>\SmartXTWidthD\setlength{\SmartXTWidthD}{\SmartXTWidthTmp}\fi
\settowidth{\SmartXTWidthTmp}{\textbf{Change (\%)}}
\ifdim\SmartXTWidthTmp>\SmartXTWidthE\setlength{\SmartXTWidthE}{\SmartXTWidthTmp}\fi
\settowidth{\SmartXTWidthTmp}{\textbf{$P$ value}}
\ifdim\SmartXTWidthTmp>\SmartXTWidthF\setlength{\SmartXTWidthF}{\SmartXTWidthTmp}\fi
\settowidth{\SmartXTWidthTmp}{Overall}
\ifdim\SmartXTWidthTmp>\SmartXTWidthA\setlength{\SmartXTWidthA}{\SmartXTWidthTmp}\fi
\settowidth{\SmartXTWidthTmp}{8.81}
\ifdim\SmartXTWidthTmp>\SmartXTWidthB\setlength{\SmartXTWidthB}{\SmartXTWidthTmp}\fi
\settowidth{\SmartXTWidthTmp}{8.08}
\ifdim\SmartXTWidthTmp>\SmartXTWidthC\setlength{\SmartXTWidthC}{\SmartXTWidthTmp}\fi
\settowidth{\SmartXTWidthTmp}{0.916 (0.890--0.944)}
\ifdim\SmartXTWidthTmp>\SmartXTWidthD\setlength{\SmartXTWidthD}{\SmartXTWidthTmp}\fi
\settowidth{\SmartXTWidthTmp}{-8.4}
\ifdim\SmartXTWidthTmp>\SmartXTWidthE\setlength{\SmartXTWidthE}{\SmartXTWidthTmp}\fi
\settowidth{\SmartXTWidthTmp}{$<0.01$}
\ifdim\SmartXTWidthTmp>\SmartXTWidthF\setlength{\SmartXTWidthF}{\SmartXTWidthTmp}\fi
\settowidth{\SmartXTWidthTmp}{Pneumothorax}
\ifdim\SmartXTWidthTmp>\SmartXTWidthA\setlength{\SmartXTWidthA}{\SmartXTWidthTmp}\fi
\settowidth{\SmartXTWidthTmp}{10.63}
\ifdim\SmartXTWidthTmp>\SmartXTWidthB\setlength{\SmartXTWidthB}{\SmartXTWidthTmp}\fi
\settowidth{\SmartXTWidthTmp}{8.79}
\ifdim\SmartXTWidthTmp>\SmartXTWidthC\setlength{\SmartXTWidthC}{\SmartXTWidthTmp}\fi
\settowidth{\SmartXTWidthTmp}{0.825 (0.777--0.877)}
\ifdim\SmartXTWidthTmp>\SmartXTWidthD\setlength{\SmartXTWidthD}{\SmartXTWidthTmp}\fi
\settowidth{\SmartXTWidthTmp}{-17.5}
\ifdim\SmartXTWidthTmp>\SmartXTWidthE\setlength{\SmartXTWidthE}{\SmartXTWidthTmp}\fi
\settowidth{\SmartXTWidthTmp}{$<0.01$}
\ifdim\SmartXTWidthTmp>\SmartXTWidthF\setlength{\SmartXTWidthF}{\SmartXTWidthTmp}\fi
\settowidth{\SmartXTWidthTmp}{Intestinal obstruction}
\ifdim\SmartXTWidthTmp>\SmartXTWidthA\setlength{\SmartXTWidthA}{\SmartXTWidthTmp}\fi
\settowidth{\SmartXTWidthTmp}{6.83}
\ifdim\SmartXTWidthTmp>\SmartXTWidthB\setlength{\SmartXTWidthB}{\SmartXTWidthTmp}\fi
\settowidth{\SmartXTWidthTmp}{6.57}
\ifdim\SmartXTWidthTmp>\SmartXTWidthC\setlength{\SmartXTWidthC}{\SmartXTWidthTmp}\fi
\settowidth{\SmartXTWidthTmp}{0.962 (0.908--1.018)}
\ifdim\SmartXTWidthTmp>\SmartXTWidthD\setlength{\SmartXTWidthD}{\SmartXTWidthTmp}\fi
\settowidth{\SmartXTWidthTmp}{-3.8}
\ifdim\SmartXTWidthTmp>\SmartXTWidthE\setlength{\SmartXTWidthE}{\SmartXTWidthTmp}\fi
\settowidth{\SmartXTWidthTmp}{$0.182$}
\ifdim\SmartXTWidthTmp>\SmartXTWidthF\setlength{\SmartXTWidthF}{\SmartXTWidthTmp}\fi
\settowidth{\SmartXTWidthTmp}{Renal calculus}
\ifdim\SmartXTWidthTmp>\SmartXTWidthA\setlength{\SmartXTWidthA}{\SmartXTWidthTmp}\fi
\settowidth{\SmartXTWidthTmp}{7.02}
\ifdim\SmartXTWidthTmp>\SmartXTWidthB\setlength{\SmartXTWidthB}{\SmartXTWidthTmp}\fi
\settowidth{\SmartXTWidthTmp}{6.59}
\ifdim\SmartXTWidthTmp>\SmartXTWidthC\setlength{\SmartXTWidthC}{\SmartXTWidthTmp}\fi
\settowidth{\SmartXTWidthTmp}{0.938 (0.890--0.988)}
\ifdim\SmartXTWidthTmp>\SmartXTWidthD\setlength{\SmartXTWidthD}{\SmartXTWidthTmp}\fi
\settowidth{\SmartXTWidthTmp}{-6.2}
\ifdim\SmartXTWidthTmp>\SmartXTWidthE\setlength{\SmartXTWidthE}{\SmartXTWidthTmp}\fi
\settowidth{\SmartXTWidthTmp}{$0.031$}
\ifdim\SmartXTWidthTmp>\SmartXTWidthF\setlength{\SmartXTWidthF}{\SmartXTWidthTmp}\fi
\settowidth{\SmartXTWidthTmp}{Spondylolysis}
\ifdim\SmartXTWidthTmp>\SmartXTWidthA\setlength{\SmartXTWidthA}{\SmartXTWidthTmp}\fi
\settowidth{\SmartXTWidthTmp}{11.92}
\ifdim\SmartXTWidthTmp>\SmartXTWidthB\setlength{\SmartXTWidthB}{\SmartXTWidthTmp}\fi
\settowidth{\SmartXTWidthTmp}{11.25}
\ifdim\SmartXTWidthTmp>\SmartXTWidthC\setlength{\SmartXTWidthC}{\SmartXTWidthTmp}\fi
\settowidth{\SmartXTWidthTmp}{0.944 (0.893--0.998)}
\ifdim\SmartXTWidthTmp>\SmartXTWidthD\setlength{\SmartXTWidthD}{\SmartXTWidthTmp}\fi
\settowidth{\SmartXTWidthTmp}{-5.6}
\ifdim\SmartXTWidthTmp>\SmartXTWidthE\setlength{\SmartXTWidthE}{\SmartXTWidthTmp}\fi
\settowidth{\SmartXTWidthTmp}{$0.058$}
\ifdim\SmartXTWidthTmp>\SmartXTWidthF\setlength{\SmartXTWidthF}{\SmartXTWidthTmp}\fi
\settowidth{\SmartXTWidthTmp}{\textbf{Task}}
\ifdim\SmartXTWidthTmp>\SmartXTWidthA\setlength{\SmartXTWidthA}{\SmartXTWidthTmp}\fi
\settowidth{\SmartXTWidthTmp}{\textbf{Unaided $\kappa$}}
\ifdim\SmartXTWidthTmp>\SmartXTWidthB\setlength{\SmartXTWidthB}{\SmartXTWidthTmp}\fi
\settowidth{\SmartXTWidthTmp}{\textbf{AI-assisted $\kappa$}}
\ifdim\SmartXTWidthTmp>\SmartXTWidthC\setlength{\SmartXTWidthC}{\SmartXTWidthTmp}\fi
\settowidth{\SmartXTWidthTmp}{\textbf{Difference (95\% CI)}}
\ifdim\SmartXTWidthTmp>\SmartXTWidthD\setlength{\SmartXTWidthD}{\SmartXTWidthTmp}\fi
\settowidth{\SmartXTWidthTmp}{\textbf{$P$ value}}
\ifdim\SmartXTWidthTmp>\SmartXTWidthF\setlength{\SmartXTWidthF}{\SmartXTWidthTmp}\fi
\settowidth{\SmartXTWidthTmp}{Overall}
\ifdim\SmartXTWidthTmp>\SmartXTWidthA\setlength{\SmartXTWidthA}{\SmartXTWidthTmp}\fi
\settowidth{\SmartXTWidthTmp}{0.537}
\ifdim\SmartXTWidthTmp>\SmartXTWidthB\setlength{\SmartXTWidthB}{\SmartXTWidthTmp}\fi
\settowidth{\SmartXTWidthTmp}{0.687}
\ifdim\SmartXTWidthTmp>\SmartXTWidthC\setlength{\SmartXTWidthC}{\SmartXTWidthTmp}\fi
\settowidth{\SmartXTWidthTmp}{+0.150 (0.109 to 0.186)}
\ifdim\SmartXTWidthTmp>\SmartXTWidthD\setlength{\SmartXTWidthD}{\SmartXTWidthTmp}\fi
\settowidth{\SmartXTWidthTmp}{$<0.01$}
\ifdim\SmartXTWidthTmp>\SmartXTWidthF\setlength{\SmartXTWidthF}{\SmartXTWidthTmp}\fi
\settowidth{\SmartXTWidthTmp}{Pneumothorax}
\ifdim\SmartXTWidthTmp>\SmartXTWidthA\setlength{\SmartXTWidthA}{\SmartXTWidthTmp}\fi
\settowidth{\SmartXTWidthTmp}{0.474}
\ifdim\SmartXTWidthTmp>\SmartXTWidthB\setlength{\SmartXTWidthB}{\SmartXTWidthTmp}\fi
\settowidth{\SmartXTWidthTmp}{0.615}
\ifdim\SmartXTWidthTmp>\SmartXTWidthC\setlength{\SmartXTWidthC}{\SmartXTWidthTmp}\fi
\settowidth{\SmartXTWidthTmp}{+0.141 (0.059 to 0.231)}
\ifdim\SmartXTWidthTmp>\SmartXTWidthD\setlength{\SmartXTWidthD}{\SmartXTWidthTmp}\fi
\settowidth{\SmartXTWidthTmp}{$<0.01$}
\ifdim\SmartXTWidthTmp>\SmartXTWidthF\setlength{\SmartXTWidthF}{\SmartXTWidthTmp}\fi
\settowidth{\SmartXTWidthTmp}{Intestinal obstruction}
\ifdim\SmartXTWidthTmp>\SmartXTWidthA\setlength{\SmartXTWidthA}{\SmartXTWidthTmp}\fi
\settowidth{\SmartXTWidthTmp}{0.571}
\ifdim\SmartXTWidthTmp>\SmartXTWidthB\setlength{\SmartXTWidthB}{\SmartXTWidthTmp}\fi
\settowidth{\SmartXTWidthTmp}{0.648}
\ifdim\SmartXTWidthTmp>\SmartXTWidthC\setlength{\SmartXTWidthC}{\SmartXTWidthTmp}\fi
\settowidth{\SmartXTWidthTmp}{+0.077 (0.012 to 0.152)}
\ifdim\SmartXTWidthTmp>\SmartXTWidthD\setlength{\SmartXTWidthD}{\SmartXTWidthTmp}\fi
\settowidth{\SmartXTWidthTmp}{$0.033$}
\ifdim\SmartXTWidthTmp>\SmartXTWidthF\setlength{\SmartXTWidthF}{\SmartXTWidthTmp}\fi
\settowidth{\SmartXTWidthTmp}{Renal calculus}
\ifdim\SmartXTWidthTmp>\SmartXTWidthA\setlength{\SmartXTWidthA}{\SmartXTWidthTmp}\fi
\settowidth{\SmartXTWidthTmp}{0.655}
\ifdim\SmartXTWidthTmp>\SmartXTWidthB\setlength{\SmartXTWidthB}{\SmartXTWidthTmp}\fi
\settowidth{\SmartXTWidthTmp}{0.743}
\ifdim\SmartXTWidthTmp>\SmartXTWidthC\setlength{\SmartXTWidthC}{\SmartXTWidthTmp}\fi
\settowidth{\SmartXTWidthTmp}{+0.088 (0.029 to 0.149)}
\ifdim\SmartXTWidthTmp>\SmartXTWidthD\setlength{\SmartXTWidthD}{\SmartXTWidthTmp}\fi
\settowidth{\SmartXTWidthTmp}{$<0.01$}
\ifdim\SmartXTWidthTmp>\SmartXTWidthF\setlength{\SmartXTWidthF}{\SmartXTWidthTmp}\fi
\settowidth{\SmartXTWidthTmp}{Spondylolysis}
\ifdim\SmartXTWidthTmp>\SmartXTWidthA\setlength{\SmartXTWidthA}{\SmartXTWidthTmp}\fi
\settowidth{\SmartXTWidthTmp}{0.408}
\ifdim\SmartXTWidthTmp>\SmartXTWidthB\setlength{\SmartXTWidthB}{\SmartXTWidthTmp}\fi
\settowidth{\SmartXTWidthTmp}{0.738}
\ifdim\SmartXTWidthTmp>\SmartXTWidthC\setlength{\SmartXTWidthC}{\SmartXTWidthTmp}\fi
\settowidth{\SmartXTWidthTmp}{+0.330 (0.237 to 0.436)}
\ifdim\SmartXTWidthTmp>\SmartXTWidthD\setlength{\SmartXTWidthD}{\SmartXTWidthTmp}\fi
\settowidth{\SmartXTWidthTmp}{$<0.01$}
\ifdim\SmartXTWidthTmp>\SmartXTWidthF\setlength{\SmartXTWidthF}{\SmartXTWidthTmp}\fi
\settowidth{\SmartXTWidthTmp}{\textbf{Metric}}
\ifdim\SmartXTWidthTmp>\SmartXTWidthA\setlength{\SmartXTWidthA}{\SmartXTWidthTmp}\fi
\settowidth{\SmartXTWidthTmp}{\textbf{Unaided}}
\ifdim\SmartXTWidthTmp>\SmartXTWidthB\setlength{\SmartXTWidthB}{\SmartXTWidthTmp}\fi
\settowidth{\SmartXTWidthTmp}{\textbf{AI-assisted}}
\ifdim\SmartXTWidthTmp>\SmartXTWidthC\setlength{\SmartXTWidthC}{\SmartXTWidthTmp}\fi
\settowidth{\SmartXTWidthTmp}{\textbf{Difference (95\% CI)}}
\ifdim\SmartXTWidthTmp>\SmartXTWidthD\setlength{\SmartXTWidthD}{\SmartXTWidthTmp}\fi
\settowidth{\SmartXTWidthTmp}{\textbf{$P$ value}}
\ifdim\SmartXTWidthTmp>\SmartXTWidthF\setlength{\SmartXTWidthF}{\SmartXTWidthTmp}\fi
\settowidth{\SmartXTWidthTmp}{Mean diagnostic confidence}
\ifdim\SmartXTWidthTmp>\SmartXTWidthA\setlength{\SmartXTWidthA}{\SmartXTWidthTmp}\fi
\settowidth{\SmartXTWidthTmp}{3.88}
\ifdim\SmartXTWidthTmp>\SmartXTWidthB\setlength{\SmartXTWidthB}{\SmartXTWidthTmp}\fi
\settowidth{\SmartXTWidthTmp}{4.10}
\ifdim\SmartXTWidthTmp>\SmartXTWidthC\setlength{\SmartXTWidthC}{\SmartXTWidthTmp}\fi
\settowidth{\SmartXTWidthTmp}{+0.22 (0.10 to 0.33)}
\ifdim\SmartXTWidthTmp>\SmartXTWidthD\setlength{\SmartXTWidthD}{\SmartXTWidthTmp}\fi
\settowidth{\SmartXTWidthTmp}{$0.012$}
\ifdim\SmartXTWidthTmp>\SmartXTWidthF\setlength{\SmartXTWidthF}{\SmartXTWidthTmp}\fi
\textbf{a. Diagnostic performance}
\par\vspace{2pt}
\begin{tabular}{@{}w{l}{\SmartXTWidthA}w{c}{\SmartXTWidthB}w{c}{\SmartXTWidthC}w{c}{\SmartXTWidthD}w{c}{\SmartXTWidthE}w{c}{\SmartXTWidthF}@{}}
\toprule
\textbf{Metric (reader group)} & \textbf{Unaided (\%)} & \textbf{AI-assisted (\%)} & \textbf{Difference (pp; 95\% CI)} &  & \textbf{$P$ value} \\
\midrule
Macro balanced accuracy (Junior) & 76.6 & 85.1 & +8.4 (5.3 to 10.5) &  & $0.062$ \\
Macro balanced accuracy (Senior) & 82.1 & 87.7 & +5.6 (2.9 to 8.2) &  & $0.062$ \\
Macro sensitivity (All readers) & 70.2 & 82.3 & +12.0 (7.1 to 16.8) &  & $<0.01$ \\
Macro specificity (All readers) & 88.5 & 90.5 & +2.0 (-1.7 to 6.4) &  & $0.316$ \\
\bottomrule
\end{tabular}\par
\par\vspace{3pt}
\textbf{b. Reading time}
\par\vspace{2pt}
\begin{tabular}{@{}w{l}{\SmartXTWidthA}w{c}{\SmartXTWidthB}w{c}{\SmartXTWidthC}w{c}{\SmartXTWidthD}w{c}{\SmartXTWidthE}w{c}{\SmartXTWidthF}@{}}
\toprule
\textbf{Task} & \textbf{Unaided (s)} & \textbf{AI-assisted (s)} & \textbf{Time ratio (95\% CI)} & \textbf{Change (\%)} & \textbf{$P$ value} \\
\midrule
Overall & 8.81 & 8.08 & 0.916 (0.890--0.944) & -8.4 & $<0.01$ \\
Pneumothorax & 10.63 & 8.79 & 0.825 (0.777--0.877) & -17.5 & $<0.01$ \\
Intestinal obstruction & 6.83 & 6.57 & 0.962 (0.908--1.018) & -3.8 & $0.182$ \\
Renal calculus & 7.02 & 6.59 & 0.938 (0.890--0.988) & -6.2 & $0.031$ \\
Spondylolysis & 11.92 & 11.25 & 0.944 (0.893--0.998) & -5.6 & $0.058$ \\
\bottomrule
\end{tabular}\par
\par\vspace{3pt}
\textbf{c. Inter-reader agreement}
\par\vspace{2pt}
\begin{tabular}{@{}w{l}{\SmartXTWidthA}w{c}{\SmartXTWidthB}w{c}{\SmartXTWidthC}w{c}{\SmartXTWidthD}w{c}{\SmartXTWidthE}w{c}{\SmartXTWidthF}@{}}
\toprule
\textbf{Task} & \textbf{Unaided $\kappa$} & \textbf{AI-assisted $\kappa$} & \textbf{Difference (95\% CI)} &  & \textbf{$P$ value} \\
\midrule
Overall & 0.537 & 0.687 & +0.150 (0.109 to 0.186) &  & $<0.01$ \\
Pneumothorax & 0.474 & 0.615 & +0.141 (0.059 to 0.231) &  & $<0.01$ \\
Intestinal obstruction & 0.571 & 0.648 & +0.077 (0.012 to 0.152) &  & $0.033$ \\
Renal calculus & 0.655 & 0.743 & +0.088 (0.029 to 0.149) &  & $<0.01$ \\
Spondylolysis & 0.408 & 0.738 & +0.330 (0.237 to 0.436) &  & $<0.01$ \\
\bottomrule
\end{tabular}\par
\par\vspace{3pt}
\textbf{d. Diagnostic confidence}
\par\vspace{2pt}
\begin{tabular}{@{}w{l}{\SmartXTWidthA}w{c}{\SmartXTWidthB}w{c}{\SmartXTWidthC}w{c}{\SmartXTWidthD}w{c}{\SmartXTWidthE}w{c}{\SmartXTWidthF}@{}}
\toprule
\textbf{Metric} & \textbf{Unaided} & \textbf{AI-assisted} & \textbf{Difference (95\% CI)} &  & \textbf{$P$ value} \\
\midrule
Mean diagnostic confidence & 3.88 & 4.10 & +0.22 (0.10 to 0.33) &  & $0.012$ \\
\bottomrule
\end{tabular}\par
}
\end{table}
\endgroup

%% file: tables/ReaderStudySurvey.tex
\begingroup
\begin{table}[!htbp]
    \centering
    \caption{\textbf{Post-study reader questionnaire.} Values are response counts from 10 readers on 5-point rating scales. For items 1--11, scores range from 1 (strongly disagree) to 5 (strongly agree). For item 12, scores range from 1 (very poor) to 5 (very good). Responses to the negatively worded item 6 are shown without reverse coding.}
    \label{tab:reader-survey}
    \SmartXFitTable{0.9\textwidth}{
\begin{tabular}{@{}cm{0.65\textwidth}ccccc@{}}
        \toprule
        \textbf{No.} & \textbf{Question} & \textbf{1} & \textbf{2} & \textbf{3} & \textbf{4} & \textbf{5} \\
        \midrule
        1 & AI diagnostic decisions were helpful for my diagnostic decisions. & 0 & 0 & 0 & 6 & 4 \\
        2 & AI-predicted probabilities were helpful for my diagnostic decisions. & 0 & 0 & 0 & 8 & 2 \\
        3 & The combined AI information influenced my final diagnostic decisions. & 0 & 1 & 2 & 6 & 1 \\
        4 & AI assistance increased my confidence in the diagnosis. & 0 & 0 & 0 & 8 & 2 \\
        5 & When my initial judgment disagreed with AI, the prediction prompted me to re-examine the image. & 0 & 0 & 0 & 5 & 5 \\
        6 & I was concerned that over-reliance on AI could weaken independent judgment. & 0 & 5 & 0 & 5 & 0 \\
        7 & I would use a similar AI-assisted diagnostic system in routine clinical practice. & 0 & 0 & 0 & 6 & 4 \\
        8 & The AI-assisted system could improve diagnostic accuracy. & 0 & 0 & 1 & 5 & 4 \\
        9 & The AI-assisted system could improve diagnostic efficiency. & 0 & 0 & 0 & 8 & 2 \\
        10 & The AI-assisted system could reduce missed diagnoses. & 0 & 0 & 1 & 6 & 3 \\
        11 & The AI-assisted system could reduce false-positive diagnoses. & 0 & 0 & 3 & 5 & 2 \\
        12 & Overall rating of the AI-assisted diagnostic system. & 0 & 0 & 1 & 7 & 2 \\
        \bottomrule
\end{tabular}
    }
\end{table}
\endgroup

%% file: tables/PretrainingConfigurations.tex
\begin{table}[!htbp]
    \centering
    \caption{\textbf{Additional analyses of pretraining configurations.} Values are unweighted means across 28 classification datasets evaluated using frozen visual representations. Alignment-strategy and anatomical-scope comparisons used SmartX-Base.}
    \label{tab:pretraining-configurations}
    \begin{tabular}{@{}lllc@{}}
        \toprule
        \textbf{Analysis} & \textbf{Configuration} & \textbf{Pretraining setup} & \textbf{Mean MCC} \\
        \midrule
        \multirow{3}{*}{Alignment strategy} & Global-to-local & Global alignment followed by local selected alignment & 0.5403 \\
                           & Without global & Local selected alignment throughout pretraining & 0.5280 \\
                           & Without local & Global pooled-report alignment throughout pretraining & 0.5334 \\
        \midrule
        \multirow{2}{*}{Anatomical scope} & Multi-region & Radiographs from all 10 anatomical regions & 0.5403 \\
                           & Chest only & Chest radiographs only & 0.4994 \\
        \midrule
        \multirow{2}{*}{Model configuration} & \ours{}-Base & Swin-B encoder at \(224\times224\) resolution & 0.5403 \\
                            & \ours{}-Large & Swin-L encoder at \(768\times768\) resolution & 0.5752 \\
        \bottomrule
    \end{tabular}
\end{table}

%% file: tables/StatisticalTest.tex
\begin{table}[!htbp]
\centering
\caption{\textbf{Overall model comparisons using Friedman tests.} Comparisons used mean AUROC across classification datasets or the 10 anatomical regions in internal clinical evaluation, and AP50 across detection datasets. The benchmark aggregate combined 28 linear-probe and 7 detection datasets evaluated across all 8 models.}
\label{tab:friedman_results}
\begin{tabular}{lcccccc}
\toprule
\textbf{Analysis set} & \textbf{Models} & \textbf{Paired tasks, $n$} & \textbf{$\chi^{2}$} & \textbf{df} & \textbf{\textit{P} value} & \textbf{Kendall's $W$} \\
\midrule
Benchmark aggregate & 8 & 35 & 163.79 & 7 & $<0.01$ & 0.67 \\
Linear probe & 8 & 28 & 142.77 & 7 & $<0.01$ & 0.73 \\
Zero-shot & 5 & 28 & 46.00 & 4 & $<0.01$ & 0.41 \\
Detection & 8 & 7 & 28.76 & 7 & $<0.01$ & 0.59 \\
Examination-level abnormality classification & 8 & 10 & 63.40 & 7 & $<0.01$ & 0.91 \\
\bottomrule
\end{tabular}
\end{table}

\begin{table}[!htbp]
\centering
\caption{\textbf{Overall comparisons between SmartX and baseline models.} Paired Wilcoxon signed-rank tests used mean AUROC for classification and AP50 for detection, with Benjamini--Hochberg adjustment across baselines within each analysis set. The benchmark aggregate combined available linear-probe, zero-shot and detection tasks, with task counts varying by baseline. Clinical comparisons used the 10 anatomical regions in internal clinical evaluation. Wins indicate tasks on which SmartX achieved a higher score.}
\label{tab:wilcoxon_results}
\begin{tabular}{@{}lccc@{}}
\toprule
\textbf{Comparison} & \textbf{Paired tasks, $n$} & \textbf{\ours{} wins} & \textbf{Benjamini--Hochberg FDR-adjusted \textit{P}} \\
\midrule
\multicolumn{4}{@{}l}{\textbf{Benchmarks}} \\
\cmidrule(lr){1-4}
\ours{} vs ARK$^+$ & 35 & 30/35 & $<0.01$ \\
\ours{} vs RAD-DINO & 35 & 33/35 & $<0.01$ \\
\ours{} vs CheSS & 35 & 35/35 & $<0.01$ \\
\ours{} vs BiomedCLIP & 63 & 57/63 & $<0.01$ \\
\ours{} vs MaCo & 63 & 61/63 & $<0.01$ \\
\ours{} vs CheXzero & 63 & 61/63 & $<0.01$ \\
\ours{} vs GLoRIA & 63 & 58/63 & $<0.01$ \\
\addlinespace[0.35em]
\multicolumn{4}{@{}l}{\textbf{Linear probe}} \\
\cmidrule(lr){1-4}
\ours{} vs ARK$^+$ & 28 & 24/28 & $<0.01$ \\
\ours{} vs RAD-DINO & 28 & 26/28 & $<0.01$ \\
\ours{} vs CheSS & 28 & 28/28 & $<0.01$ \\
\ours{} vs BiomedCLIP & 28 & 28/28 & $<0.01$ \\
\ours{} vs MaCo & 28 & 27/28 & $<0.01$ \\
\ours{} vs CheXzero & 28 & 28/28 & $<0.01$ \\
\ours{} vs GLoRIA & 28 & 27/28 & $<0.01$ \\
\addlinespace[0.35em]
\multicolumn{4}{@{}l}{\textbf{Zero-shot}} \\
\cmidrule(lr){1-4}
\ours{} vs BiomedCLIP & 28 & 22/28 & $<0.01$ \\
\ours{} vs MaCo & 28 & 27/28 & $<0.01$ \\
\ours{} vs CheXzero & 28 & 26/28 & $<0.01$ \\
\ours{} vs GLoRIA & 28 & 24/28 & $<0.01$ \\
\addlinespace[0.35em]
\multicolumn{4}{@{}l}{\textbf{Detection}} \\
\cmidrule(lr){1-4}
\ours{} vs ARK$^+$ & 7 & 6/7 & $0.0391$ \\
\ours{} vs RAD-DINO & 7 & 7/7 & $<0.01$ \\
\ours{} vs CheSS & 7 & 7/7 & $<0.01$ \\
\ours{} vs BiomedCLIP & 7 & 7/7 & $<0.01$ \\
\ours{} vs MaCo & 7 & 7/7 & $<0.01$ \\
\ours{} vs CheXzero & 7 & 7/7 & $<0.01$ \\
\ours{} vs GLoRIA & 7 & 7/7 & $<0.01$ \\
\addlinespace[0.35em]
\multicolumn{4}{@{}l}{\textbf{Examination-level abnormality classification}} \\
\cmidrule(lr){1-4}
\ours{} vs ARK$^+$ & 10 & 10/10 & $<0.01$ \\
\ours{} vs RAD-DINO & 10 & 10/10 & $<0.01$ \\
\ours{} vs CheSS & 10 & 10/10 & $<0.01$ \\
\ours{} vs BiomedCLIP & 10 & 10/10 & $<0.01$ \\
\ours{} vs MaCo & 10 & 10/10 & $<0.01$ \\
\ours{} vs CheXzero & 10 & 10/10 & $<0.01$ \\
\ours{} vs GLoRIA & 10 & 10/10 & $<0.01$ \\
\bottomrule
\end{tabular}
\end{table}